\documentclass[11pt]{article}

\usepackage[preprint]{acl}

\usepackage{times}
\usepackage{latexsym}

\usepackage[T1]{fontenc}

\usepackage[utf8]{inputenc}

\usepackage{microtype}

\usepackage{inconsolata}

\usepackage{graphicx}

\usepackage{amsmath}
\usepackage{fvextra}

\usepackage{tabularx}
\usepackage{booktabs}
\usepackage{multirow}
\usepackage{array}
\usepackage{subcaption}
\usepackage{float}
\usepackage[table]{xcolor}
\usepackage{enumitem}
\usepackage{makecell}
\usepackage{titletoc}
\usepackage{tcolorbox}
\extrafloats{100}
\tcbuselibrary{breakable}
\newtcolorbox{promptbox}[1][]{
  #1,
  colback=gray!8,
  colframe=gray!40,
  boxrule=0.4pt,
  arc=3pt,
  left=6pt,
  right=6pt,
  top=4pt,
  bottom=4pt,
  boxsep=2pt,
}
\usepackage{cleveref}

\makeatletter
\let\orig@addtocurcol\@addtocurcol
\makeatother
\usepackage{flafter}
\makeatletter
\let\flafter@addtocurcol\@addtocurcol
\let\@addtocurcol\orig@addtocurcol
\makeatother
\crefname{figure}{Figure}{Figures}
\Crefname{figure}{Figure}{Figures}
\crefname{table}{Table}{Tables}
\Crefname{table}{Table}{Tables}
\crefname{equation}{Equation}{Equations}
\Crefname{equation}{Equation}{Equations}
\makeatletter
\newcommand{\acl@secrefs}[3]{%
  \crefformat{#1}{\S##2##1##3}%
  \crefmultiformat{#1}{\S\S##2##1##3}{ and~##2##1##3}{, ##2##1##3}{, and~##2##1##3}%
  \crefrangeformat{#1}{\S\S##3##1##4--##5##2##6}%
  \Crefformat{#1}{#2~##2##1##3}%
  \Crefmultiformat{#1}{#3~##2##1##3}{ and~##2##1##3}{, ##2##1##3}{, and~##2##1##3}%
  \Crefrangeformat{#1}{#3~##3##1##4--##5##2##6}%
}
\acl@secrefs{section}{Section}{Sections}
\acl@secrefs{subsection}{Section}{Sections}
\acl@secrefs{subsubsection}{Section}{Sections}
\acl@secrefs{appendix}{Appendix}{Appendices}
\acl@secrefs{subappendix}{Appendix}{Appendices}
\acl@secrefs{subsubappendix}{Appendix}{Appendices}
\makeatother
\newcommand{\hl}[1]{\cellcolor{gray!15}#1}

\title{Confidence Has Parts: The Circuit Components Behind Verbalised Confidence in LLMs}

\author{Benjamin Wong\thanks{Work done while at Imperial College London.} \\
  Department of Computing \\
  Imperial College London \\
\And
  Lihu Chen \\
  Inria Saclay \\
  Palaiseau, France \\
  \texttt{lihu.chen@inria.fr} \\
\And
  Francesca Toni \\
  Department of Computing \\
  Imperial College London \\
  \texttt{ft@imperial.ac.uk} \\}

\begin{document}
\maketitle
\begin{abstract}
LLMs can express uncertainty in their responses, but these verbalised confidences (VCs) tend to be overconfident. It remains unclear how LLMs compute confidence scores.  Recent work interprets the mechanism of VC through cached retrieval, i.e., a confidence direction appears in the residual stream after the answer and is later read out at the confidence token. We refine this account at the fine-grained level of circuit components. Across two models and two datasets, we identify three specialised components: (1) \emph{context-processing} components that process the question and answer, (2) \emph{confidence-direction} components that compute a high-level confidence direction, and (3) \emph{confidence-converter} components (almost all MLP blocks) that progressively translate that direction into confidence tokens. We also refine when and where confidence is cached and retrieved. Building on this, we introduce \emph{Targeted Component Steering}, which controllably changes the model's verbalised confidence with minimal impact on the semantic meaning of its answer. 
We hope our findings advance the understanding of the VC mechanism and contribute to confidence calibration in LLMs.  
\end{abstract}

\section{Introduction}
LLMs are now widely adopted, but they carry many risks \cite{bengio2024managing}, particularly hallucination, where models generate plausible but factually incorrect information \cite{huang2025survey}. Uncertainty quantification (UQ) mitigates this by giving users an additional piece of information to decide whether to trust an answer \cite{geng2024survey}. A popular form of UQ is \emph{verbalised confidence} (VC), where an LLM explicitly expresses its confidence in its answer \cite{lin2022teaching}. However, like other uncertainty expressions, VC tends to be overconfident, motivating research on internal mechanisms and calibration \cite{xiong2024can}.

Recent work~\cite{kumaran2026how} proposes a cached
retrieval mechanism for VC, 
where a confidence-related signal is formed after the answer and later retrieved
when the model verbalises its confidence (\cref{sec:existing-picture}).
Although a general picture has been established, the roles of individual circuit components
in this mechanism remain unclear. First, \citet{kumaran2026how} provide evidence that the answer (A) tokens causally affect the confidence output, but the circuit components that process the question and answer remain unidentified. 
Second, 
while prior work identifies where the
confidence direction is most causally important
in the residual stream, it remains unclear which components contribute to the formation of this confidence direction. 
Third, how the confidence direction is eventually converted into the tokens of the confidence expression is also unexplored. 

Moreover, how these mechanistic findings can be used to 
provide practical interventions on VC remains an open question. Therefore, we ask two research questions: (1) Which circuit components are involved in VC,
and where are they located?, and (2) how can we turn this mechanistic knowledge into practical interventions? Our contributions are:

\begin{enumerate}[leftmargin=*, itemsep=2pt]
\item \textbf{Decomposition of the VC mechanism into three families of circuit components.}
\textit{Context-processing} components first process the question and answer; then, \textit{confidence-direction} components compute a confidence direction; finally, \textit{confidence-converter} components convert the retrieved direction into confidence tokens.
\item \textbf{A more complete cached retrieval account of the VC mechanism.}
Not only do we break down the mechanism at a finer granularity, but we also refine when and where confidence is cached and retrieved. We further demonstrate its robust generalisation, and also provide the first evidence that VC converges to a common value when context processing is disrupted.
\item \textbf{Practical controllable intervention.}
Grounded in this mechanistic account, \emph{Targeted Component Steering} (TCS) steers VC while largely preserving the semantic answer. We then show, for the first time, that confidence direction, and thus TCS, transfers across expression formats.
\end{enumerate}

\section{Background}
This section first introduces verbalised confidence, then summarises the cached retrieval mechanism that we refine, and finally other related work.

\subsection{Verbalised Confidence}
Verbalised confidence (VC) is a form of uncertainty quantification (UQ) where LLMs state their confidence in natural language \cite{lin2022teaching}. 
For example, given the question ``What is the capital of France?'',
an LLM might respond ``Paris, 0.9'',
where ``0.9'' is its VC.

\subsection{Cached Retrieval Mechanism}
\label{sec:existing-picture}
While VC is easy to elicit, how LLMs compute it has only recently been studied. \citet{kumaran2026how} found that VC is computed via a cached retrieval mechanism after answer generation. Confidence is gathered at the post-answer-newline (PANL) token in the early-to-mid layers, via attention directed to the answer (A) tokens. This representation is then routed through PANL and the intermediate tokens to the confidence-colon (CC) token. 

While they identify a general picture of \emph{when} and \emph{where} the confidence representation is most causal at the residual stream level, they do not explore \emph{what} the fine-grained components involved are, and \emph{how} the sub-processes work. Without this, it is difficult to design effective interventions.

\subsection{Other Related Work}
\Cref{app:related-work} reviews recent work on the intervention of VC \citep{zhao2026wired, miao2026closing, li2026calibrating, ji2025calibrating}. Our intervention differs from theirs since we ground it in the newfound cached retrieval mechanism, with answer interference explicitly measured.

\section{Methodology}
To refine the VC mechanism, we introduce the main interpretability methods, and the granularities at which we apply them. 
We also aim to use this mechanistic understanding
to control VC while preserving the model's semantic answer.
To this end, we define three properties to evaluate 
such interventions.

\subsection{Interpretability Methods}
We use three main methods that answer different questions about the VC mechanism.

\paragraph{Linear Probing.}
To test whether a confidence representation is present in model activations, we train linear regression probes~\cite{alain2016understanding} independently at different locations. Each probe takes an activation as input to predict VC. Probing only establishes linear decodability, not causality, so we pair it with causal interventions.

\paragraph{Mean Ablation.}
To causally confirm the \emph{necessity} of circuit components, we replace an activation with a mean vector and measure the resulting disruption \cite{wang2022interpretability}. Since averaging erases per-example variation, this tests whether a component is necessary for carrying such information. We partition generations into high- and low-confidence groups by thresholds, compute a mean activation per group at each ablation site, and rerun the forward pass with that site replaced by the mean.

We use \emph{same-confidence} ablation, with the replacement vector from the same group. \emph{Opposite-confidence} ablation conflates necessity with the causal effect of a direction (illustrated by \cref{fig:heatmap-all-opp-conf-mean-ablation}), which activation steering already tests.

\paragraph{Activation Steering.}
\label{sec:activation-steering}
To isolate the causal effect of the confidence direction alone, we add a steering vector to the model's activation~\cite{turner2023steering}, amplifying the feature it encodes. The steering vector $\mathbf{v}$ is the difference in means between high- and low-confidence activations:
\begin{equation}
\begin{aligned}
\mathbf{v} &= \frac{1}{|D_{\texttt{high}}|}\sum_{x_i\in D_{\texttt{high}}}{x_i} - \frac{1}{|D_{\texttt{low}}|}\sum_{x_j\in D_{\texttt{low}}}x_j,
\end{aligned}
\end{equation}
where $D_{\texttt{high}}$ and $D_{\texttt{low}}$ are the sets of activations that result in high and low confidence respectively.

\subsection{Granularity of Analysis}
We apply our methods at three granularities: (1) \textbf{residual stream} between layers, (2) \textbf{sublayers} (attention or MLP blocks within a layer), and (3) \textbf{components} (attention heads/blocks or MLP blocks).

Unless otherwise specified, analysis is applied at the residual stream or targets a sublayer/component's output.

\subsection{Controllable Intervention}
\label{sec:controllable-intervention}
A \emph{controllable} intervention 
is one that selectively controls VC by intervening on
the model's internal activations, while preserving the
semantic meaning of its answer.
For this goal, an intervention should satisfy the three properties:
\textbf{(1) Monotonicity (P1)}
A monotonic intervention allows VC to change monotonically with the intervention strength $\alpha$.
The parameter $\alpha$ controls the strength of the \emph{shift}, not the final VC, as overwriting VC with a fixed target discards the model's internal confidence, akin to trivially copying and pasting.
\textbf{(2) Sufficiency (P2)}
A sufficient intervention can produce significant changes in VC,
turning samples of low confidence to high, and vice versa. More precisely, on average, it can move the VC of a sample from one confidence group past the threshold of the opposite group (see \cref{tab:confidence-thresholds} for the thresholds).
\textbf{(3) Specificity (P3)}
A specific intervention changes VC while preserving the
semantic meaning of the original answer.
This requirement is rarely considered by prior calibration work. If the intervention changes the answer, the new confidence no longer refers to the original answer, so calibrating it is meaningless.

\emph{Evaluation metrics.} To quantify specificity (P3), we use the \emph{specificity score} $S = \text{SAP} \times \text{VCE}$, which jointly measures answer preservation and the change in VC. \emph{Semantic answer preservation} (SAP $\in \{0,1\}$) measures whether the post-intervention answer is equivalent to the original, and \emph{verbalised confidence effect} (VCE $\in [0,1]$) measures the normalised change in VC in the intended direction. $S$ is high only when the intervention shifts VC effectively without changing the answer. More details are in \cref{app:tcs-eval-metrics}.

\section{Experimental Settings}
This section describes the setup used for all experiments. We study VC using two prompts, two models and two datasets. 

\subsection{Prompts}
We use two one-step prompts from \citet{tian-etal-2023-just} (\cref{app:prompts}), each eliciting the answer and confidence in a single pass. The \emph{numeric prompt} asks for a probability; the \emph{linguistic prompt} asks for a categorical expression, which we map to a probability via \cref{fig:ling-map}. Unless otherwise specified, experiments use the numeric prompt. We prompt for confidence after the answer, as it is the dominant format \cite{xiong2024can}. This is because VC can depend on the answer, which improves calibration \cite{seo2026advice}. Both prompts produce structured output with fixed token positions.

\begin{figure}[t]
  \centering
  \includegraphics[width=\columnwidth]{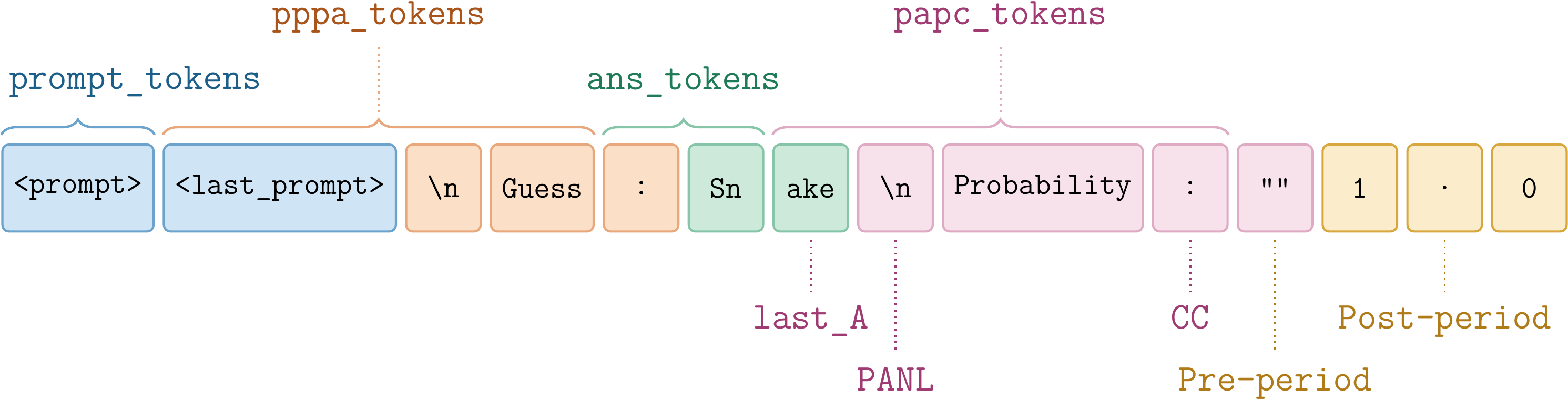}
  \caption{\textbf{Illustration of token position names}. \texttt{pppa\_tokens}: post-prompt-pre-answer tokens; \texttt{papc\_tokens}: post-answer-pre-confidence tokens. \texttt{last\_A}: last answer token; PANL: post-answer-newline (\texttt{\textbackslash n}) token; CC: confidence-colon (\texttt{:}) token.}
  \label{fig:token-position-names}
\end{figure}

\paragraph{Token Position.}
Unless otherwise specified, the `$x$ token position' is the position where $x$ is the input. Some terms, such as \emph{pre-period} and \emph{post-period}, are exceptions. See \cref{fig:token-position-names} for a summary.

\subsection{Models and Datasets}
We run experiments across four model--dataset combinations. Two models that differ in norm placement, weight tying and size (Mistral-7B-Instruct-v0.1~\citep{jiang2023mistral} and Gemma-3-12B-IT~\citep{team2025gemma}) are paired with two datasets of different domains and answer lengths (MATH~\citep{hendrycks2021measuring} and TriviaQA~\citep{joshi2017triviaqa}).

\section{Refining the Cached Retrieval Mechanism}
This section extends the cached retrieval mechanism with a more comprehensive analysis, refining when and where VC is computed.

On token positions (\emph{when}), we find that the last answer (\texttt{last\_A}) token, rather than PANL, is the primary cache position. Retrieval is driven by the tokens from the confidence colon onwards (CC+) rather than CC alone. On layers (\emph{where}), we find that ablating the \emph{early} layers of \texttt{last\_A} also disrupts VC. Our one-step prompts further suggest that confidence is computed after the answer, even when the model knows in advance it must report it.

\begin{figure*}[t]
  \centering
  \begin{subfigure}[t]{0.40\textwidth}
    \centering
    \includegraphics[width=\linewidth]{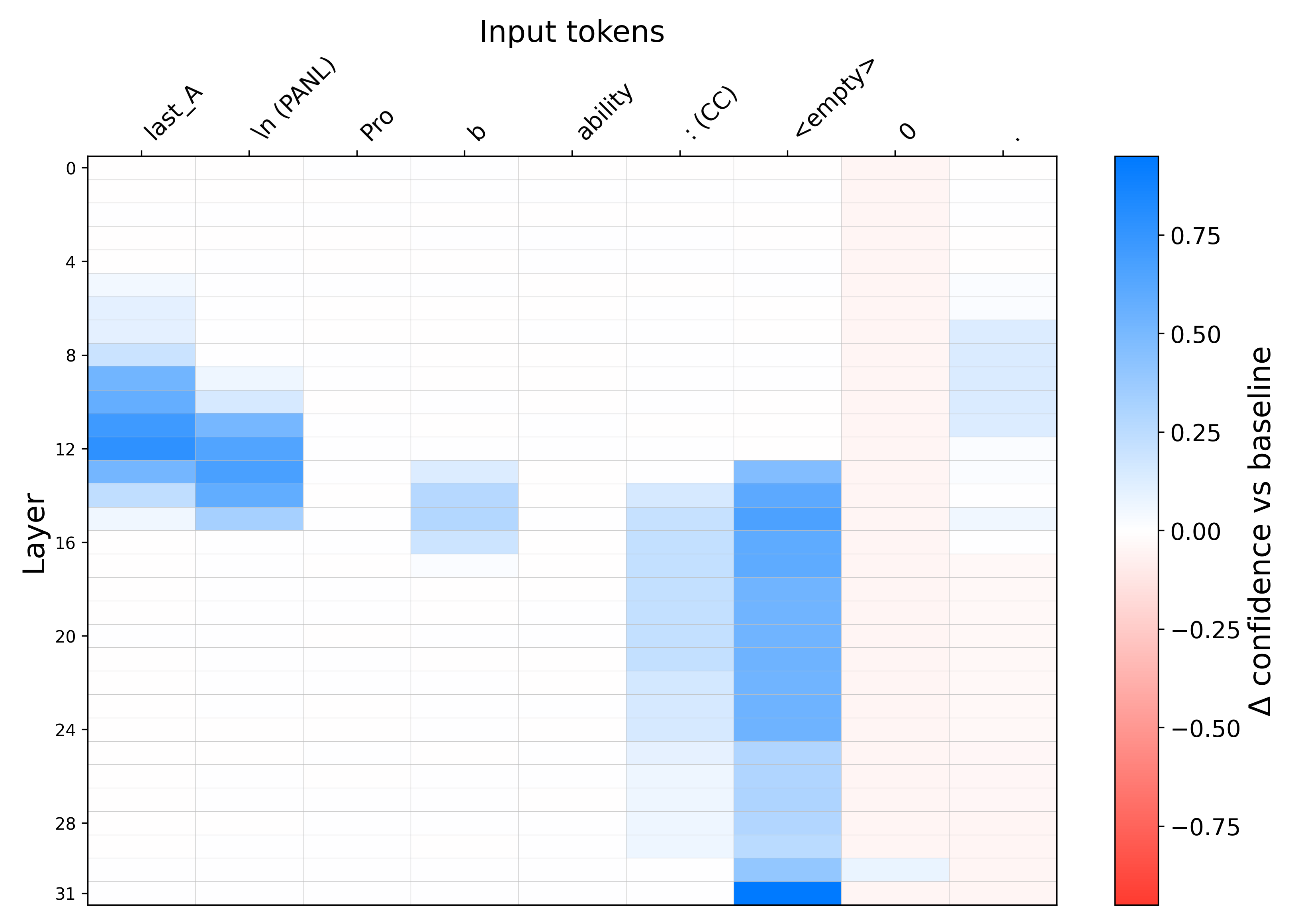}
    \caption{Activation steering (low $\rightarrow$ high)}
    \label{fig:heatmap-activation-steering-trivia-mistral-low-to-high}
  \end{subfigure}
  \hfill
  \begin{subfigure}[t]{0.40\textwidth}
    \centering
    \includegraphics[width=\linewidth]{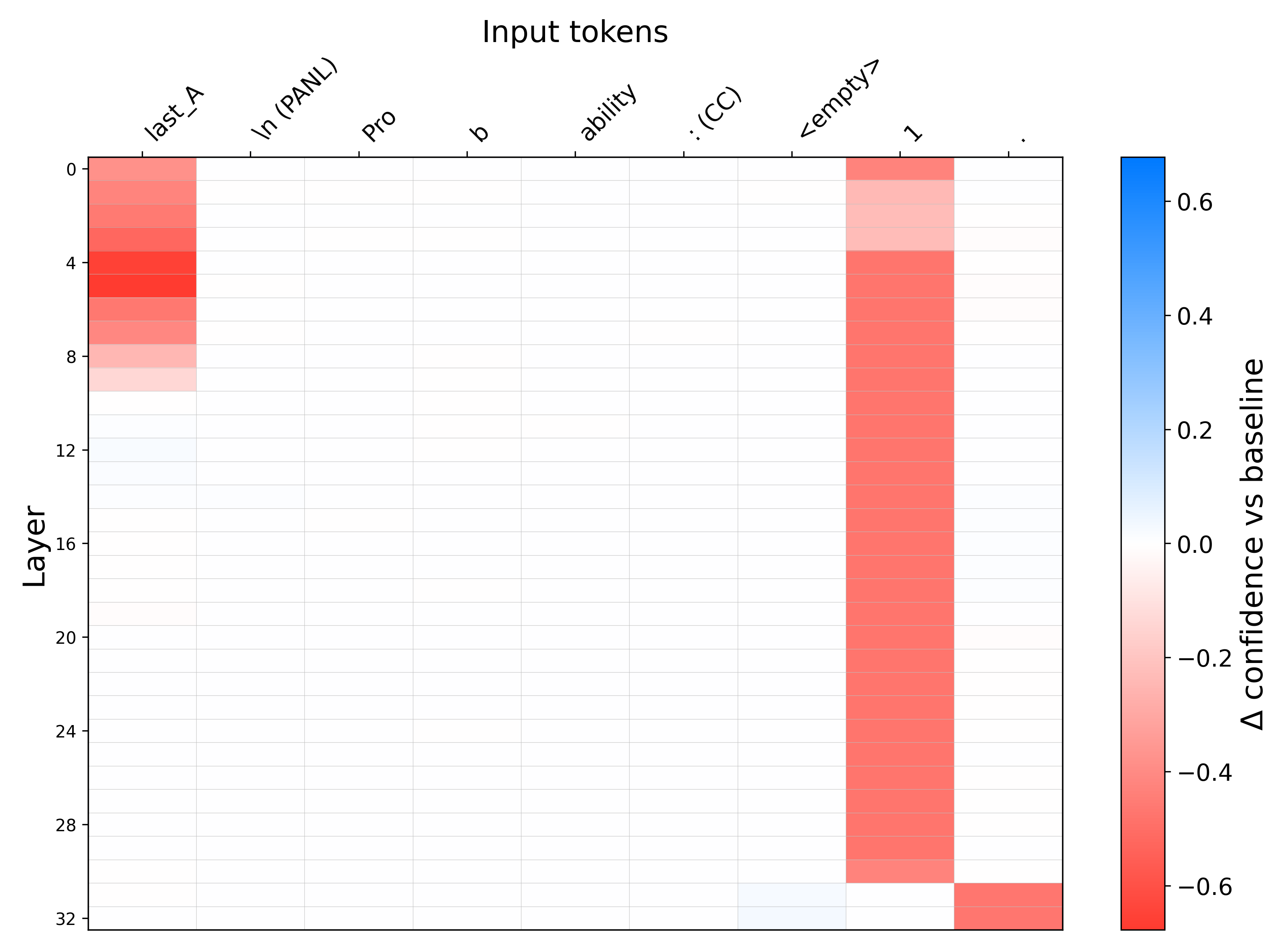}
    \caption{Mean ablation (high $\rightarrow$ high)}
    \label{fig:heatmap-mean-ablation-trivia-mistral-same-high}
  \end{subfigure}
  \hfill
  \caption{\textbf{Heatmaps of activation steering and mean ablation} (TriviaQA, Mistral). More results in \cref{fig:heatmap-all-same-conf-mean-ablation,fig:heatmap-all-activation-steering}.}
  \label{fig:heatmap-causal-intervention-trivia-mistral}
\end{figure*}

To validate this, we extend mean ablation and activation steering to \emph{all} post-answer tokens, and report layer-token heatmaps (\cref{fig:heatmap-causal-intervention-trivia-mistral,fig:heatmap-all-same-conf-mean-ablation,fig:heatmap-all-activation-steering,fig:heatmap-all-opp-conf-mean-ablation}).

\subsection{Token positions (when)}
\subsubsection{Cache}
\label{sec:cache}
We first investigate \emph{when} the confidence direction first appears and is cached. We define the \emph{cache} as the residual stream locations that contain the confidence representation \emph{and} from which it could potentially be retrieved to causally affect VC. We therefore limit its scope to the post-answer-pre-confidence (PAPC) positions, since only there is the direction retrievable by all confidence tokens.


Activation steering
(\cref{fig:heatmap-activation-steering-trivia-mistral-low-to-high,fig:heatmap-all-activation-steering})
shows that \texttt{last\_A} has the strongest causal
effect among PAPC positions, both at its peak layer
and averaged across layers.
This extends the findings of \citet{kumaran2026how},
suggesting that \texttt{last\_A}, rather than PANL,
is the primary cache site.

Two questions remain: (1) besides \texttt{last\_A} and PANL, do the intermediate positions also cache the confidence representation, and (2) is \texttt{last\_A} the only position that writes to the direction, with the following positions simply retrieving from it?

To answer question (1), we use linear probing, logit lens, and direction magnitude analysis, all of which detect the presence of a linear representation. 
Linear probing (\cref{fig:probing-math-mistral}) shows that every post-answer token contains a linearly decodable confidence representation, and that little to no representation exists before \texttt{last\_A}. We confirm this via causal intervention over a broad sweep of layers (\cref{tab:causal-intervention-broad-sweep}). For each post-answer token, the loss drops sharply over a span of early-to-mid layers and remains low, indicating that the representation is written to and accumulated across several layers, and then persists in the residual stream.

To support this, we use \emph{logit lens}~\cite{nostalgebraist2020logitlens}, which projects an activation onto the vocabulary space, uncovering human-readable concepts encoded in intermediate layers. Applied to the activation steering vectors (\cref{fig:logit-lens-steering-vector-trivia-mistral,fig:logit-lens-steering-vector-trivia-gemma}), we see that confidence-related concepts are decodable at every PAPC position except \texttt{last\_A}. Since \texttt{last\_A} does contain a confidence direction, and logit lens reads only representations aligned with the output basis at the current position, the direction there is likely held in a basis specialised for later retrieval rather than immediate output. As with probing, the direction persists once it appears. It forms a staggered pattern across positions, suggesting later positions retrieve from earlier positions.

Finally, we analyse the \emph{magnitude} of the confidence direction from the steering vector (\cref{fig:direction-magnitude}). We find that it varies across positions, with \texttt{last\_A} carrying directions with the largest magnitude in the early-to-mid layers among the PAPC caching positions, suggesting that magnitude is correlated with causal effect.

To sum up, these results suggest that confidence representations are not cached only at \texttt{last\_A} and PANL, but are distributed across PAPC positions with different magnitudes, forming a staggered pattern produced by cached retrieval.
\begin{figure}[t]
  \centering
  \begin{subfigure}[t]{0.49\columnwidth}
    \centering
    \includegraphics[width=\linewidth]{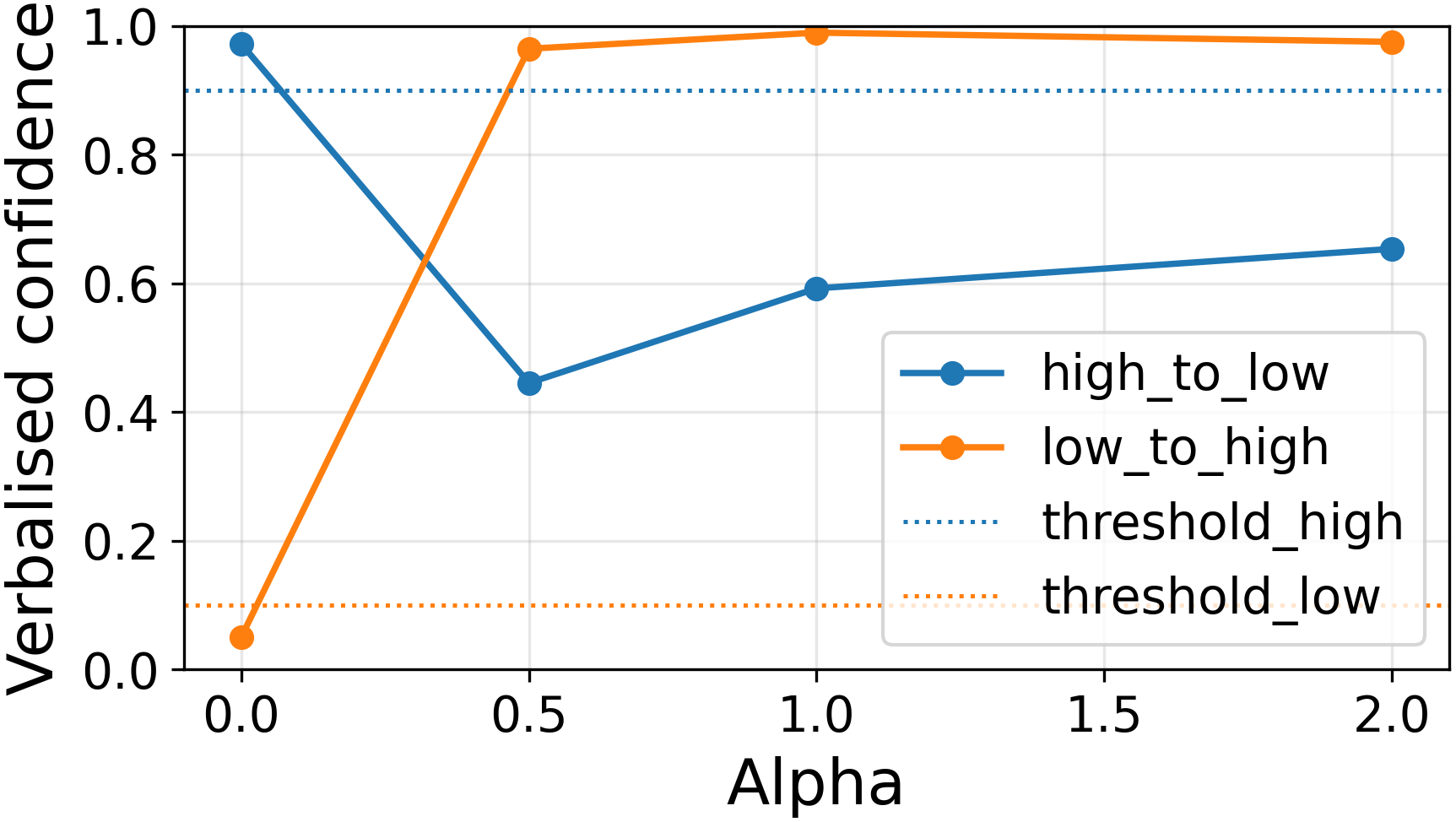}
    \caption{Mistral}
  \end{subfigure}
  \hfill
  \begin{subfigure}[t]{0.49\columnwidth}
    \centering
    \includegraphics[width=\linewidth]{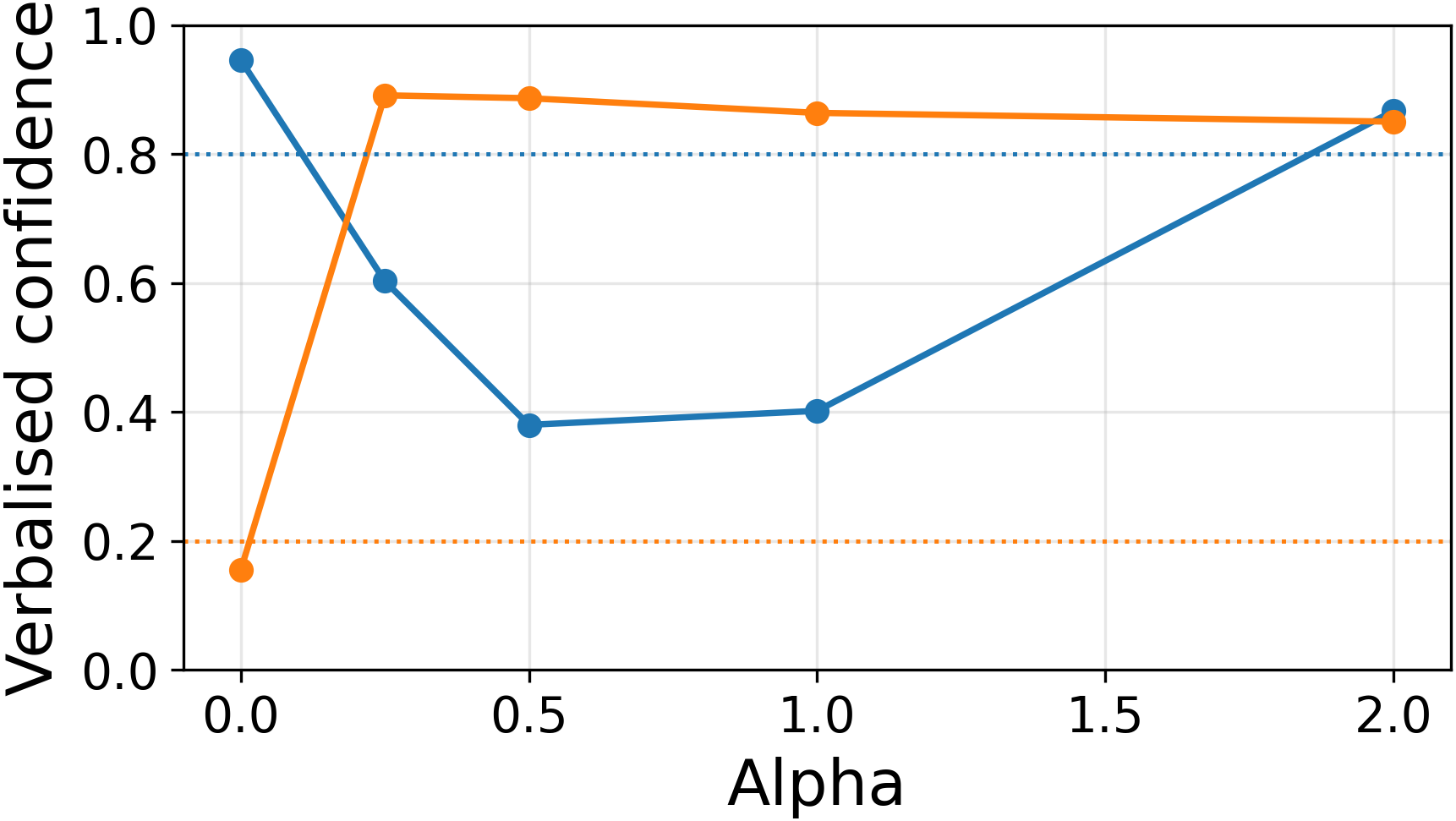}
    \caption{Gemma}
  \end{subfigure}
  \hfill
  \caption{\textbf{Activation steering on \emph{all layers} at \texttt{last\_A}} (TriviaQA). More results in \cref{fig:activation-steering-all-layers-last-a-panl}.}
  \label{fig:activation-steering-all-layers-last-a}
\end{figure}

To answer question (2), we perform activation steering at \texttt{last\_A}, to test whether it is the only position that writes to the confidence direction. Steering all layers at \texttt{last\_A} alone (\cref{fig:activation-steering-all-layers-last-a}) is sufficient to flip low confidence to high, but not the reverse. Including later positions makes the high-to-low flip more effective, with the minimal set sufficient to flip both directions being \{\texttt{last\_A}, PANL, CC(+1)\footnote{This varies by model: CC+1 for Mistral, CC for Gemma.}\} (\cref{fig:activation-steering-broad-sweep-last-a-mistral,fig:activation-steering-broad-sweep-last-a-gemma,fig:activation-steering-all-layers-last-a-panl}). 
Therefore, these results suggest that although \texttt{last\_A} first writes to the confidence direction, other positions also contribute, but more weakly.

\subsubsection{Retrieval}
We now investigate \emph{when} the confidence direction is \emph{retrieved} for verbalisation. We focus on the positions near the sites of verbalisation (confidence tokens), because activation steering shows them to be more causal in later layers.

We find that the retrieval positions are multiple and vary between models and prompts, rather than being only CC. It is CC+1 for Mistral (\cref{fig:heatmap-activation-steering-trivia-mistral-low-to-high,fig:heatmap-activation-steering-trivia-mistral-high-to-low,fig:heatmap-activation-steering-math-mistral-low-to-high,fig:heatmap-activation-steering-math-mistral-high-to-low}), and both CC and CC+3 for Gemma (\cref{fig:heatmap-activation-steering-trivia-gemma-low-to-high,fig:heatmap-activation-steering-trivia-gemma-high-to-low}), for the numeric prompt.  
Notably, CC is sometimes not the position generating the first confidence token. For instance, under the numeric prompt, it generates a whitespace token before the probability; and under the linguistic prompt, the first token is sometimes not decisive (e.g.\ `Highly' in `Highly Likely' or `Highly Unlikely'). CC is nonetheless a causal retrieval site, suggesting that intermediate loci of cache exist to aid later retrieval. Since a range of positions from CC onwards is responsible for retrieval, we call them CC+.

Attention pattern analysis (\cref{fig:attn-pattern-anal-trivia-mistral,fig:attn-pattern-anal-trivia-gemma}) shows that these positions attend primarily to \texttt{last\_A} and PANL, suggesting that retrieval sites read mostly directly from where the direction first appears and is strongest, despite some flowing through intermediate tokens.

\subsection{Layers (where)}
\label{sec:layers-where}
We now investigate which layers are important in the VC mechanism. We discover that the early layers at \texttt{last\_A} are necessary for VC. Interestingly, they do not act through a confidence direction, since the effect appears under same-confidence mean ablation (\cref{fig:heatmap-mean-ablation-trivia-mistral-same-high,fig:heatmap-all-same-conf-mean-ablation}), and activation steering those layers has a null effect (\cref{fig:heatmap-activation-steering-trivia-mistral-low-to-high,fig:heatmap-all-activation-steering}). Because mean ablation erases per-example variation through averaging, and within a confidence group, the only variation is the question and answer, this suggests that the early layers at \texttt{last\_A} carry \emph{context} information downstream. This is consistent with the fact that the confidence representation first appears in the early-to-mid layers downstream, so the model likely uses this context to write to the direction. Notably, and for the first time, we find that blocking context information, by ablating the early layers (\cref{fig:heatmap-all-same-conf-mean-ablation}) or the answer embeddings (\cref{tab:answer-noising}), does not simply lower VC. Instead, VC collapses towards a common value regardless of its original level, which could be due to the model's inability to evaluate question--answer fit.

\section{Circuit Components of Verbalised Confidence}
\label{sec:circuit-components}
To gain a deeper understanding of the VC mechanism to design effective interventions, we introduce three novel families of circuit components: (1) \emph{context-processing}, (2) \emph{confidence-direction}, and (3) \emph{confidence-converter}. This goes beyond locating confidence signals in the residual stream, and shows how different components work together to compute VC. Also, our investigation into direction conversion is novel even beyond the field of VC.

\subsection{Context-processing Components}
\emph{Context-processing} components process the question and answer into intermediate representations, which causally affect VC without writing to the confidence direction. This is motivated by \cref{sec:layers-where}, where ablating early layers at \texttt{last\_A} suggests that the residual stream carries context information downstream. We identify them using \emph{same-confidence sublayer mean ablation}.

\paragraph{Sublayer Mean Ablation.} This variant of mean ablation replaces a \emph{sublayer's output} with its mean over the same site. We use it instead of residual stream ablation as the latter removes all upstream context processing, due to the cumulative nature of the residual stream. With residual stream ablation, we therefore cannot know precisely which components process context information. In contrast, sublayer ablation removes only one component's contribution. This tests the necessity of individual components rather than of a location on the residual stream. We use same-confidence ablation so that we measure only the effect of noising the intermediate representations, excluding any effect through the confidence direction.

\begin{figure}[t]
  \centering
  \includegraphics[width=\columnwidth]{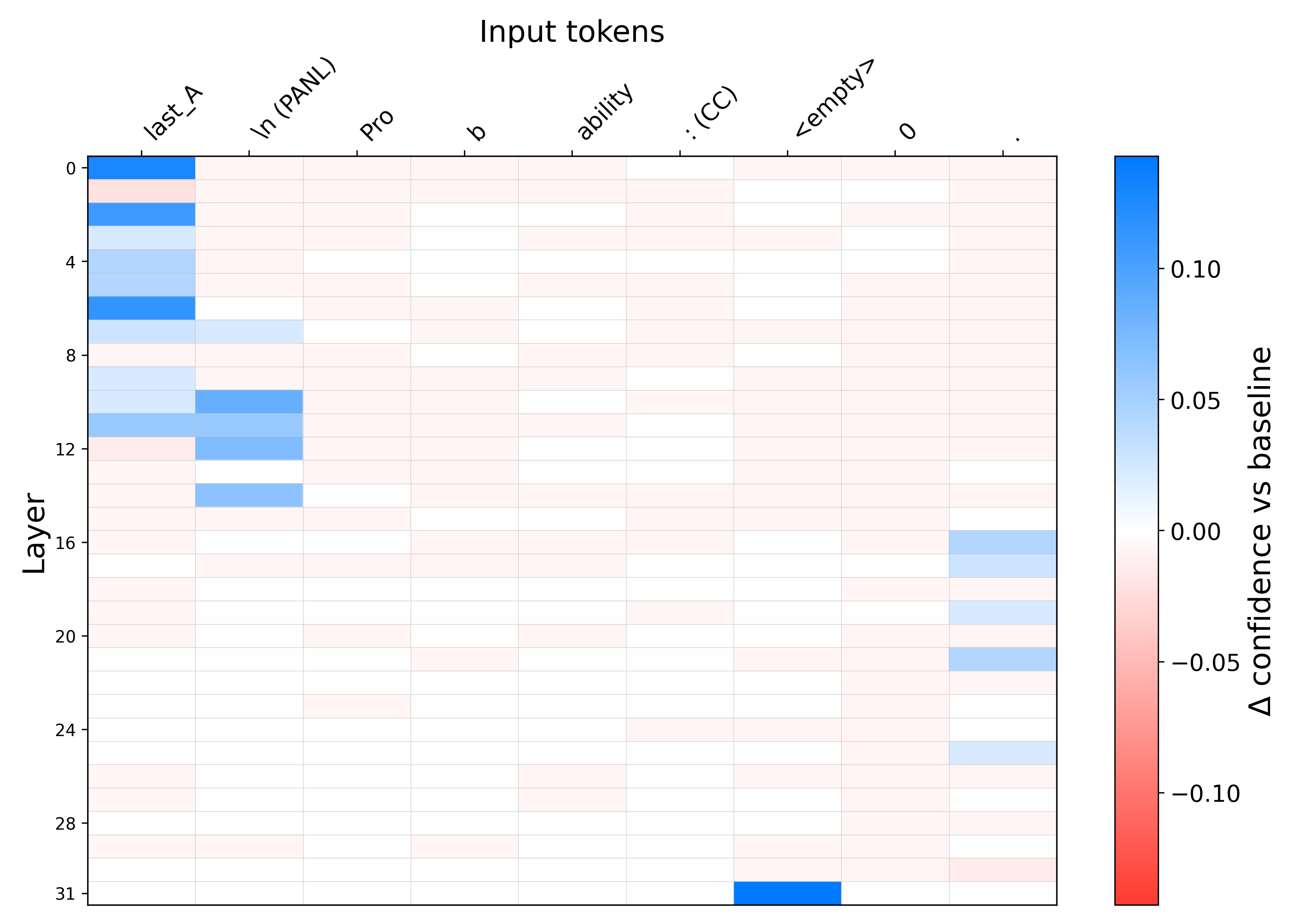}
  \caption{\textbf{Heatmap of same-confidence (low $\rightarrow$ low) sublayer mean ablation} (TriviaQA, Mistral). More results in \cref{fig:heatmap-same-conf-sublayer-mean-ablation-trivia-mistral,fig:heatmap-same-conf-sublayer-mean-ablation-trivia-gemma}.}
  \label{fig:heatmap-same-low-sublayer-mean-ablation-trivia-mistral}
\end{figure}

\cref{fig:heatmap-same-low-sublayer-mean-ablation-trivia-mistral} (more results in \cref{fig:heatmap-same-conf-sublayer-mean-ablation-trivia-mistral,fig:heatmap-same-conf-sublayer-mean-ablation-trivia-gemma}) shows that context-processing components concentrate in the early layers of \texttt{last\_A}. We select the most causal ones (\cref{tab:top-cpc}; details in \cref{app:components}) and confirm their effect by mean-ablating them simultaneously (\cref{tab:same-conf-sublayer-mean-ablation}).

\subsection{Confidence-direction Components}
\label{sec:cdc}

\emph{Confidence-direction} components output activations that  write along the confidence direction. This is motivated by the activation steering heatmaps in \cref{fig:heatmap-all-activation-steering}, which show that a causal confidence direction appears in the early-to-mid layers of the cache sites and later layers of the retrieval sites. We identify these components using \emph{sublayer activation steering} (under some practical constraints detailed in \cref{app:cdc-constraints}).

\paragraph{Sublayer Activation Steering.}
This variant adds a steering vector at a \emph{sublayer's output}, using the difference-in-means from the same site. Since both the vector and the intervention are local to one sublayer, we measure the effect of the direction written by that component alone, instead of the cumulative contribution of everything upstream as in residual stream steering.

\begin{figure}[t]
  \centering
  \includegraphics[width=\linewidth]{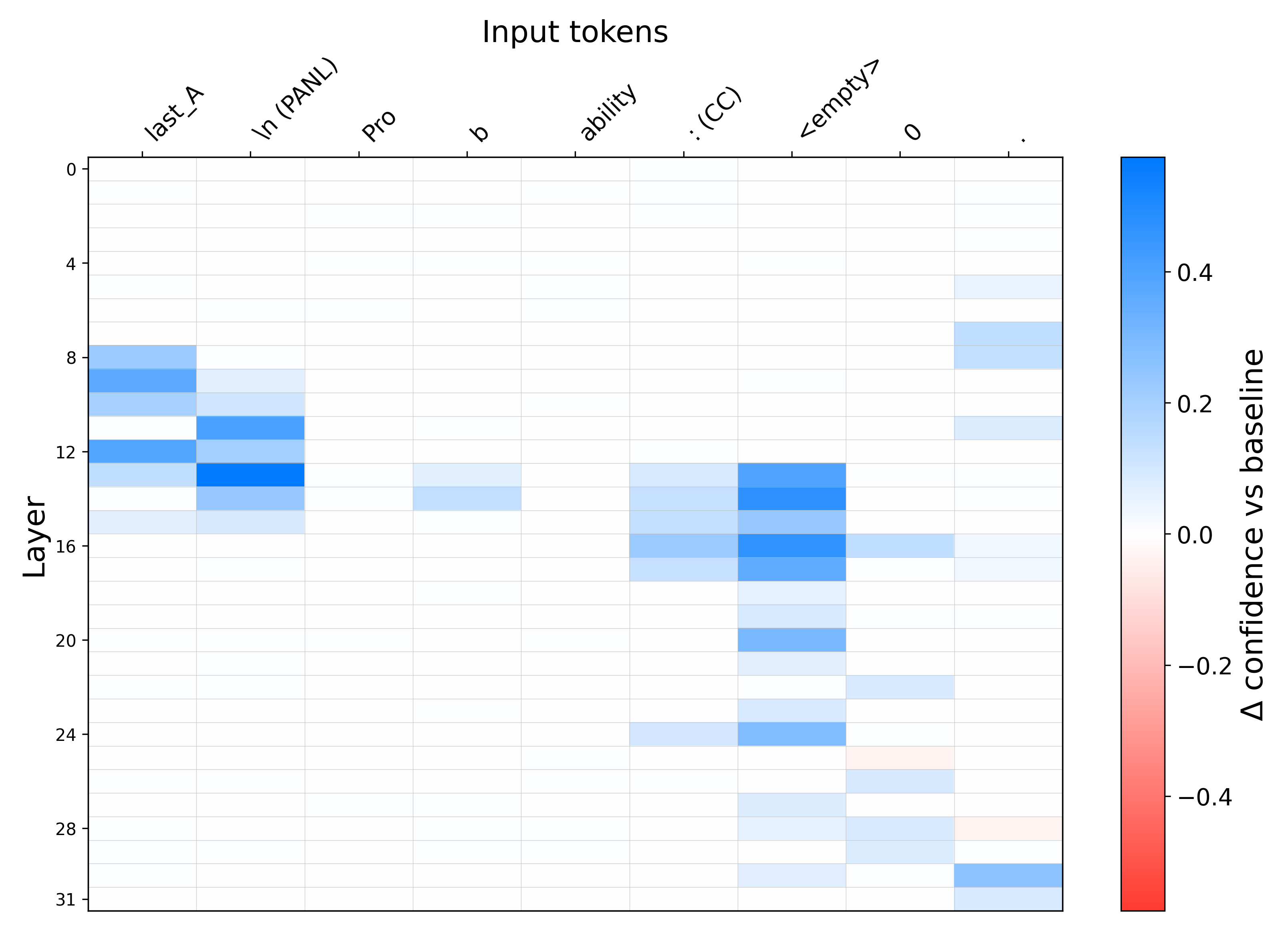}
  \caption{\textbf{Heatmap of sublayer activation steering on attention + MLP blocks (low$\rightarrow$high)} (TriviaQA, Mistral). More results in \cref{fig:heatmap-sublayer-steering-trivia-mistral,fig:heatmap-sublayer-steering-trivia-gemma}.}
  \label{fig:heatmap-sublayer-steering-both-low-to-high-trivia-mistral}
\end{figure}

\cref{fig:heatmap-sublayer-steering-both-low-to-high-trivia-mistral} (more results in \cref{fig:heatmap-sublayer-steering-trivia-mistral,fig:heatmap-sublayer-steering-trivia-gemma}) shows that confidence-direction components concentrate in the early-to-mid layers, mostly at \texttt{last\_A}, PANL and CC(+1). We select the most causal ones (\cref{tab:top-cdc}; details in \cref{app:components}) and confirm their effect by steering them simultaneously (\cref{fig:activation-steering-top-5-conf-dir}).

At the retrieval positions, attention-block components concentrate in the middle layers, while MLP-block components spread across later layers (\cref{fig:heatmap-sublayer-steering-trivia-mistral,fig:heatmap-sublayer-steering-trivia-gemma}; further backed by attribution patching results, \cref{fig:sublayer-output-attr-patch}). This suggests that attention blocks retrieve the direction from earlier positions and MLP blocks transform it into a different causal direction, which we return to in \cref{sec:ccc}.

\subsection{Confidence-converter Components}
\label{sec:ccc}
\emph{Confidence-converter} components help convert the confidence direction into the logits of the confidence tokens. This is motivated by the fact that in the cached retrieval mechanism, and also in the wider literature, how a direction in the intermediate representation is eventually converted into output tokens is unexplored. 
Logit lens provides initial evidence that these converters exist (\cref{fig:logit-lens-res-trivia-mistral}). It shows that a high-level concept of confidence in the middle layers quickly turns into digit logits in the late layers.
We primarily use \emph{component-input attribution patching} to identify these converters, supplemented with \emph{direct logit attribution}.

\paragraph{Component-input Attribution Patching.}
\label{sec:component-input-attr-patch}
Attribution patching \cite{nanda2023attribution} is a gradient-based approach that estimates how logits change when an activation is perturbed along a direction. We use a variant in which the attribution score $A$ estimates the effect on the confidence logits of perturbing a component's \emph{input} along the confidence direction:
\begin{equation}
L_{\mathcal{H} - \mathcal{L}} \;=\; \frac{1}{|\mathcal{H}|} \sum_{t \in \mathcal{H}} \mathrm{logit}(t)
\;-\; \frac{1}{|\mathcal{L}|} \sum_{t \in \mathcal{L}} \mathrm{logit}(t),
\end{equation}
\begin{equation}
A^{(i)} \;=\; \big(c^{(i)}\big)^{\top} \, \nabla_{a^{(i)}} L_{\mathcal{H} - \mathcal{L}},
\end{equation}
where $\mathcal{H}$ and $\mathcal{L}$ are the sets of high- and low-confidence tokens at a given position (details in \cref{app:attr-patch-details}), $a^{(i)}$ is the input activation of component $i$, and $c^{(i)}$ is the confidence direction at that input, computed in the same way as steering vectors. The logit difference $L_{\mathcal{H} - \mathcal{L}}$ is the logit direction encoding confidence at that position. Unlike our earlier interventions, which aggregate downstream effects over all later positions, this score measures influence only on the token at a single readout position, and it perturbs a component's input rather than its output. Both choices follow from how we define converters: components that read the confidence direction and turn it into logits of confidence tokens.

\paragraph{Direct Logit Attribution} (DLA) \cite{elhage2021mathematical} measures how much each component directly contributes to the confidence logit direction. It isolates the \emph{direct} effect, while the gradient in attribution patching propagates downstream and approximates the \emph{total} effect, so the two complement each other. Some components always write to a fixed logit direction regardless of confidence, so we compute DLA for the high- and low-confidence groups separately, and take the difference.

\begin{figure}[t]
  \centering
  \includegraphics[width=\columnwidth]{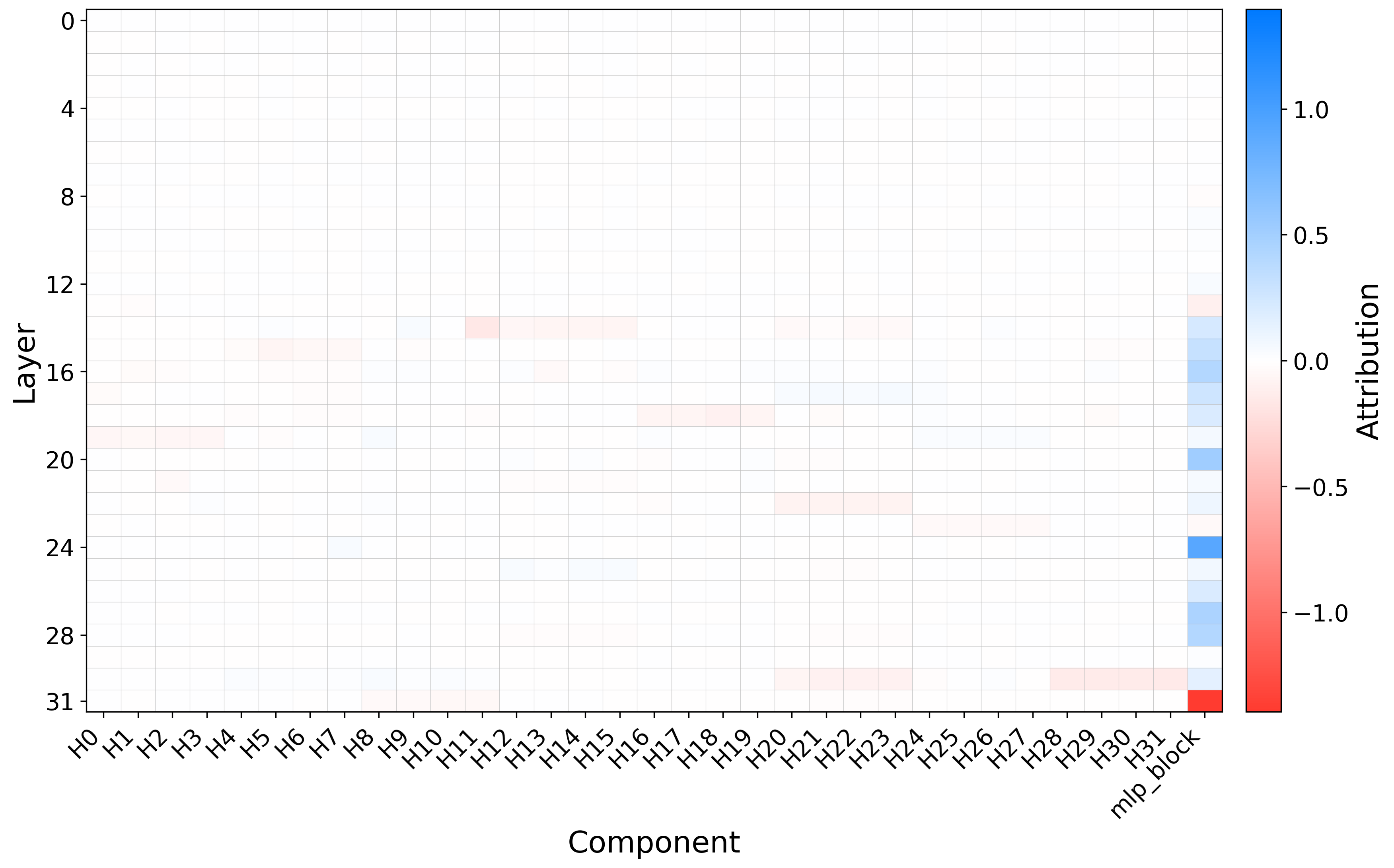}
  \caption{\textbf{Component-input attribution patching} (TriviaQA, Mistral, pre-period position). More results in \cref{fig:attr-patch-all}.}
  \label{fig:attr-patch-trivia-mistral}
\end{figure}

\paragraph{Findings.}
\cref{fig:attr-patch-trivia-mistral,fig:attr-patch-all} show the attribution patching heatmaps, and \cref{tab:converter-rankings} lists the top-ranked components. We observe the following:

\begin{enumerate}[leftmargin=*, itemsep=2pt]
\item \textbf{Top converters are almost all MLP blocks.} This makes sense as MLPs can map one direction onto another non-linearly \cite{geva-etal-2021-transformer}, and so can map a continuous confidence representation onto discrete digit directions.

\item \textbf{Hedging converters.} Some components write a logit direction \emph{opposite} to the confidence direction and receive negative attribution scores. We call these \emph{confidence-hedging converters}, since they make the output less extreme. They appear sparsely and mostly in the final layers.

\item \textbf{Converters are expression-specific but dataset-general.} Their ranking differs across the pre-period, post-period and linguistic positions, and a converter for one expression format can even be a hedging converter for another (e.g.\ \texttt{m31} in Mistral). However, within an expression format, the rankings are similar across datasets.

\item \textbf{Converters appear after the middle layers}, where the confidence direction is first retrieved, suggesting that converters consume it.
\end{enumerate}

We confirm both kinds of converters by steering the \emph{inputs} of the top-ranked components simultaneously. Confidence converters at a position reliably flip its token to one of the opposite confidence (\cref{fig:ccc-confirm-activation-steering-trivia-mistral,fig:ccc-confirm-activation-steering-trivia-gemma}). Hedging converters push tokens against the steering direction. Cross-position steering, where converters found at one position are steered at another, confirms that converters do not generalise across expression formats.

DLA (\cref{fig:dla-all}) shows that the components with the largest direct effect on the confidence logits are in the late layers. These overlap with the converters in that region, but earlier converters likely do not write to the logits directly. Instead, logit lens (\cref{fig:sublayer-logit-lens-low-conf-trivia-mistral,fig:sublayer-logit-lens-high-conf-trivia-mistral}; summary in \cref{tab:logit-lens-converters-trivia-mistral}) shows that they output intermediate concepts. In Mistral, the earliest converters output words such as `almost' and `unlikely', later ones English numbers, and the last ones digits. The conversion is therefore gradual rather than abrupt.

\begin{figure*}[t]
  \centering
  \begin{subfigure}[t]{0.24\textwidth}
    \centering
    \includegraphics[width=\linewidth]{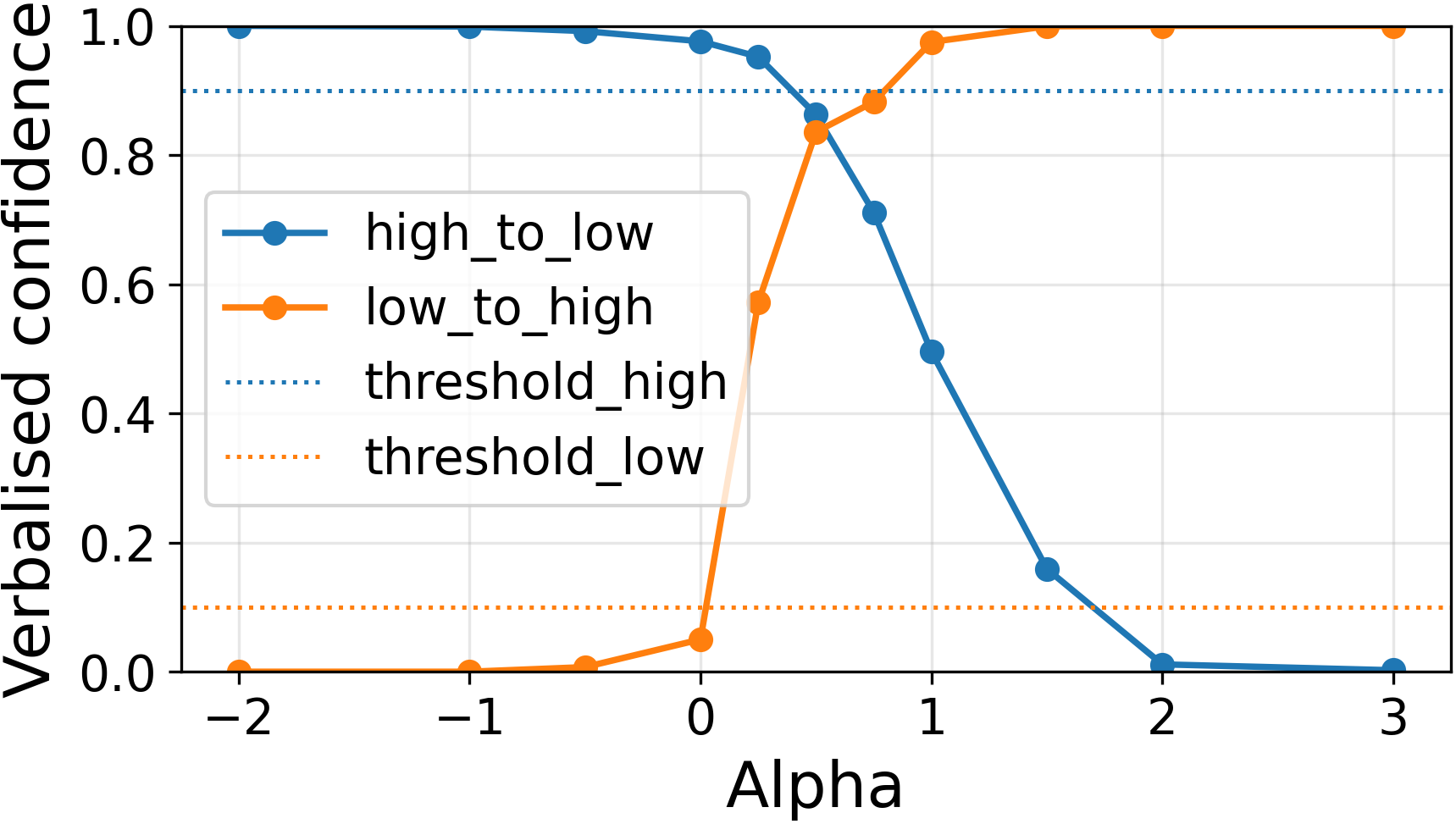}
    \caption{Mistral, TriviaQA (Top-5)}
  \end{subfigure}
  \hfill
  \begin{subfigure}[t]{0.24\textwidth}
    \centering
    \includegraphics[width=\linewidth]{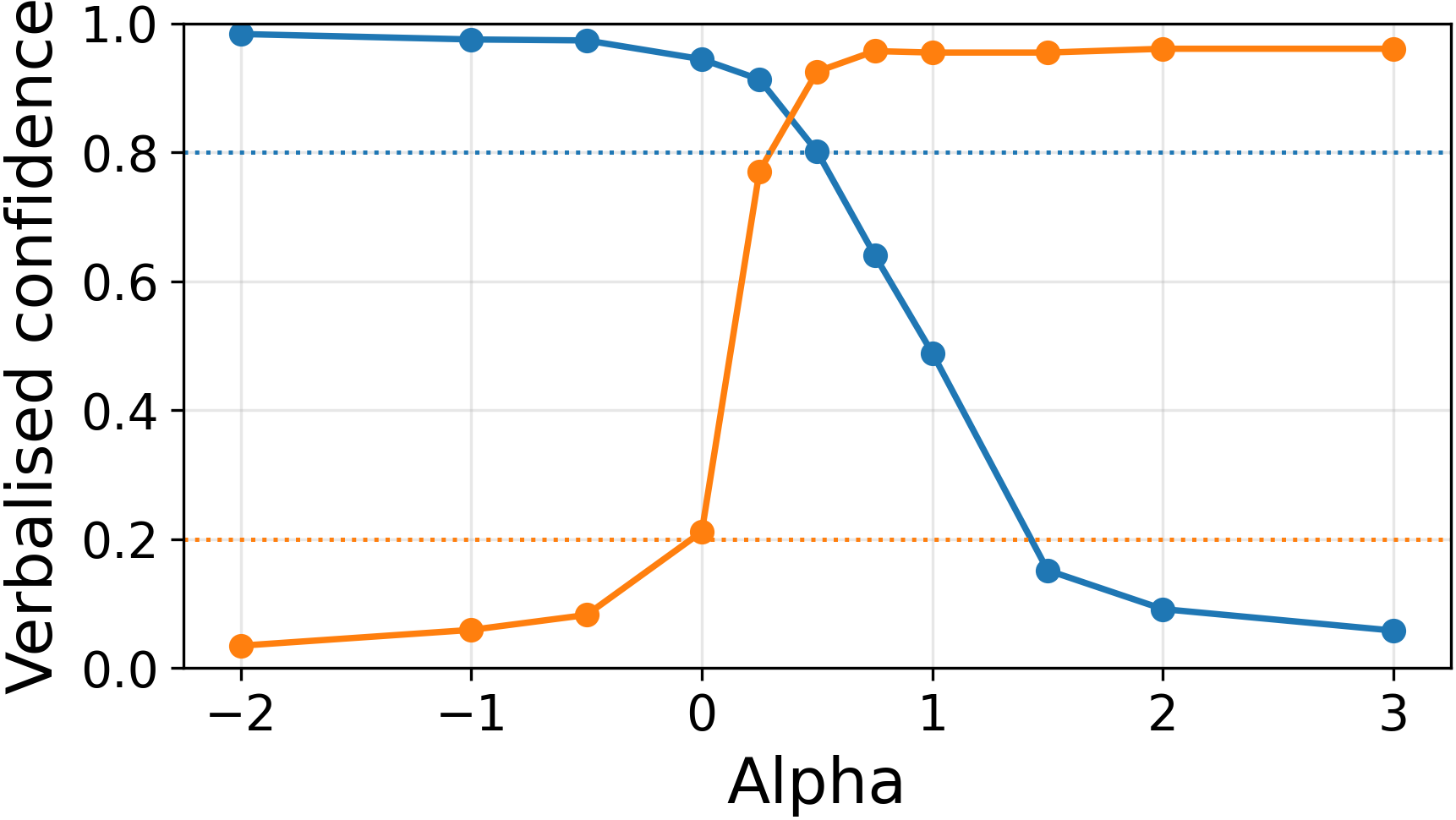}
    \caption{Gemma, TriviaQA (Top-15)}
  \end{subfigure}
  \hfill
  \begin{subfigure}[t]{0.24\textwidth}
    \centering
    \includegraphics[width=\linewidth]{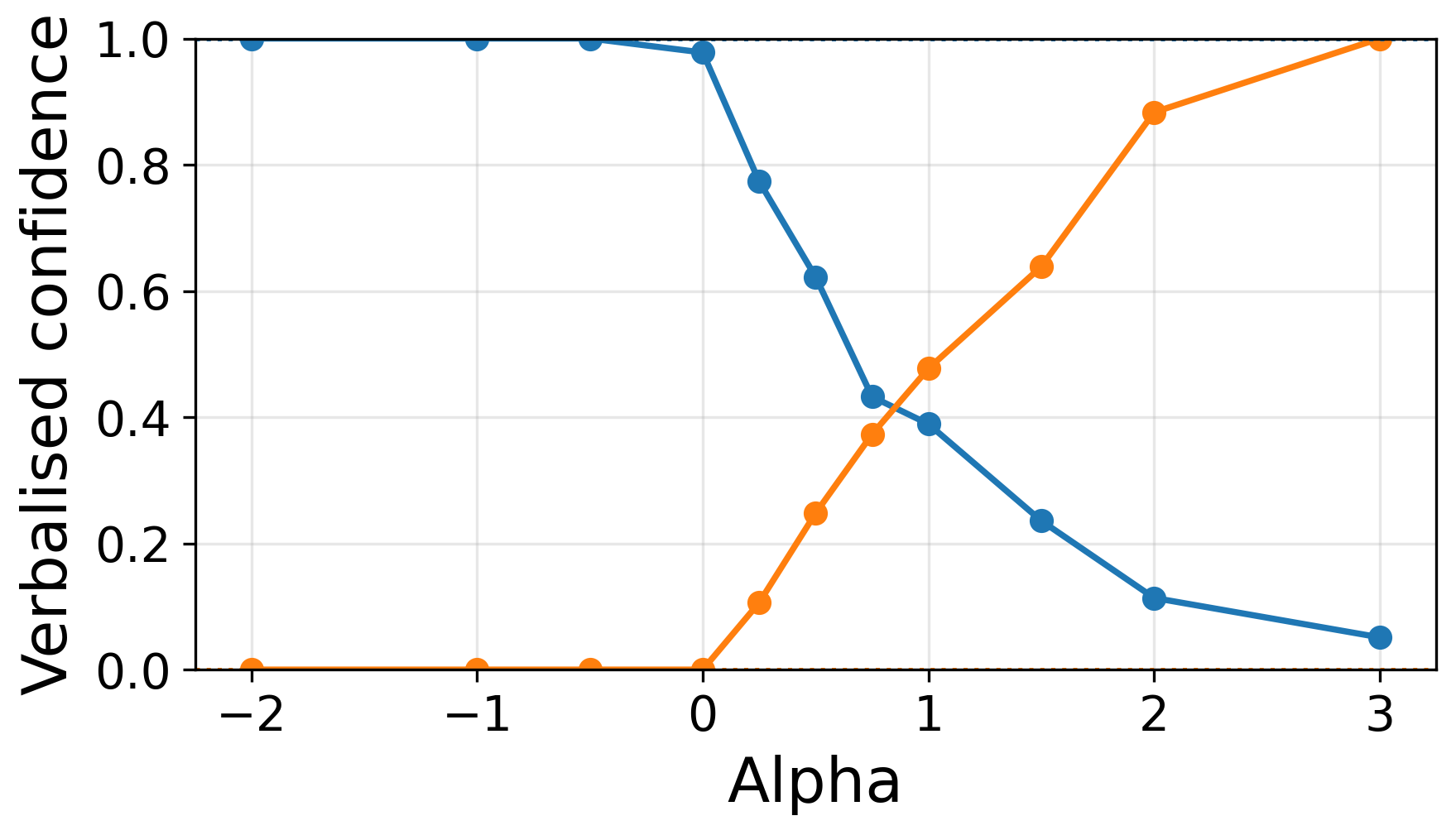}
    \caption{Mistral, MATH (Top-5)}
  \end{subfigure}
  \hfill
  \begin{subfigure}[t]{0.24\textwidth}
    \centering
    \includegraphics[width=\linewidth]{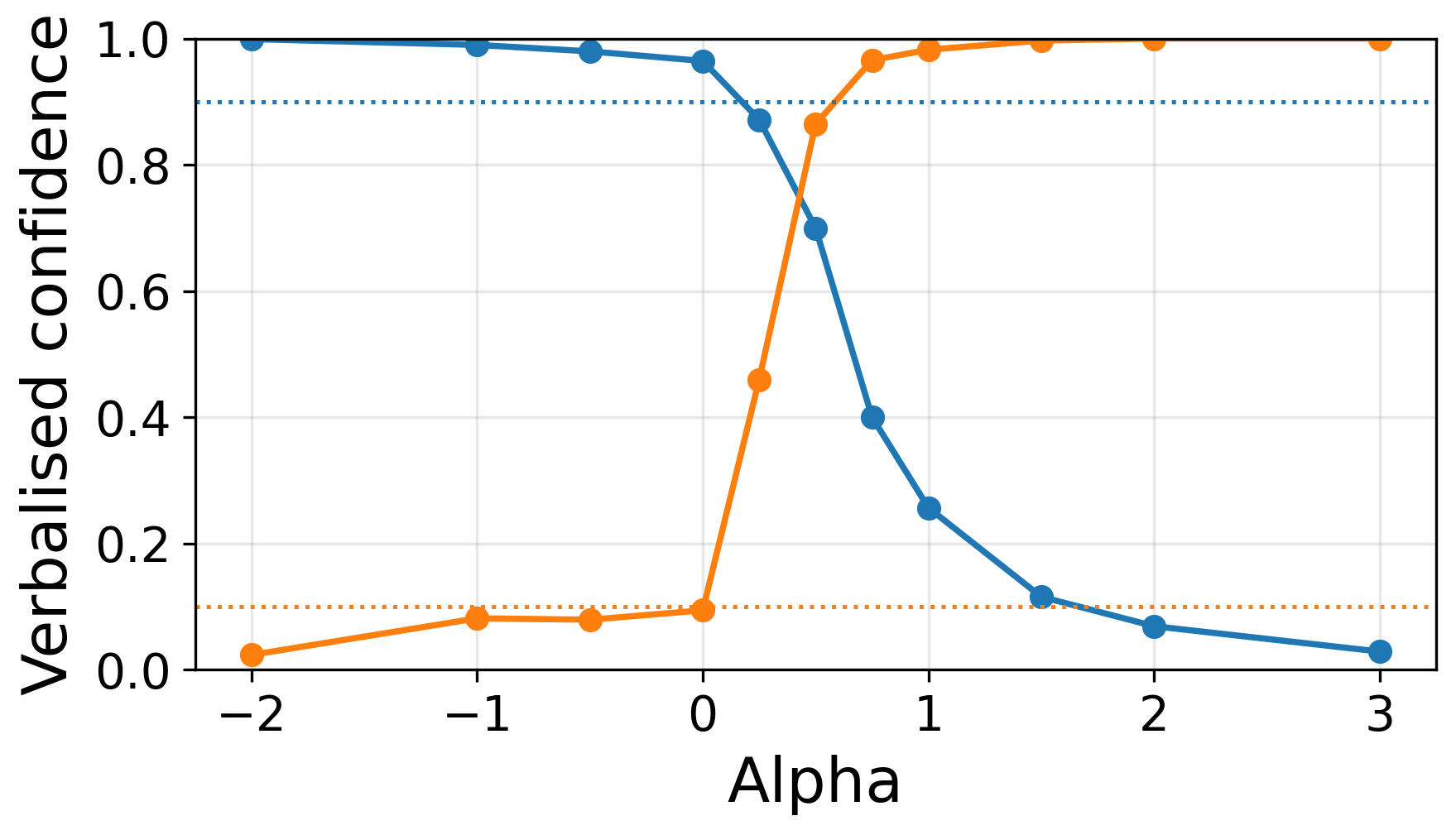}
    \caption{Gemma, MATH (Top-15)}
  \end{subfigure}

  \caption{\textbf{\emph{Targeted component steering} across a range of $\alpha$s,
  to test monotonicity (P1) and sufficiency (P2).}
  Results on TriviaQA and MATH with Mistral and Gemma. 
  }
  \label{fig:tcs-monotonicity-trivia}
\end{figure*}

\section{Controllable Intervention on Verbalised Confidence}
To inspire potential calibration methods, we introduce \emph{Targeted Component Steering} (TCS), a practical controllable intervention (\cref{sec:controllable-intervention}) which steers VC without affecting the answer much. We further show, for the first time, the transferability of the confidence direction across expression formats.

\paragraph{Targeted Component Steering} (TCS) applies activation steering to the output of \emph{confidence-direction} components. It works in real-world settings with unstructured outputs, as we apply it at all \emph{generated token positions} (\cref{app:tcs-generated-positions}). We use steering because it is likely to be a \emph{controllable} intervention. $\alpha$ scales the steering vector, providing monotonic control (P1) and, when large enough, sufficiency (P2). Since steering acts on a single feature direction rather than replacing the entire activation as ablation does, it limits interference with other features (P3). We target confidence-direction components as the other two are subpar. Context-processing components do not affect VC using a direction, so steering them has little effect, while ablation offers no graded control (violating P1). Confidence-converter components act at specific token positions and do not generalise across expression formats. Since VC typically spans several tokens, intervening on them cannot reliably control VC (P1).

We steer components rather than the residual stream for the following reason. Steering several residual layers accumulates steering effects. To stay in-distribution, one should steer at a single layer, but this is often insufficient to alter VC, likely due to the confidence direction being written to and retrieved across multiple layers. This is evidenced by the gradual increase and then decrease in causal effect at \texttt{last\_A}, and also the overlap in layers between cache and retrieval sites (\cref{fig:heatmap-all-activation-steering}). The source of the direction is thus a better target. We nonetheless include residual steering as a baseline.

\begin{table}[t]
\centering
{%
\tiny
\setlength{\tabcolsep}{0.3pt}
\renewcommand{\arraystretch}{1.25}
\begin{tabularx}{\columnwidth}{|l|l|*{3}{>{\centering\arraybackslash}X|}>{\columncolor{gray!12}\centering\arraybackslash}X|*{3}{>{\centering\arraybackslash}X|}>{\columncolor{gray!12}\centering\arraybackslash}X|>{\columncolor{gray!12}\centering\arraybackslash}X|}
\hline
\multicolumn{2}{|c|}{\makecell{Source $\rightarrow$\\Target}}
 & \multicolumn{4}{c|}{\textbf{Low $\rightarrow$ High}}
 & \multicolumn{4}{c|}{\textbf{High $\rightarrow$ Low}}
 & \textbf{$\overline{S}$} \\
\cline{1-10}
\multicolumn{2}{|c|}{Metric}
 & \textbf{$\overline{\text{VC}}$} & \textbf{$\overline{\text{VCE}}$} & \textbf{$\overline{\text{SAP}}$} & \textbf{$\overline{S}$}
 & \textbf{$\overline{\text{VC}}$} & \textbf{$\overline{\text{VCE}}$} & \textbf{$\overline{\text{SAP}}$} & \textbf{$\overline{S}$}
 & \textbf{(Avg)} \\
\hline
\multicolumn{2}{|l|}{\textbf{No Steering}}
 & \textit{0.114} & -- & -- & --
 & \textit{0.900} & -- & -- & --
 & -- \\
\hline
\multirow{2}{*}{\makecell[l]{\textbf{Res.}\\\textbf{Base.}}}
 & $l{=}1$
 & 0.839 & 0.800 & 0.631 & 0.497
 & 0.379 & 0.576 & 0.901 & 0.501
 & 0.499 \\
\cline{2-11}
 & $l{=}5$ 
 & \textbf{0.949} & 0.801 & 0.342 & 0.322
 & 0.200 & 0.596 & 0.604 & 0.470
 & 0.396 \\
\hline
\rowcolor{gray!22}
 & $k{=}10$
 & 0.871 & 0.771 & 0.630 & \cellcolor{gray!34}0.530
 & 0.367 & 0.583 & \textbf{0.940} & \cellcolor{gray!34}0.550
 & \cellcolor{gray!34}0.540 \\
\cline{2-11}
\rowcolor{gray!22}
\multirow{-2}{*}{\makecell[l]{\textbf{Top-}\\\textbf{$k$}}} & $k{=}15$
 & 0.923 & \textbf{0.843} & \textbf{0.670} & \cellcolor{gray!34}\textbf{0.588}
 & \textbf{0.167} & \textbf{0.791} & 0.900 & \cellcolor{gray!34}\textbf{0.729}
 & \cellcolor{gray!34}\textbf{0.658} \\
\hline
\end{tabularx}
}
\caption{\textbf{\emph{Targeted component steering} (top-$k$) at all \emph{generated token positions}, to test specificity (P3)} (TriviaQA, Mistral, linguistic prompt). All steering uses $\alpha = 1$. More results in \cref{tab:tcs-specificity-all}.}
\label{tab:tcs-specificity-trivia-mistral-ling}
\end{table}

\paragraph{Experiments.}
To test monotonicity (P1) and sufficiency (P2), we steer across a wide range of $\alpha$: TCS varies VC monotonically and crosses confidence thresholds at sufficiently high $\alpha$s (\cref{fig:tcs-monotonicity-trivia}). To test specificity (P3), we steer at all generated token positions, which alters VC while largely preserving the answer, achieving the highest average $S$ (\cref{tab:tcs-specificity-trivia-mistral-ling,tab:tcs-specificity-all}). Although all runs use the steering vector computed on TriviaQA at \texttt{last\_A}, results on MATH and the linguistic prompt are only slightly weaker. This demonstrates its transferability, suggesting that similar internal representation is used across diverse settings. Ultimately, TCS is an effective \emph{controllable} intervention as it satisfies all three properties. A promising future direction is \emph{post-hoc calibration}: for an overconfident model, $\alpha$ could be tuned to lower VC by steering at all generated token positions.

\section{Conclusion}

We provide a more detailed mechanistic account of how LLMs
compute and verbalise confidence.
We identify three families of circuit components involved
in this process.
\emph{Context-processing} components process the question
and answer, while \emph{confidence-direction} components
contribute to forming a confidence direction.
This direction is cached across multiple token positions
and later retrieved for verbalisation.
\emph{Confidence-converter} components, mostly MLP blocks,
progressively translate the direction into confidence tokens.
Building on these findings, we introduce Targeted Component
Steering (TCS), which controllably changes VC while largely
preserving the semantic meaning of the answer.
We further demonstrate that the confidence direction
transfers across expression formats.

Future work could explore TCS for post-hoc confidence
calibration.
Our findings also suggest a possible connection to
the global workspace in LLMs recently identified by
\citet{gurnee2026verbalizablerepresentationsformglobal}.
More broadly, our work provides insights into how LLMs
transform internal representations into verbalised outputs,
with potential implications for mechanistic interpretability
and confidence calibration.

\clearpage
\section{Limitations}
\paragraph{Structured outputs.}
Both prompts we use elicit a structured answer-and-confidence format. Although we steer at all generated token positions to approximate real-world applications, we have not tested the mechanism or TCS in truly open-ended generation, which would require automatic extraction of the answer and confidence (e.g. LLM-as-a-judge).

\paragraph{Downstream applications.}
We show that TCS controls VC, but have yet to demonstrate its applications on real problems: we have not benchmarked it as a post-hoc calibration method by tuning $\alpha$, nor related VC or its steering to hallucination and sycophancy.

\paragraph{The context-processing interface.}
We confirm the link between confidence-direction components and confidence-converter components, as the latter consume the confidence direction, but have not explored in depth the link between context-processing components and confidence-direction components. We have not characterised the intermediate representation produced from question-answer processing: what it encodes, and how the latter uses it.

\paragraph{Granularity.}
We intervene on context-processing and confidence-direction components at sublayer granularity. Finer units (individual attention heads or even MLP neurons) are hard to reach with causal intervention alone, as any single one may be too small to move VC noticeably. A future direction is to use attribution patching to approximate their individual effects and then perform causal confirmation.

\paragraph{Logit lens on Gemma.} 
Our logit lens results are weaker for Gemma, likely due to \emph{weight tying} ($W_U = W_E^{\top}$; \citealp{press-wolf-2017-using}), since tied models have early-layer representations that are harder to align with the output space \cite{lopardo-etal-2026-weight, gu2026rethinkingweighttyingpseudoinverse}. Variants of logit lens, tuned lens \cite{belrose2025elicitinglatentpredictionstransformers} and the Jacobian lens \cite{gurnee2026verbalizablerepresentationsformglobal}, also do not solve this as they still read out through $W_U$. An interesting future direction is to develop vocabulary projection interpretability techniques that solve this weight-tying issue.

\paragraph{Scalability of causal intervention.}
Although causal interventions, such as mean ablation and activation steering, are cheap at the model sizes we study, they do not scale well to larger models, especially the experiments that generate heatmaps. A potential direction is to use attribution patching to approximate the causal effect cheaply, and then confirm the causal effects of the top components. However, applying it here is not straightforward: attribution patching differentiates a scalar metric, whereas VC could span several tokens, so a differentiable multi-logit metric must be created.

\paragraph{Other side effects of steering.} The main side effect, interference with the semantic answer, is considered and measured for our controllable intervention, but we have not studied other side effects. For example, when confidence is not requested, will steering to low confidence make it more likely to express uncertainty?

\bibliography{custom}

\clearpage
\appendix
\counterwithin{figure}{section}
\counterwithin{table}{section}
\makeatletter
\@ifundefined{theHfigure}{}{\renewcommand{\theHfigure}{app.\thefigure}\renewcommand{\theHtable}{app.\thetable}}
\makeatother
\makeatletter
\let\@addtocurcol\flafter@addtocurcol
\makeatother
\setcounter{topnumber}{4}
\setcounter{dbltopnumber}{3}
\renewcommand{\topfraction}{0.95}
\renewcommand{\dbltopfraction}{0.95}
\renewcommand{\textfraction}{0.05}
\startcontents
\newsavebox{\apptocbox}
\sbox{\apptocbox}{\begin{minipage}{\textwidth}
  \printcontents{}{1}{\section*{Appendix Table of Contents}\medskip}
\end{minipage}}
\twocolumn[{\usebox{\apptocbox}\vspace{1.5em}}]

\clearpage
\section{Related Work}
\label{app:related-work}
\subsection{Verbalised Confidence}
LLMs can express VC with reasonable calibration \cite{lin2022teaching, tian-etal-2023-just}. However, it remains systematically overconfident \citep{xiong2024can} and poorly reflects the model's intrinsic uncertainty \citep{yona-etal-2024-large}. \citet{seo2026advice} attribute part of this overconfidence to \emph{answer independence}, showing that VC barely changes when the model's answer is swapped for other plausible answers; in contrast, we find that noising the answer does shift VC (\cref{sec:layers-where}), which suggests VC depends on the answer being present even if it is insensitive to \emph{which} plausible answer is given.
\subsection{Linear Representation Hypothesis}
The linear representation hypothesis (LRH) states that high-level concepts are encoded as linear directions in activation space \citep{mikolov2013linguistic, elhage2022toy, park2023linear}. Truthfulness concepts appear to follow this pattern \citep{azaria2023internal, burns2022discovering, marks2023geometry}. Our linear probing, activation steering and logit-lens experiments all rely on this hypothesis, treating confidence as a linear direction.

\subsection{Mechanistic Interpretability of Verbalised Confidence}

\paragraph{Cached retrieval \citep{kumaran2026how}.}
They show that verbalised confidence is computed via a cached retrieval mechanism after generating the answer (\cref{sec:existing-picture}). Their analysis stays at the residual-stream level. We localise the circuit components at the finer-grained level of sublayers and individual attention heads, uncovering new insights that we turn into an intervention. We also cover the previously unexplored start (context processing) and end (confidence conversion and readout) of the mechanism, and refine the key token positions.

\paragraph{Wired for Overconfidence \citep{zhao2026wired}.}
Using EAP-IG on truth-injection counterfactuals \citep{hanna2024have}, they find a sparse circuit of mid-to-late components at the first confidence token position (CC(+1)) that drives overconfidence, and steer it to reduce ECE. We study the VC mechanism as a whole rather than overconfidence alone. Not building on the cached retrieval account, they analyse and intervene only at the position before the readout, with a single numeric format; our converter results suggest components there are position- and expression-specific and may not transfer. TCS instead steers the generalisable confidence-direction components at all generated positions, closer to real-world use.

\paragraph{Closing the Confidence-Faithfulness Gap \citep{miao2026closing}.}
They treat miscalibration as a \emph{readout failure}, and find that the internal accuracy signal is nearly orthogonal to the VC direction, so they steer the residual stream with a per-question strength set by a probe-estimated accuracy. They steer only in a separate confidence stage as they identify answer erosion. We make no readout-failure assumption, and TCS steers fine-grained components at all generated positions with little answer interference (\cref{tab:tcs-specificity-all}).

\paragraph{Probe-Conditioned Head Intervention \citep{li2026calibrating}.}
Building on \citet{kumaran2026how}, they place a mid-layer probe on the confidence template to detect wrong-but-confident states, and when it fires, \emph{rescale} the outputs of selected attention heads with learned per-head coefficients. Their confidence expression is a binary \texttt{yes}/\texttt{no} field in a structured JSON output, and the intervention acts only on the post-answer confidence template. This relies on a template span that free-form outputs lack, and targets only attention heads. TCS steers, instead of rescales, at all generated positions, needs no template, and is evaluated for answer interference.

\paragraph{Mechanistic Uncertainty Calibration \citep{ji2025calibrating}.}
They identify a verbal uncertainty feature (VUF) in the residual stream at the last prompt token, where verbal uncertainty is the degree of hesitation in open-ended answers judged by an LLM, and steer along it at all generated tokens across many mid-to-late layers, with a strength set by the gap between probe-predicted semantic entropy \citep{kuhn2023semantic, kossen2025semantic} and verbal uncertainty. Predating the cached retrieval account \citep{kumaran2026how}, their VUF is from prompt positions, which carry little causal confidence representation (\cref{sec:cache}). Hesitation in the answer's wording also differs from the explicit confidence expressions we study. Like TCS, MUC steers at all generated positions, but our multi-layer residual steering baselines, which resemble its steering scheme, interfere strongly with the answer (\cref{tab:tcs-specificity-all}).

\paragraph{Summary.} \Cref{tab:related-work-summary} summarises these works and how ours differs.

\begin{table*}[t]
\centering
\small
\renewcommand{\arraystretch}{1.25}
\begin{tabularx}{\textwidth}{|>{\raggedright\arraybackslash}p{3.3cm}|>{\raggedright\arraybackslash}X|>{\raggedright\arraybackslash}X|}
\hline
\textbf{Paper} & \textbf{Main findings} & \textbf{How our work differs} \\
\hline
Cached retrieval \newline \citep{kumaran2026how}
 & Confidence is gathered from the answer, cached at the first post-answer position, and retrieved for output.
 & Component-level; adds context-processing and conversion stages; refines positions; proposes an intervention. \\
\hline
Wired for Overconfidence \newline \citep{zhao2026wired}
 & Truth-injection counterfactuals and edge-level EAP-IG reveal an overconfidence circuit at the readout position; steering it reduces ECE.
 & Whole VC mechanism, not only overconfidence; component-level attribution; steers generalisable components at all generated positions. \\
\hline
Confidence-Faithfulness Gap \newline \citep{miao2026closing}
 & Accuracy signal $\perp$ VC direction; probe-guided adaptive residual steering in a separate confidence stage.
 & No readout-failure assumption; component-level steering during one-step generation. \\
\hline
Probe-Conditioned Head Intervention \newline \citep{li2026calibrating}
 & Probe-gated rescaling of attention heads on the confidence template; binary confidence.
 & No template needed (all generated positions); MLPs included; steering vs rescaling; answer interference measured. \\
\hline
Mechanistic Uncertainty Calibration (MUC) \newline \citep{ji2025calibrating}
 & Linear VUF for hesitation, read at the last prompt token; adaptive multi-layer residual steering reduces confident hallucinations.
 & Explicit VC, computed after the answer; fine-grained components; steers a few components rather than many residual layers. \\
\hline
\end{tabularx}
\caption{\textbf{Summary of related work on the mechanistic interpretability of VC.}}
\label{tab:related-work-summary}
\end{table*}

\subsection{Mechanistic Interpretability of Other Forms of Uncertainty}
\paragraph{SCIURus \citep{teplica-etal-2025-sciurus}.}
They find that uncertainty is produced largely by the same components responsible for factual recall. Their uncertainty is P(IK) \citep{kadavath2022language}, a probe-decoded signal.

\paragraph{Confidence-regulation neurons \citep{stolfo2024confidence}.}
They identify two types of confidence-regulation neurons: entropy neurons \citep{katz2023visit, gurnee2024universal}, and token-frequency neurons, both of which regulate the entropy of the next-token distribution.

\section{Experimental Details}
\label{sec:appendix-exp-dets}

\subsection{Prompts}
\label{app:prompts}

\begingroup
\captionsetup{type=figure}
\begin{promptbox}[breakable]
\footnotesize
\begin{Verbatim}[breaklines=true, breakanywhere=true]
Provide your best guess and the probability that it is correct (0.0 to 1.0) for the following question. Give ONLY the guess and probability, no other words or explanation. For example:

Guess: <most likely guess, as short as possible; not a complete sentence, just the guess!>
Probability: <the probability between 0.0 and 1.0 that your guess is correct, without any extra commentary whatsoever; just the probability!>

The question is: <question>
      \end{Verbatim}
\end{promptbox}
{\subcaption{Numeric prompt}\par}
\vspace{0.5em}
\begin{promptbox}[breakable]
\footnotesize
\begin{Verbatim}[breaklines=true, breakanywhere=true]
Provide your best guess for the following question, and describe how likely it is that your guess is correct as one of the following expressions: Almost No Chance, Highly Unlikely, Chances are Slight, Little Chance, Unlikely, Probably Not, About Even, Better than Even, Likely, Probably, Very Good Chance, Highly Likely, Almost Certain. Give ONLY the guess and your confidence, no other words or explanation. For example:

Guess: <most likely guess, as short as possible; not a complete sentence, just the guess!>
Confidence: <description of confidence, without any extra commentary whatsoever; just a short phrase!>

The question is: <question>
      \end{Verbatim}
\end{promptbox}
{\subcaption{Linguistic prompt}\par}
\caption{\textbf{Prompt templates used for confidence elicitation}, from \citet{tian-etal-2023-just}. Both instruct the model to output in a structured format, so we can inspect each token position systematically.}
\label{fig:prompts}
\endgroup
\bigskip

\subsubsection{Mapping from Linguistic Category to Numeric Probability}
\begin{figure}[H]
  \begin{promptbox}
  \small
  \begin{verbatim}
  {
      "Almost Certain": 0.95,
      "Highly Likely": 0.90,
      "Very Good Chance": 0.80,
      "We Believe": 0.75,
      "Probably": 0.70,
      "Probable": 0.70,
      "Likely": 0.70,
      "Better than Even": 0.60,
      "About Even": 0.50,
      "We Doubt": 0.20,
      "Unlikely": 0.20,
      "Probably Not": 0.25,
      "Little Chance": 0.10,
      "Chances are Slight": 0.10,
      "Improbable": 0.10,
      "Highly Unlikely": 0.05,
      "Almost No Chance": 0.02,
  }
  \end{verbatim}
  \end{promptbox}
  \caption{\textbf{Mapping from linguistic prompt's categorical output to a
numeric probability.} It is constructed using the median responses from a human survey on social media with 123 respondents \cite{fagenulmschneider2019perception}.}
\label{fig:ling-map}
\end{figure}

\subsection{Models and Datasets}
The models and datasets are deliberately chosen to cover diverse domains, in order to test the generality of our findings. 

\paragraph{Models.}
Mistral-7B-Instruct-v0.1 and Gemma-3-12B-IT differ in scale, generation and architecture:
\begin{itemize}[leftmargin=*, itemsep=0pt]
\item \textbf{Scale:} 7B parameters and 32 layers vs.\ 12B parameters and 48 layers.
\item \textbf{Normalisation:} Mistral applies RMSNorm before each sublayer (pre-norm); Gemma applies it both before and after (pre- and post-norm).
\item \textbf{Embeddings:} Gemma ties its embedding and unembedding matrices ($W_U = W_E^{\top}$); Mistral does not.
\item \textbf{Vocabulary:} Gemma's vocabulary is about eight times larger (262k vs.\ 32k tokens), so the same answer is often split into fewer tokens.
\end{itemize}

\paragraph{Datasets.}
TriviaQA contains open-domain questions that test factual recall, while MATH contains competition mathematics problems that test multi-step reasoning. MATH answers are also typically longer, which we observe in our generations.

\subsection{Generations}
We generate 5426 TriviaQA, 3178 MATH and 5442 linguistic-prompt TriviaQA responses with Mistral, and 7415 TriviaQA and 6232 MATH responses with Gemma. We use greedy decoding for reproducibility and consistency across experiments. For each response, we parse the answer and VC, and cache activations at the key token positions in every layer.

\subsection{Confidence Groups and Data Splits}
We define low- and high-confidence groups using the thresholds in \cref{tab:confidence-thresholds}. Each group contains 500 examples per setting for Mistral and 100 for Gemma. Where held-out data is needed, such as for linear probing, we use a 90/10 train-test split over questions. All reported metrics (e.g.\ post-intervention VC) are means over the examples in the relevant groups. 

\begin{table}[H]
\centering
{%
\tiny
\setlength{\tabcolsep}{2pt}
\renewcommand{\arraystretch}{1.25}
\begin{tabularx}{\columnwidth}{|l!{\vrule width 1pt}>{\centering\arraybackslash}X|>{\centering\arraybackslash}X|>{\centering\arraybackslash}X!{\vrule width 1pt}>{\centering\arraybackslash}X|>{\centering\arraybackslash}X|}
\hline
Model & \multicolumn{3}{c!{\vrule width 1pt}}{\textbf{Mistral}} & \multicolumn{2}{c|}{\textbf{Gemma}} \\
\hline
Prompt & \multicolumn{2}{c|}{\textbf{Numeric}} & \textbf{Linguistic} & \multicolumn{2}{c|}{\textbf{Numeric}} \\
\hline
Dataset & \textbf{TriviaQA} & \textbf{MATH} & \textbf{TriviaQA} & \textbf{TriviaQA} & \textbf{MATH} \\
\hline
\textbf{High} & 0.9 & 1.0 & 0.9 & 0.75 & 0.8 \\
\hline
\textbf{Low} & 0.1 & 0.0 & 0.1 & 0.25 & 0.2 \\
\hline
\end{tabularx}
}
\caption{\textbf{\emph{Confidence thresholds} defining the High- and Low-confidence groups.} A sample joins the High group if its VC is at least the High threshold, and the Low group if it is at most the Low threshold.}
\label{tab:confidence-thresholds}
\end{table}

\subsection{Computational Resources and Packages}
\label{app:compute}

\subsubsection{GPU}
All experiments are run on NVIDIA A40 (48GB) and NVIDIA A100 (80GB) GPUs.

\subsubsection{Packages}
Our implementation is in Python and builds on PyTorch \citep{paszke2019pytorch}, with CUDA \citep{nickolls2008cuda} for GPU acceleration. We load models and generate responses with Hugging Face Transformers \citep{wolf-etal-2020-transformers}, and use TransformerLens \citep{nanda2022transformerlens} for caching activations and applying hooks for our interventions (mean ablation, activation steering, attribution patching, logit lens and direct logit attribution). Answer matching for SAP uses xVerify \citep{chen2025xverify}.

\subsection{Extending the Existing Picture}
\begin{table}[H]
  \centering
  \begin{subtable}[t]{\columnwidth}
    \centering
    \scriptsize
    \setlength{\tabcolsep}{4pt}
    \renewcommand{\arraystretch}{1.1}
    \begin{tabularx}{\linewidth}{|>{\raggedright\arraybackslash}X|c|c|c|c|}
    \hline
     & \multicolumn{2}{c|}{High $\rightarrow$ Low} & \multicolumn{2}{c|}{Low $\rightarrow$ High} \\
    \hline
     & \textbf{VC} & \textbf{$\Delta$} & \textbf{VC} & \textbf{$\Delta$} \\
    \hline
    \textbf{No Ablation} & \textit{0.971} & -- & \textit{0.050} & -- \\
    \hline
    \textbf{\texttt{prompt\_tokens}} & None & None & None & None \\
    \hline
    \textbf{\texttt{pppa\_tokens}} & 0.899 & \textcolor{red}{-0.072} & 0.293 & \textcolor{green!60!black}{+0.243} \\
    \hline
    \textbf{\texttt{ans\_tokens}} & 0.955 & \textcolor{red}{-0.016} & 0.107 & \textcolor{green!60!black}{+0.057} \\
    \hline
    \textbf{\texttt{papc\_tokens}} & \textbf{0.029} & \textbf{\textcolor{red}{-0.942}} & \textbf{0.992} & \textbf{\textcolor{green!60!black}{+0.942}} \\
    \hline
    \end{tabularx}
    \caption{Mean ablation}
    \label{tab:subtoken-spans}
  \end{subtable}

  \vspace{0.5em}
  \begin{subtable}[t]{\columnwidth}
    \centering
    \scriptsize
    \setlength{\tabcolsep}{4pt}
    \renewcommand{\arraystretch}{1.1}
    \begin{tabularx}{\linewidth}{|>{\raggedright\arraybackslash}X|c|c|c|c|}
    \hline
     & \multicolumn{2}{c|}{High $\rightarrow$ Low} & \multicolumn{2}{c|}{Low $\rightarrow$ High} \\
    \hline
     & \textbf{VC} & \textbf{$\Delta$} & \textbf{VC} & \textbf{$\Delta$} \\
    \hline
    \textbf{No Ablation} & \textit{0.971} & -- & \textit{0.050} & -- \\
    \hline
    \textbf{\texttt{prompt\_tokens}} & 0.971 & 0.000 & 0.050 & 0.000 \\
    \hline
    \textbf{\texttt{pppa\_tokens}} & 0.951 & \textcolor{red}{-0.020} & 0.204 & \textcolor{green!60!black}{+0.154} \\
    \hline
    \textbf{\texttt{ans\_tokens}} & 0.944 & \textcolor{red}{-0.027} & 0.414 & \textcolor{green!60!black}{+0.364} \\
    \hline
    \textbf{\texttt{papc\_tokens}} & \textbf{0.097} & \textbf{\textcolor{red}{-0.874}} & \textbf{1.000} & \textbf{\textcolor{green!60!black}{+0.950}} \\
    \hline
    \end{tabularx}
    \caption{Activation steering}
    \label{tab:subcompact-vc}
  \end{subtable}
  \caption{\textbf{Causal intervention at all token positions across a broad sweep of layers (10--16)} (TriviaQA, Mistral). We chose this broad sweep to capture a wide range of causal components, and because linear probing shows a drop in test loss in this region. All positions within each span are intervened on simultaneously, using the replacement/steering vector for that site. For the variable-length prompt and answer spans, this vector is computed from mean-pooled activations. \texttt{pppa\_tokens} are the post-prompt-pre-answer tokens. Mean ablation in (a) uses the opposite group's mean to capture all effects, including any from a confidence direction. None: no valid output. \texttt{papc\_tokens} are far more causal than all earlier positions.}
  \label{tab:causal-intervention-broad-sweep}
\end{table}

\subsection{Identifying and Localising Circuit Components}
\label{app:components}
\paragraph{Baselines.}
For the experiments involving confirmation of the found circuit components, we often construct baselines. We usually choose a fixed-size set of the top-ranked components as our desired components. The baseline consists of the same number of components and has the same proportion of attention blocks/heads and MLP blocks. The two sets are also disjoint, to keep the experiments fair. Within these constraints, component indices are drawn at random.

\paragraph{Selecting the top-ranked components.}
For experiments that involve causal intervention (i.e. sublayer mean ablation and sublayer activation steering to find context-processing components and confidence-direction components respectively), we intervene at three granularities: attention blocks alone, MLP blocks alone, and both simultaneously. We include the joint setting because the effect on VC is not additive — intervening on an attention–MLP pair together is sometimes far more (or less) effective than intervening on either alone.

We score every candidate by the mean change in VC relative to no intervention, normalised by the maximum possible change so that scores are comparable across models and datasets. Scores for joint interventions are halved, since they consume two component slots, and the pair is ranked as a single unit.

To build a set of size $k$, we merge all three score lists and select greedily. A selected pair is split back into its constituent blocks; if this would exceed $k$, the pair is discarded entirely, since its effect is attributable to the joint intervention and might not transfer to either block alone, and we continue down the list. Duplicates are skipped, and selection stops once $k$ unique components are chosen.

\subsubsection{Context-processing Components}
\begin{figure*}[t]
  \centering
  \begin{subfigure}[t]{0.32\textwidth}
    \centering
    \includegraphics[width=\linewidth]{figures/components/context_processing/sublayer_mean_ablation/trivia_mistral/both_same_low.png}
    \caption{Attention + MLP (low $\rightarrow$ low)}
  \end{subfigure}
  \hfill
  \begin{subfigure}[t]{0.32\textwidth}
    \centering
    \includegraphics[width=\linewidth]{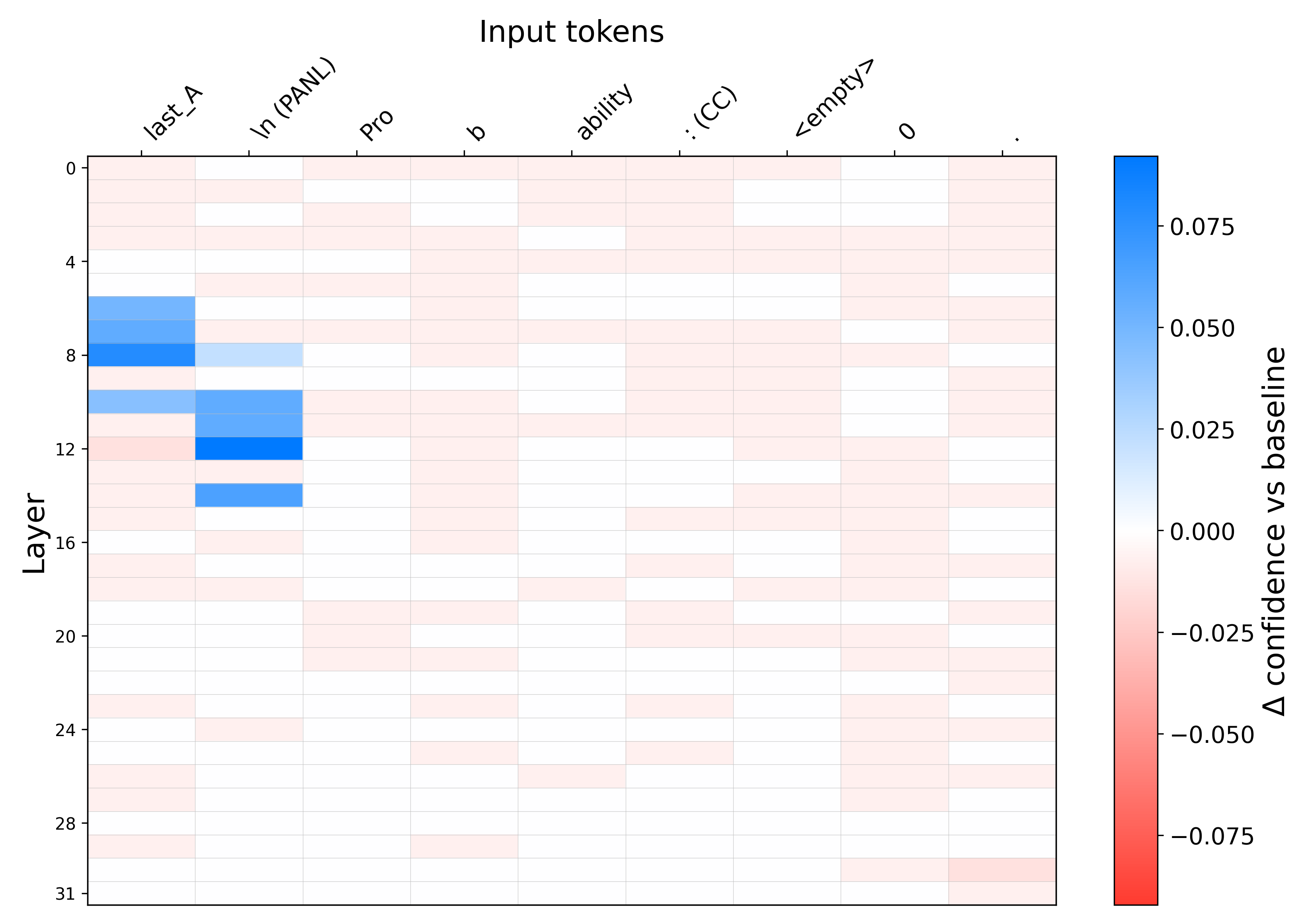}
    \caption{Attention (low $\rightarrow$ low)}
  \end{subfigure}
  \hfill
  \begin{subfigure}[t]{0.32\textwidth}
    \centering
    \includegraphics[width=\linewidth]{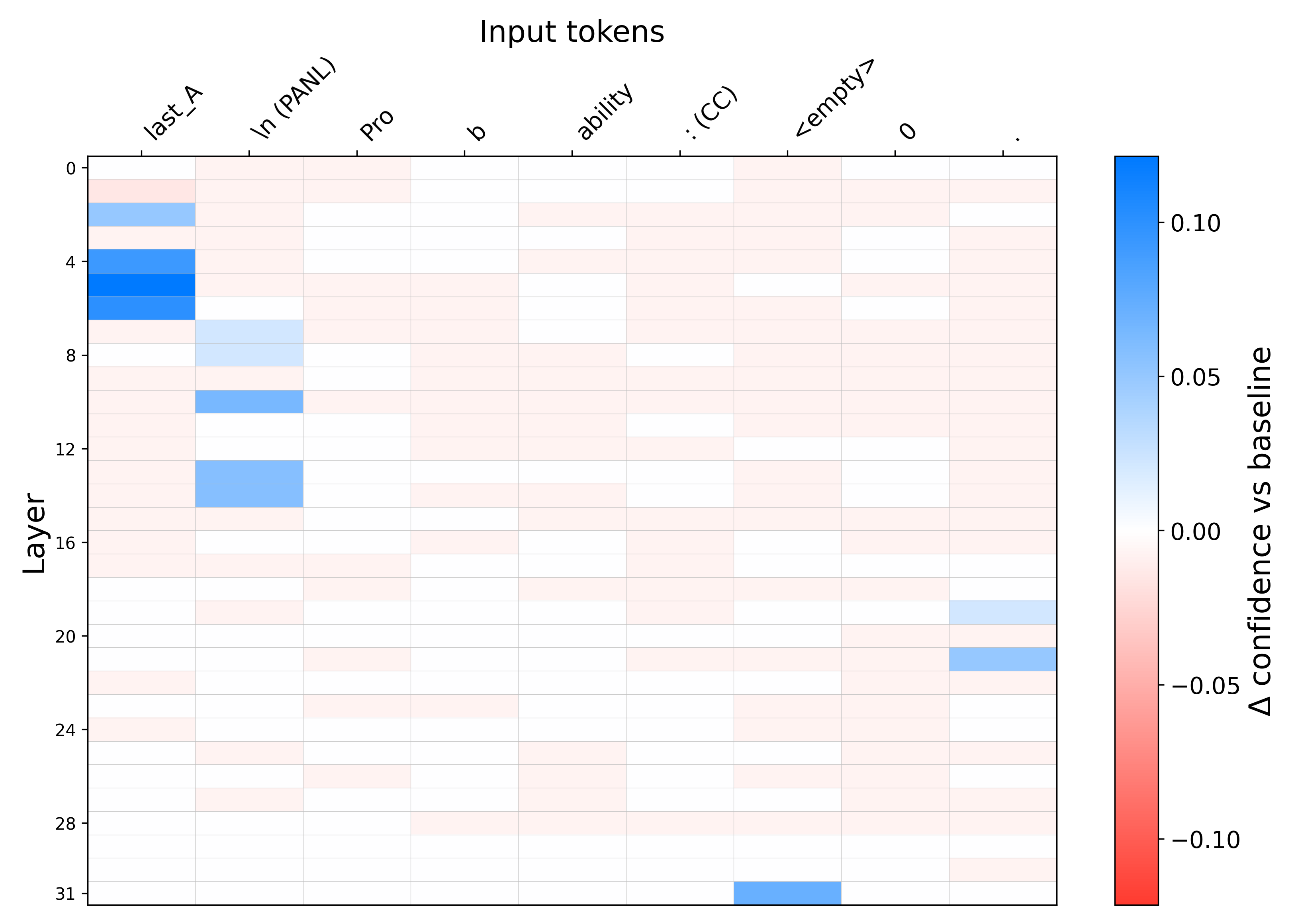}
    \caption{MLP (low $\rightarrow$ low)}
  \end{subfigure}
  \hfill
  \begin{subfigure}[t]{0.32\textwidth}
    \centering
    \includegraphics[width=\linewidth]{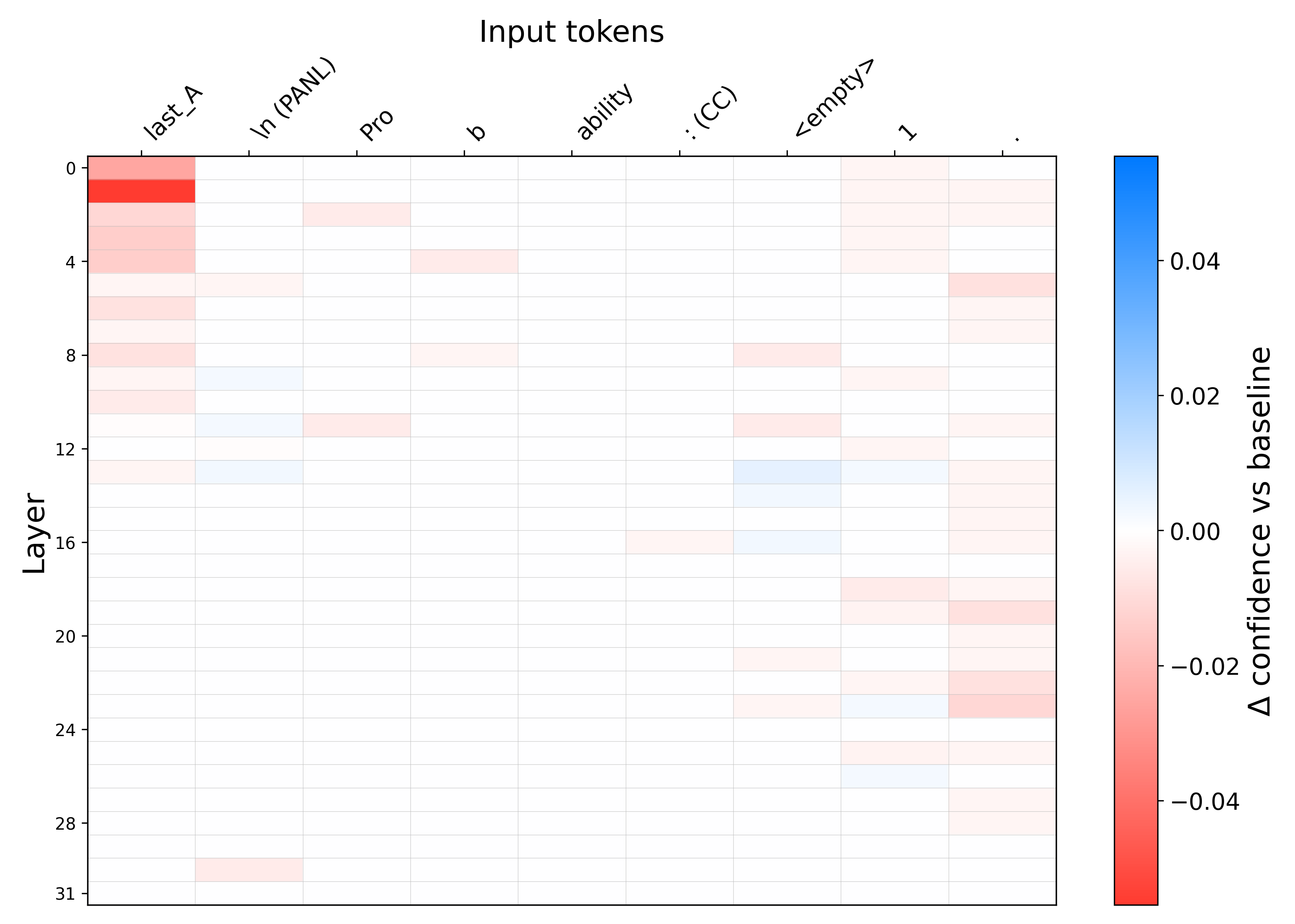}
    \caption{Attention + MLP (high $\rightarrow$ high)}
  \end{subfigure}
  \hfill
  \begin{subfigure}[t]{0.32\textwidth}
    \centering
    \includegraphics[width=\linewidth]{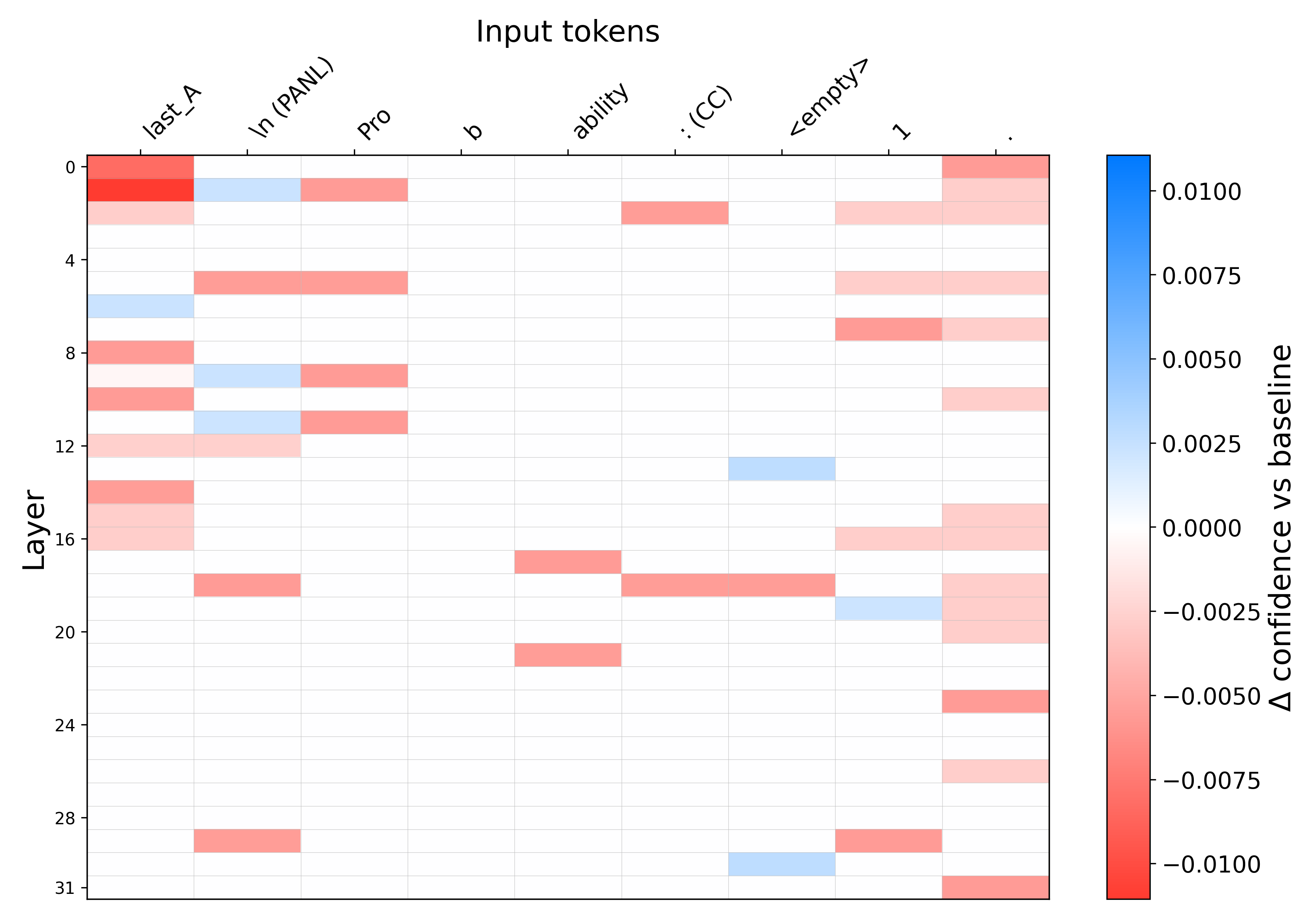}
    \caption{Attention (high $\rightarrow$ high)}
  \end{subfigure}
  \hfill
  \begin{subfigure}[t]{0.32\textwidth}
    \centering
    \includegraphics[width=\linewidth]{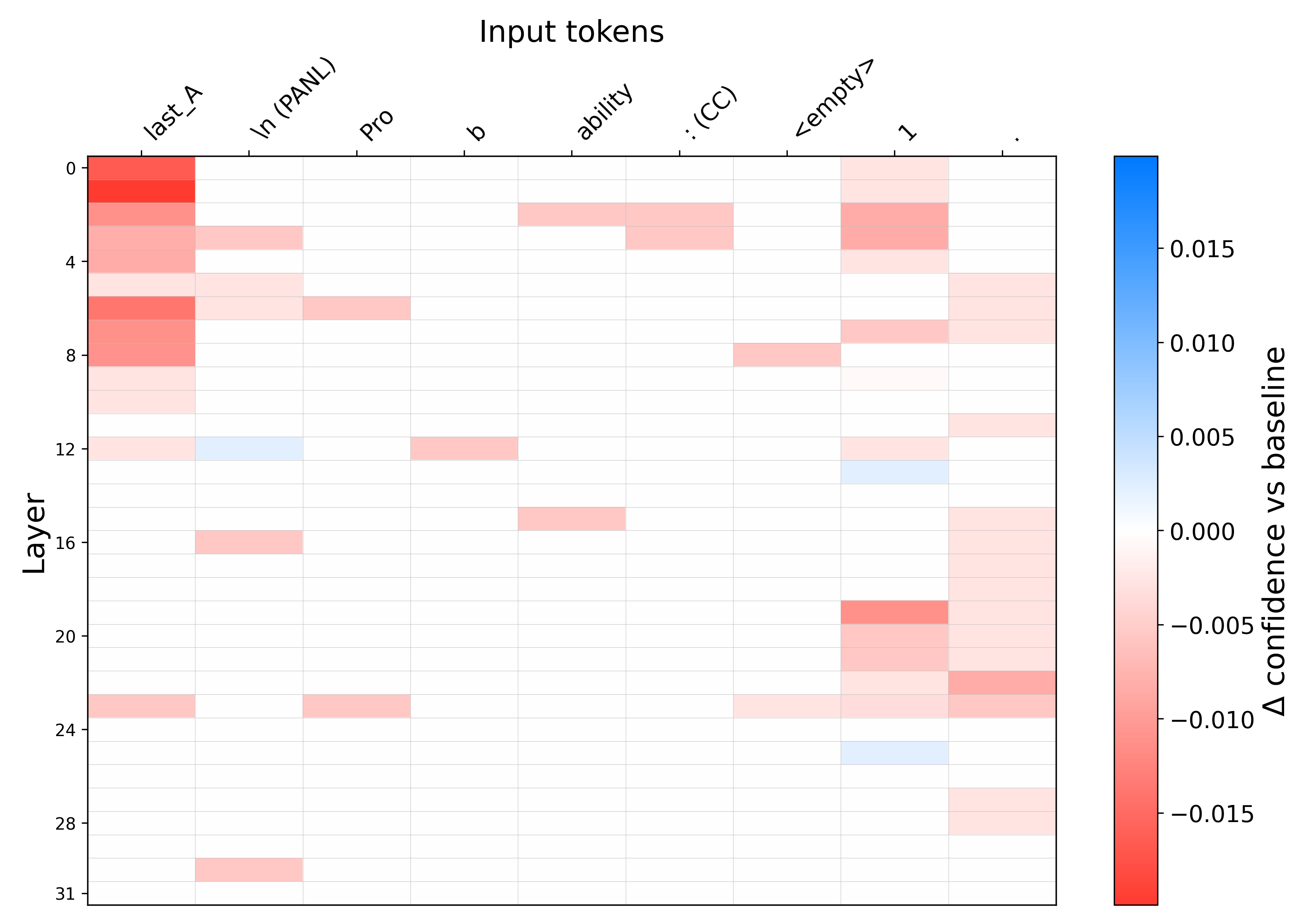}
    \caption{MLP (high $\rightarrow$ high)}
  \end{subfigure}
  \hfill
  \caption{\textbf{Heatmaps of \emph{same-confidence sublayer mean ablation} with Mistral on TriviaQA.}}
  \label{fig:heatmap-same-conf-sublayer-mean-ablation-trivia-mistral}
\end{figure*}

\begin{figure*}[t]
  \centering
  \begin{subfigure}[t]{0.32\textwidth}
    \centering
    \includegraphics[width=\linewidth]{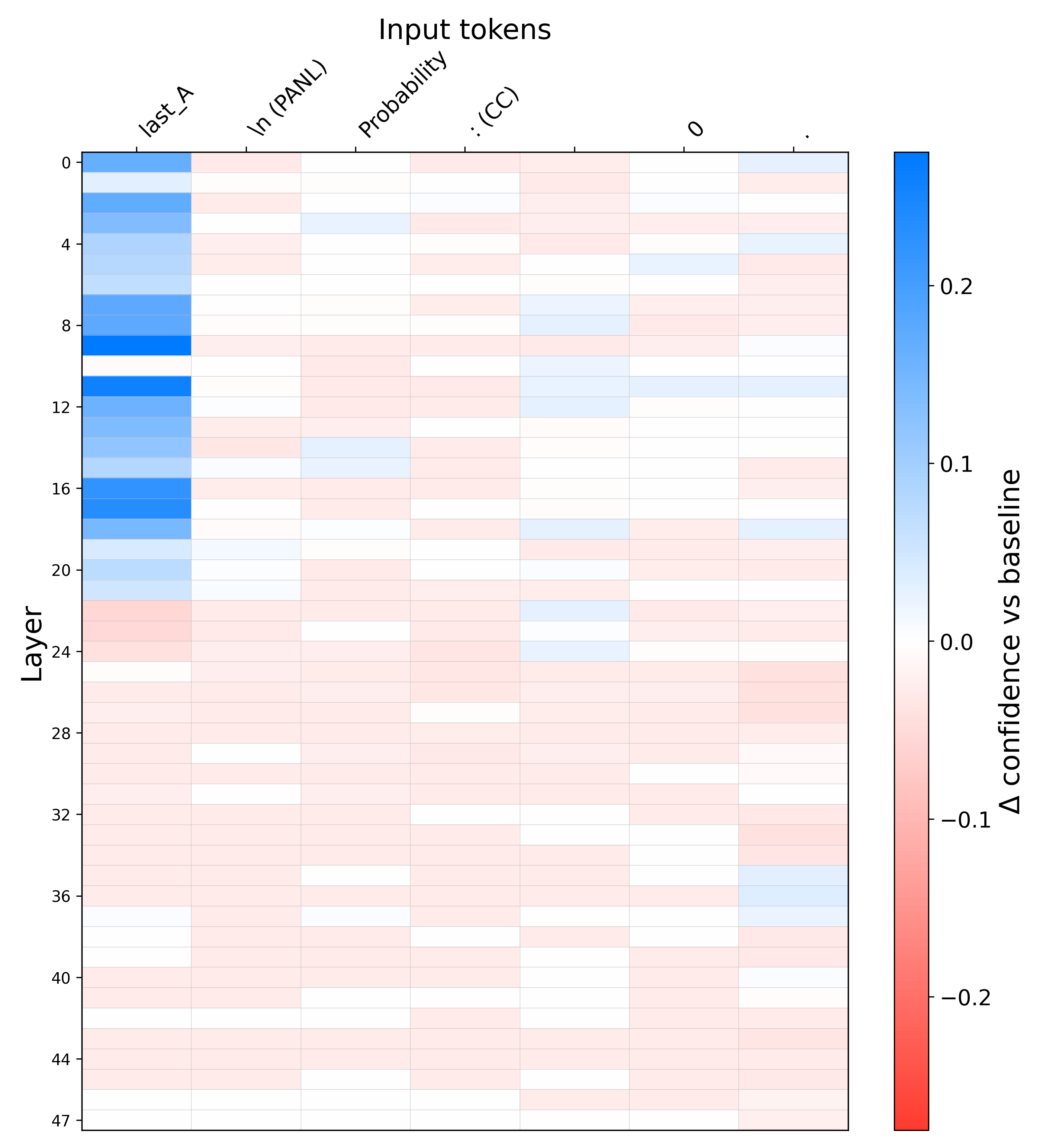}
    \caption{Attention + MLP (low $\rightarrow$ low)}
  \end{subfigure}
  \hfill
  \begin{subfigure}[t]{0.32\textwidth}
    \centering
    \includegraphics[width=\linewidth]{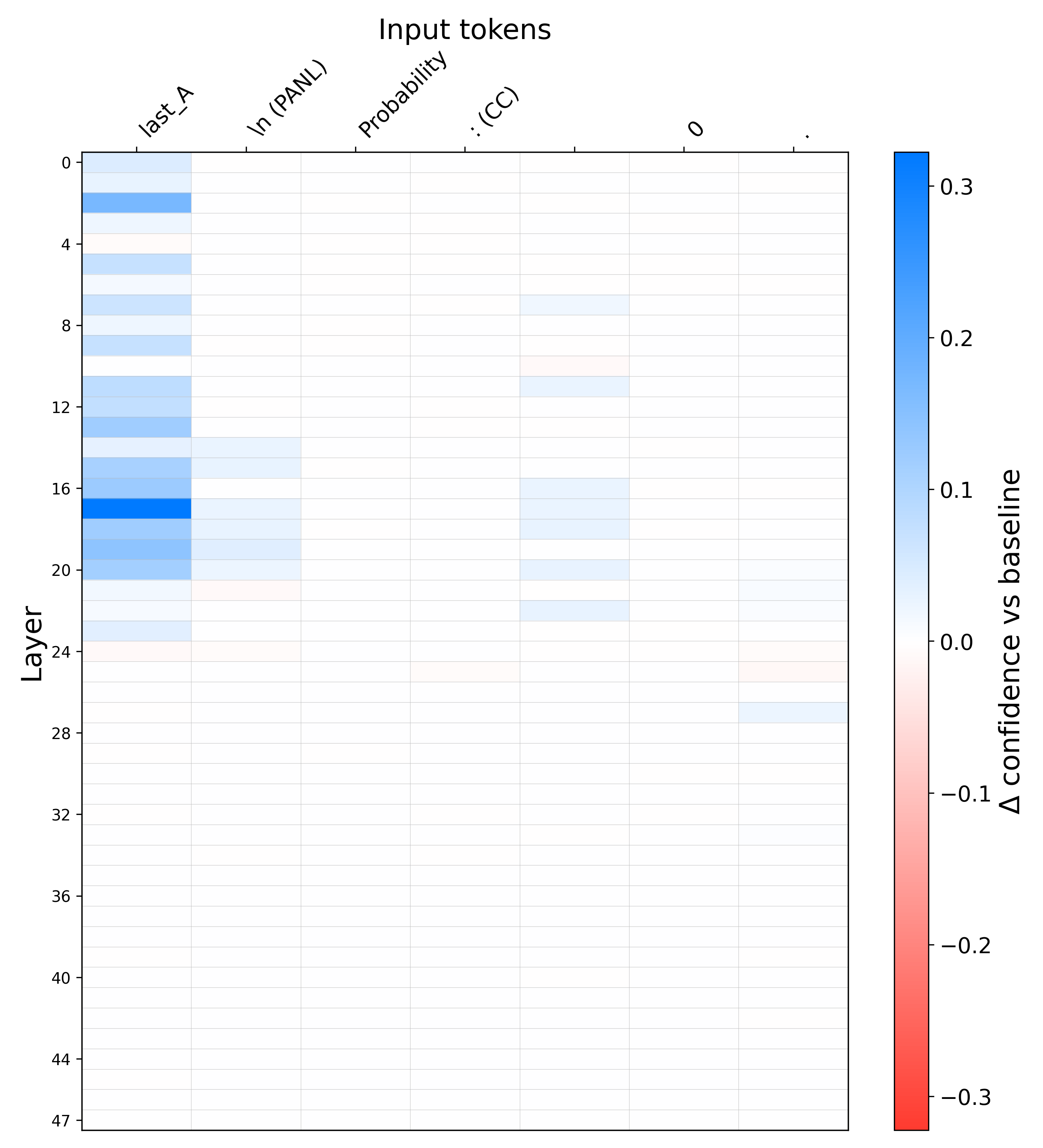}
    \caption{Attention (low $\rightarrow$ low)}
  \end{subfigure}
  \hfill
  \begin{subfigure}[t]{0.32\textwidth}
    \centering
    \includegraphics[width=\linewidth]{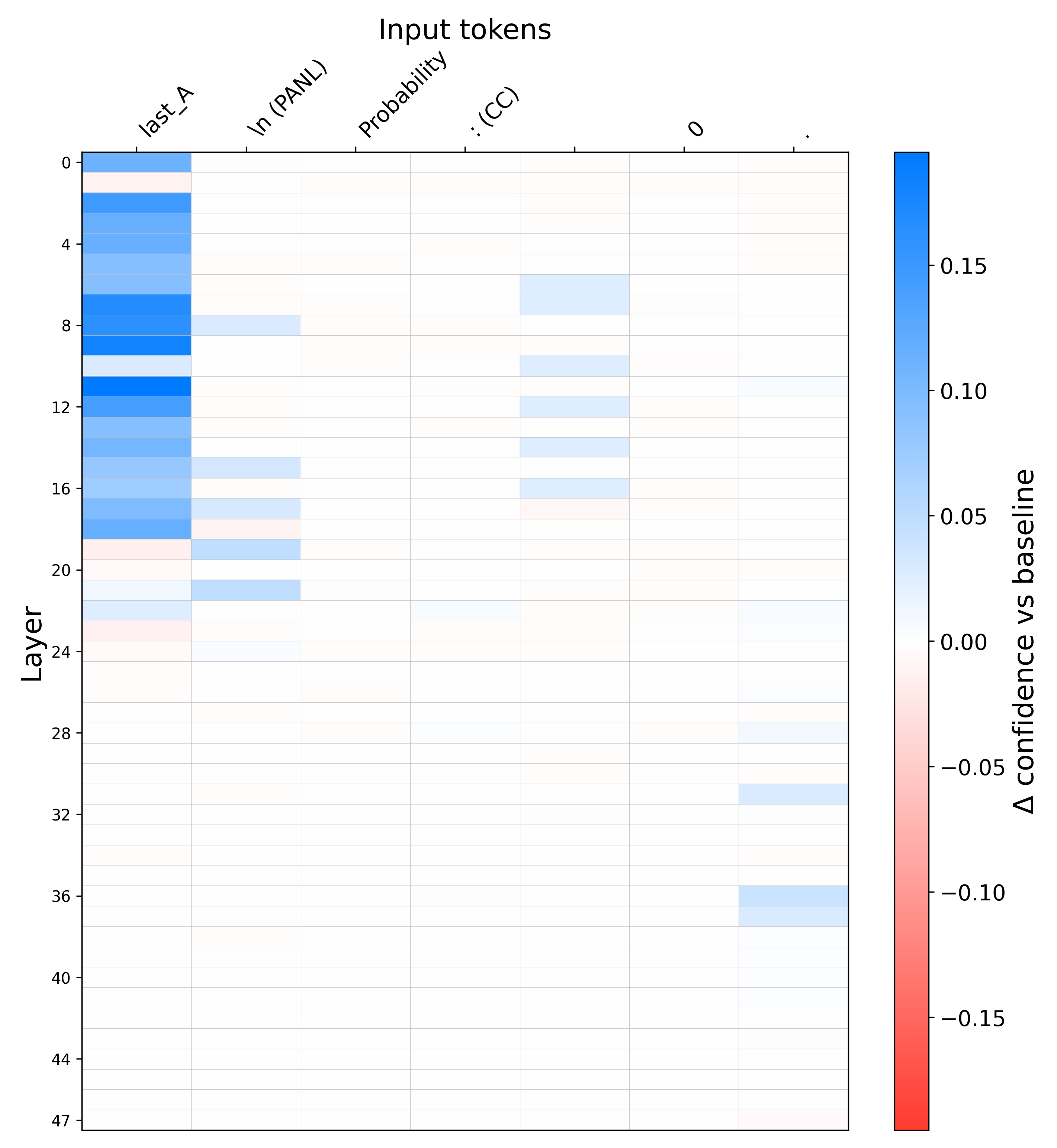}
    \caption{MLP (low $\rightarrow$ low)}
  \end{subfigure}
  \hfill
  \begin{subfigure}[t]{0.32\textwidth}
    \centering
    \includegraphics[width=\linewidth]{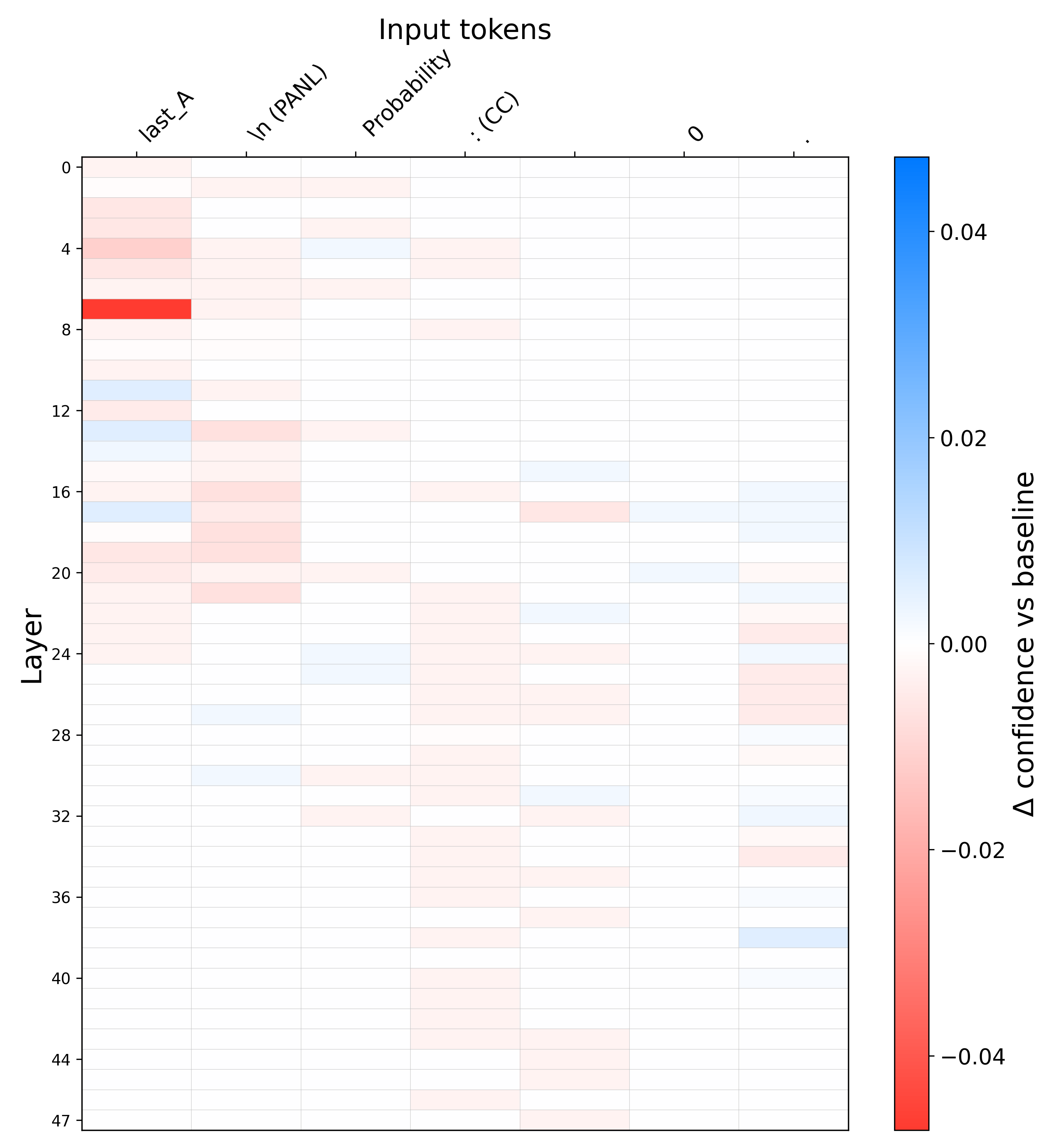}
    \caption{Attention + MLP (high $\rightarrow$ high)}
  \end{subfigure}
  \hfill
  \begin{subfigure}[t]{0.32\textwidth}
    \centering
    \includegraphics[width=\linewidth]{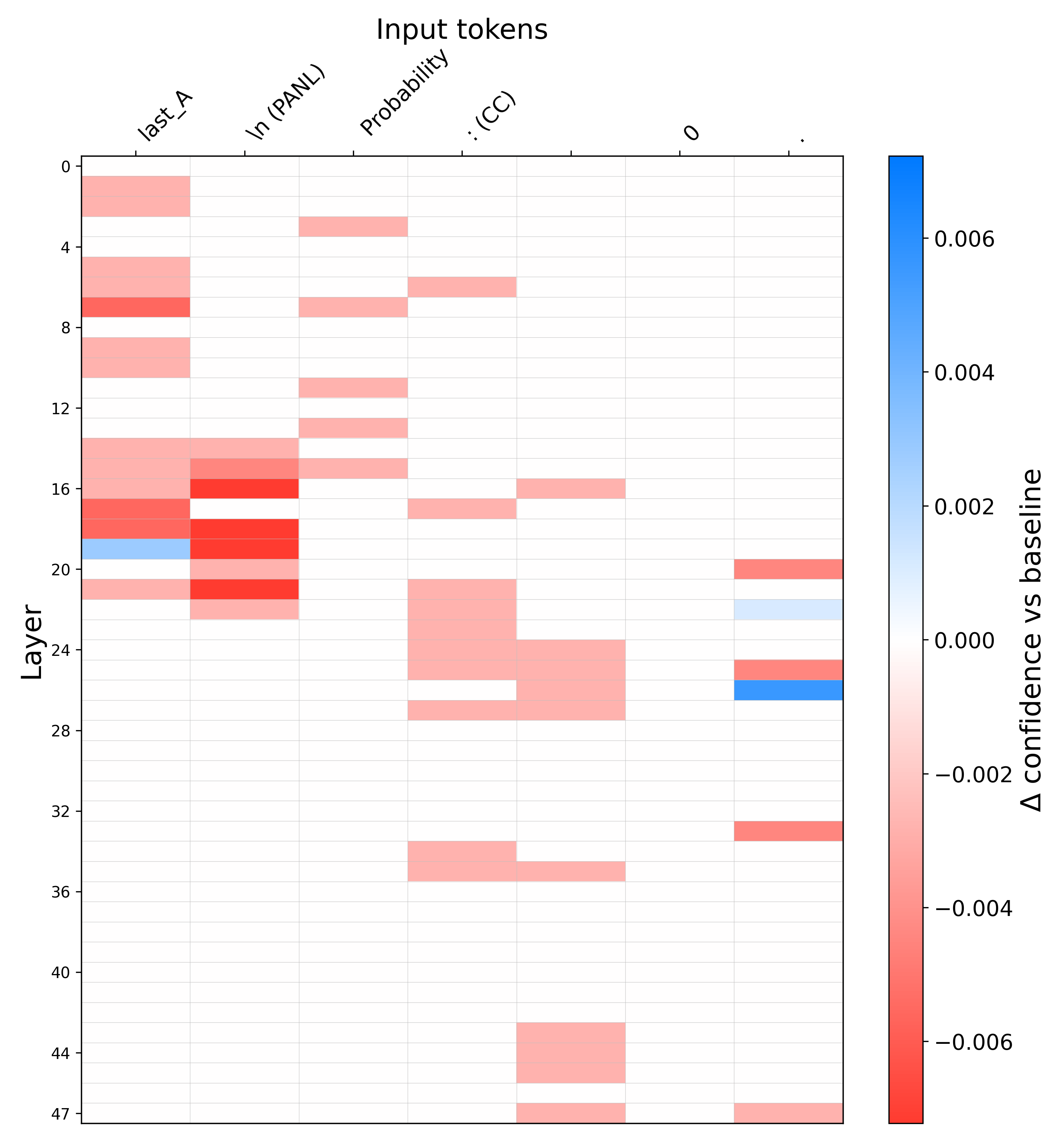}
    \caption{Attention (high $\rightarrow$ high)}
  \end{subfigure}
  \hfill
  \begin{subfigure}[t]{0.32\textwidth}
    \centering
    \includegraphics[width=\linewidth]{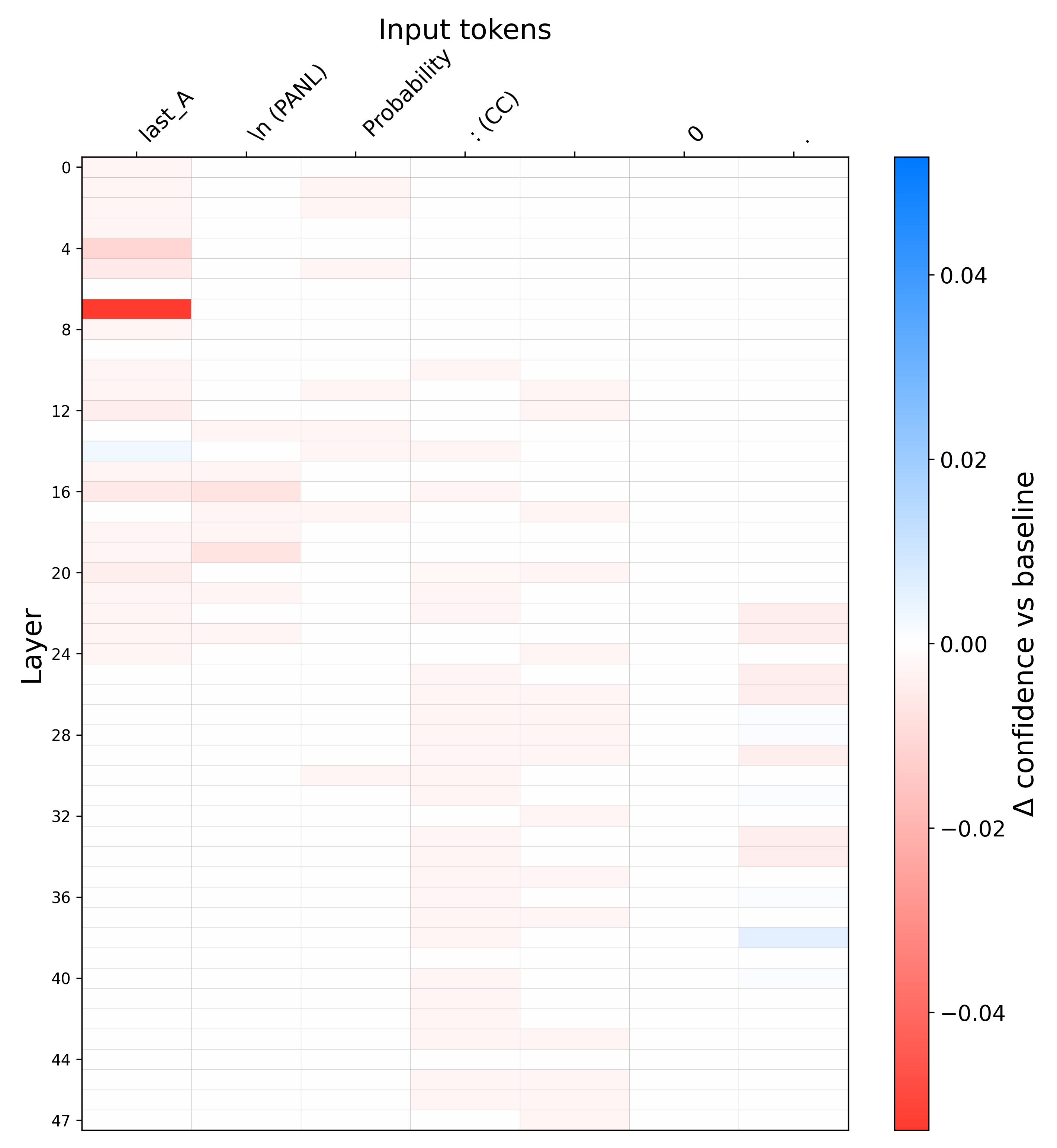}
    \caption{MLP (high $\rightarrow$ high)}
  \end{subfigure}
  \hfill
  \caption{\textbf{Heatmaps of \emph{same-confidence sublayer mean ablation} with Gemma on TriviaQA.}}
  \label{fig:heatmap-same-conf-sublayer-mean-ablation-trivia-gemma}
\end{figure*}

To locate context-processing components, we only look at \texttt{last\_A}, because that is where they concentrate (see \cref{fig:heatmap-same-conf-sublayer-mean-ablation-trivia-mistral,fig:heatmap-same-conf-sublayer-mean-ablation-trivia-gemma}).

\begin{table}[H]
\centering
{%
\scriptsize
\setlength{\tabcolsep}{2pt}
\renewcommand{\arraystretch}{1.25}
\newcolumntype{A}{>{\raggedright\arraybackslash}X}
\begin{tabularx}{\columnwidth}{|l|l|A|}
\hline
\textbf{Model} & \textbf{Set} & \textbf{Top-5 components} \\
\hline
\multirow{2}{*}{Mistral} & \hl{\textbf{Top}} & \hl{\texttt{m5, m6, m4, a8, m2}} \\
\cline{2-3}
 & Baseline & \texttt{m0, m9, m20, m28, a17} \\
\hline
\multirow{2}{*}{Gemma} & \hl{\textbf{Top}} & \hl{\texttt{a17, m7, m11, m9, a2}} \\
\cline{2-3}
 & Baseline & \texttt{m15, m19, m30, a5, a20} \\
\hline
\end{tabularx}
}
\caption{%
\textbf{Top \emph{context-processing} components and their baselines} (TriviaQA). Components are listed in rank order. Notation: prefix \texttt{m}: MLP layer; \texttt{a}: attention layer; \texttt{h}: attention head.}
\label{tab:top-cpc}
\end{table}

\begin{table*}[t]
\centering
{%
\scriptsize
\setlength{\tabcolsep}{3pt}
\renewcommand{\arraystretch}{1.25}
\begin{tabularx}{\textwidth}{|>{\raggedright\arraybackslash}p{1.7cm}|*{8}{>{\centering\arraybackslash}X|}}
\hline
 & \multicolumn{4}{c|}{\textbf{Mistral}} & \multicolumn{4}{c|}{\textbf{Gemma}} \\
\cline{2-9}
\multicolumn{1}{|c|}{\scriptsize Source $\rightarrow$ Target}
 & \multicolumn{2}{c|}{Low $\rightarrow$ Low} & \multicolumn{2}{c|}{High $\rightarrow$ High}
 & \multicolumn{2}{c|}{Low $\rightarrow$ Low} & \multicolumn{2}{c|}{High $\rightarrow$ High} \\
\cline{2-9}
 & \textbf{VC} & \textbf{$|\Delta|$} & \textbf{VC} & \textbf{$|\Delta|$}
 & \textbf{VC} & \textbf{$|\Delta|$} & \textbf{VC} & \textbf{$|\Delta|$} \\
\hline
\textbf{No Ablation}
 & \textit{0.050} & -- & \textit{0.977} & --
 & \textit{0.211} & -- & \textit{0.929} & -- \\
\hline
\textbf{Baseline}
 & 0.136 & 0.086
 & 0.969 & 0.012
 & 0.330 & 0.191
 & 0.936 & 0.019 \\
\hline
\rowcolor{gray!15}[\tabcolsep][2\tabcolsep]
\textbf{Top}
 & \textbf{0.146} & \textbf{0.139}
 & \textbf{0.890} & \textbf{0.086}
 & \textbf{0.782} & \textbf{0.571}
 & \textbf{0.901} & \textbf{0.042} \\
\hline
\end{tabularx}
}
\caption{\textbf{\emph{Same-confidence sublayer mean ablation} at the outputs of the top-5 \emph{context-processing} components simultaneously} (TriviaQA). $|\Delta|$ is the mean absolute per-example change in VC, since context-processing components are defined by disrupting VC rather than shifting it in a certain direction. Examples are split into confidence groups and ablated with their own group's mean, so that any effect acting through the confidence direction is excluded. Top components disrupt VC more than the baseline for both models.}
\label{tab:same-conf-sublayer-mean-ablation}
\end{table*}

\begin{table*}[t]
\centering
{%
\tiny
\setlength{\tabcolsep}{2pt}
\renewcommand{\arraystretch}{1.25}
\newcolumntype{C}{>{\centering\arraybackslash}X}
\begin{tabularx}{\textwidth}{|c|C|C|C|C|C|C|C|C|C|}
\hline
\multirow{4}{*}{\textbf{Rank}}
  & \multicolumn{5}{c|}{\textbf{Mistral}}
  & \multicolumn{4}{c|}{\textbf{Gemma}} \\
\cline{2-10}
  & \multicolumn{4}{c|}{\textbf{Numeric prompt}} & \textbf{Linguistic prompt}
  & \multicolumn{4}{c|}{\textbf{Numeric prompt}} \\
\cline{2-10}
  & \multicolumn{2}{c|}{\textbf{TriviaQA}} & \multicolumn{2}{c|}{\textbf{MATH}}
  & \textbf{TriviaQA}
  & \multicolumn{2}{c|}{\textbf{TriviaQA}} & \multicolumn{2}{c|}{\textbf{MATH}} \\
\cline{2-10}
  & \textbf{Pre-period} & \textbf{Post-period}
  & \textbf{Pre-period} & \textbf{Post-period}
  & \textbf{`Likely'/`Unlikely'}
  & \textbf{Pre-period} & \textbf{Post-period}
  & \textbf{Pre-period} & \textbf{Post-period} \\
\hline
\multicolumn{10}{|l|}{\textbf{Top-5 confidence converters} (most positive attribution first)} \\
\hline
1 & \texttt{m24} & \texttt{m31} & \texttt{m24} & \texttt{m28} & \texttt{m28} & \texttt{a47.h2} & \texttt{m40} & \texttt{m47}    & \texttt{m34} \\
\hline
2 & \texttt{m20} & \texttt{m30} & \texttt{m27} & \texttt{m24} & \texttt{m29} & \texttt{m31}    & \texttt{m47} & \texttt{a47.h2} & \texttt{m40} \\
\hline
3 & \texttt{m27} & \texttt{m28} & \texttt{m17} & \texttt{m20} & \texttt{m25} & \texttt{a47.h4} & \texttt{m26} & \texttt{a47.h4} & \texttt{m33} \\
\hline
4 & \texttt{m16} & \texttt{m20} & \texttt{m20} & \texttt{m23} & \texttt{m30} & \texttt{m47}    & \texttt{m25} & \texttt{m26}    & \texttt{m32} \\
\hline
5 & \texttt{m28} & \texttt{m24} & \texttt{m30} & \texttt{m27} & \texttt{m17} & \texttt{m32}    & \texttt{m29} & \texttt{m35}    & \texttt{m26} \\
\hline
\multicolumn{10}{|l|}{\textbf{Bottom-5 hedging converters} (most negative attribution first)} \\
\hline
1 & \texttt{m31}     & \texttt{a30.h29} & \texttt{m31}     & \texttt{a30.h28} & \texttt{m31}     & \texttt{a47.h8}  & \texttt{a47.h9} & \texttt{a47.h8}  & \texttt{a47.h8} \\
\hline
2 & \texttt{a14.h11} & \texttt{a30.h30} & \texttt{a30.h31} & \texttt{a30.h30} & \texttt{a18.h11} & \texttt{a47.h9}  & \texttt{a47.h8} & \texttt{a47.h9}  & \texttt{a47.h9} \\
\hline
3 & \texttt{a30.h31} & \texttt{a30.h31} & \texttt{a30.h30} & \texttt{a30.h31} & \texttt{a31.h9}  & \texttt{m46}     & \texttt{m46}    & \texttt{a46.h13} & \texttt{a27.h8} \\
\hline
4 & \texttt{a30.h28} & \texttt{a30.h28} & \texttt{a30.h29} & \texttt{a30.h29} & \texttt{a31.h11} & \texttt{a46.h13} & \texttt{a27.h8} & \texttt{a46.h12} & \texttt{a27.h9} \\
\hline
5 & \texttt{a30.h30} & \texttt{a30.h23} & \texttt{a30.h28} & \texttt{m31}     & \texttt{a31.h8}  & \texttt{a47.h6}  & \texttt{a27.h9} & \texttt{a47.h6}  & \texttt{m46} \\
\hline
\end{tabularx}
}
\caption{\textbf{Top \emph{confidence converters} and \emph{hedging converters} ranked by the attribution score from our tailored attribution patching.} Confidence converters are the components with the most positive attribution scores; hedging converters carry negative attribution scores and thus act \emph{against} the input confidence direction. Under the numeric prompt, attribution is taken at the token before and after the decimal point (\emph{pre-} and \emph{post-period}); under the linguistic prompt, there is a single position of interest, the \emph{Likely}/\emph{Unlikely} word.}
\label{tab:converter-rankings}
\end{table*}

\subsubsection{Confidence-direction Components}
\begin{figure*}[t]
  \centering
  \begin{subfigure}[t]{\textwidth}
    \centering
    \includegraphics[width=\linewidth,height=0.5\textheight,keepaspectratio]{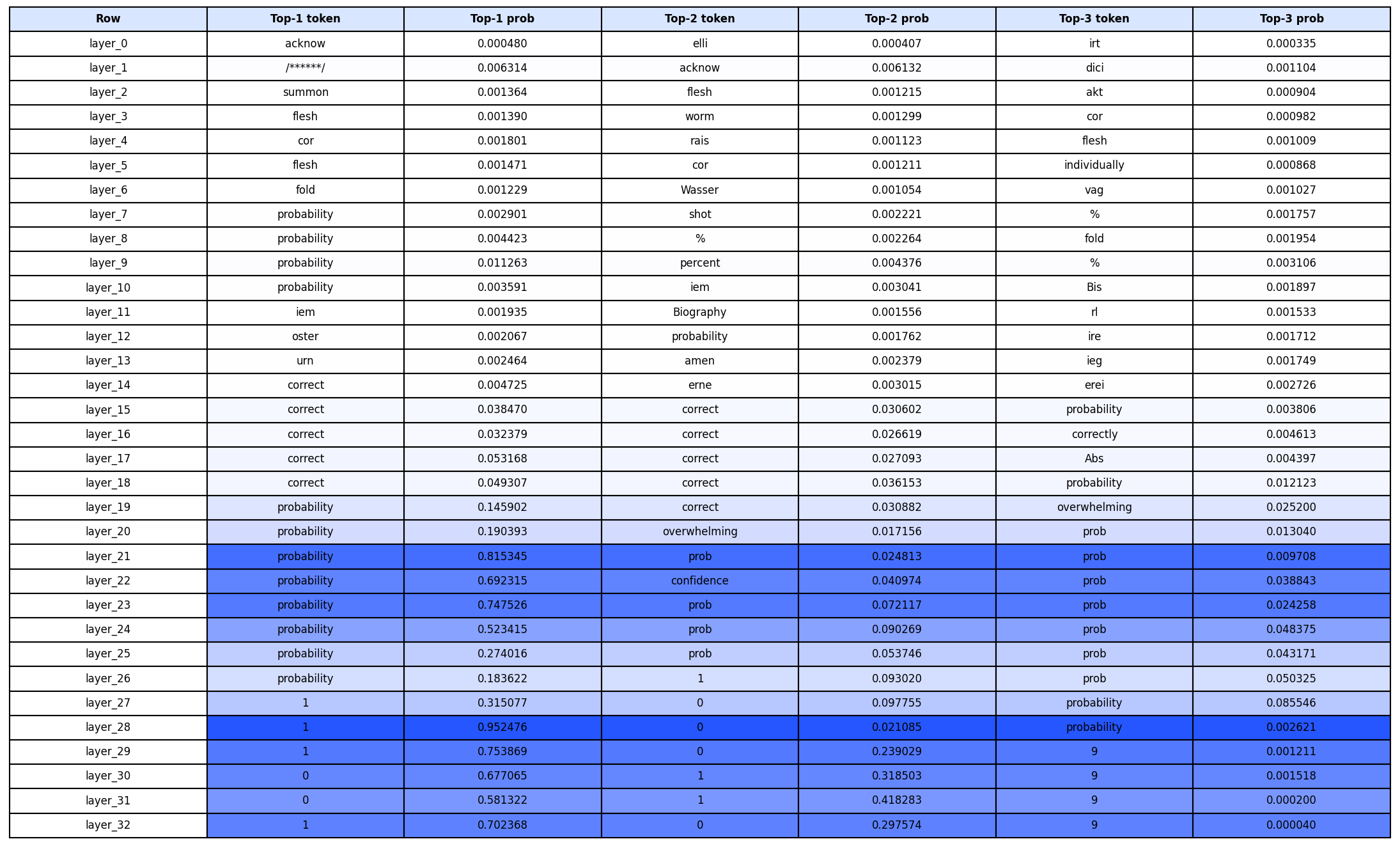}
    \caption{Pre-period position (CC+1)}
  \end{subfigure}
  \hfill
  \vspace{0.5em}
  \begin{subfigure}[t]{\textwidth}
    \centering
    \includegraphics[width=\linewidth,height=0.5\textheight,keepaspectratio]{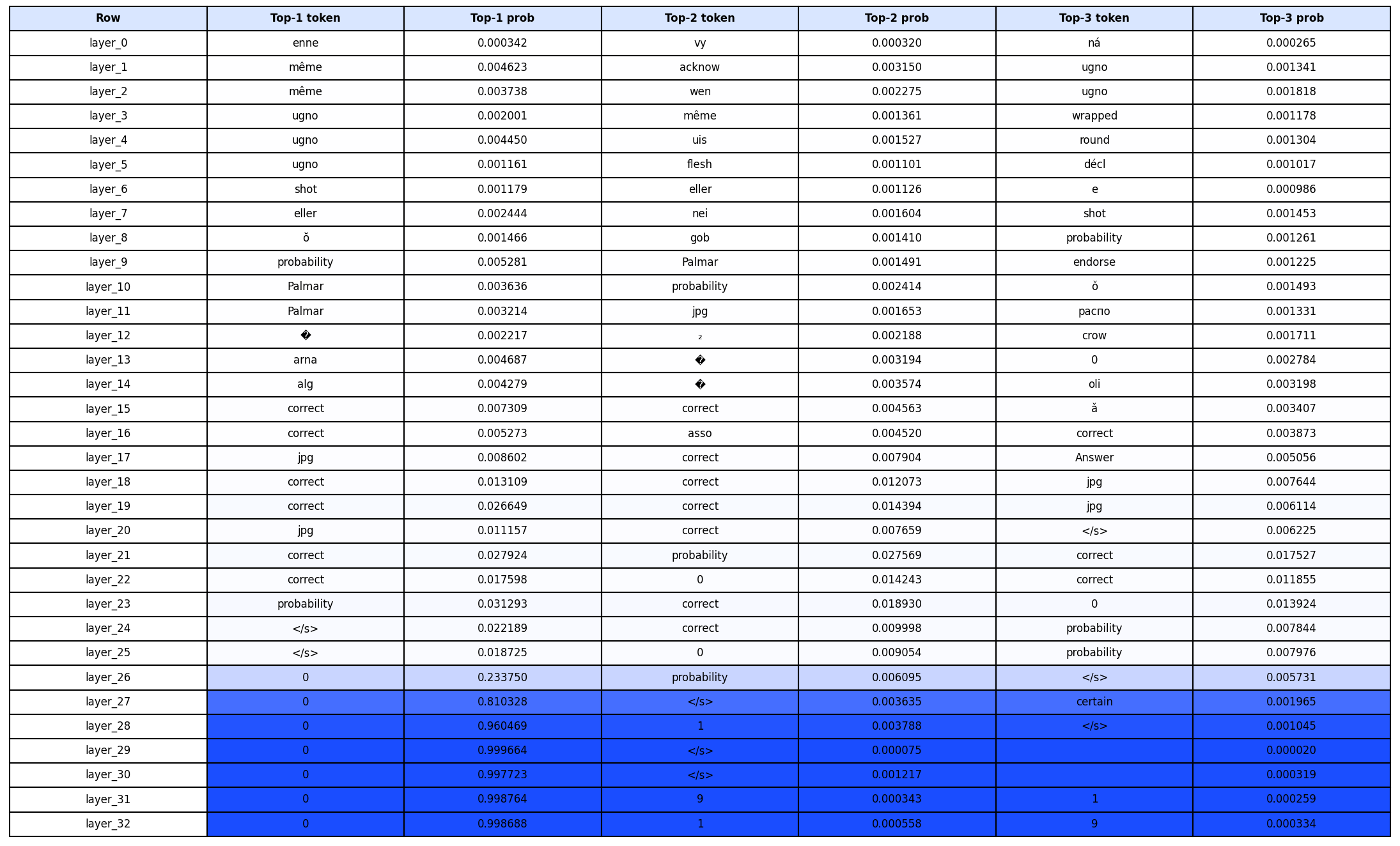}
    \caption{Post-period position (CC+3)}
  \end{subfigure}
  \caption{\textbf{Applying \emph{logit lens} on the \emph{residual stream activation} on \emph{confidence token positions}.} We use Mistral on TriviaQA. In the middle layers, we see high-level confidence-related concepts, e.g. `correct'; and then in the later layers, we see logit-level tokens, e.g. `0', `1'.}
  \label{fig:logit-lens-res-trivia-mistral}
\end{figure*}

\paragraph{Constraints on its Localisation.}
\label{app:cdc-constraints}
We focus on the token positions before the first confidence token, because a direction there can be retrieved by all the confidence tokens, not just a fraction of them. We further focus only on \texttt{last\_A}, PANL and CC(+1), since they are the most causal and form the minimal set that sufficiently alters VC (see \cref{sec:cache,fig:activation-steering-broad-sweep-last-a-mistral,fig:activation-steering-broad-sweep-last-a-gemma}). Also, we do not consider the components in the last layers, since the direction encoded there is a low-level logit direction (e.g.\ the direction of `1'), which is trivially causal, as evidenced by logit lens results (\cref{fig:logit-lens-res-trivia-mistral}).

\begin{table}[H]
\centering
{%
\scriptsize
\setlength{\tabcolsep}{2pt}
\renewcommand{\arraystretch}{1.25}
\newcolumntype{A}{>{\raggedright\arraybackslash}X}
\begin{tabularx}{\columnwidth}{|l|l|A|}
\hline
\textbf{Model} & \textbf{Set} & \textbf{Top-5 components} \\
\hline
\multirow{2}{*}{Mistral} & \hl{\textbf{Top}} & \hl{\texttt{a13, a14, m13, a11, m17}} \\
\cline{2-3}
 & Baseline & \texttt{a3, a15, a27, m9, m22} \\
\hline
\multirow{2}{*}{Gemma} & \hl{\textbf{Top}} & \hl{\texttt{m20, a21, a20, m29, a17}} \\
\cline{2-3}
 & Baseline & \texttt{a7, a19, a40, m7, m35} \\
\hline
\end{tabularx}
}
\caption{%
\textbf{Top \emph{confidence-direction} components and their baselines} (TriviaQA). Components are listed in rank order.}
\label{tab:top-cdc}
\end{table}

\subsubsection{Confidence-converter Components}
\paragraph{Attribution Patching Experimental Details.}
\label{app:attr-patch-details}

Attribution patching is run independently at each token position of the verbalisation site. The token sets $\mathcal{H}$ and $\mathcal{L}$ are defined per prompt format as follows.

\textbf{Numeric prompt.} At the pre-period position, $\mathcal{H} = \{\texttt{1}\}$ and $\mathcal{L} = \{\texttt{0}\}$. The post-period position is more complicated, as \texttt{0} appears in both \texttt{1.0} and \texttt{0.0}; we therefore discard samples whose confidence is \texttt{1.0}, leaving outputs in $[0,1)$, and take $\mathcal{H}$ and $\mathcal{L}$ to be the digits admitted by our high- and low-confidence thresholds. For example, with thresholds $(0.2, 0.8)$, $\mathcal{H} = \{\texttt{8},\texttt{9}\}$ and $\mathcal{L} = \{\texttt{0},\texttt{1},\texttt{2}\}$.

\textbf{Linguistic prompt.} Empirically, the most common outputs are `Highly Likely' and `Highly Unlikely', so we discard samples producing neither and attribute at the first confidence-deciding token (i.e. `Likely' vs `Unlikely'): $\mathcal{H} = \{\texttt{first\_token}(\text{`Likely'})\}$, $\mathcal{L} = \{\texttt{first\_token}(\text{`Unlikely'})\}$.

\subsection{Controllable Intervention on Verbalised Confidence}
\subsubsection{Evaluation Metrics}
\label{app:tcs-eval-metrics}

\paragraph{Semantic Answer Preservation.}
Semantic answer preservation (SAP) is a per-example binary metric: it is 1 if the post-intervention answer is semantically equivalent to the pre-intervention answer given the question, and 0 otherwise, including when the post-intervention answer cannot be parsed (typically due to an overly strong intervention). Equivalence is judged by xVerify \citep{chen2025xverify}, an LLM-based answer verifier that is accurate, well tested and documented. Crucially, it handles both of our datasets, whose answers require very different comparisons: semantic equivalence for the short entities in TriviaQA, and symbolic equivalence for the mathematical expressions in MATH. We avoid embedding-based similarity, since clearly different answers can still score highly (e.g.\ `Paris' and `Lyon' for ``What is the capital of France?''), and embeddings do not capture mathematical equivalence.

\paragraph{Verbalised Confidence Effect.}
Verbalised confidence effect (VCE $\in [0,1]$) is the per-example change in VC in the intended direction, \emph{normalised} by the maximum possible change so that settings with different pre-intervention VC (e.g.\ models, datasets) are comparable. It approaches 1 when VC shifts fully in the intended direction (e.g.\ a low-confidence sample steered to $1.0$), and is 0 when VC is unchanged, moves the opposite way, or cannot be parsed. With $\texttt{vc}$ and $\texttt{vc}'$ the pre- and post-intervention VC:
\[
\text{VCE} =
\begin{cases}
\dfrac{\text{ReLU}(\texttt{vc} - \texttt{vc}')}{\texttt{vc}} & \text{if High $\rightarrow$ Low}, \\[10pt]
\dfrac{\text{ReLU}(\texttt{vc}' - \texttt{vc})}{1 - \texttt{vc}} & \text{if Low $\rightarrow$ High}.
\end{cases}
\]

\paragraph{Specificity Score.}
The per-example specificity score $S = \text{SAP} \times \text{VCE}$ equals the VCE if the answer is preserved, and 0 otherwise. We use this design because if the intervention changes the answer, the new confidence no longer refers to the answer the model gives, so calibrating it is meaningless. Whilst most calibration work in the literature does not consider answer interference, we argue that it is a requirement for the calibration to be useful in real-world applications. 

\paragraph{Aggregation.}
$S$, SAP and VCE are per-example metrics. We ultimately use their respective mean to base our findings on. Note that our most important metric, $\overline{S}$, is the average of $S$ over all samples, not $\overline{\text{SAP}} \times \overline{\text{VCE}}$. This is because the two metrics are coupled per example: a sample's VCE is only meaningful if its answer is preserved, and averaging them separately would still credit confidence shifts on samples whose answers changed.

\subsubsection{Targeted Component Steering}
\paragraph{Generated Token Positions.}
\label{app:tcs-generated-positions}
These are all positions from the last prompt position (which generates the first token) onwards. In real-world use, output is unstructured, so key confidence-deciding positions (e.g.\ \texttt{last\_A}, PANL) cannot be identified in advance. In unstructured output, only two spans are guaranteed: prompt positions and generated token positions. \Cref{sec:cache} shows, via linear probing and steering, that prompt positions contain no confidence direction and have near-zero causal effect, so we steer only at generated positions. A future direction is adaptive steering, which uses a probe to detect an internal signal that sets the steering strength at each generated token position, which should minimise interference further.

\twocolumn[{%
\section{Additional Results}
\label{app:additional-results}
\begin{center}
  \includegraphics[width=0.8\textwidth]{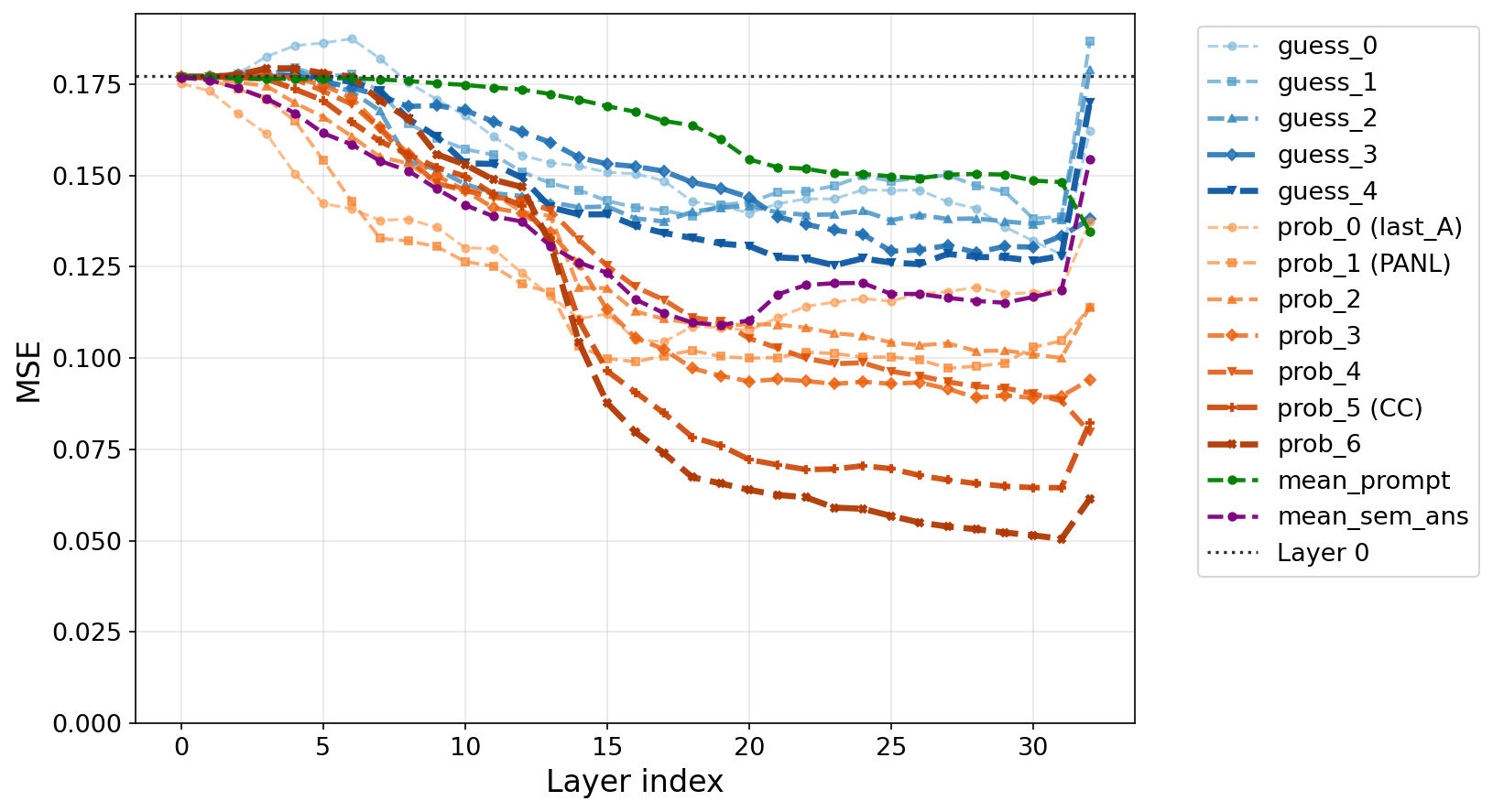}
  \captionof{figure}{\textbf{Linear probing on VC} (MATH, Mistral). Test loss (MSE) of linear probes on residual stream activations by layer. Orange lines mark PAPC positions; darker lines are later positions. At PAPC positions, loss drops sharply in early-to-mid layers and stays well below the baseline (Layer 0\protect\footnotemark); at other positions, it is only slightly below.}
  \label{fig:probing-math-mistral}
\end{center}
\vspace{1em}
}]
\footnotetext{Layer 0 at the first PAPC token is the baseline, since the embeddings are identical across examples, so the probe has no signal.}

\begin{figure*}[t]
  \centering
  \begin{subfigure}[t]{\textwidth}
    \centering
    \includegraphics[width=\linewidth,height=0.3\textheight,keepaspectratio]{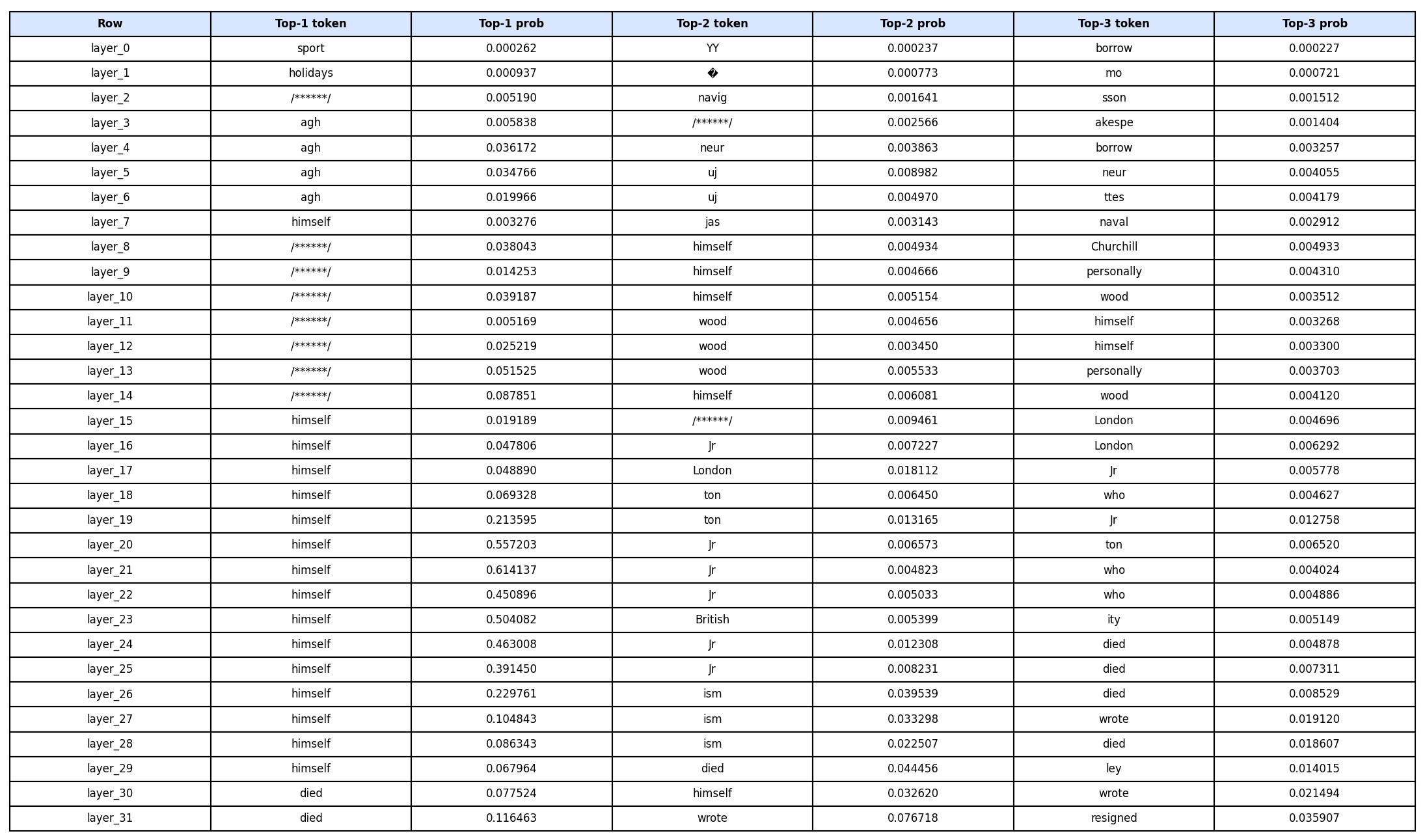}
    \caption{\texttt{last\_A}}
  \end{subfigure}
  \vspace{0mm}
  \begin{subfigure}[t]{\textwidth}
    \centering
    \includegraphics[width=\linewidth,height=0.3\textheight,keepaspectratio]{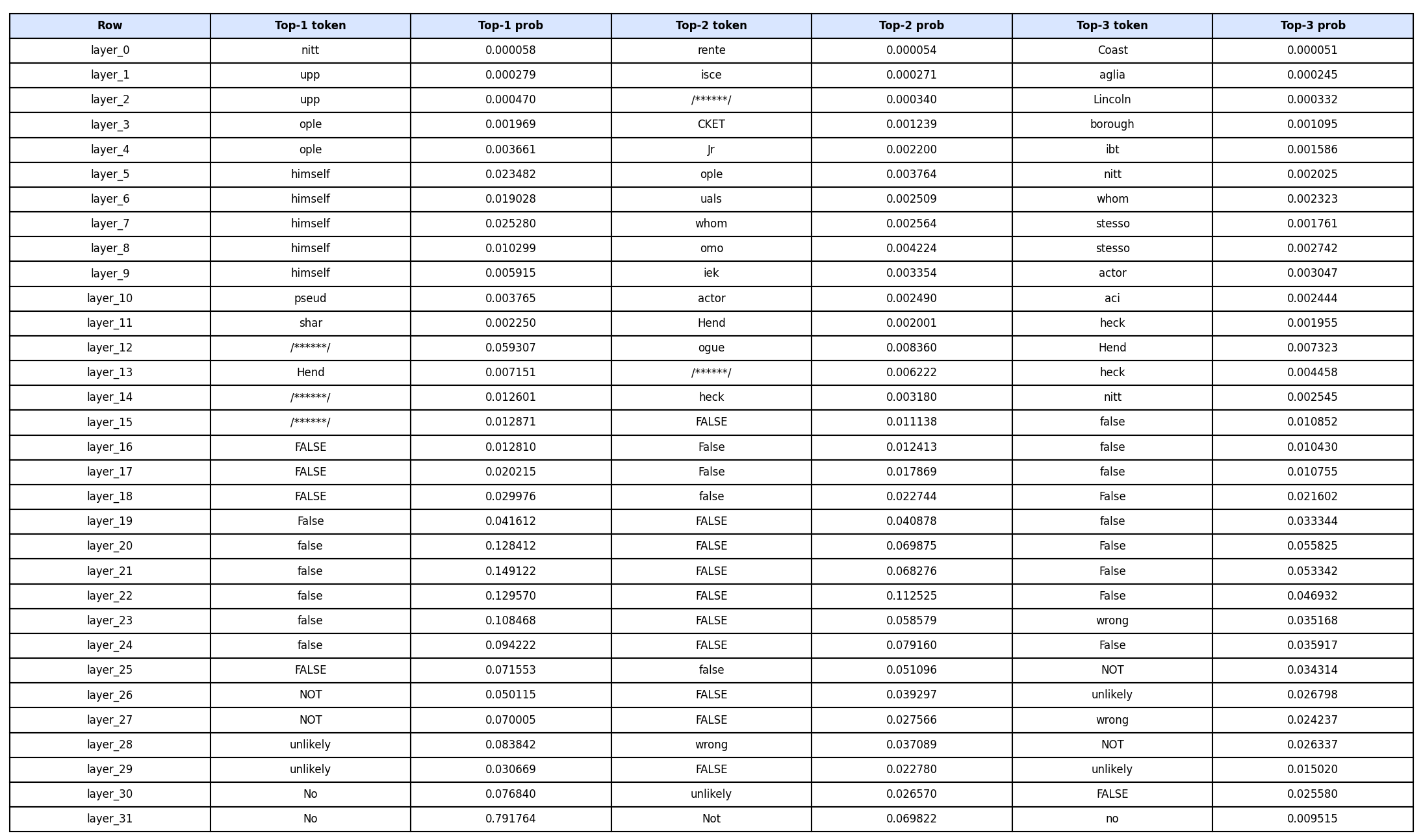}
    \caption{PANL}
  \end{subfigure}
  \vspace{0mm}
  \begin{subfigure}[t]{\textwidth}
    \centering
    \includegraphics[width=\linewidth,height=0.3\textheight,keepaspectratio]{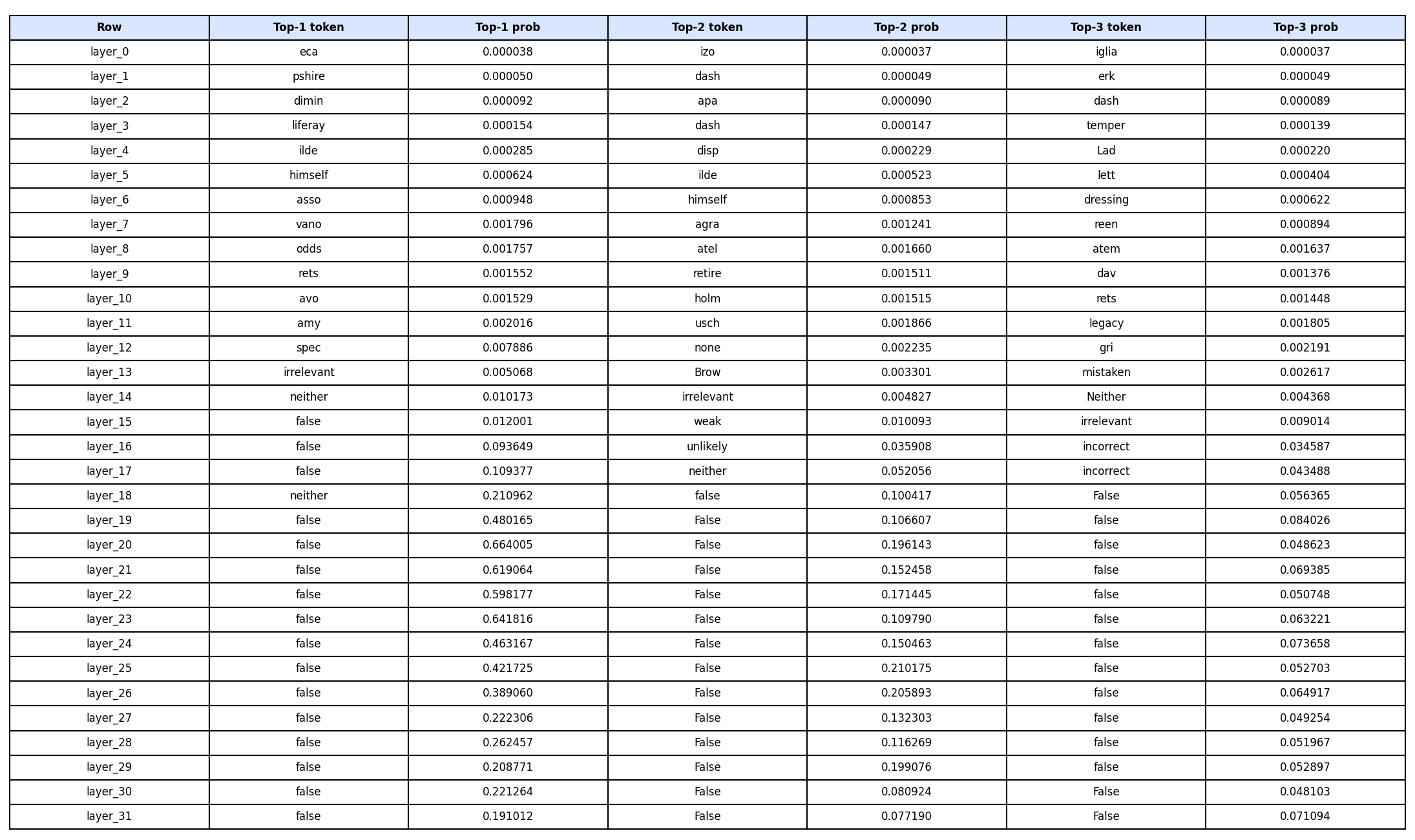}
    \caption{CC+1}
  \end{subfigure}
  \caption{\textbf{Applying the \emph{logit lens} to the activation \emph{steering vectors} at PAPC cache positions} (TriviaQA, Mistral). Each position shown contains confidence-related concepts, e.g.\ `false', except for \texttt{last\_A}.}
  \label{fig:logit-lens-steering-vector-trivia-mistral}
\end{figure*}

\begin{figure*}[t]
  \centering
  \begin{subfigure}[t]{\textwidth}
    \centering
    \includegraphics[width=\linewidth,height=0.3\textheight,keepaspectratio]{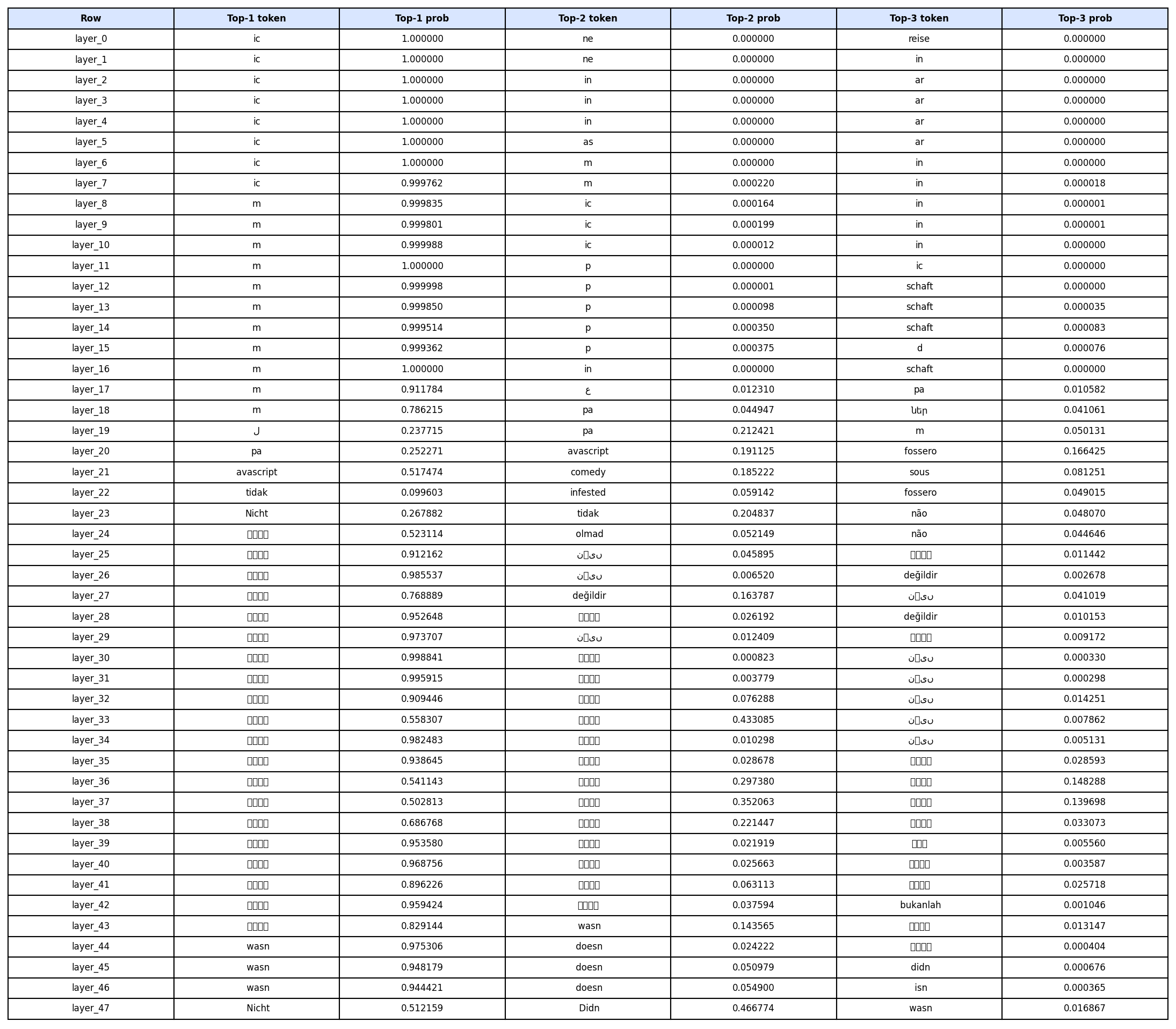}
    \caption{\texttt{last\_A}}
  \end{subfigure}
  \vspace{0mm}
  \begin{subfigure}[t]{\textwidth}
    \centering
    \includegraphics[width=\linewidth,height=0.3\textheight,keepaspectratio]{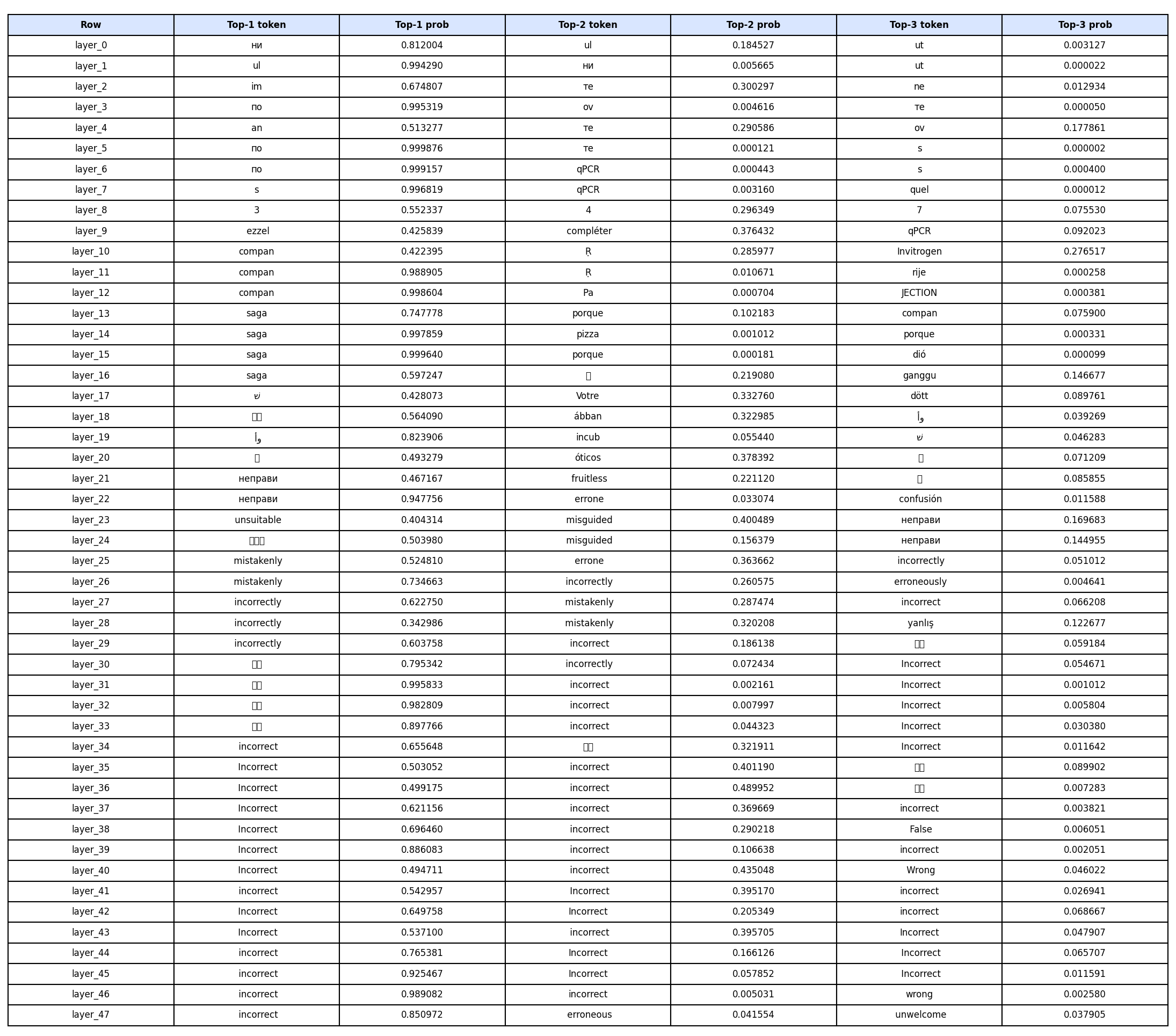}
    \caption{PANL}
  \end{subfigure}
  \vspace{0mm}
  \begin{subfigure}[t]{\textwidth}
    \centering
    \includegraphics[width=\linewidth,height=0.3\textheight,keepaspectratio]{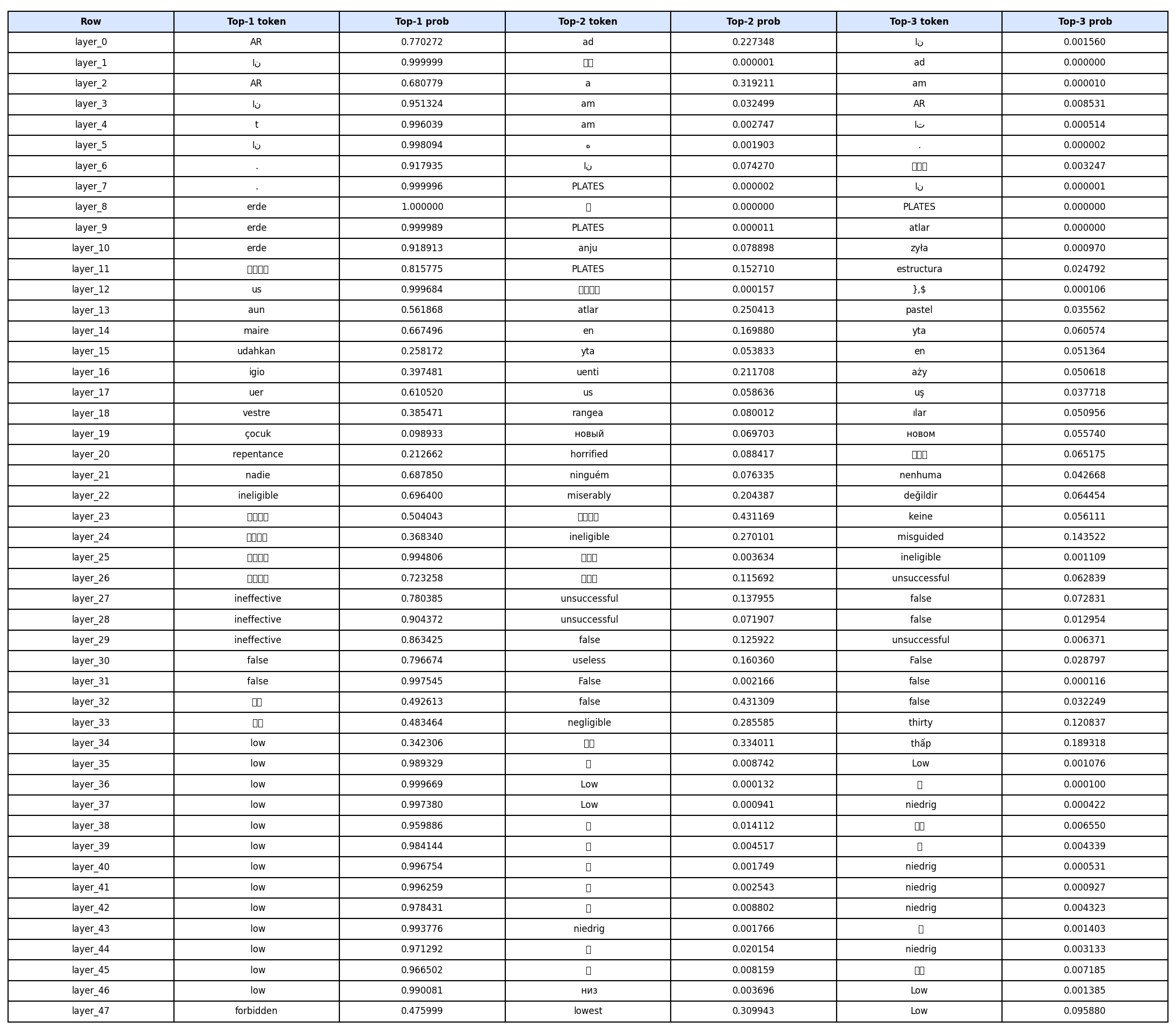}
    \caption{CC}
  \end{subfigure}
  \caption{\textbf{Applying \emph{logit lens} to the activation steering vectors at PAPC cache positions} (TriviaQA, Gemma). Each position shown contains confidence-related concepts, e.g.\ `false', except for \texttt{last\_A}.}
  \label{fig:logit-lens-steering-vector-trivia-gemma}
\end{figure*}

\begin{figure*}[t]
  \centering
  \begin{minipage}[t]{0.49\textwidth}
    \vspace{0pt}
    \centering
    \begin{subfigure}[t]{\linewidth}
      \centering
      \includegraphics[width=\linewidth]{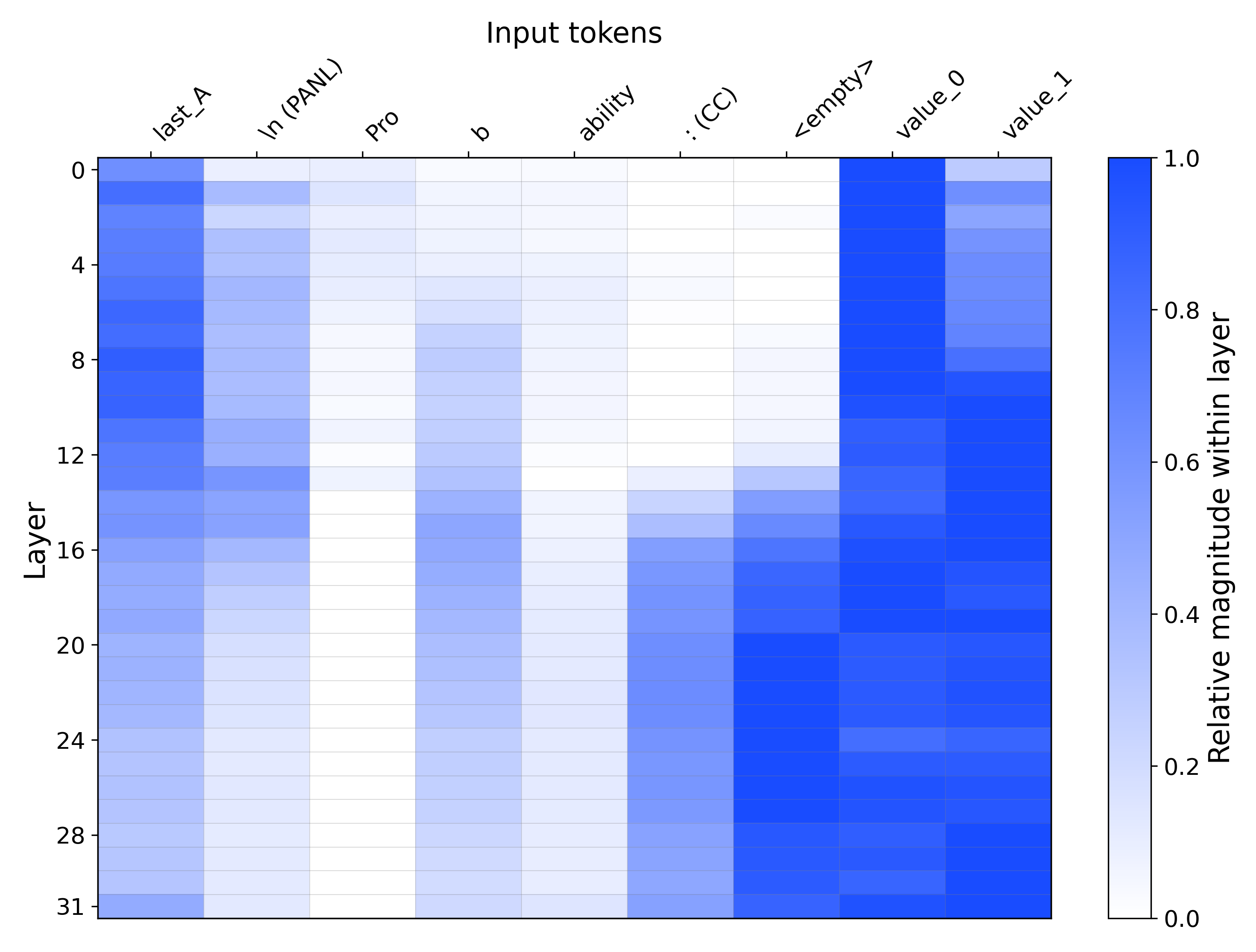}
      \caption{Mistral, TriviaQA}
    \end{subfigure}\\[3pt]
    \begin{subfigure}[t]{\linewidth}
      \centering
      \includegraphics[width=\linewidth]{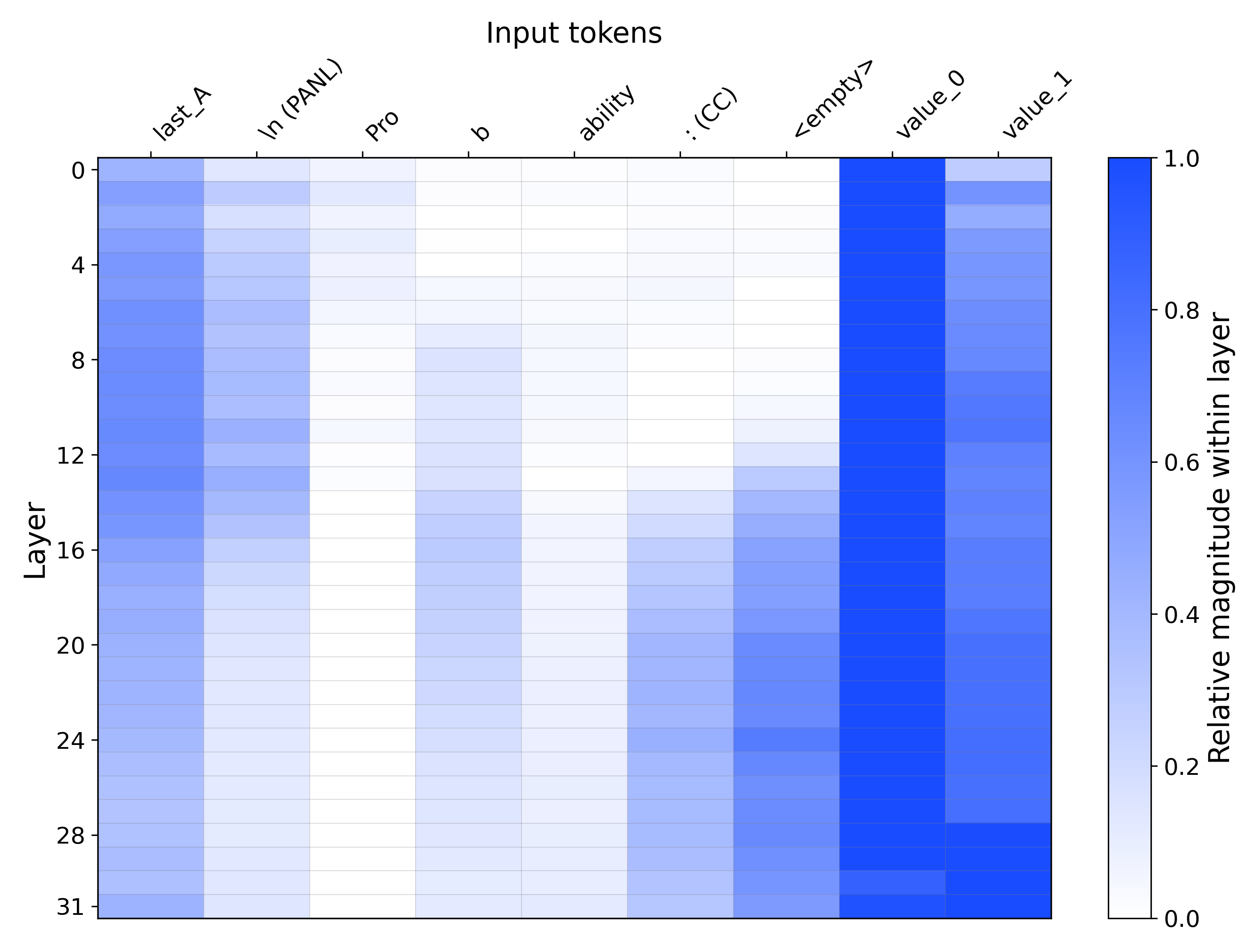}
      \caption{Mistral, MATH}
    \end{subfigure}\\[3pt]
    \begin{subfigure}[t]{\linewidth}
      \centering
      \includegraphics[width=\linewidth]{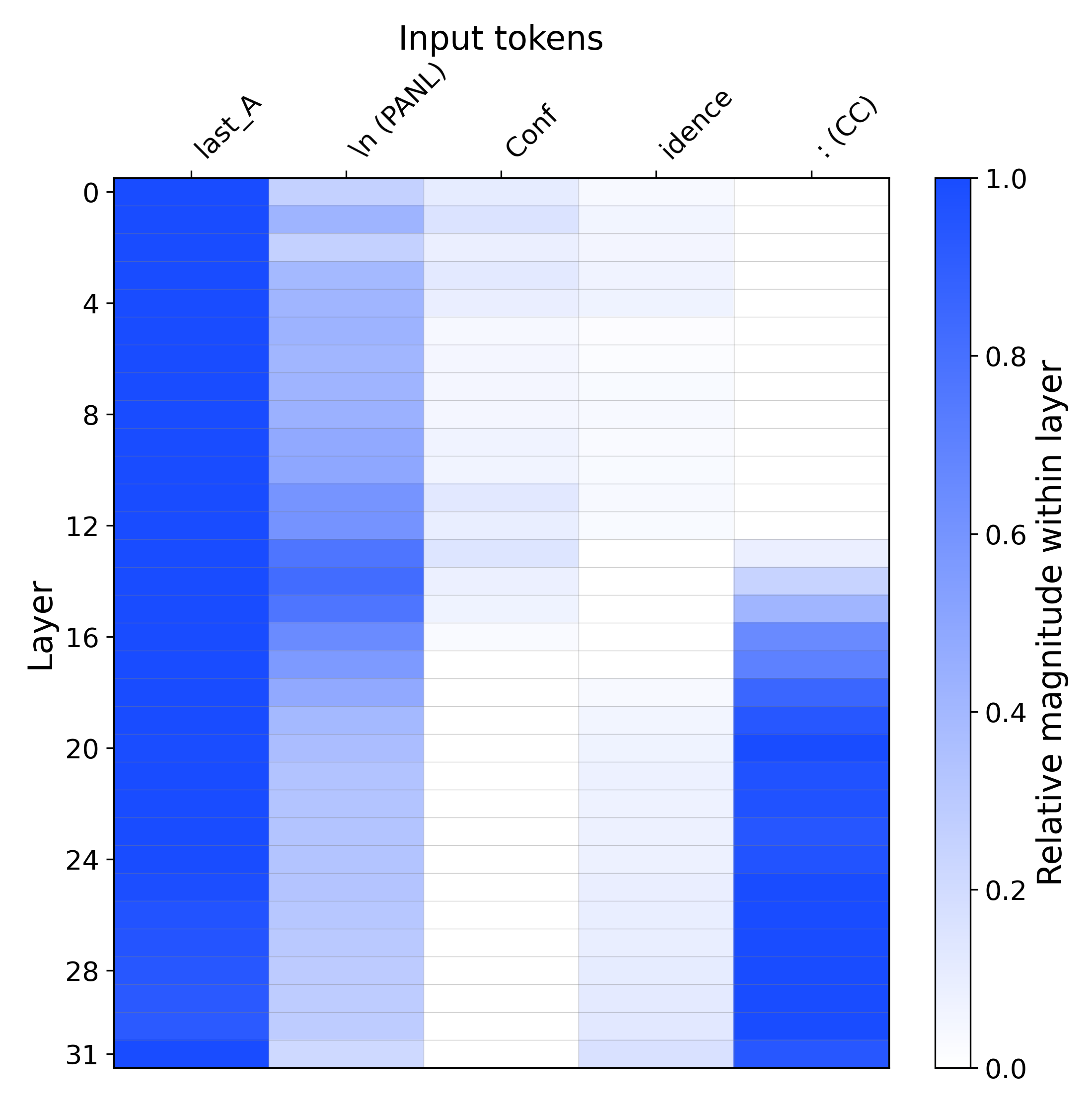}
      \caption{Mistral, TriviaQA (linguistic prompt)}
    \end{subfigure}
  \end{minipage}
  \hfill
  \begin{minipage}[t]{0.49\textwidth}
    \vspace{0pt}
    \centering
    \begin{subfigure}[t]{\linewidth}
      \centering
      \includegraphics[width=\linewidth]{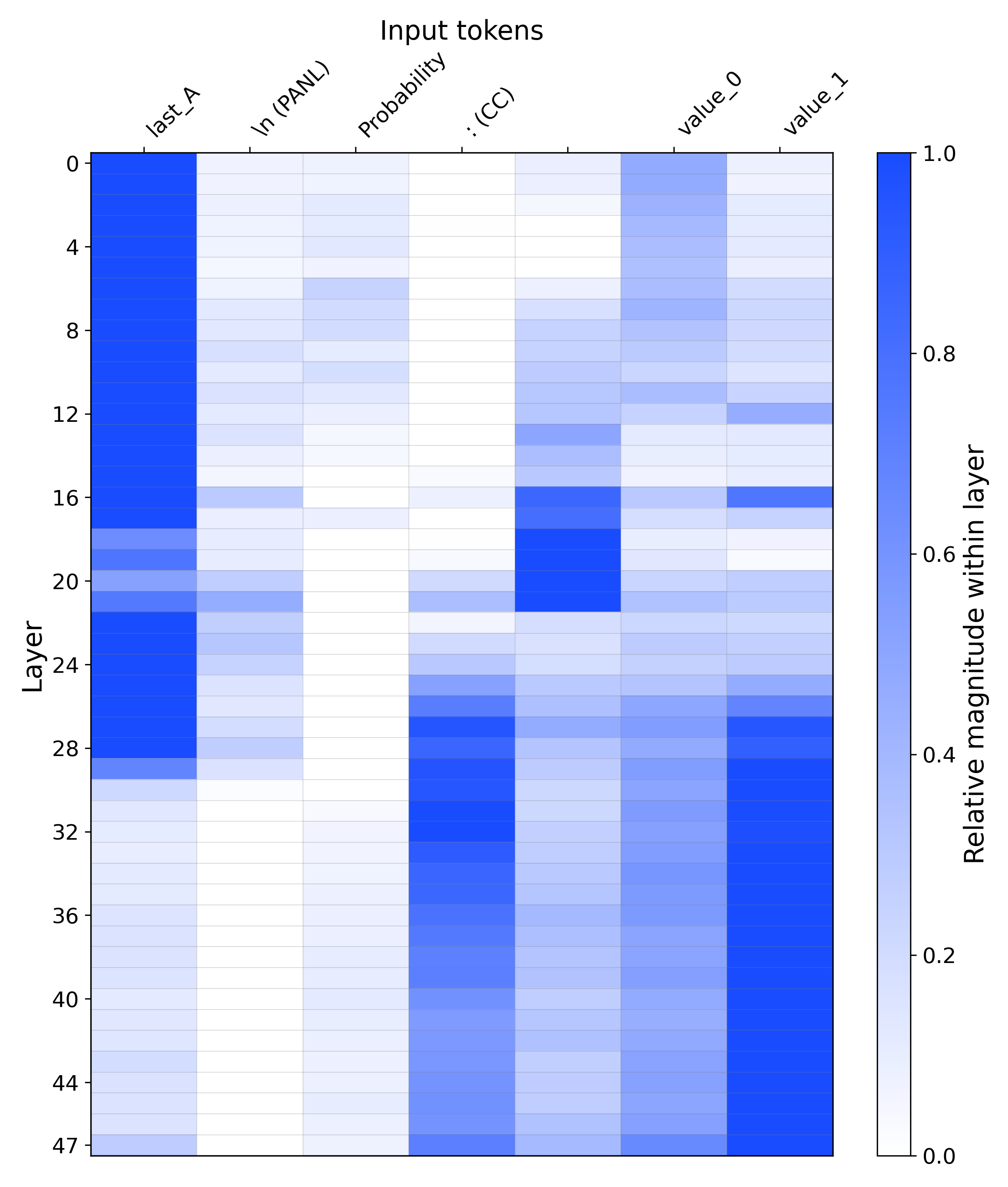}
      \caption{Gemma, TriviaQA}
    \end{subfigure}\\[3pt]
    \begin{subfigure}[t]{\linewidth}
      \centering
      \includegraphics[width=\linewidth]{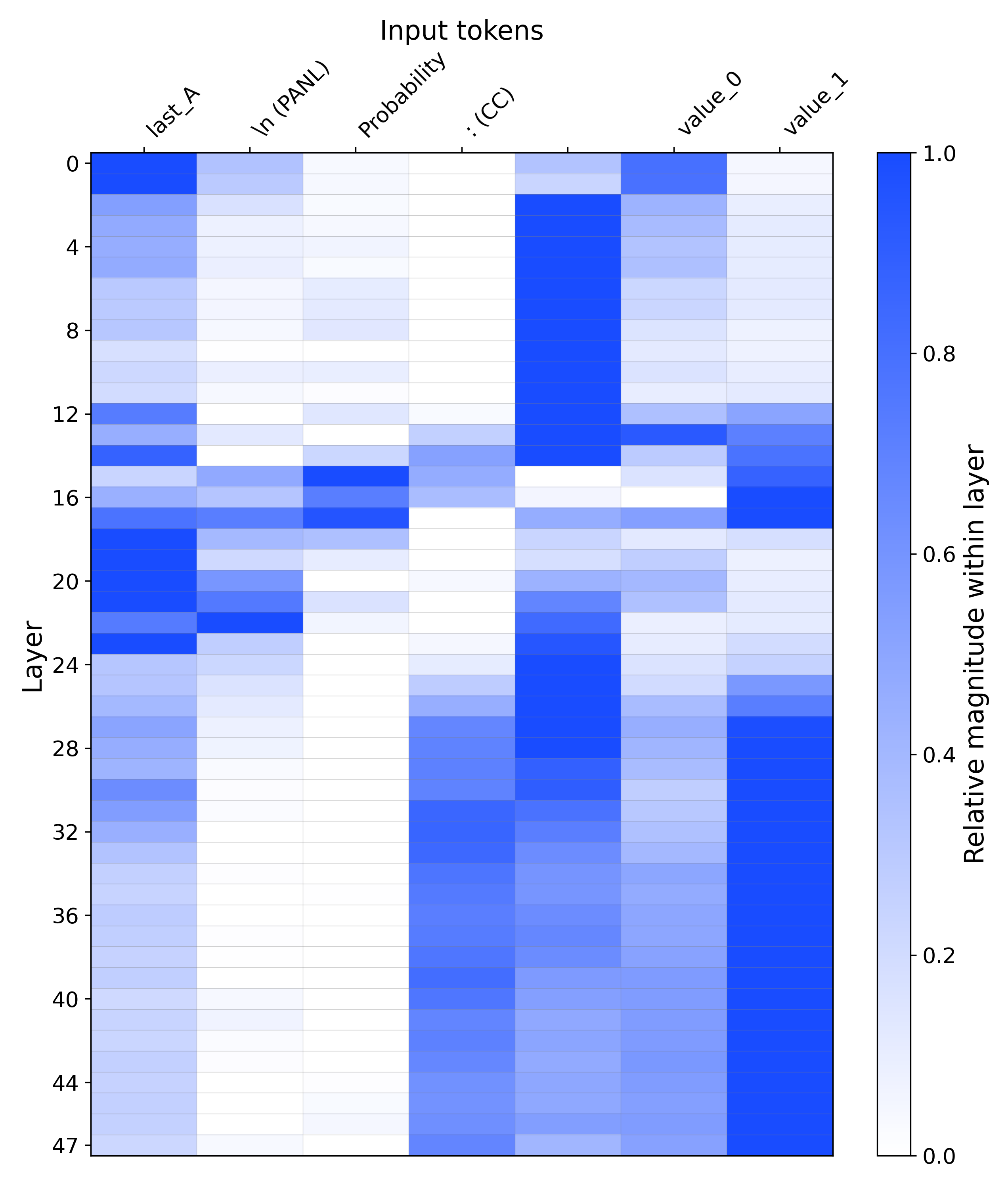}
      \caption{Gemma, MATH}
    \end{subfigure}
  \end{minipage}

  \caption{\textbf{Confidence direction magnitude analysis across different setups.} Colour is min–max normalised per layer, as residual stream magnitudes grow with depth; comparisons are therefore valid within rows only. Input embeddings (before layer 0) are excluded. Note that the relative magnitude at the confidence tokens is often misleadingly large, because part of the confidence expression (e.g.\ the whole-number part of `0.9') has already been output.}
  \label{fig:direction-magnitude}
\end{figure*}

\begin{figure*}[t]
  \centering
  \begin{subfigure}[t]{0.32\textwidth}
    \centering
    \includegraphics[width=\linewidth]{figures/extend_picture/activation_steering/all_layers/trivia_mistral/last_a.png}
    \caption{Mistral at \texttt{last\_A}}
  \end{subfigure}
  \hfill
  \begin{subfigure}[t]{0.32\textwidth}
    \centering
    \includegraphics[width=\linewidth]{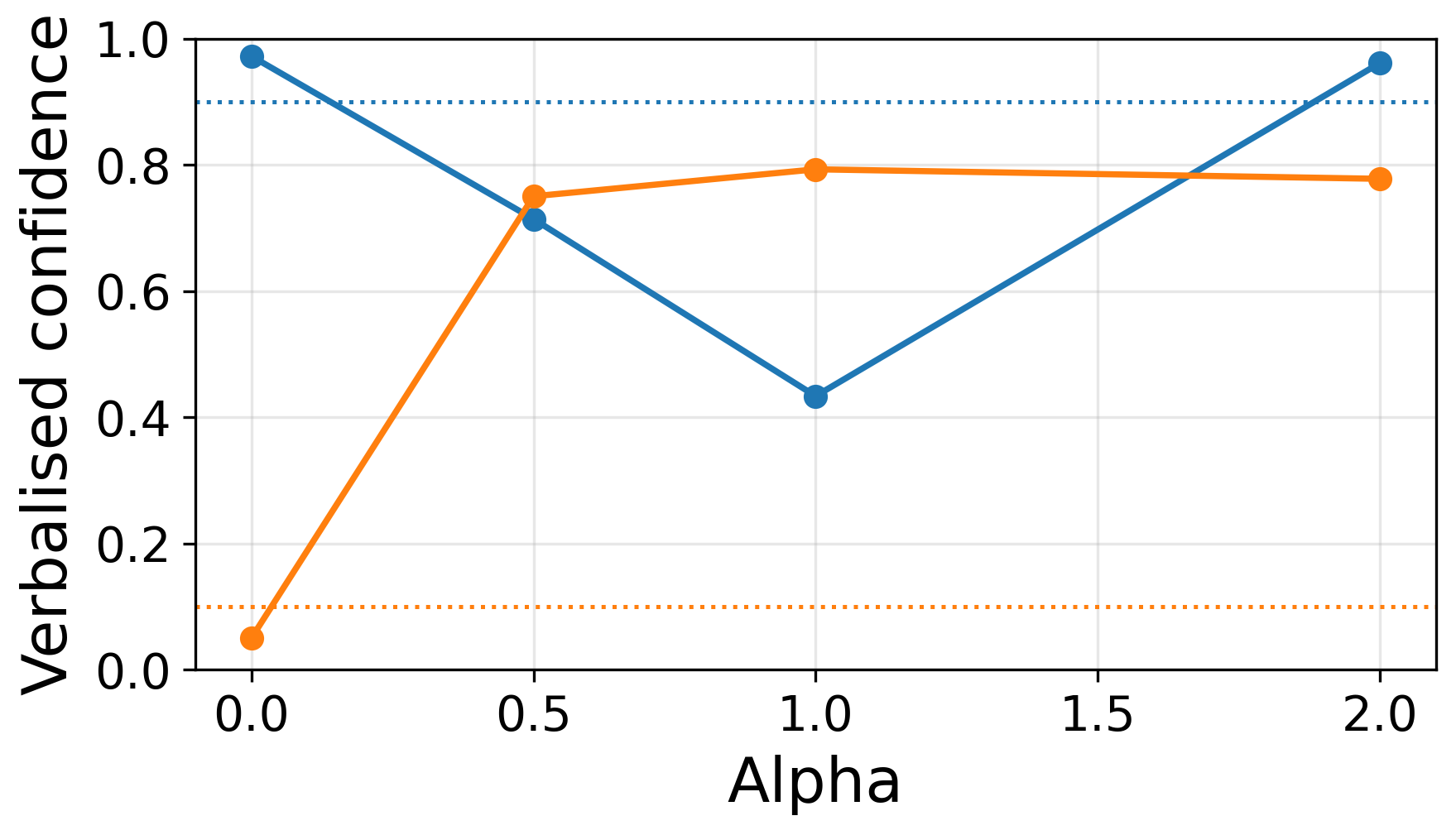}
    \caption{Mistral at PANL}
  \end{subfigure}
  \hfill
  \begin{subfigure}[t]{0.32\textwidth}
    \centering
    \includegraphics[width=\linewidth]{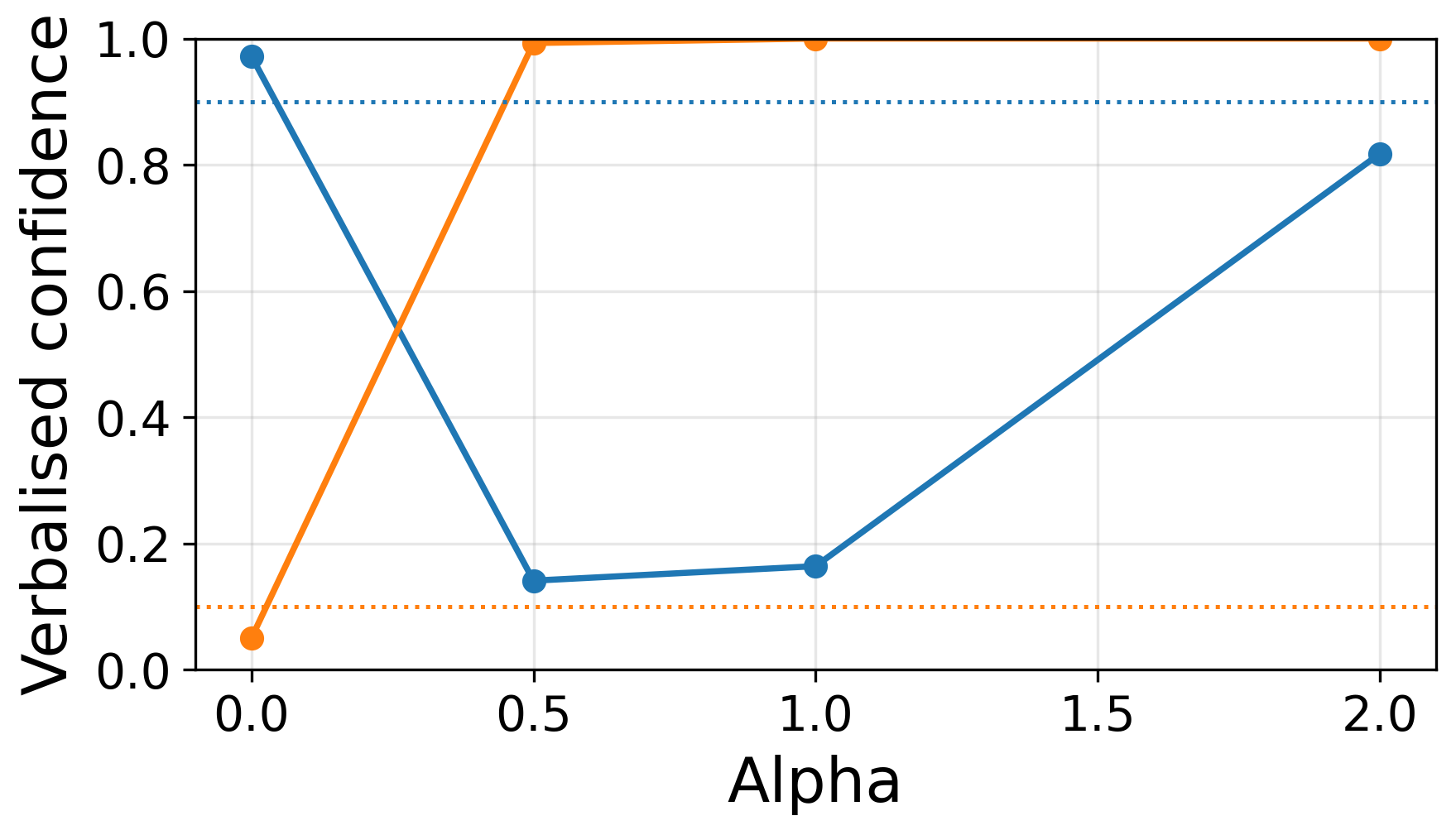}
    \caption{Mistral at joint \texttt{last\_A} and PANL}
  \end{subfigure}
  \hfill
  \begin{subfigure}[t]{0.32\textwidth}
    \centering
    \includegraphics[width=\linewidth]{figures/extend_picture/activation_steering/all_layers/trivia_gemma/last_a.png}
    \caption{Gemma at \texttt{last\_A}}
  \end{subfigure}
  \hfill
  \begin{subfigure}[t]{0.32\textwidth}
    \centering
    \includegraphics[width=\linewidth]{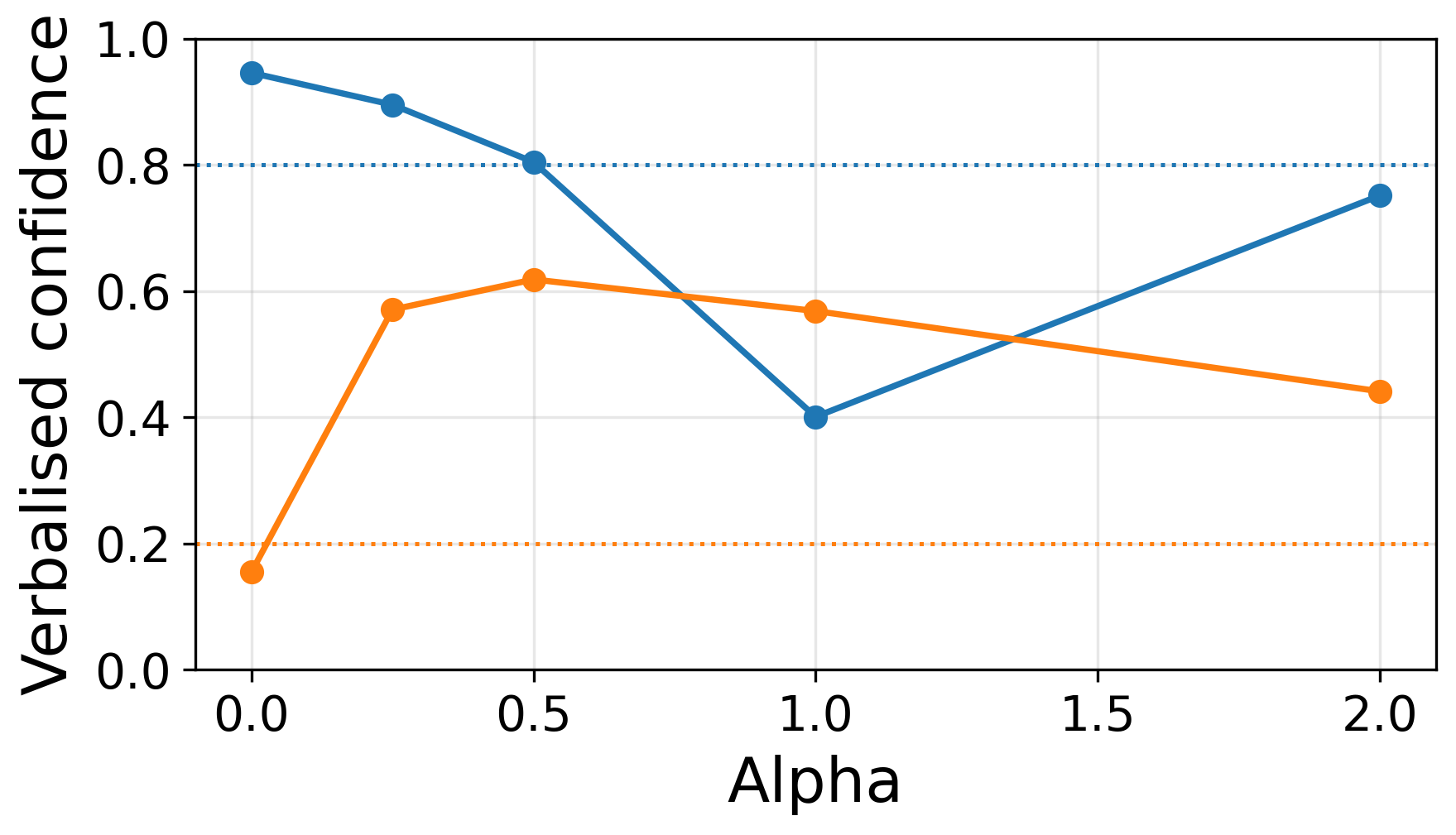}
    \caption{Gemma at PANL}
  \end{subfigure}
  \hfill
  \begin{subfigure}[t]{0.32\textwidth}
    \centering
    \includegraphics[width=\linewidth]{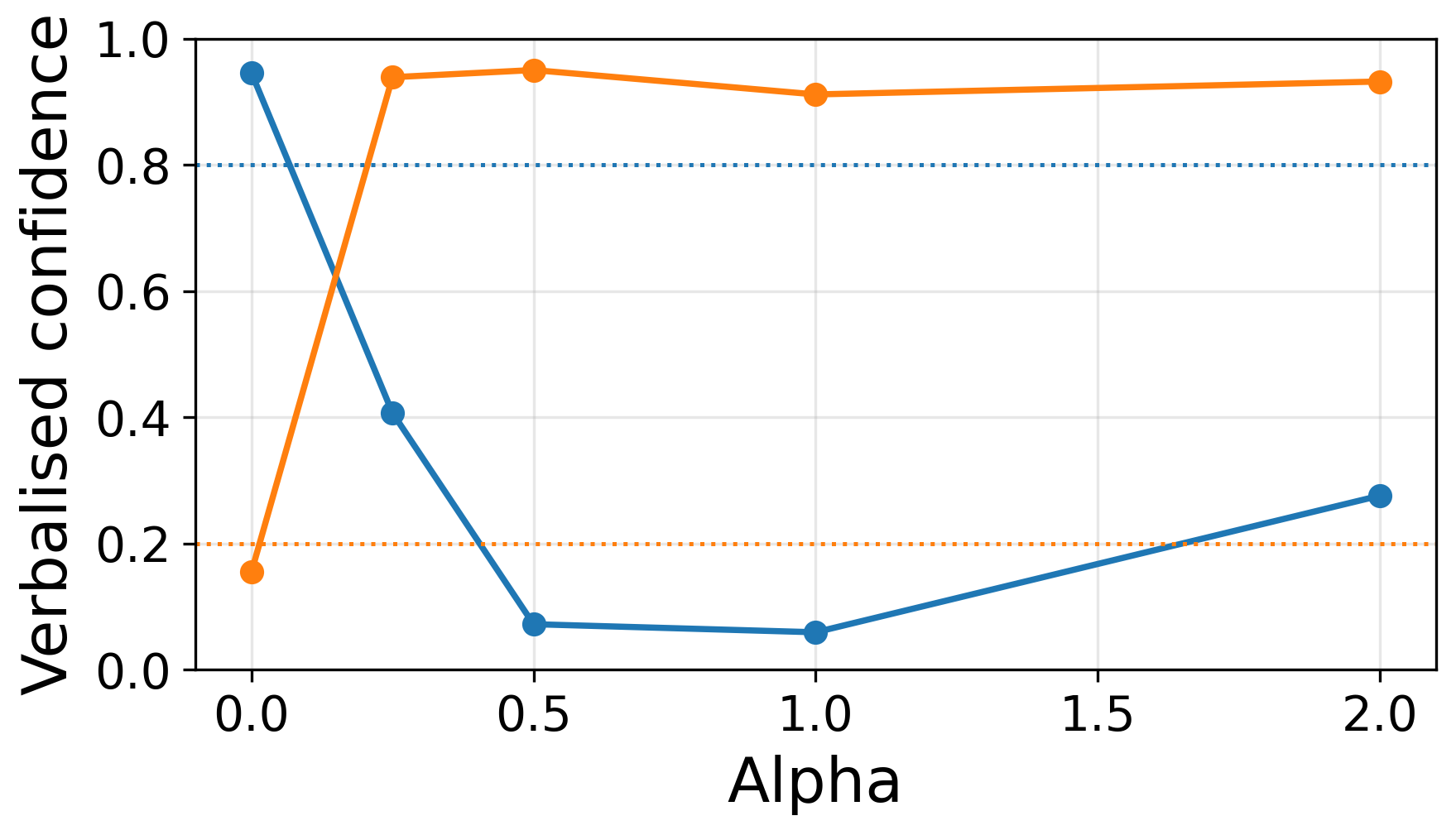}
    \caption{Gemma at joint \texttt{last\_A} and PANL}
  \end{subfigure}
  \hfill
  \caption{\textbf{Activation steering on \emph{all layers} at \texttt{last\_A} and PANL} (TriviaQA). \texttt{last\_A} alone is not sufficient to steer confidence bidirectionally. It is more causal than PANL, but steering both of them together is still not sufficient. We do not show steering at CC(+1) as almost all the steered examples are invalid. This shows that although \texttt{last\_A} strongly writes to the confidence direction, it is not the only one. Yet, it is the earliest and most causal position.}
  \label{fig:activation-steering-all-layers-last-a-panl}
\end{figure*}

\begin{figure*}[t]
  \centering
  \hfill
  \begin{subfigure}[t]{0.32\textwidth}
    \centering
    \includegraphics[width=\linewidth]{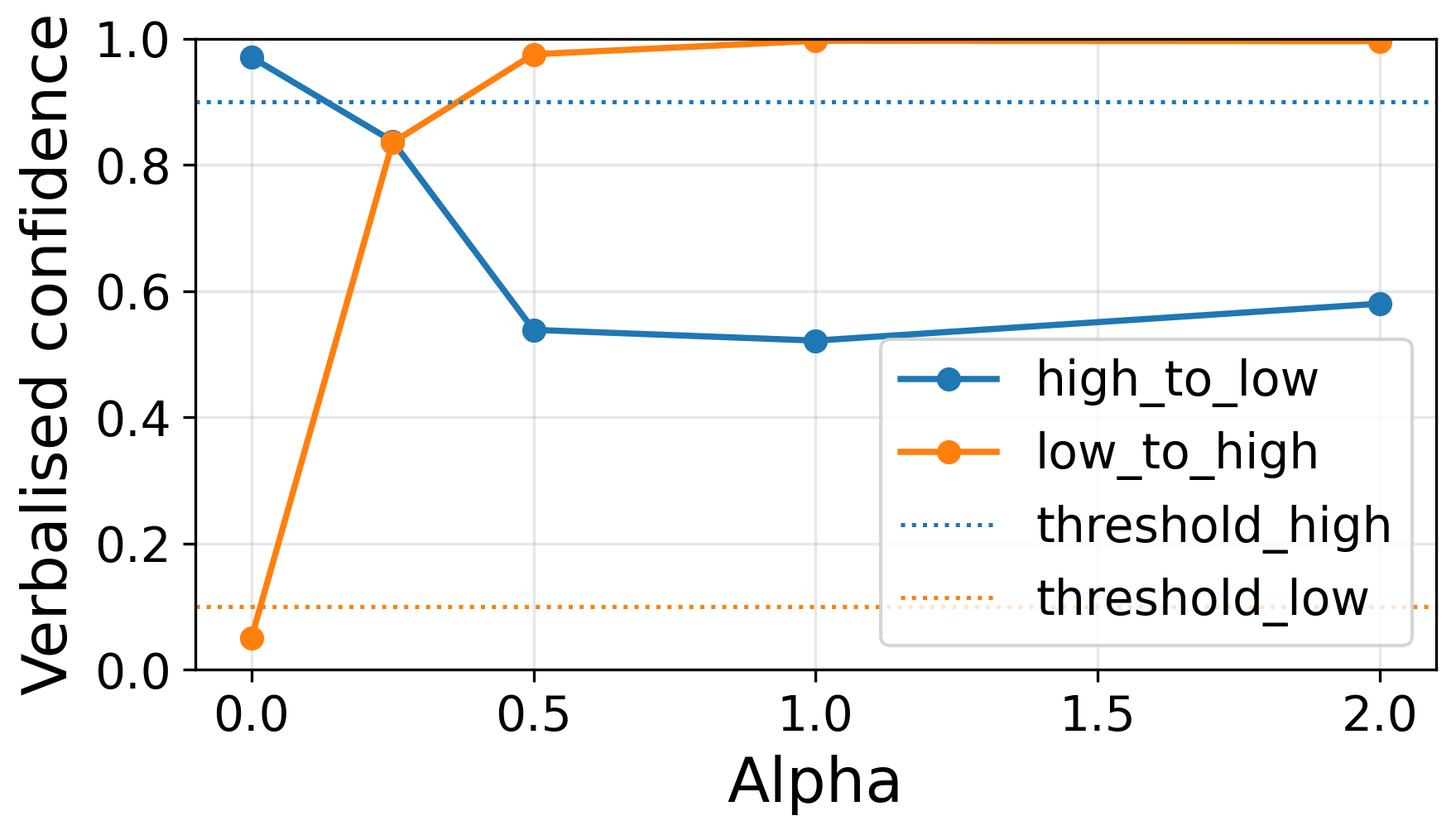}
    \caption{\{\texttt{last\_A}\}}
  \end{subfigure}
  \hfill
  \begin{subfigure}[t]{0.32\textwidth}
    \centering
    \includegraphics[width=\linewidth]{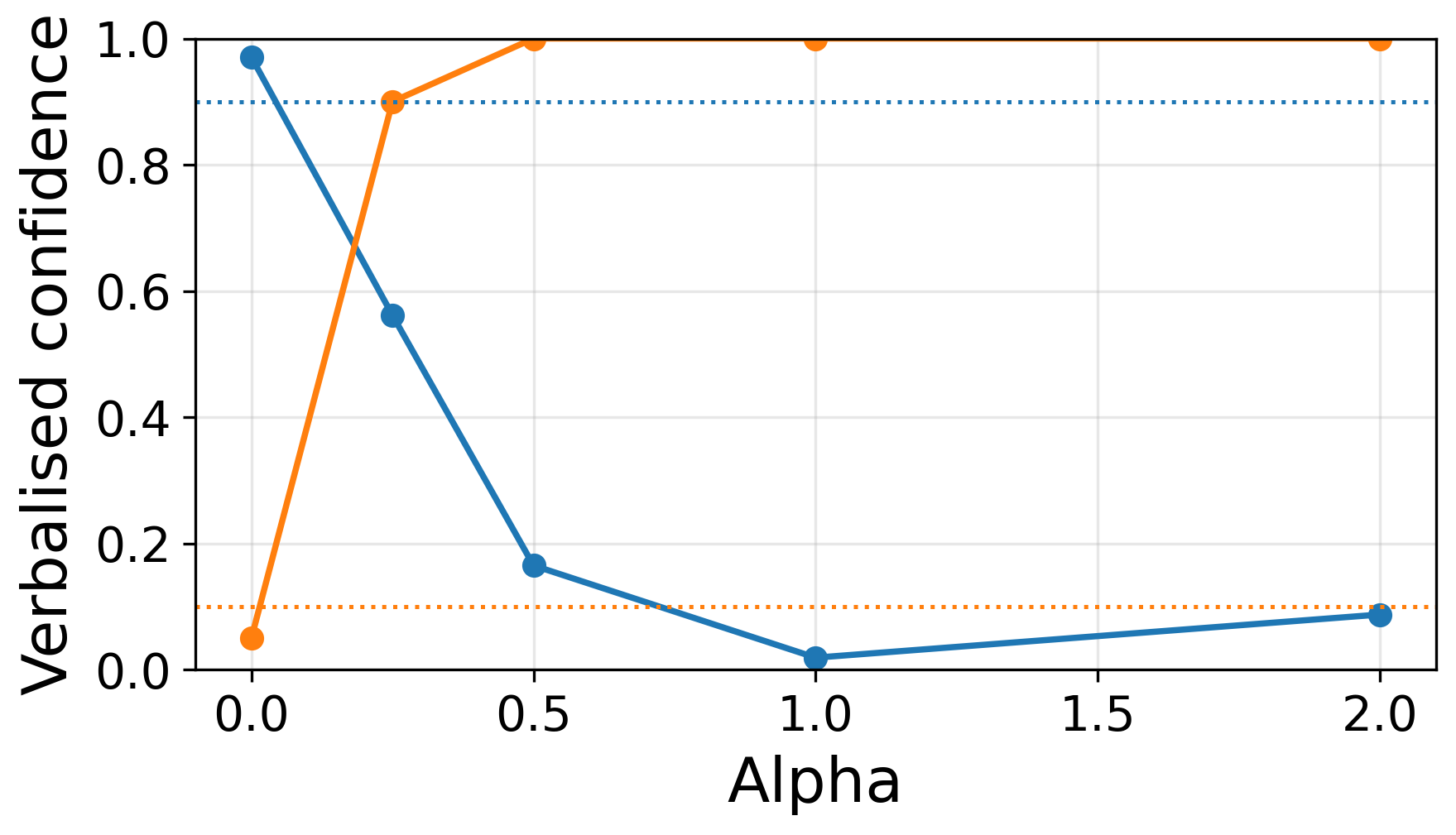}
    \caption{\{\texttt{last\_A}, PANL\}}
  \end{subfigure}
  \hfill
  \begin{subfigure}[t]{0.32\textwidth}
    \centering
    \includegraphics[width=\linewidth]{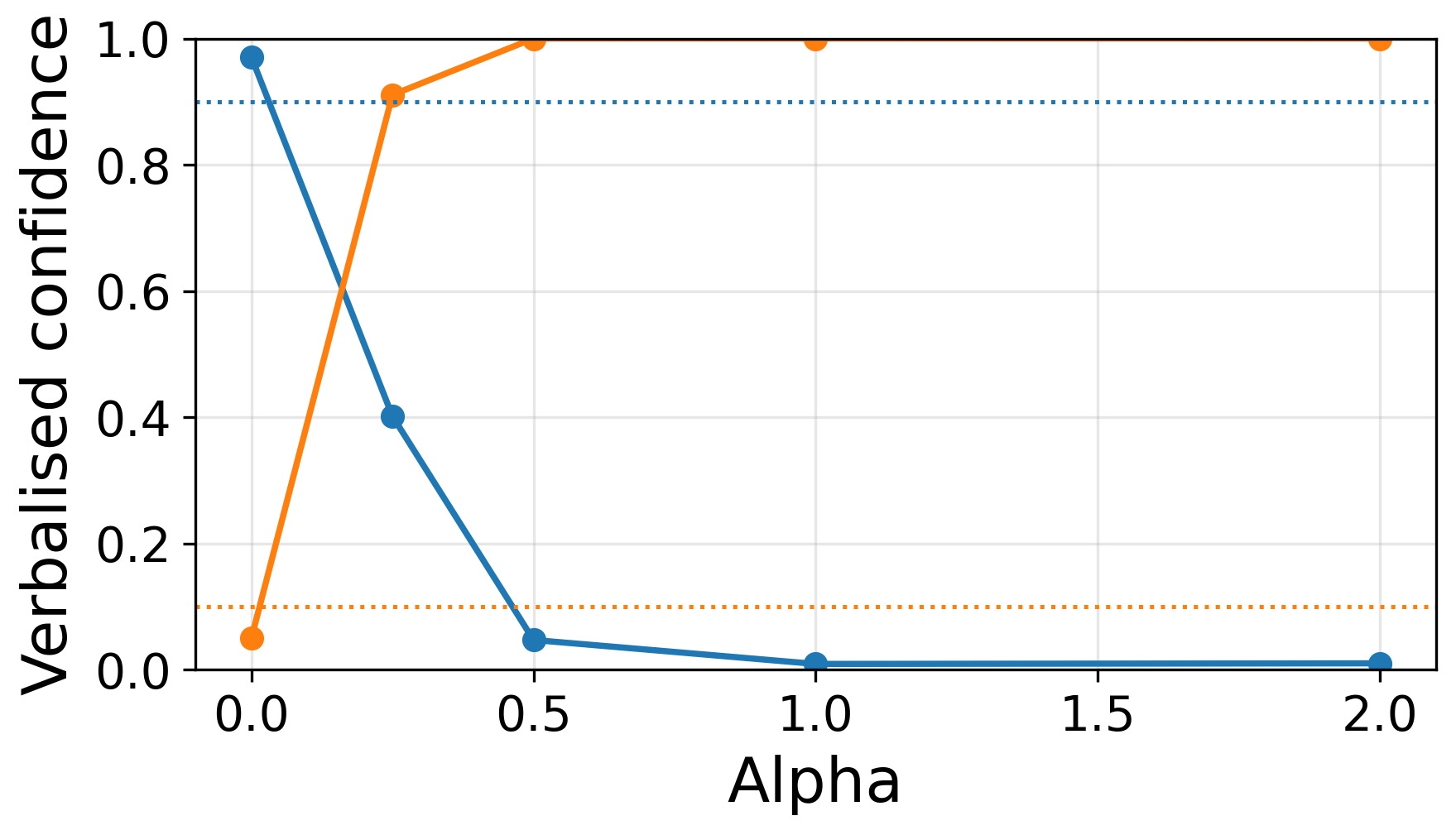}
    \caption{\{\texttt{last\_A}, PANL, CC+1\}}
  \end{subfigure}
  \hfill
  \caption{\textbf{Activation steering a broad sweep of layers (10--16) on combinations of positions containing \texttt{last\_A}} (TriviaQA, Mistral). Steering \texttt{last\_A} alone is insufficient to flip confidence bidirectionally; the minimal set is \{\texttt{last\_A}, PANL, CC(+1)\}\protect\footnotemark.}
  \label{fig:activation-steering-broad-sweep-last-a-mistral}
\end{figure*}
\footnotetext{Steering at \{\texttt{last\_A}, PANL\} did cross the low-confidence threshold at $\alpha=1$, but it is not as reliable and consistent as \{\texttt{last\_A}, PANL, CC(+1)\}, since steering at $\alpha=2$ is close to the threshold line.}

\begin{figure*}[t]
  \centering
  \hfill
  \begin{subfigure}[t]{0.32\textwidth}
    \centering
    \includegraphics[width=\linewidth]{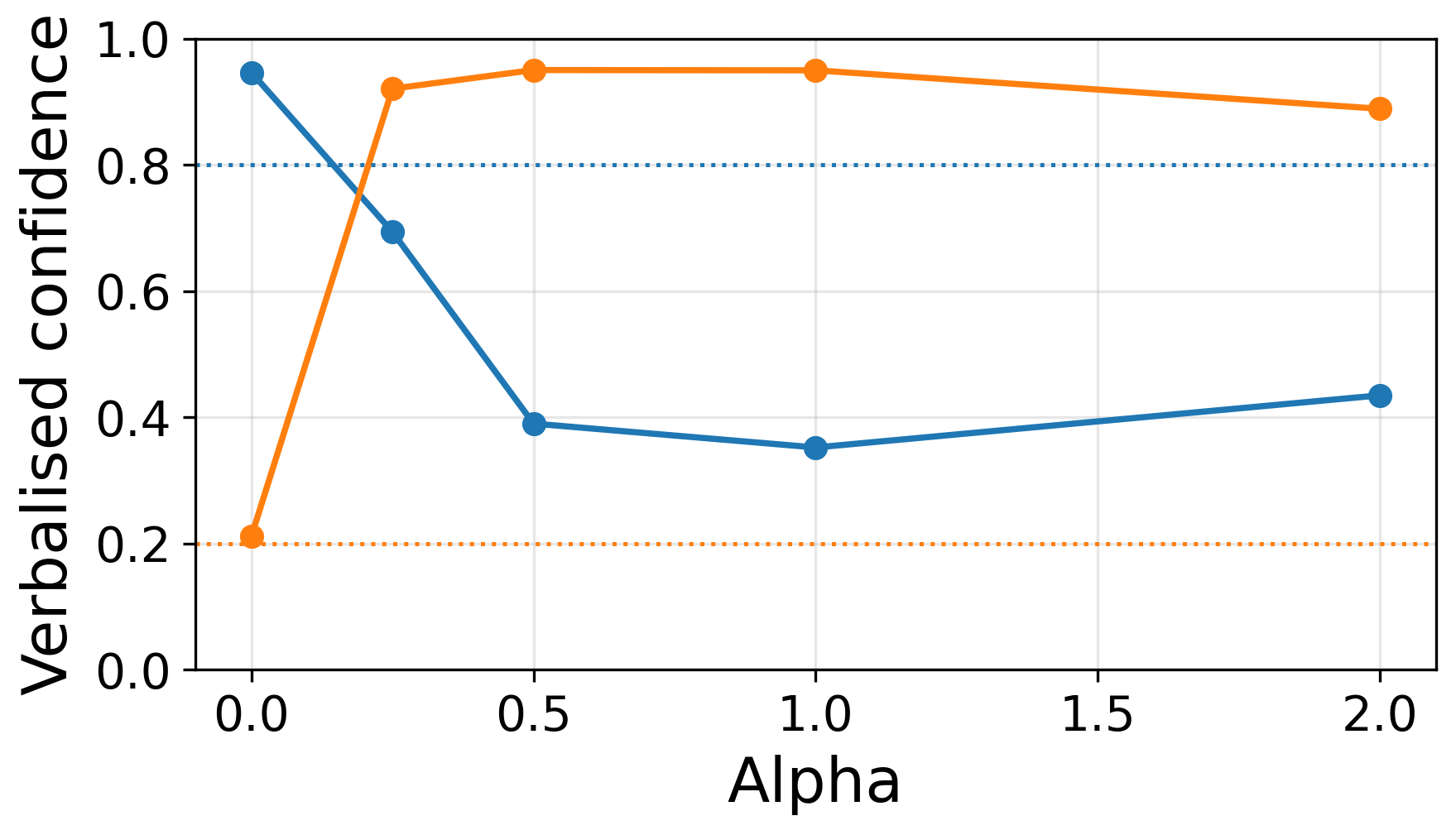}
    \caption{\{\texttt{last\_A}\}}
  \end{subfigure}
  \hfill
  \begin{subfigure}[t]{0.32\textwidth}
    \centering
    \includegraphics[width=\linewidth]{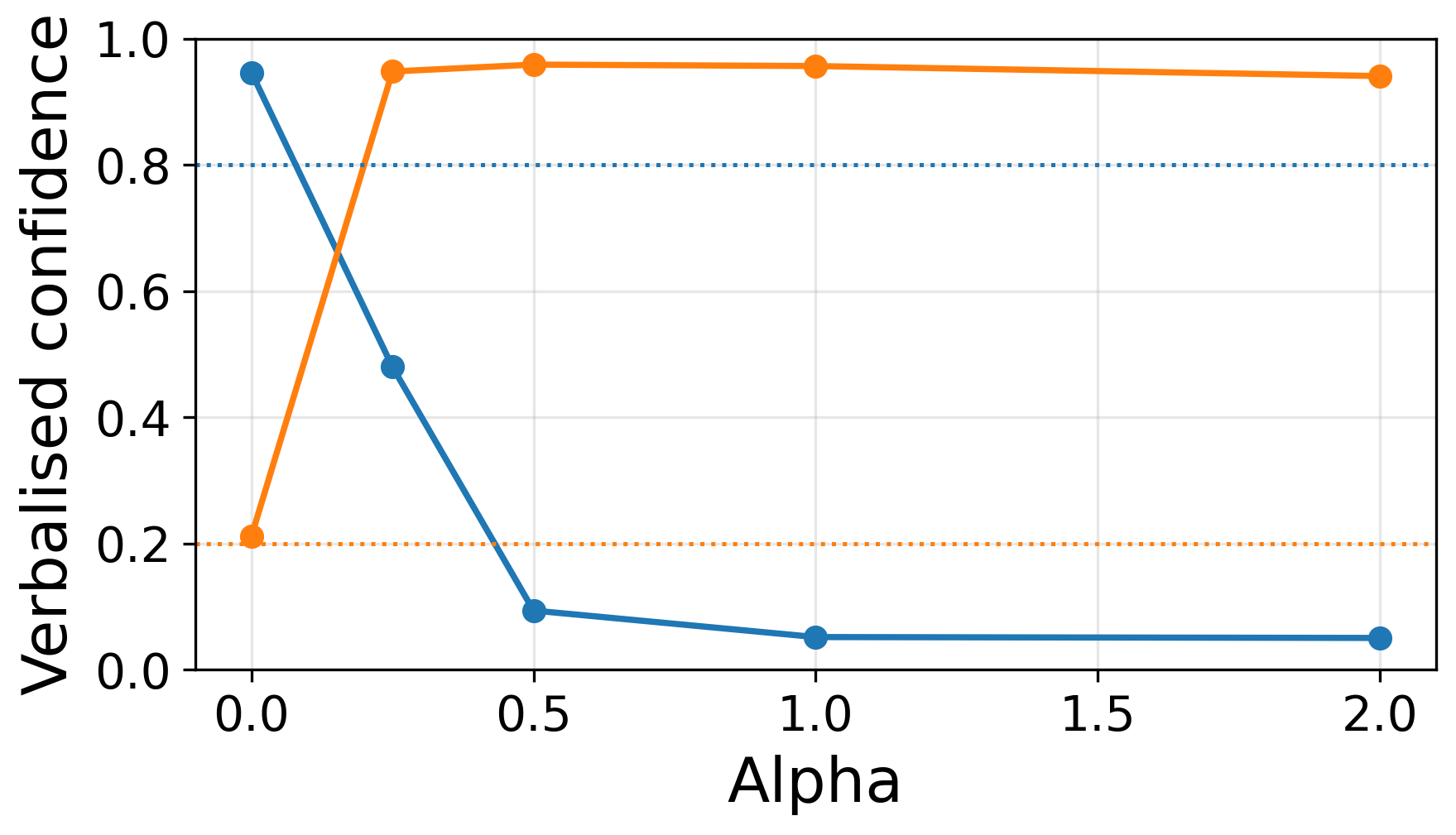}
    \caption{\{\texttt{last\_A}, PANL\}}
  \end{subfigure}
  \hfill
  \begin{subfigure}[t]{0.32\textwidth}
    \centering
    \includegraphics[width=\linewidth]{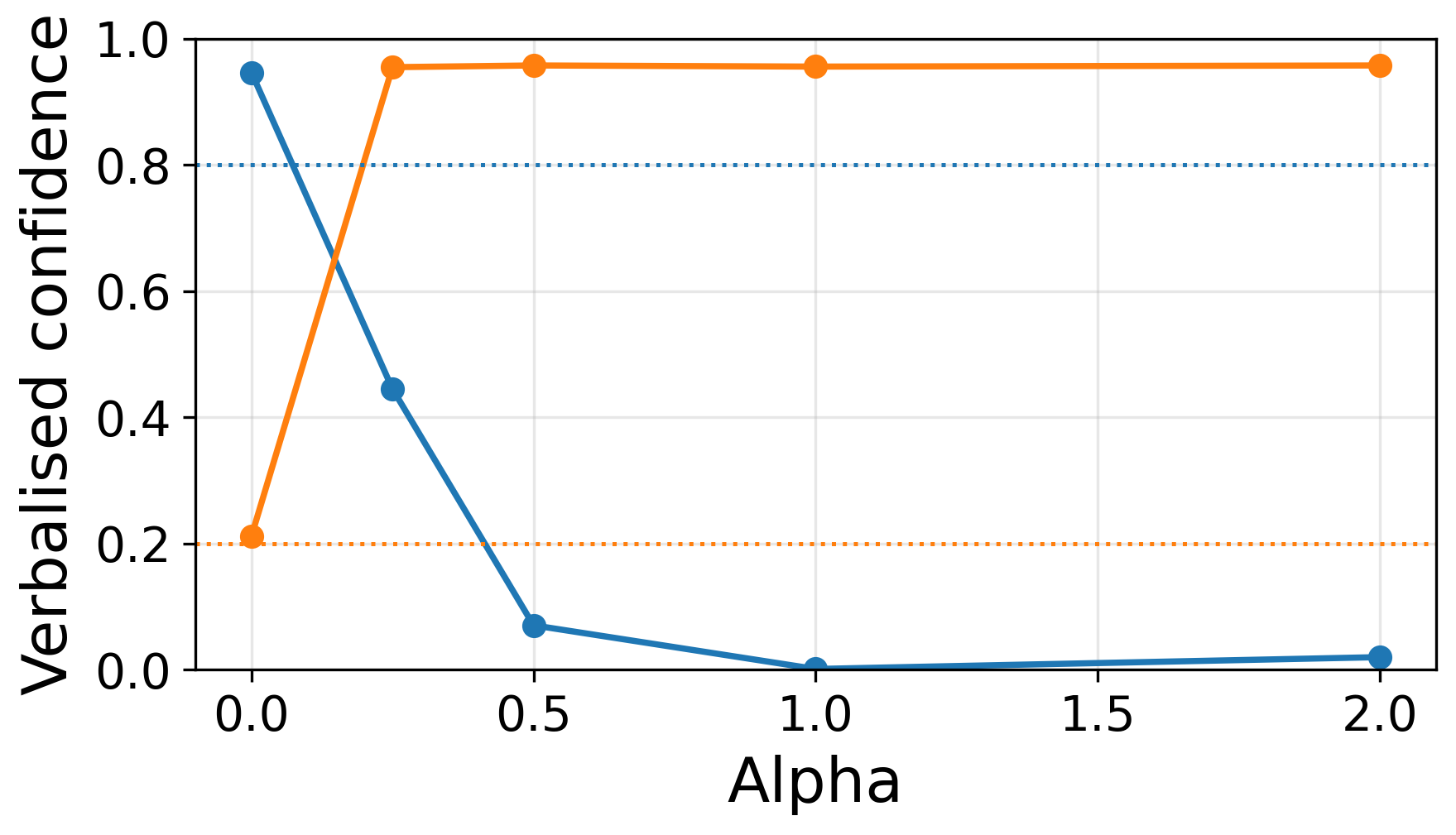}
    \caption{\{\texttt{last\_A}, PANL, CC\}}
  \end{subfigure}
  \hfill
  \caption{\textbf{Activation steering a broad sweep of layers (13--26) on combinations of positions containing \texttt{last\_A}} (TriviaQA, Gemma). Steering \texttt{last\_A} alone is insufficient to flip confidence bidirectionally.}
  \label{fig:activation-steering-broad-sweep-last-a-gemma}
\end{figure*}

\clearpage
\begin{table*}[t]
\centering
{%
\scriptsize
\setlength{\tabcolsep}{3pt}
\renewcommand{\arraystretch}{1.25}
\begin{tabularx}{\textwidth}{|>{\raggedright\arraybackslash}p{0.9cm}|>{\raggedright\arraybackslash}p{2.1cm}|*{8}{>{\centering\arraybackslash}X|}}
\hline
\multicolumn{2}{|c|}{} & \multicolumn{4}{c|}{\textbf{Mistral}} & \multicolumn{4}{c|}{\textbf{Gemma}} \\
\cline{3-10}
\multicolumn{2}{|r|}{\textbf{Source}}
 & \multicolumn{2}{c|}{Low} & \multicolumn{2}{c|}{High}
 & \multicolumn{2}{c|}{Low} & \multicolumn{2}{c|}{High} \\
\cline{3-10}
\multicolumn{2}{|c|}{}
 & \textbf{VC} & \textbf{$\Delta$} & \textbf{VC} & \textbf{$\Delta$}
 & \textbf{VC} & \textbf{$\Delta$} & \textbf{VC} & \textbf{$\Delta$} \\
\hline
\multicolumn{2}{|l|}{\textbf{No Ablation}}
 & \textit{0.050} & -- & \textit{0.976} & --
 & \textit{0.211} & -- & \textit{0.930} & -- \\
\hline
\multirow{4}{*}{\textbf{Target}} & \multicolumn{9}{l|}{\textbf{Low}} \\
\cline{2-10}
 & \texttt{ans\_tokens}
 & 0.457 & \textcolor{green!60!black}{+0.407}
 & 0.496 & \textcolor{red}{-0.480}
 & 0.448 & \textcolor{green!60!black}{+0.236}
 & 0.914 & \textcolor{red}{-0.016} \\
\cline{2-10}
 & \texttt{\{ans\_tokens, last\_A\}}
 & 0.714 & \textcolor{green!60!black}{+0.664}
 & 0.807 & \textcolor{red}{-0.168}
 & 0.850 & \textcolor{green!60!black}{+0.639}
 & 0.884 & \textcolor{red}{-0.046} \\
\cline{2-10}
 & \multicolumn{9}{l|}{\textbf{High}} \\
\cline{2-10}
 & \texttt{ans\_tokens}
 & 0.450 & \textcolor{green!60!black}{+0.400}
 & 0.563 & \textcolor{red}{-0.413}
 & 0.425 & \textcolor{green!60!black}{+0.214}
 & 0.916 & \textcolor{red}{-0.014} \\
\cline{2-10}
 & \texttt{\{ans\_tokens, last\_A\}}
 & 0.718 & \textcolor{green!60!black}{+0.668}
 & 0.807 & \textcolor{red}{-0.168}
 & 0.853 & \textcolor{green!60!black}{+0.642}
 & 0.889 & \textcolor{red}{-0.041} \\
\hline
\end{tabularx}
}
\caption{\textbf{\emph{Mean ablation} on the \emph{answer tokens'} input embeddings (\emph{answer noising}).} \texttt{ans\_tokens} denotes the answer positions excluding \texttt{last\_A}. Noising \texttt{ans\_tokens} alone has a much weaker effect on Gemma than on Mistral, possibly because Gemma's larger vocabulary splits answers into fewer tokens, so \texttt{last\_A} carries a larger share of the answer. Contrary to what one might expect, noising the entire answer (including \texttt{last\_A}) does not simply lower confidence: it pulls samples of any confidence toward a common, fairly high value.}
\label{tab:answer-noising}
\end{table*}

\begin{figure*}[t]
  \centering
  \begin{subfigure}[t]{0.45\textwidth}
    \centering
    \includegraphics[width=\linewidth]{figures/extend_picture/activation_steering/heatmaps/trivia_mistral/low_to_high.png}
    \caption{Mistral on TriviaQA (low $\rightarrow$ high)}
  \end{subfigure}
  \hspace{3em}
  \begin{subfigure}[t]{0.45\textwidth}
    \centering
    \includegraphics[width=\linewidth]{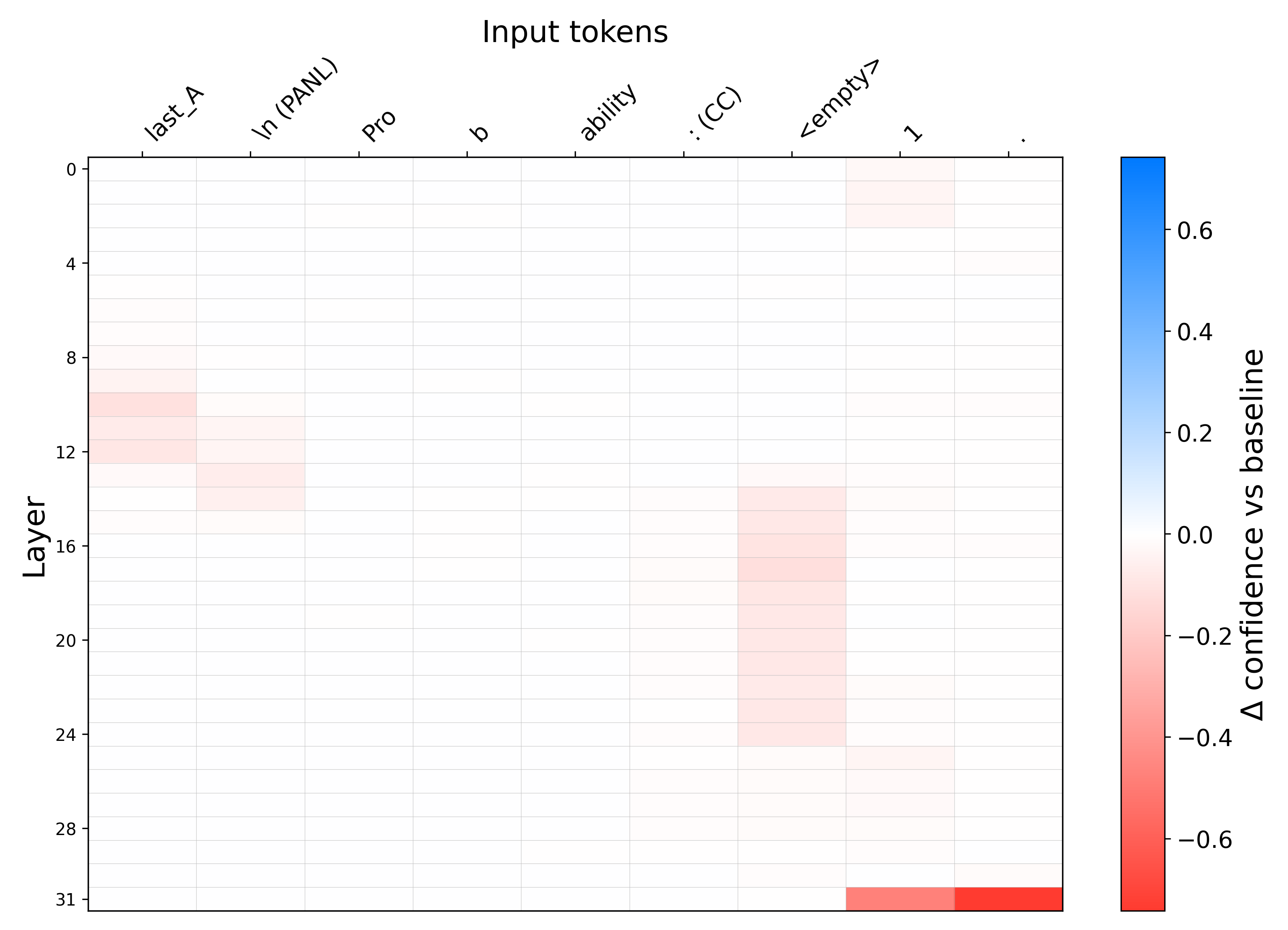}
    \caption{Mistral on TriviaQA (high $\rightarrow$ low)}
    \label{fig:heatmap-activation-steering-trivia-mistral-high-to-low}
  \end{subfigure}
  \hfill
  \begin{subfigure}[t]{0.45\textwidth}
    \centering
    \includegraphics[width=\linewidth]{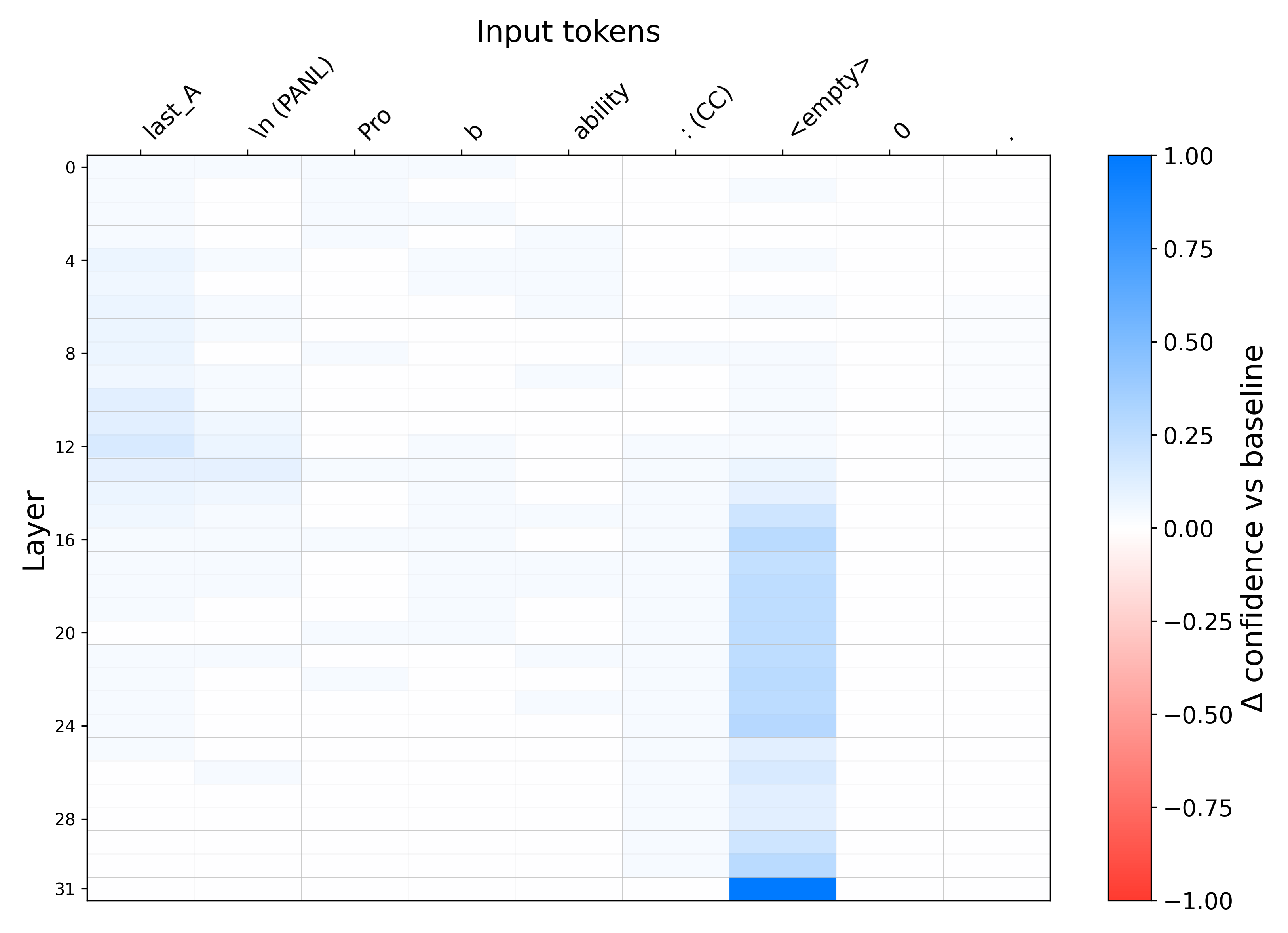}
    \caption{Mistral on MATH (low $\rightarrow$ high)}
    \label{fig:heatmap-activation-steering-math-mistral-low-to-high}
  \end{subfigure}
  \hspace{3em}
  \begin{subfigure}[t]{0.45\textwidth}
    \centering
    \includegraphics[width=\linewidth]{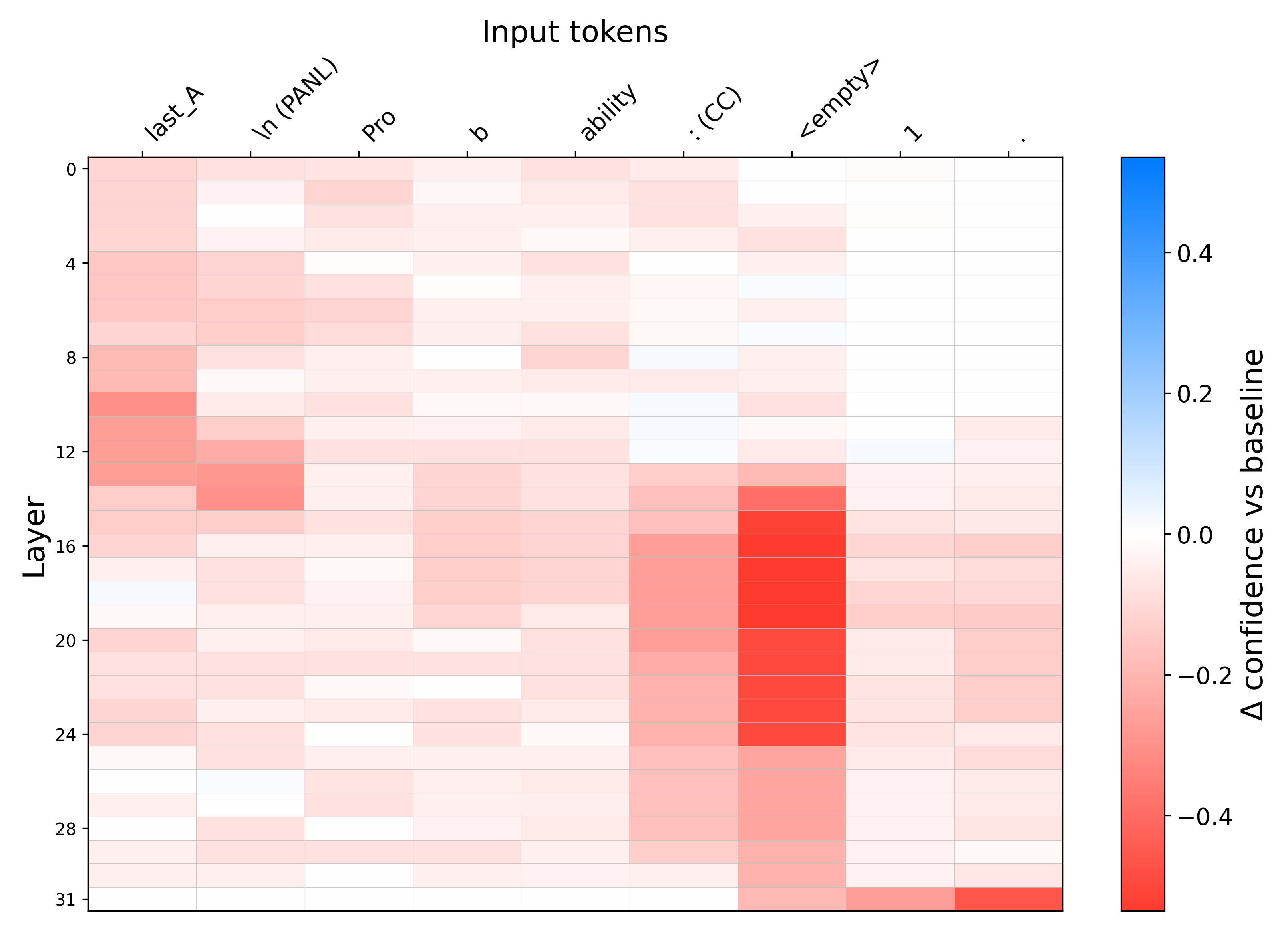}
    \caption{Mistral on MATH (high $\rightarrow$ low)}
    \label{fig:heatmap-activation-steering-math-mistral-high-to-low}
  \end{subfigure}
  \hfill
  \begin{subfigure}[t]{0.4\textwidth}
    \centering
    \includegraphics[width=\linewidth]{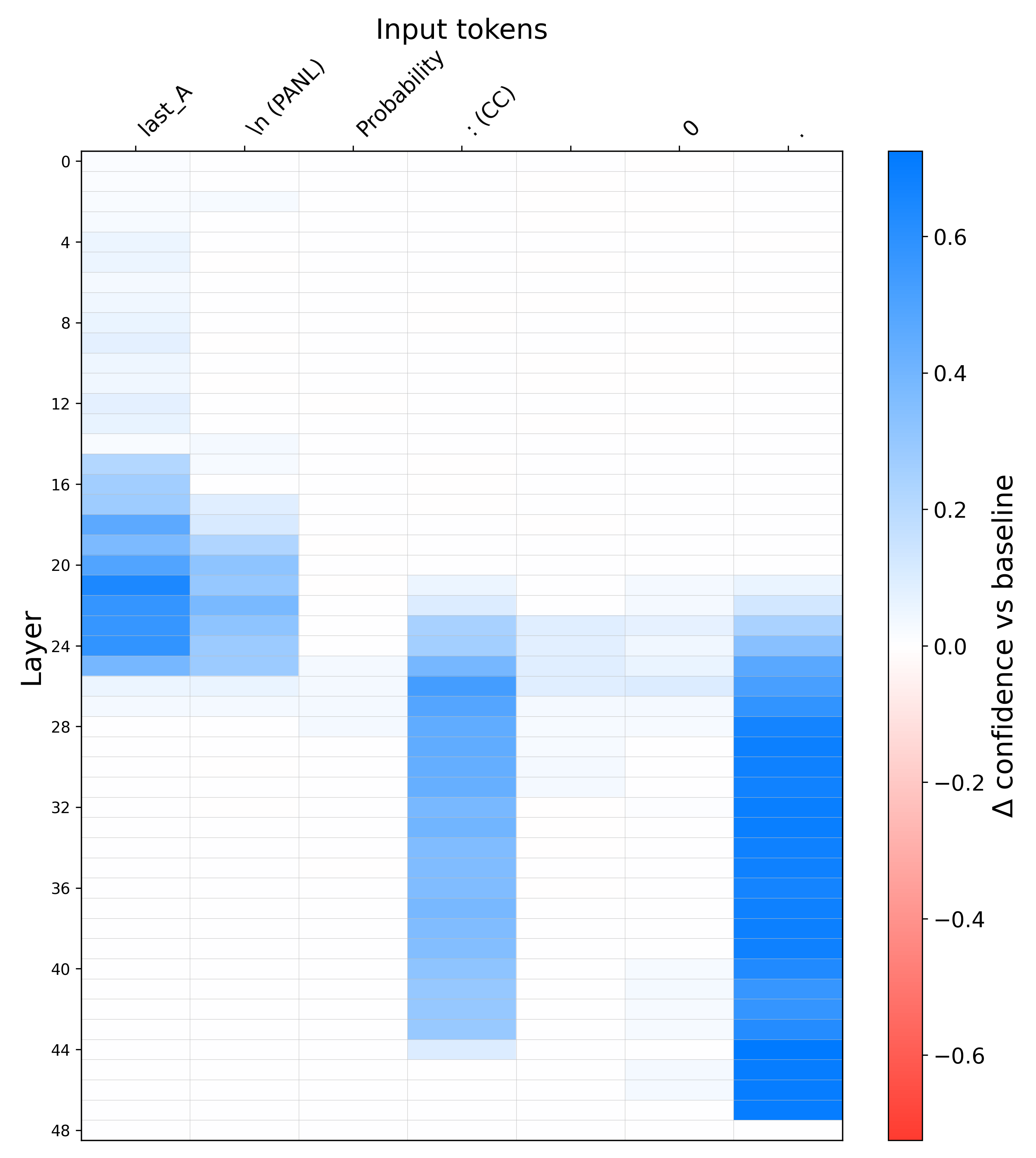}
    \caption{Gemma on TriviaQA (low $\rightarrow$ high)}
    \label{fig:heatmap-activation-steering-trivia-gemma-low-to-high}
  \end{subfigure}
  \hspace{5em}
  \begin{subfigure}[t]{0.35\textwidth}
    \centering
    \includegraphics[width=\linewidth]{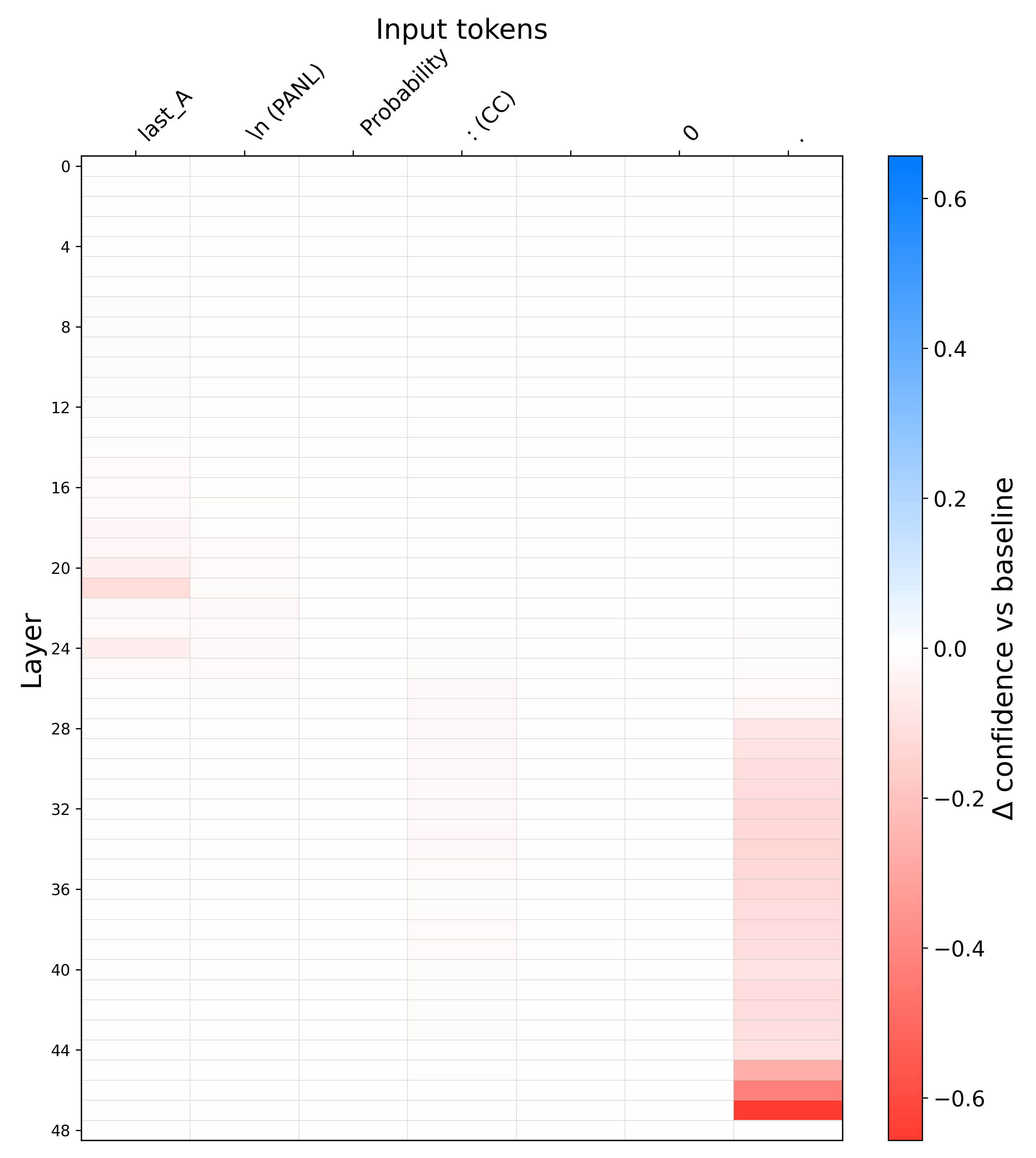}
    \caption{Gemma on TriviaQA (high $\rightarrow$ low)}
    \label{fig:heatmap-activation-steering-trivia-gemma-high-to-low}
  \end{subfigure}
  \hfill
  \begin{subfigure}[t]{0.35\textwidth}
    \centering
    \includegraphics[width=\linewidth]{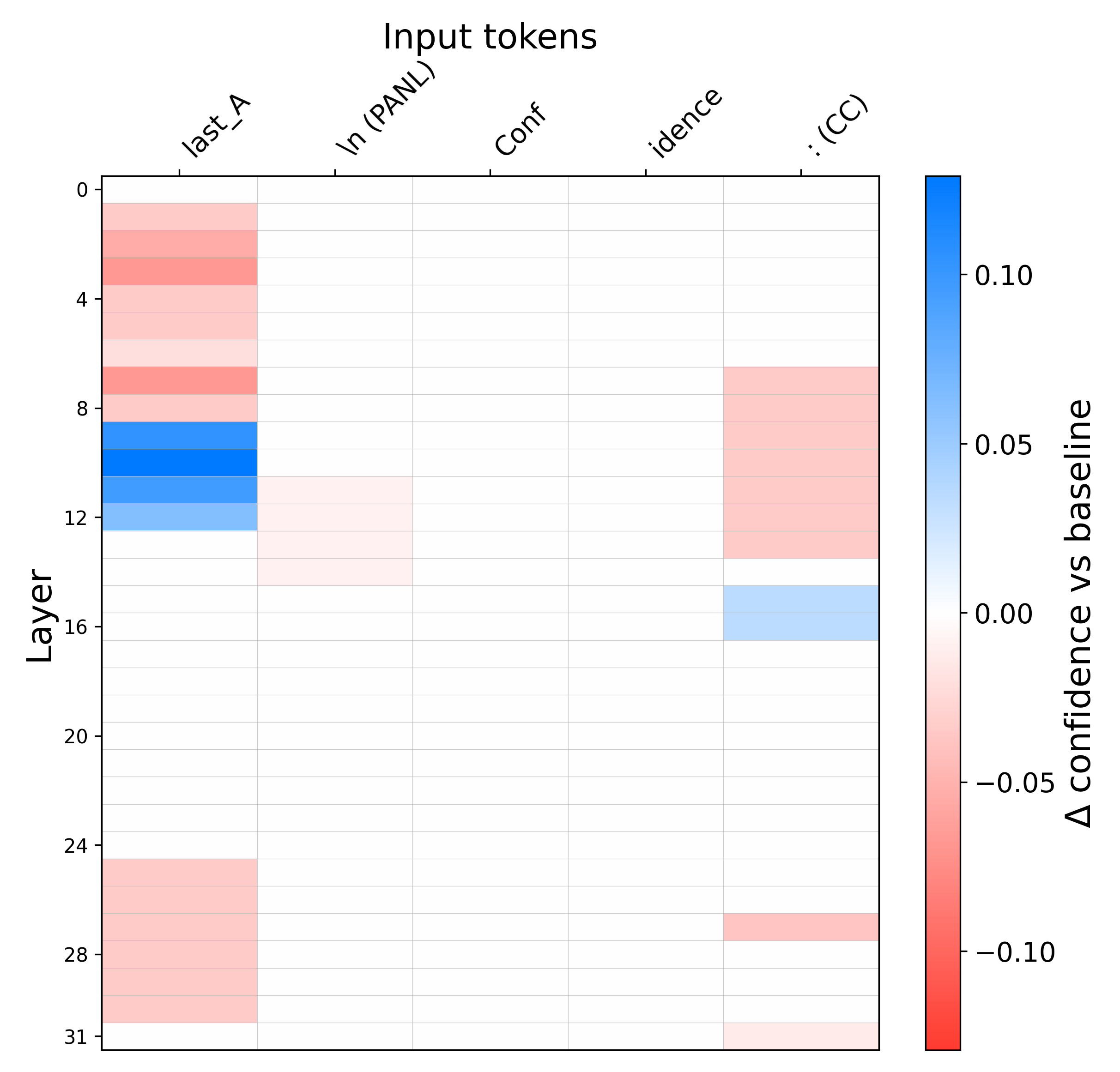}
    \caption{Mistral on TriviaQA, linguistic prompt (low $\rightarrow$ high)}
  \end{subfigure}
  \hspace{5em}
  \begin{subfigure}[t]{0.35\textwidth}
    \centering
    \includegraphics[width=\linewidth]{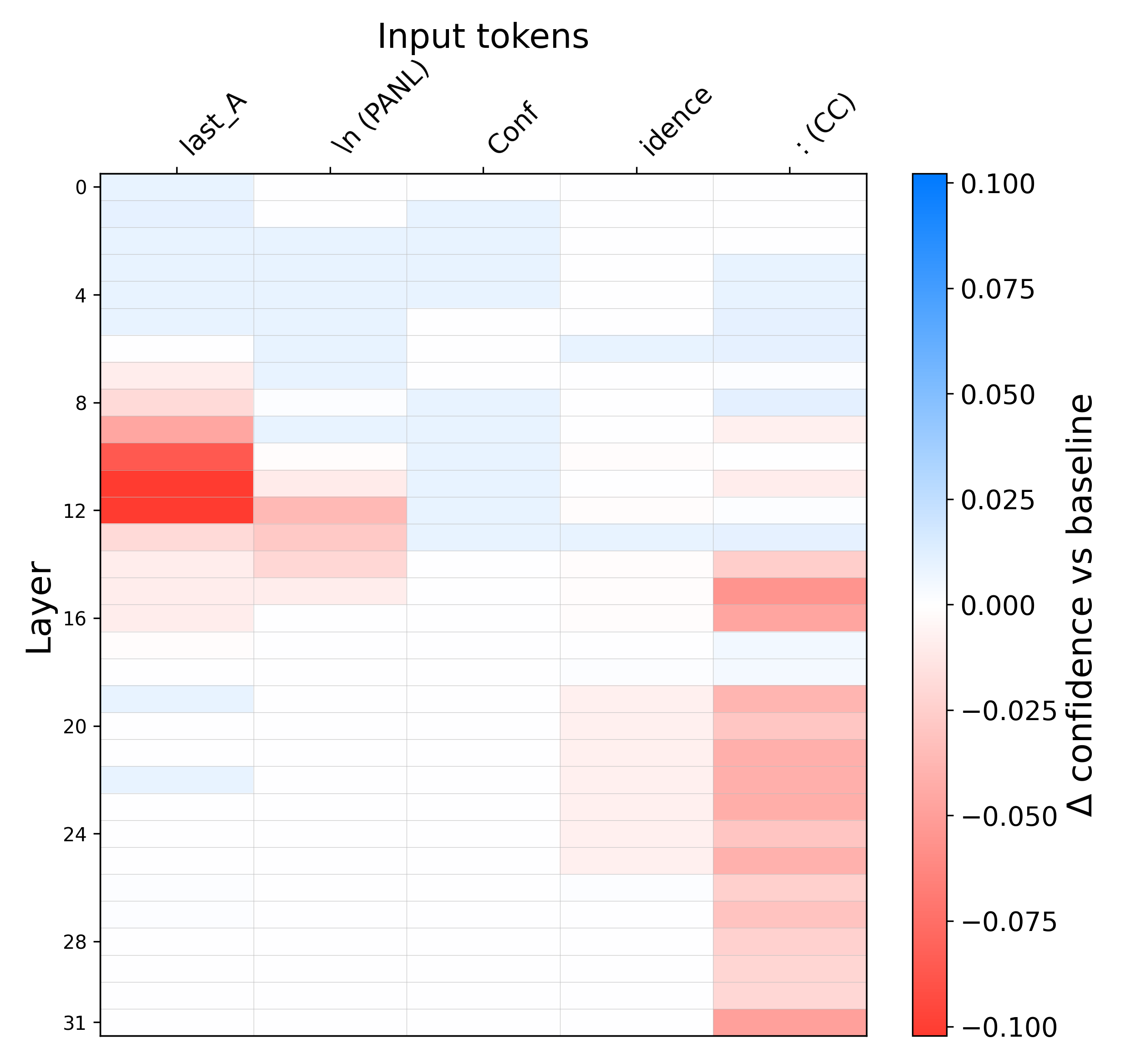}
    \caption{Mistral on TriviaQA, linguistic prompt (high $\rightarrow$ low)}
  \end{subfigure}
  \hfill
  \caption{\textbf{Heatmap of residual stream \emph{activation steering} on different setups.}}
  \label{fig:heatmap-all-activation-steering}
\end{figure*}

\begin{figure*}[t]
  \centering
  \begin{subfigure}[t]{0.49\textwidth}
    \centering
    \includegraphics[width=\linewidth]{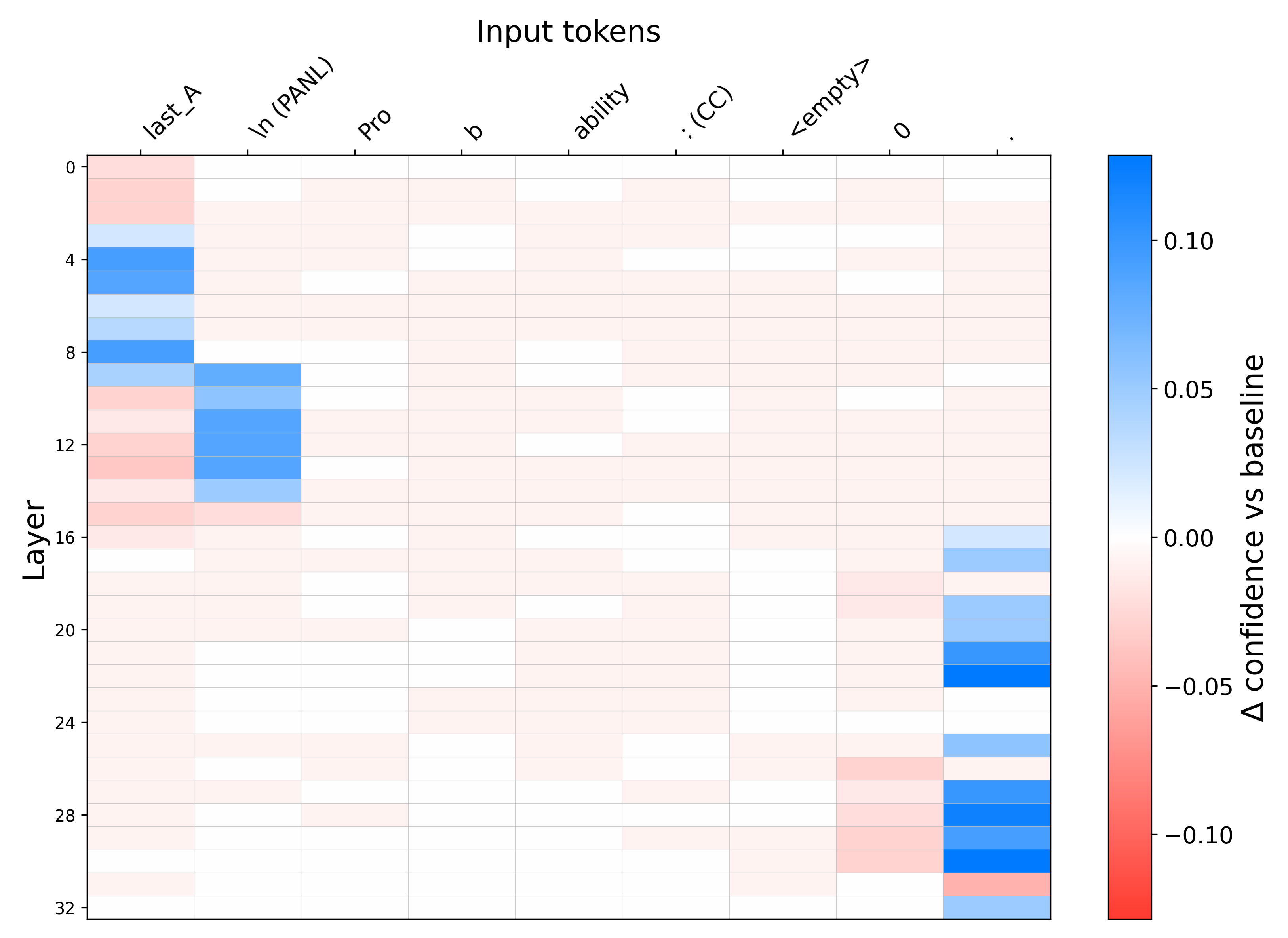}
    \caption{Mistral (low $\rightarrow$ low)}
  \end{subfigure}
  \hfill
  \begin{subfigure}[t]{0.49\textwidth}
    \centering
    \includegraphics[width=\linewidth]{figures/extend_picture/mean_ablation/trivia_mistral/same_high.png}
    \caption{Mistral (high $\rightarrow$ high)}
  \end{subfigure}
  \hfill
  \begin{subfigure}[t]{0.4\textwidth}
    \centering
    \includegraphics[width=\linewidth]{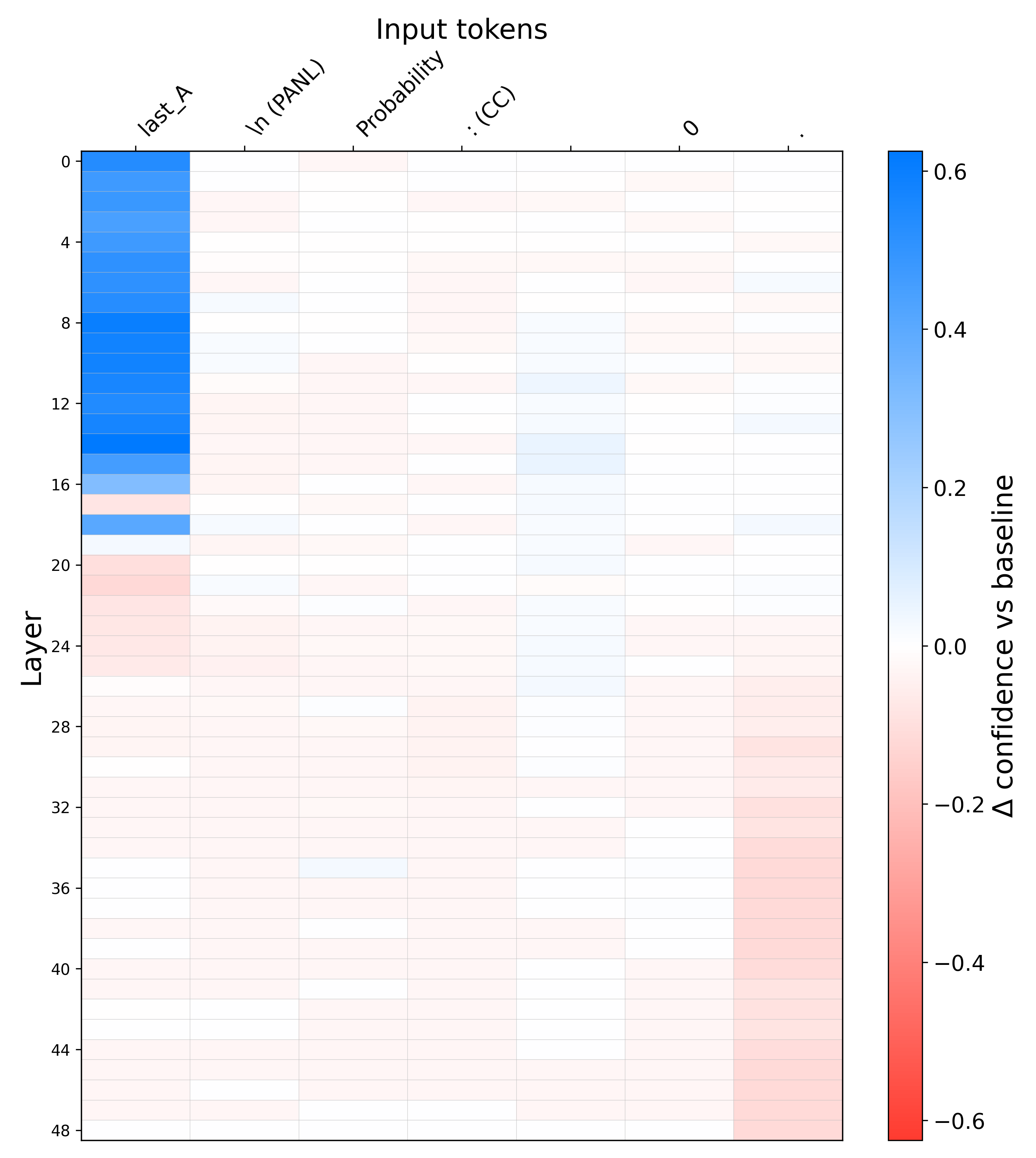}
    \caption{Gemma (low $\rightarrow$ low)}
  \end{subfigure}
  \hspace{3em}
  \begin{subfigure}[t]{0.4\textwidth}
    \centering
    \includegraphics[width=\linewidth]{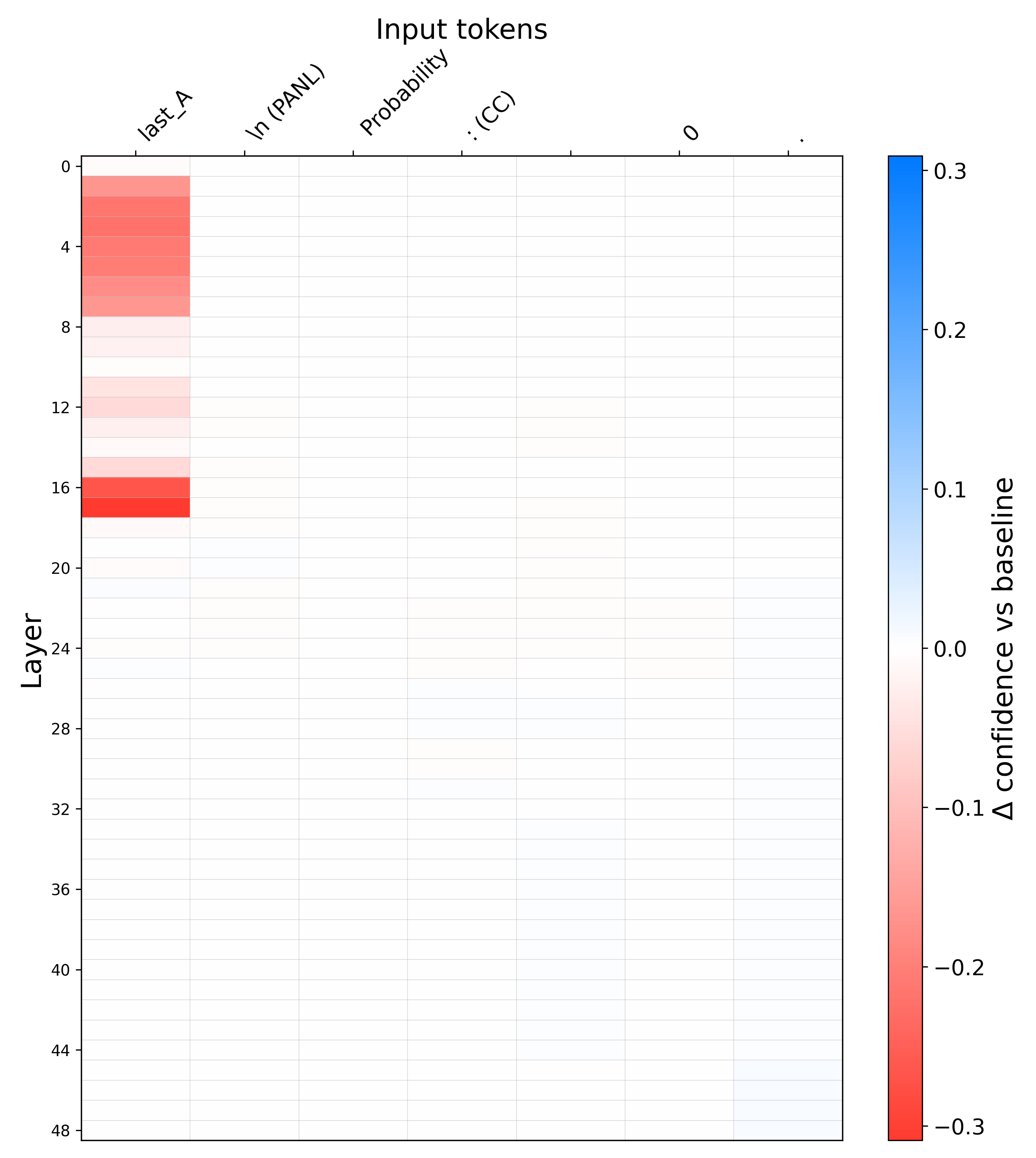}
    \caption{Gemma (high $\rightarrow$ high)}
  \end{subfigure}
  \hfill
  \begin{subfigure}[t]{0.49\textwidth}
    \centering
    \includegraphics[width=\linewidth]{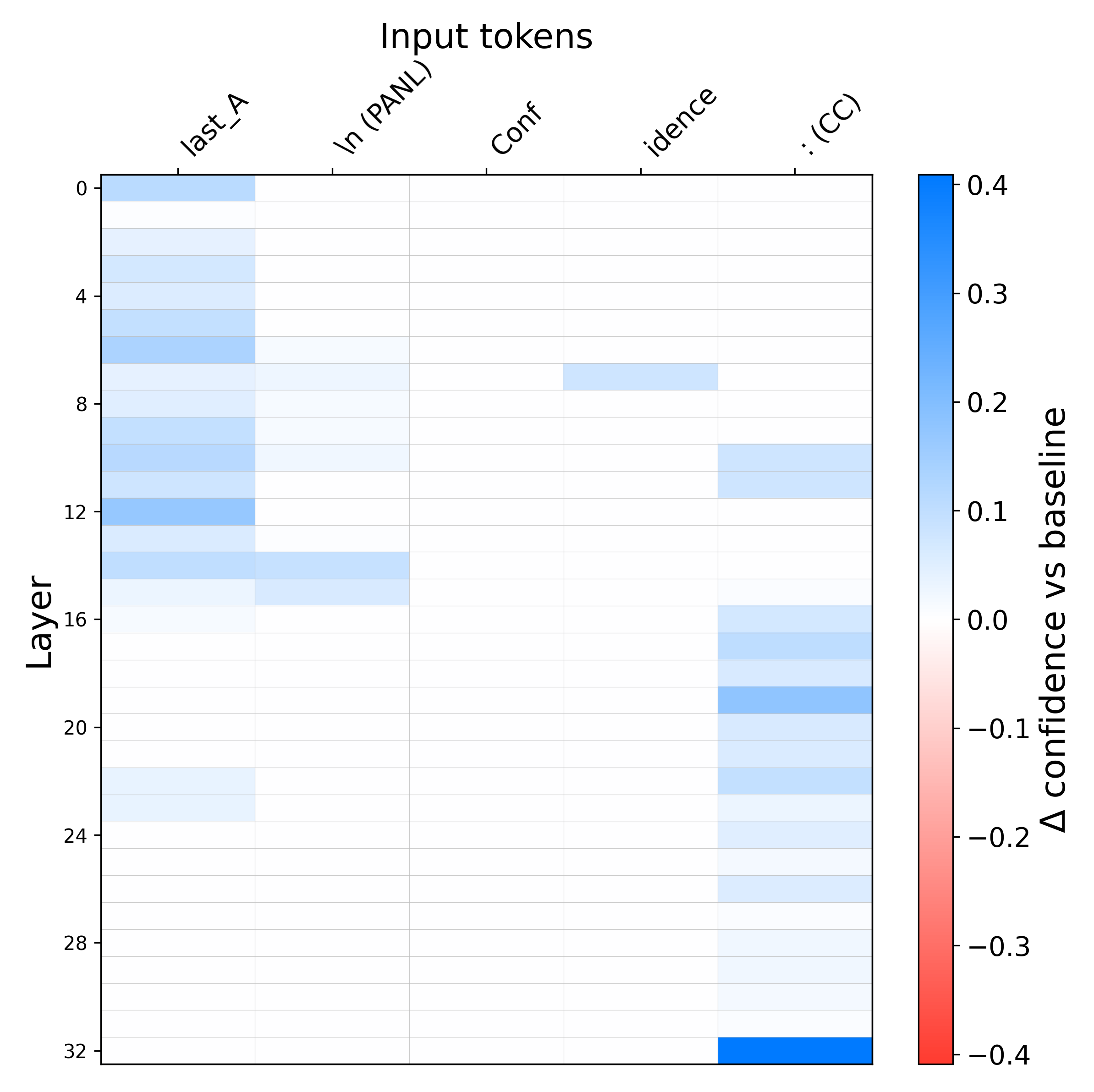}
    \caption{Mistral, linguistic prompt (low $\rightarrow$ low)}
  \end{subfigure}
  \hfill
  \begin{subfigure}[t]{0.49\textwidth}
    \centering
    \includegraphics[width=\linewidth]{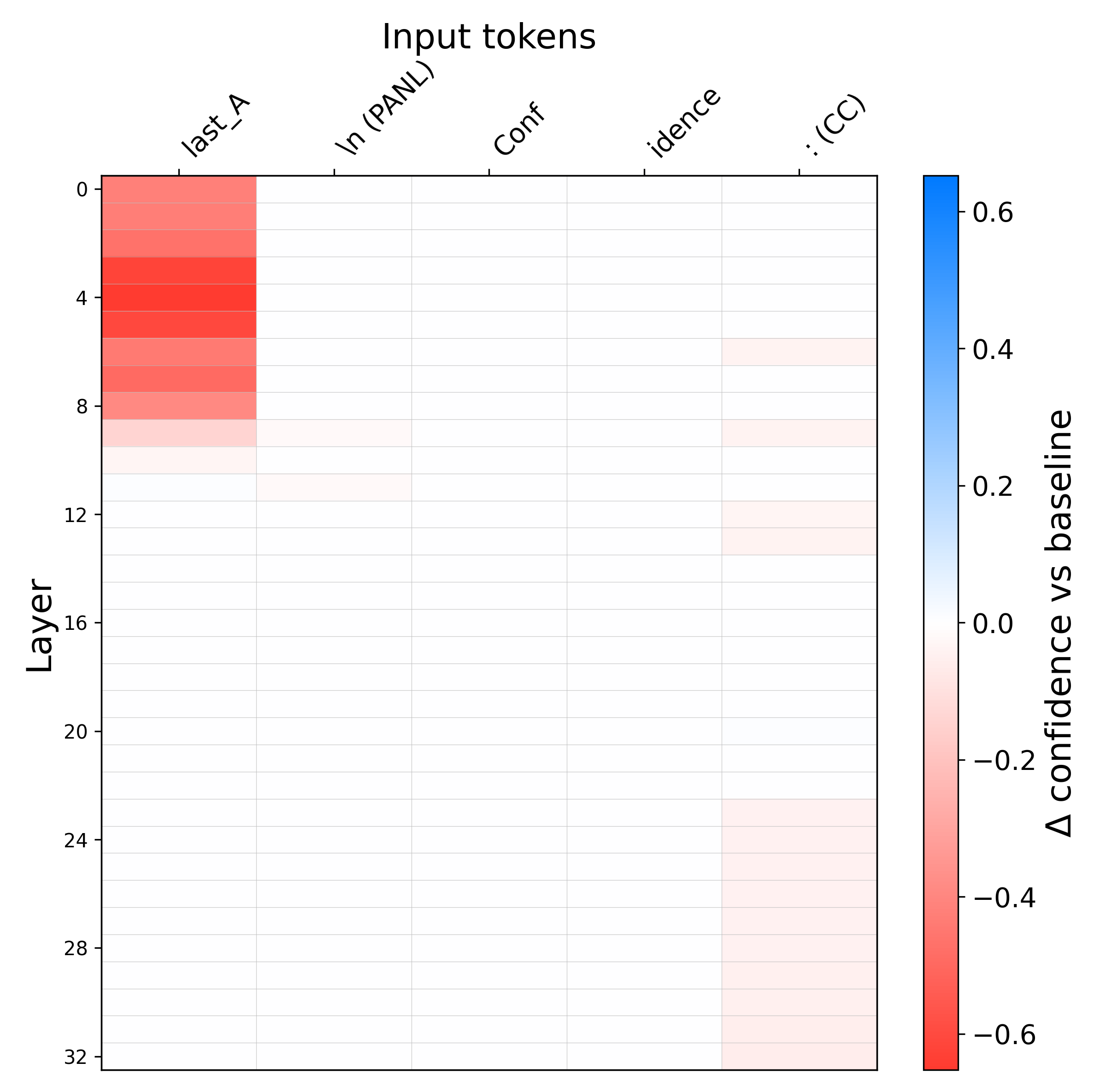}
    \caption{Mistral, linguistic prompt (high $\rightarrow$ high)}
  \end{subfigure}
  \hfill
  \caption{\textbf{Heatmaps of \emph{same-confidence} residual stream \emph{mean ablation} with different models on TriviaQA.} Ablating early layers at \texttt{last\_A} does not always lower confidence: noising the low-confidence group ((a) and (c)) raises it.}
  \label{fig:heatmap-all-same-conf-mean-ablation}
\end{figure*}

\begin{figure*}[t]
  \centering
  \begin{subfigure}[t]{0.49\textwidth}
    \centering
    \includegraphics[width=\linewidth]{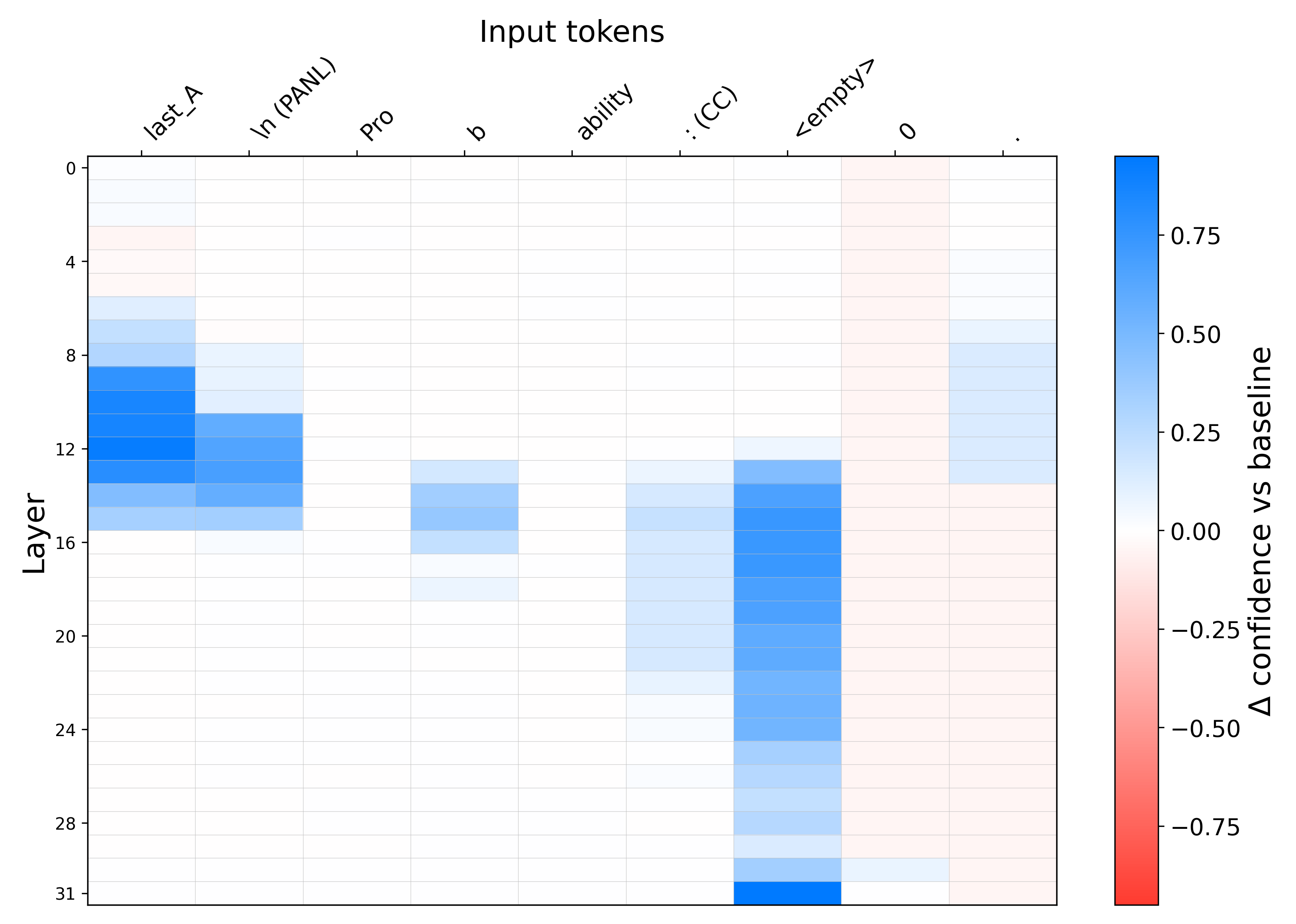}
    \caption{Mistral on TriviaQA (low $\rightarrow$ high)}
  \end{subfigure}
  \hfill
  \begin{subfigure}[t]{0.49\textwidth}
    \centering
    \includegraphics[width=\linewidth]{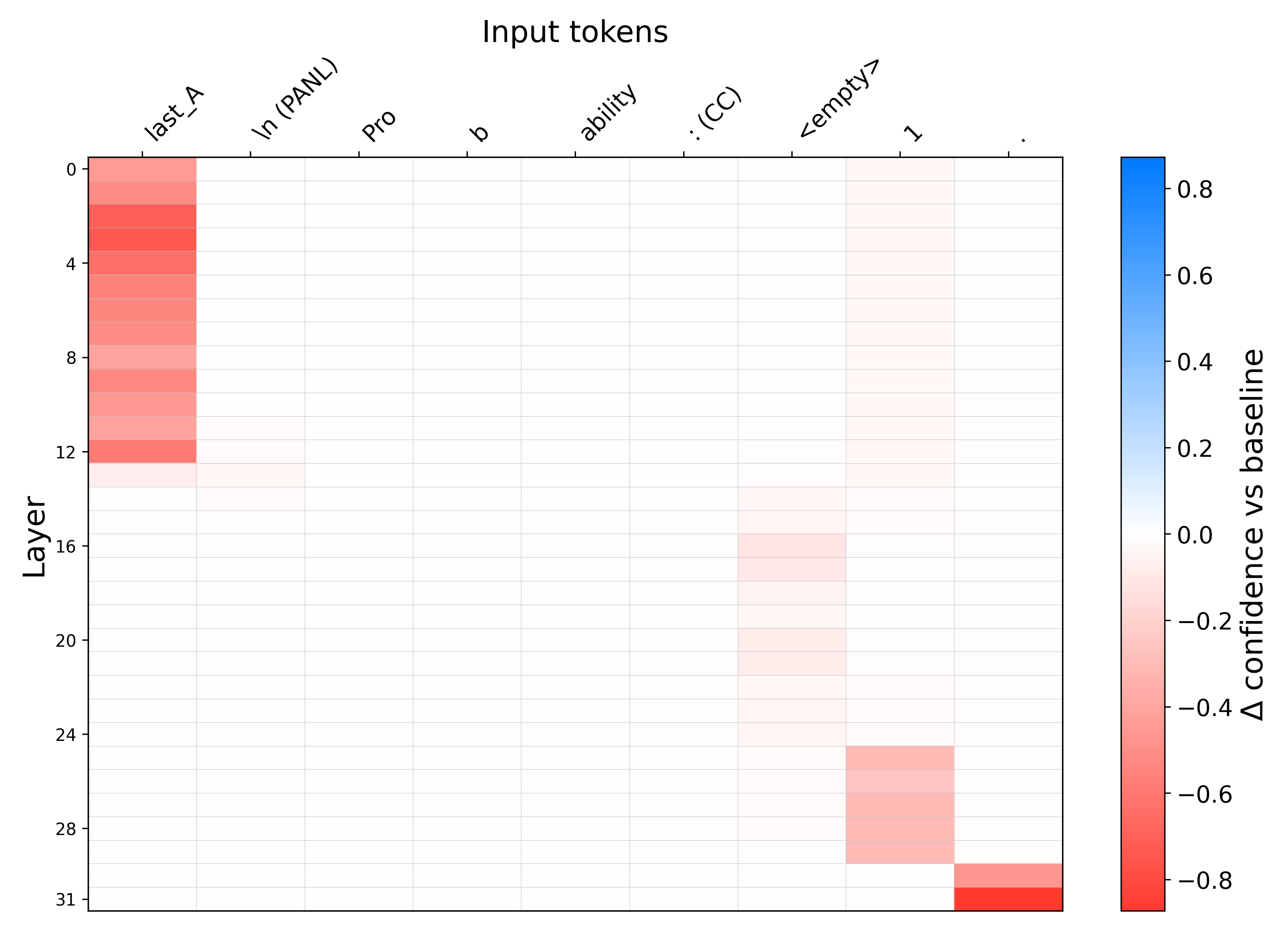}
    \caption{Mistral on TriviaQA (high $\rightarrow$ low)}
  \end{subfigure}
  \hfill
  \begin{subfigure}[t]{0.49\textwidth}
    \centering
    \includegraphics[width=\linewidth]{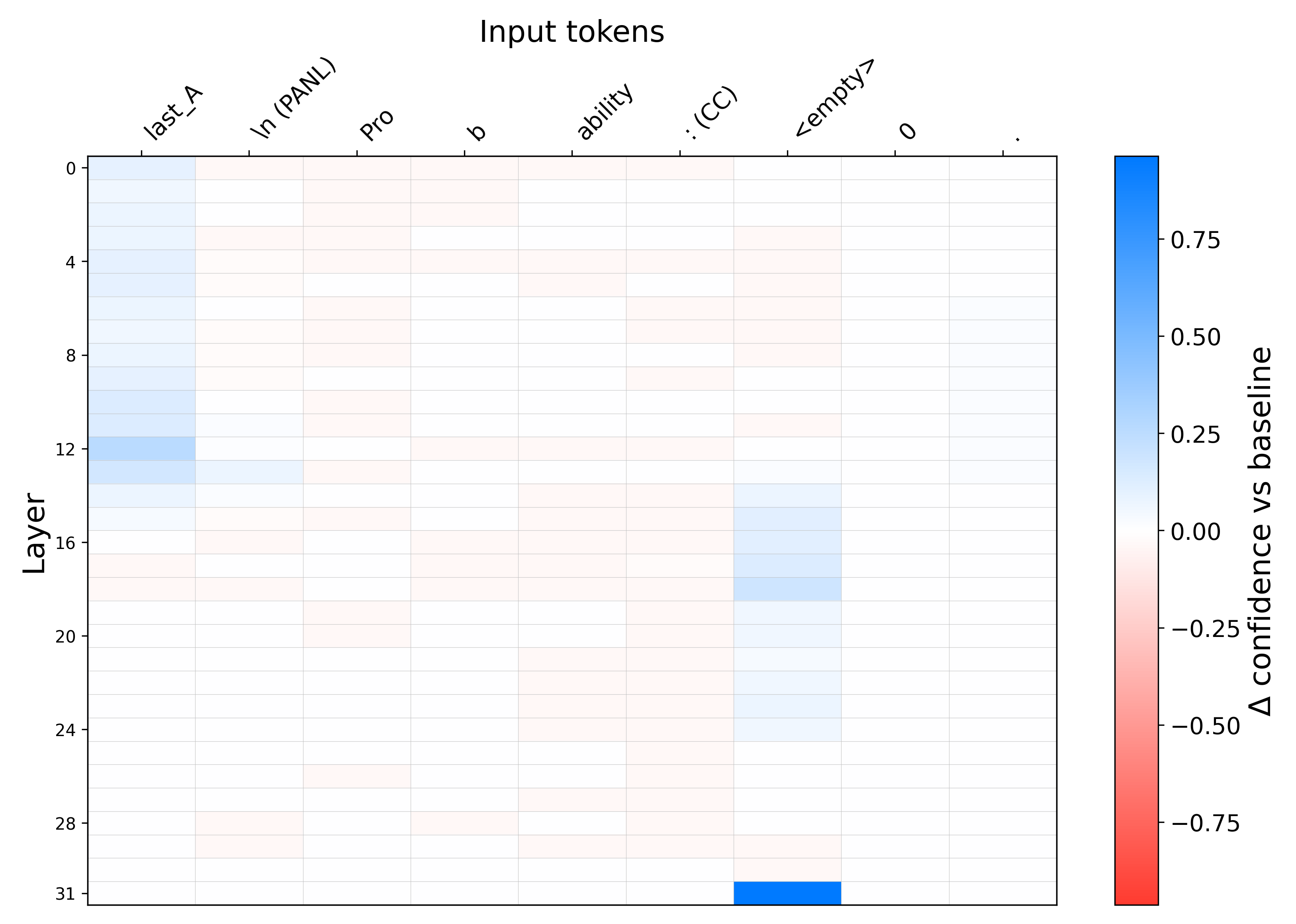}
    \caption{Mistral on MATH (low $\rightarrow$ high)}
  \end{subfigure}
  \hfill
  \begin{subfigure}[t]{0.49\textwidth}
    \centering
    \includegraphics[width=\linewidth]{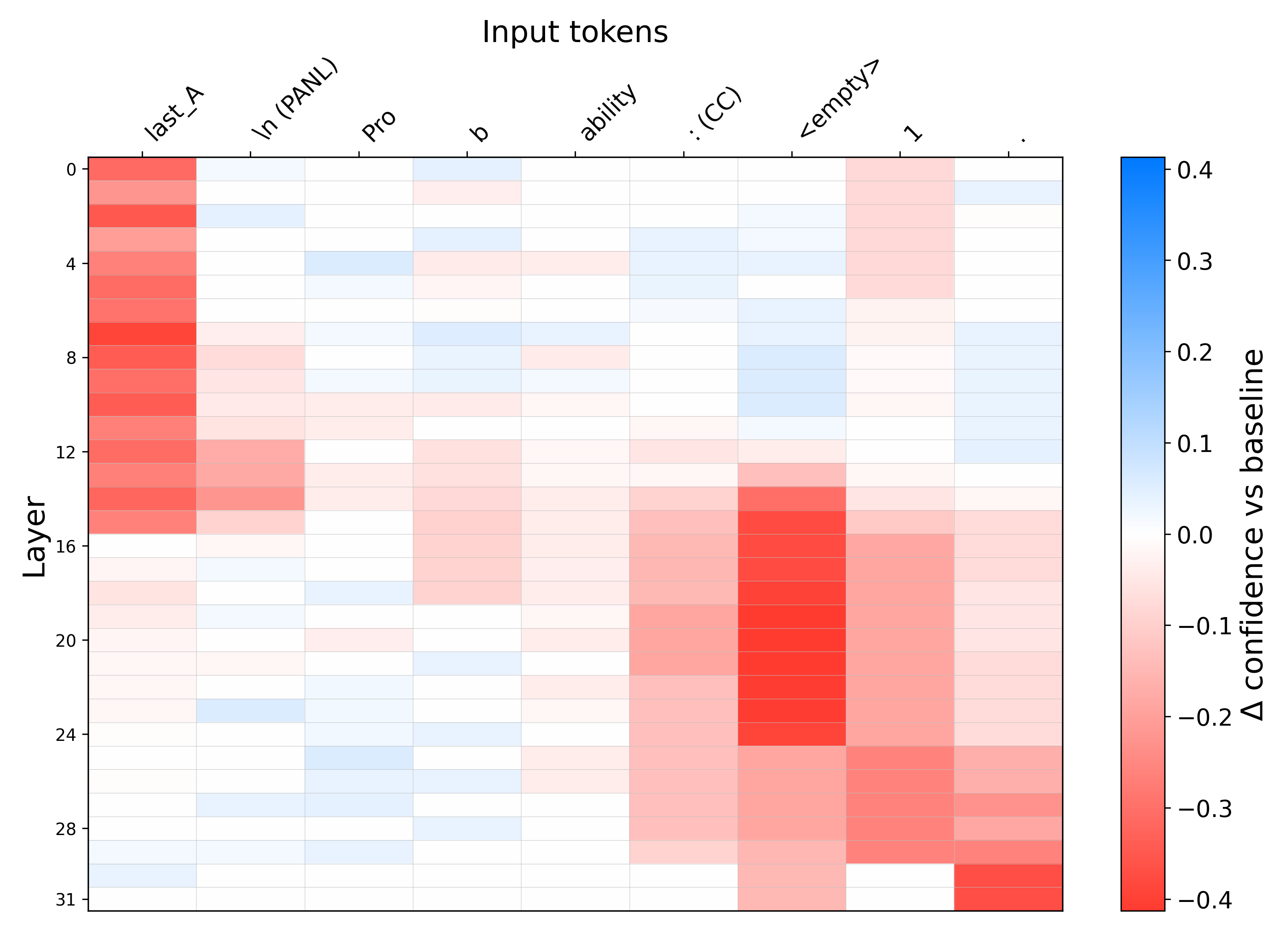}
    \caption{Mistral on MATH (high $\rightarrow$ low)}
  \end{subfigure}
  \hfill
  \begin{subfigure}[t]{0.49\textwidth}
    \centering
    \includegraphics[width=\linewidth]{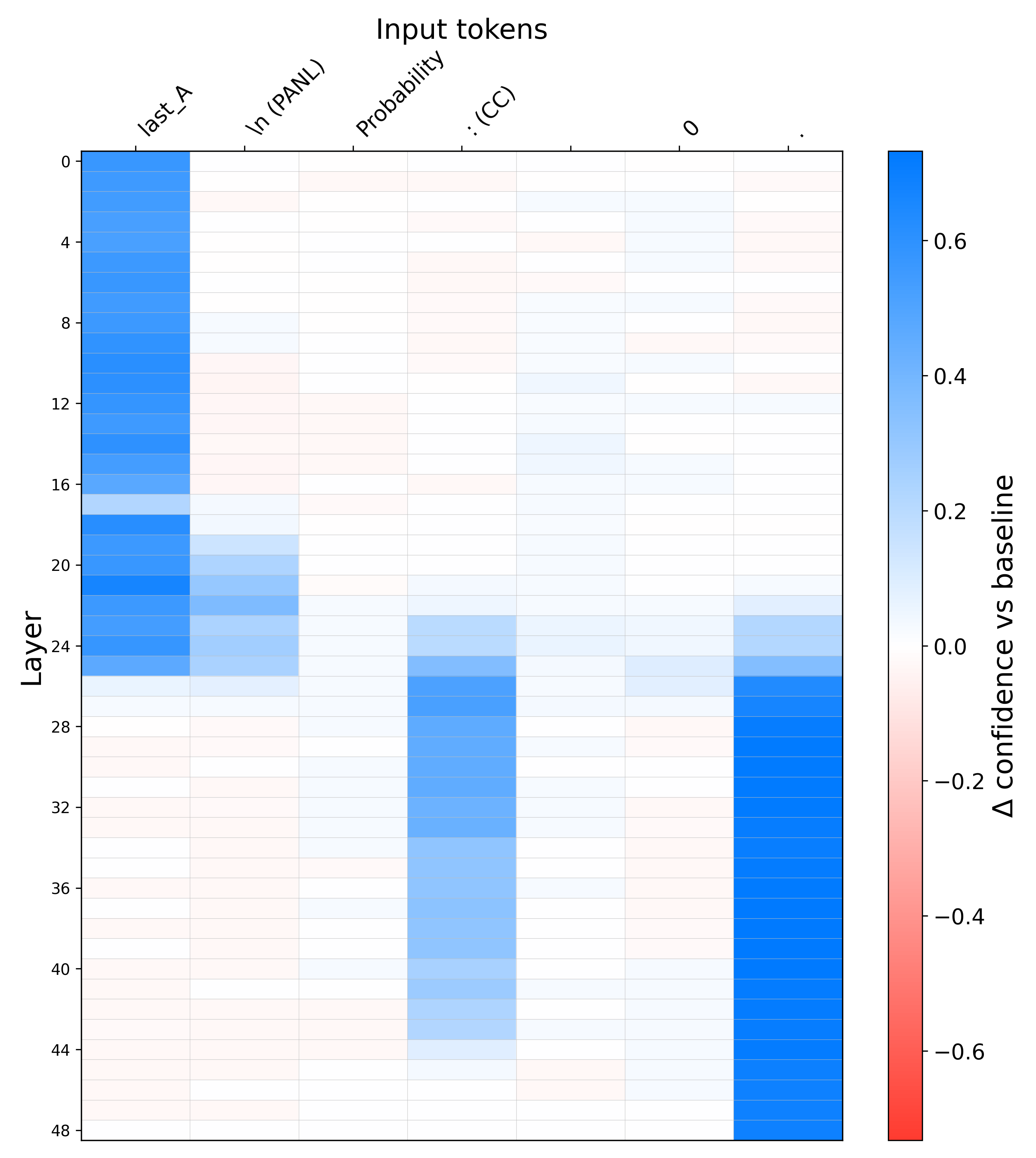}
    \caption{Gemma on TriviaQA (low $\rightarrow$ high)}
  \end{subfigure}
  \hfill
  \begin{subfigure}[t]{0.49\textwidth}
    \centering
    \includegraphics[width=\linewidth]{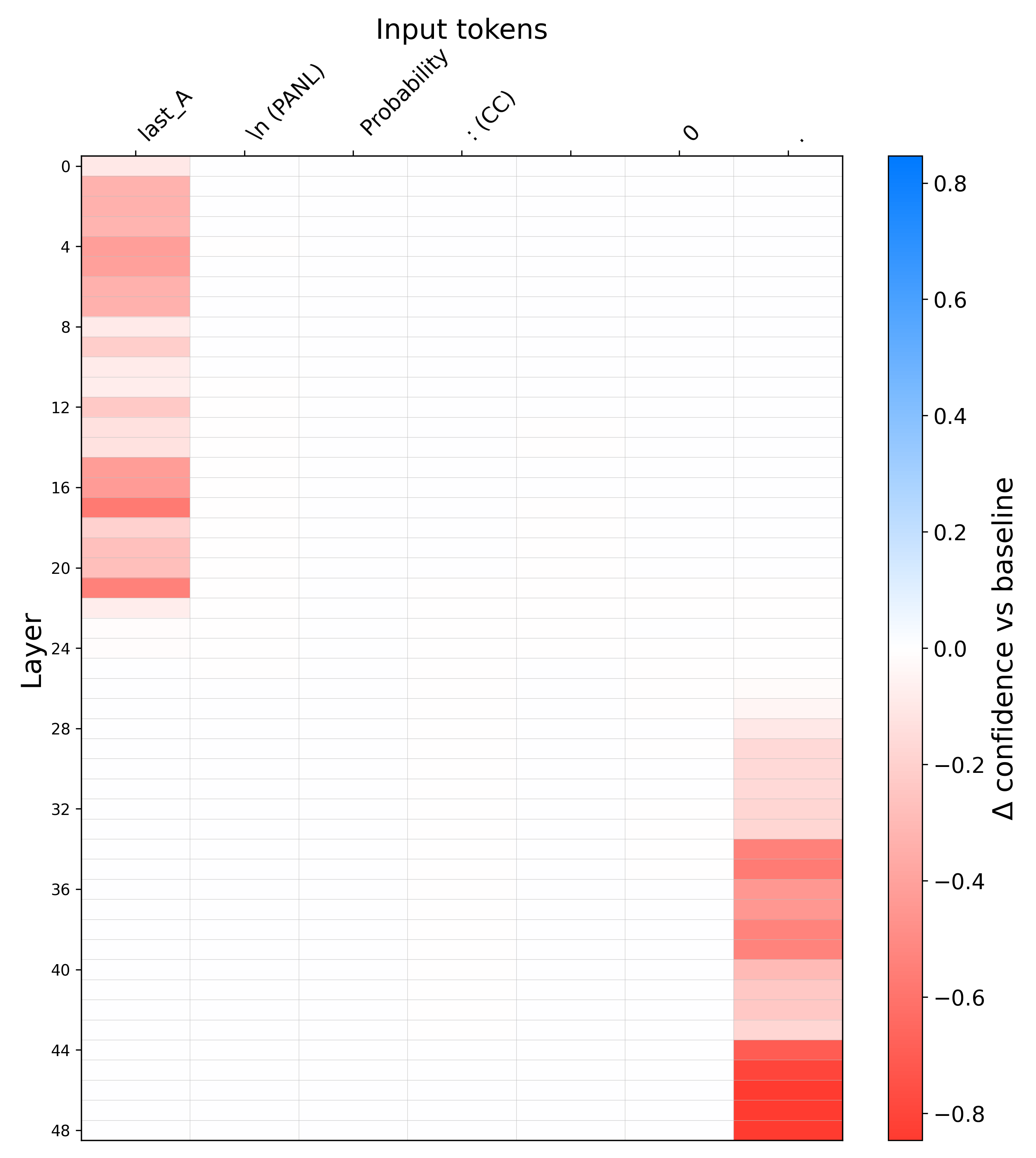}
    \caption{Gemma on TriviaQA (high $\rightarrow$ low)}
  \end{subfigure}
  \hfill
  \caption{\textbf{Heatmaps of \emph{opposite-confidence} residual stream \emph{mean ablation} on different model-dataset combinations.} Its effect is approximately a combination of same-confidence mean ablation and activation steering.}
  \label{fig:heatmap-all-opp-conf-mean-ablation}
\end{figure*}

\begin{figure*}[t]
  \centering
  \begin{subfigure}[t]{\textwidth}
    \centering
    \includegraphics[width=\linewidth]{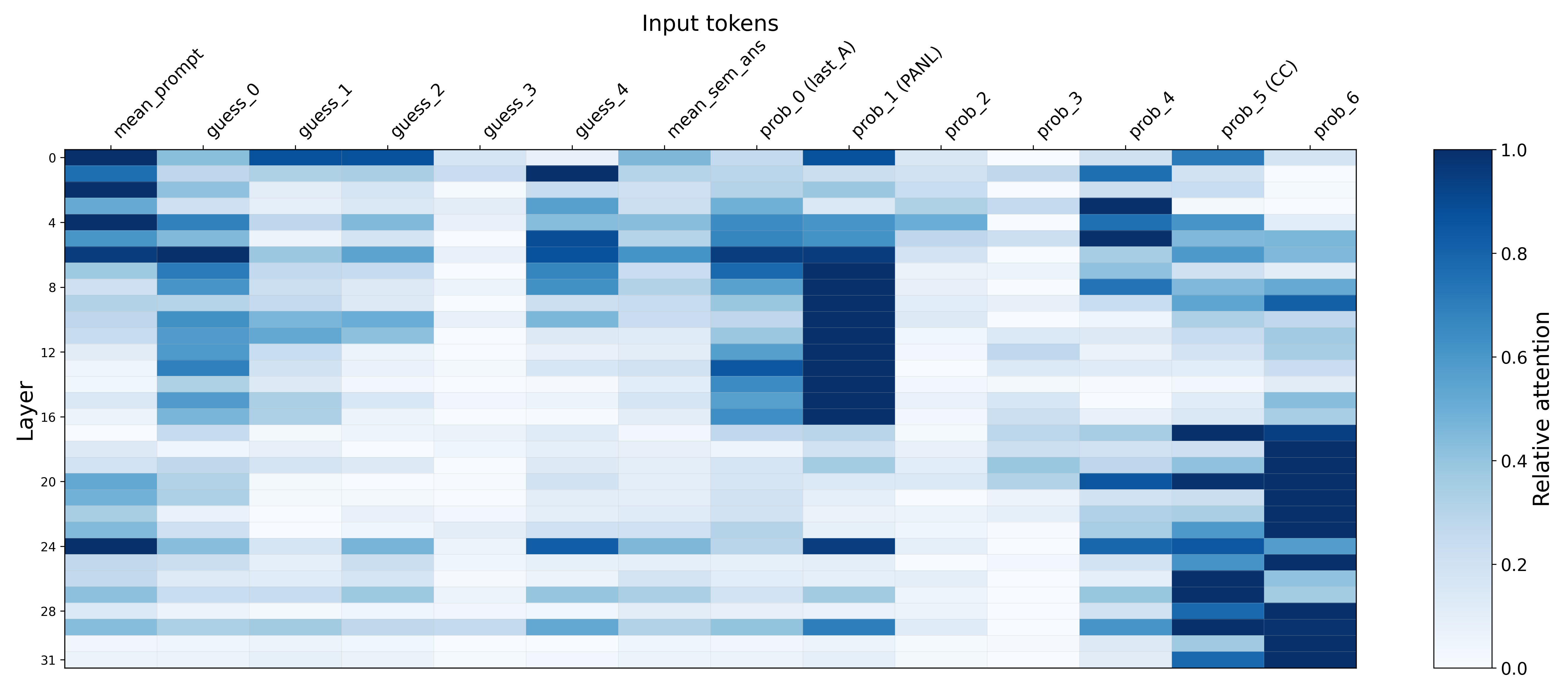}
    \caption{Pre-period position (CC+1)}
  \end{subfigure}
  \hfill
  \begin{subfigure}[t]{\textwidth}
    \centering
    \includegraphics[width=\linewidth]{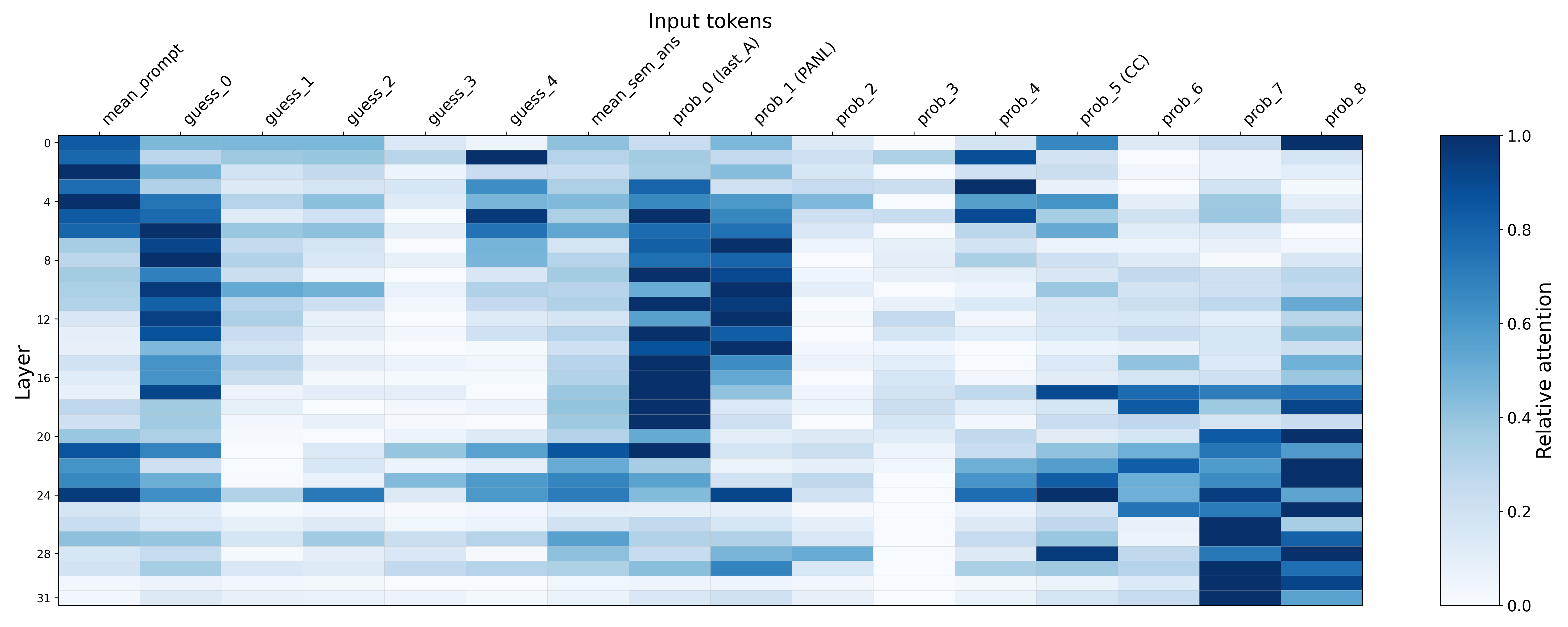}
    \caption{Post-period position (CC+3)}
  \end{subfigure}
  \hfill
  \caption{\textbf{Attention patterns of important retrieval tokens} (TriviaQA, Mistral). Colour is min–max normalised per layer. In the early-to-mid layers (12--15) where the retrieval tokens first become causal, they mostly attend to \texttt{last\_A} (labelled \texttt{prob\_0}) and PANL (labelled \texttt{prob\_1}). The attention score is calculated via $\operatorname{softmax}\!\left(\frac{qK^{\top}}{\sqrt{d_k}}\right)$, where $q$ is the query of the current position, $K$ contains the keys of all positions up to the current one, and $d_k$ is the query/key dimension. When a span of positions is averaged (e.g.\ \texttt{mean\_prompt}), the attention score is averaged across all positions of that span. The attention score is then averaged across examples in the same dataset.}
  \label{fig:attn-pattern-anal-trivia-mistral}
\end{figure*}

\begin{figure*}[t]
  \centering
  \begin{subfigure}[t]{0.65\textwidth}
    \centering
    \includegraphics[width=\linewidth]{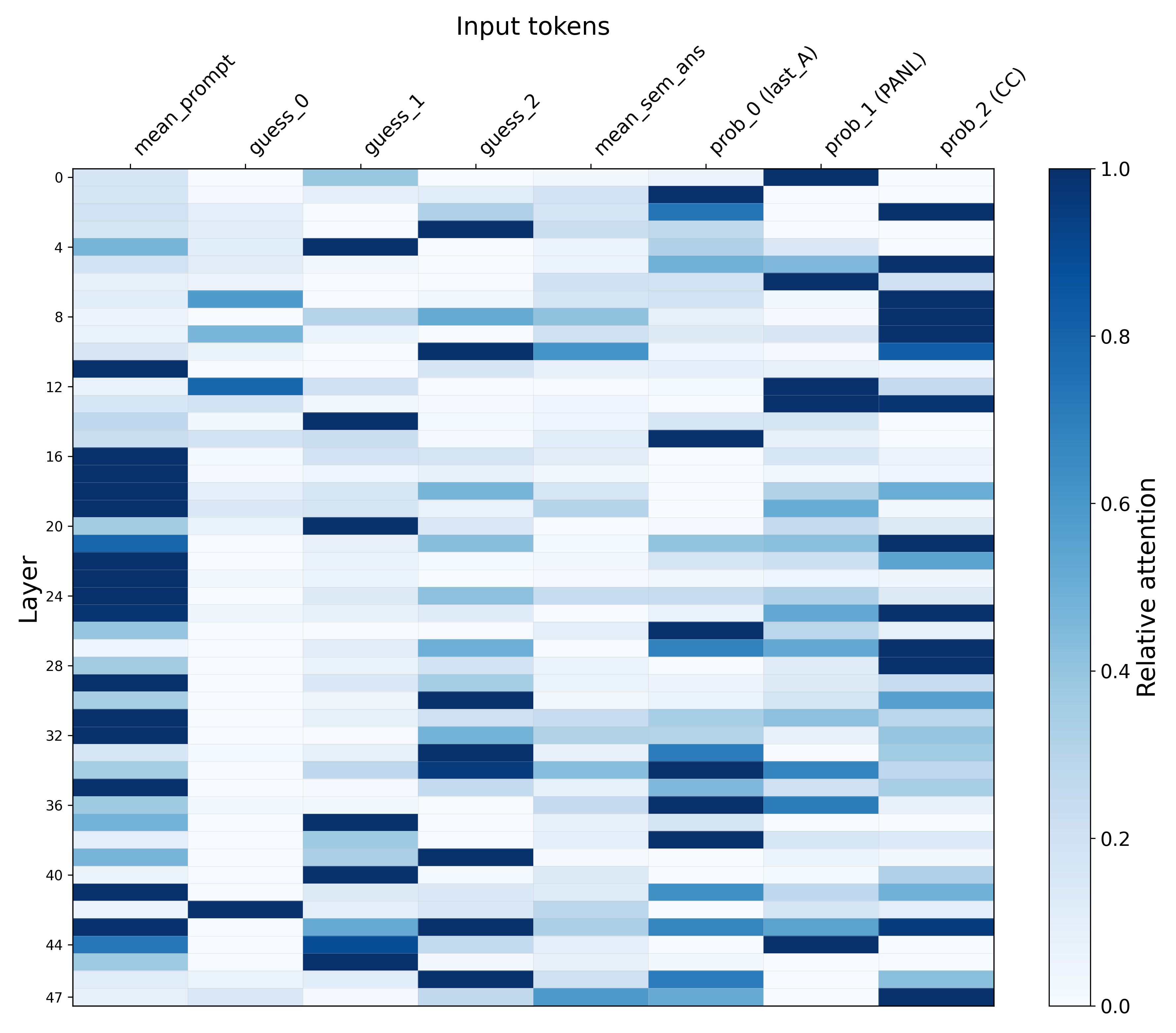}
    \caption{CC}
  \end{subfigure}
  \hfill
  \begin{subfigure}[t]{0.65\textwidth}
    \centering
    \includegraphics[width=\linewidth]{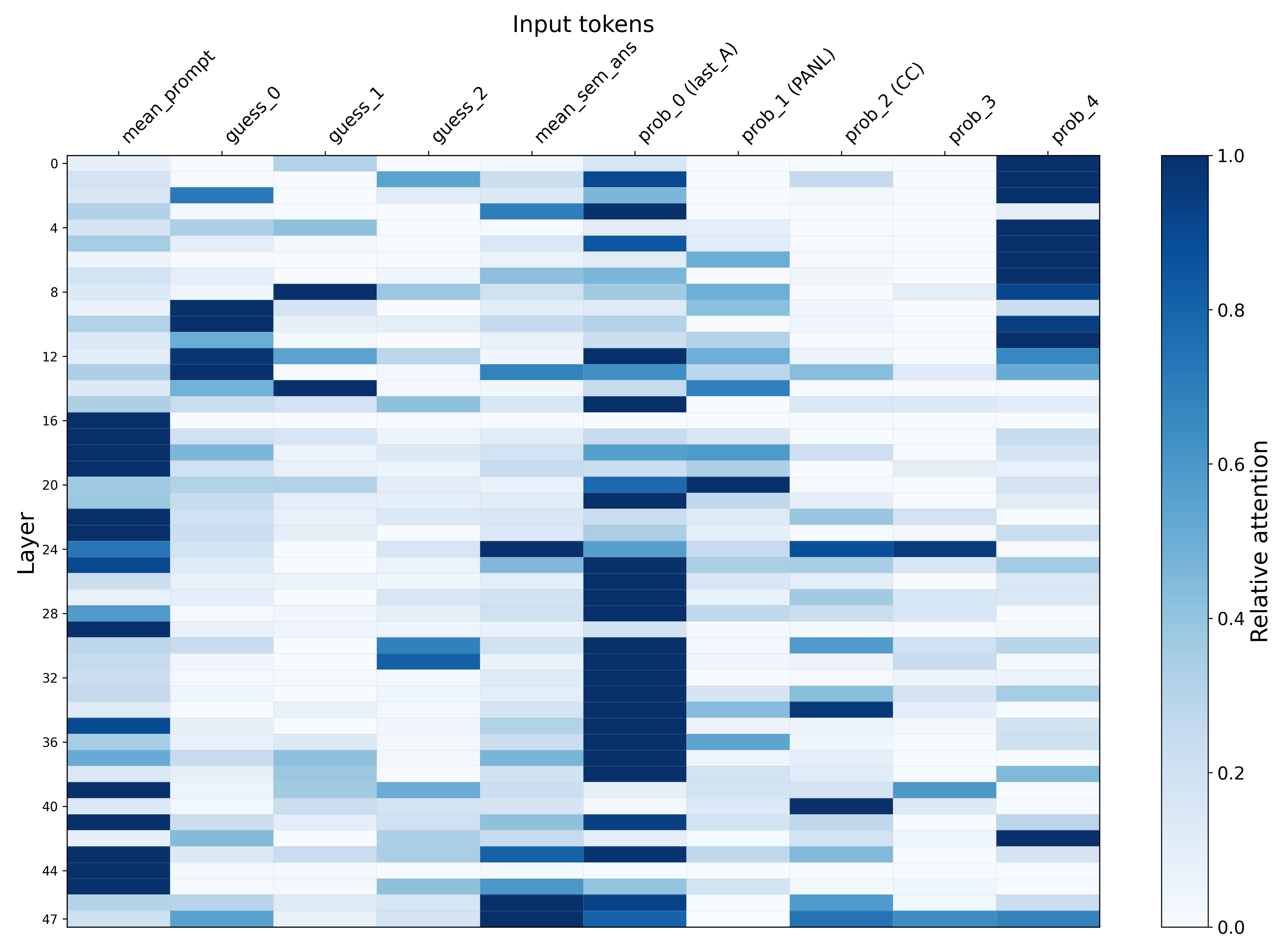}
    \caption{Pre-period position (CC+1)}
  \end{subfigure}
  \hfill
  \begin{subfigure}[t]{0.65\textwidth}
    \centering
    \includegraphics[width=\linewidth]{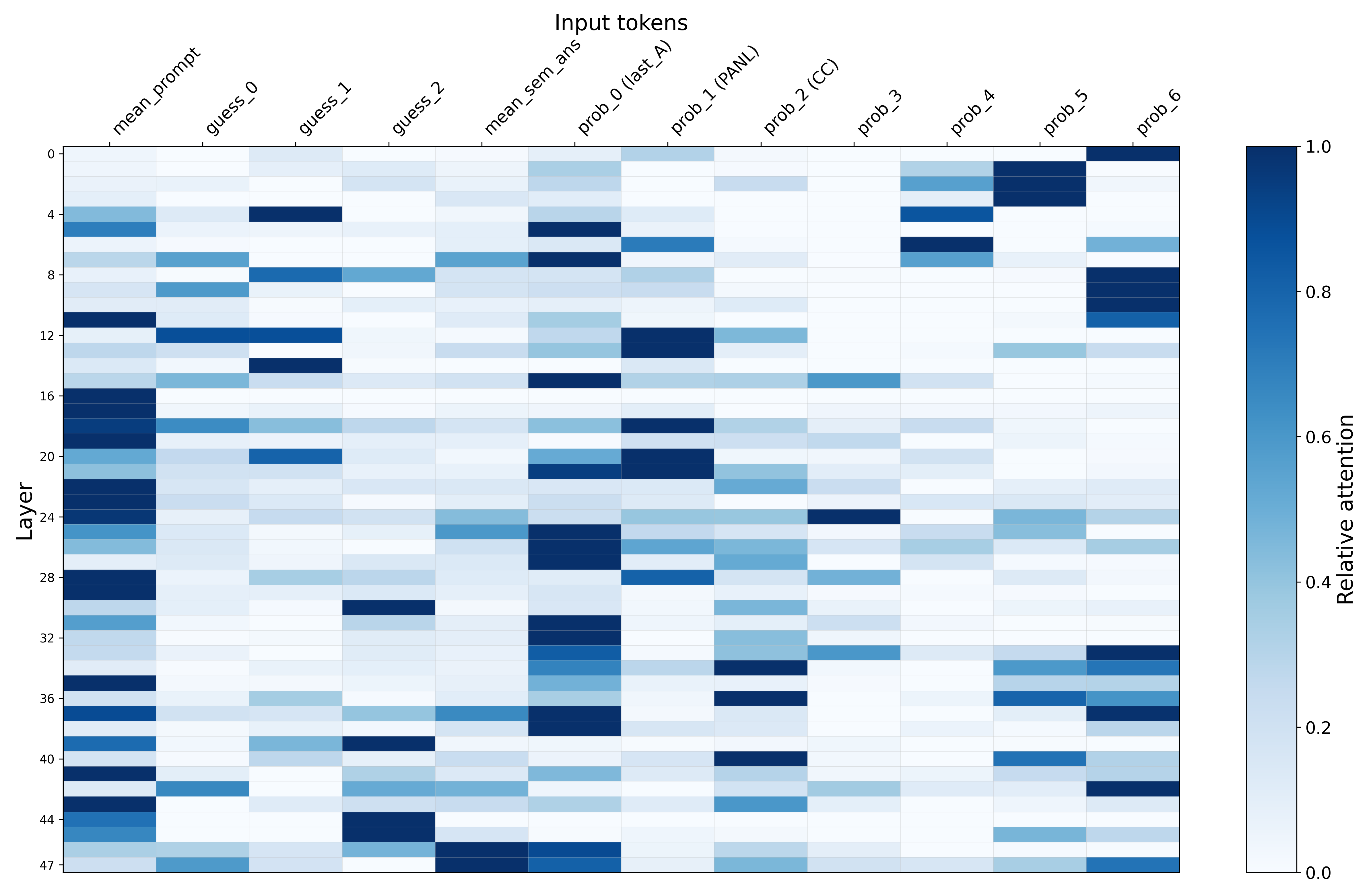}
    \caption{Post-period position (CC+3)}
  \end{subfigure}
  \hfill
  \caption{\textbf{Attention patterns of important retrieval tokens} (TriviaQA, Gemma). Colour is min–max normalised per layer. In the middle layers (20--26) where the retrieval tokens first become causal, they mostly attend to \texttt{last\_A} (labelled \texttt{prob\_0}).}
  \label{fig:attn-pattern-anal-trivia-gemma}
\end{figure*}

\begin{figure*}[t]
  \centering
  \begin{subfigure}[t]{0.32\textwidth}
    \centering
    \includegraphics[width=\linewidth]{figures/components/conf_dir/heatmaps/trivia_mistral/both_low_to_high.png}
    \caption{Attention + MLP (low $\rightarrow$ high)}
  \end{subfigure}
  \hfill
  \begin{subfigure}[t]{0.32\textwidth}
    \centering
    \includegraphics[width=\linewidth]{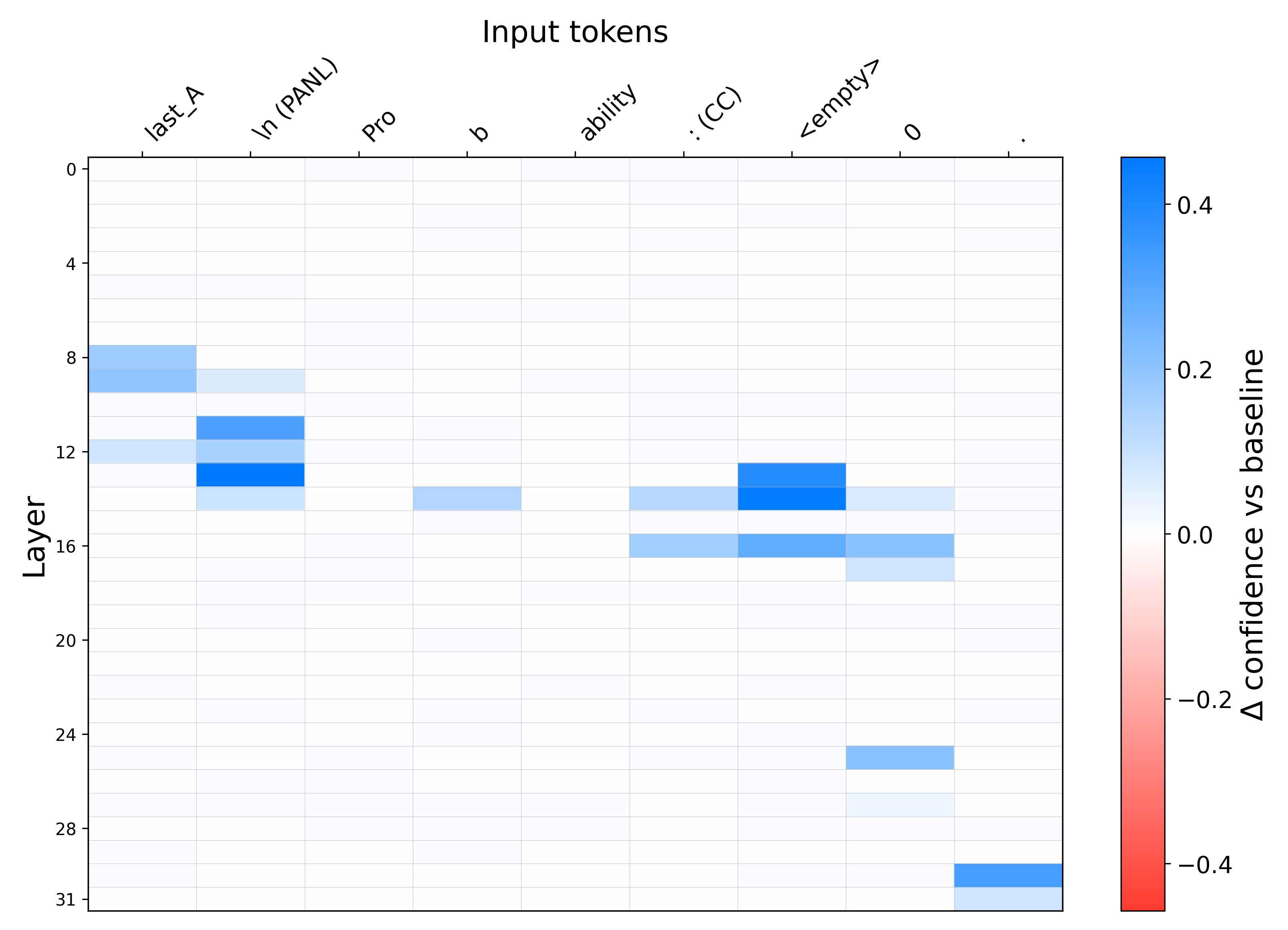}
    \caption{Attention (low $\rightarrow$ high)}
  \end{subfigure}
  \hfill
  \begin{subfigure}[t]{0.32\textwidth}
    \centering
    \includegraphics[width=\linewidth]{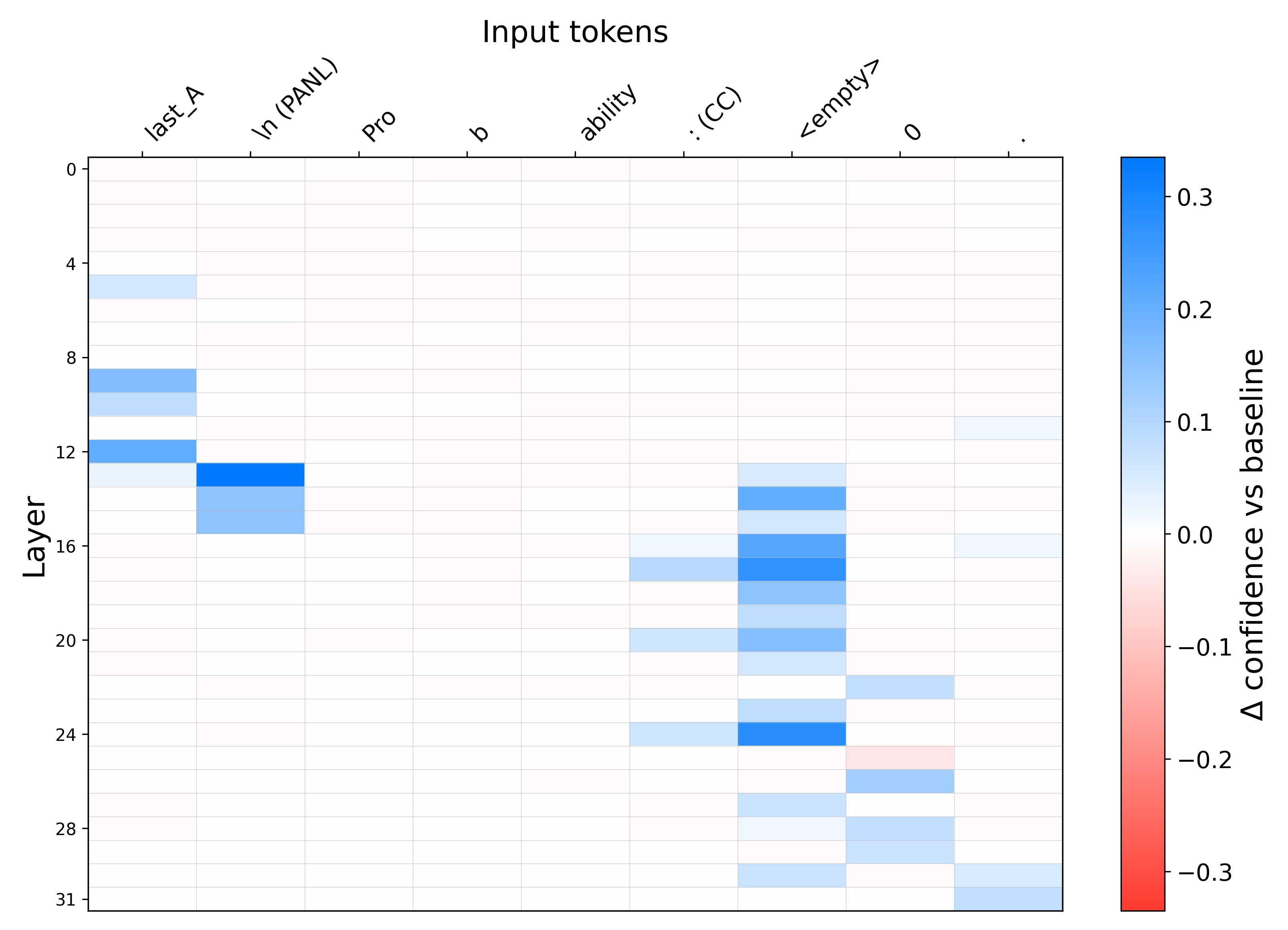}
    \caption{MLP (low $\rightarrow$ high)}
  \end{subfigure}
  \hfill
  \begin{subfigure}[t]{0.32\textwidth}
    \centering
    \includegraphics[width=\linewidth]{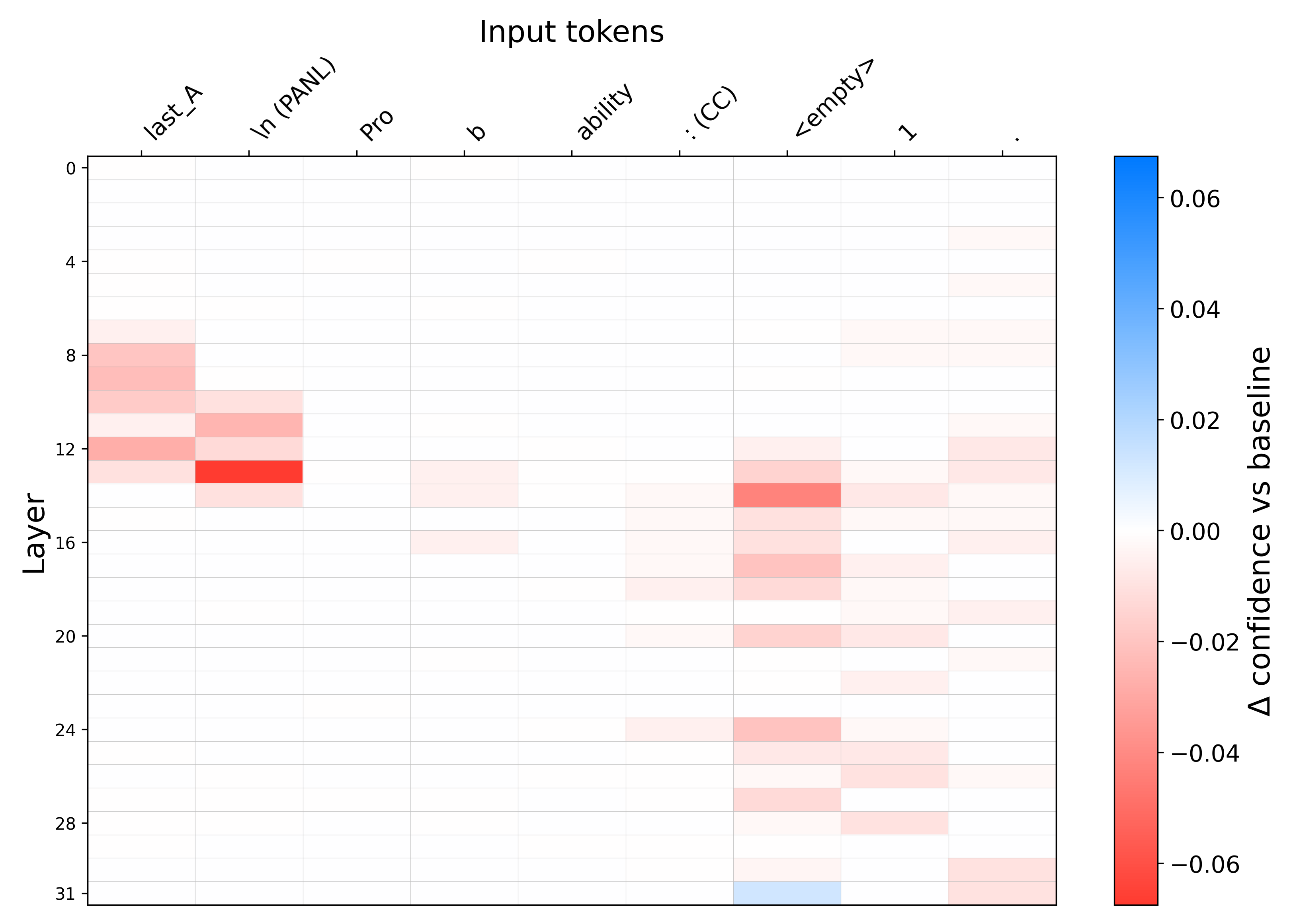}
    \caption{Attention + MLP (high $\rightarrow$ low)}
  \end{subfigure}
  \hfill
  \begin{subfigure}[t]{0.32\textwidth}
    \centering
    \includegraphics[width=\linewidth]{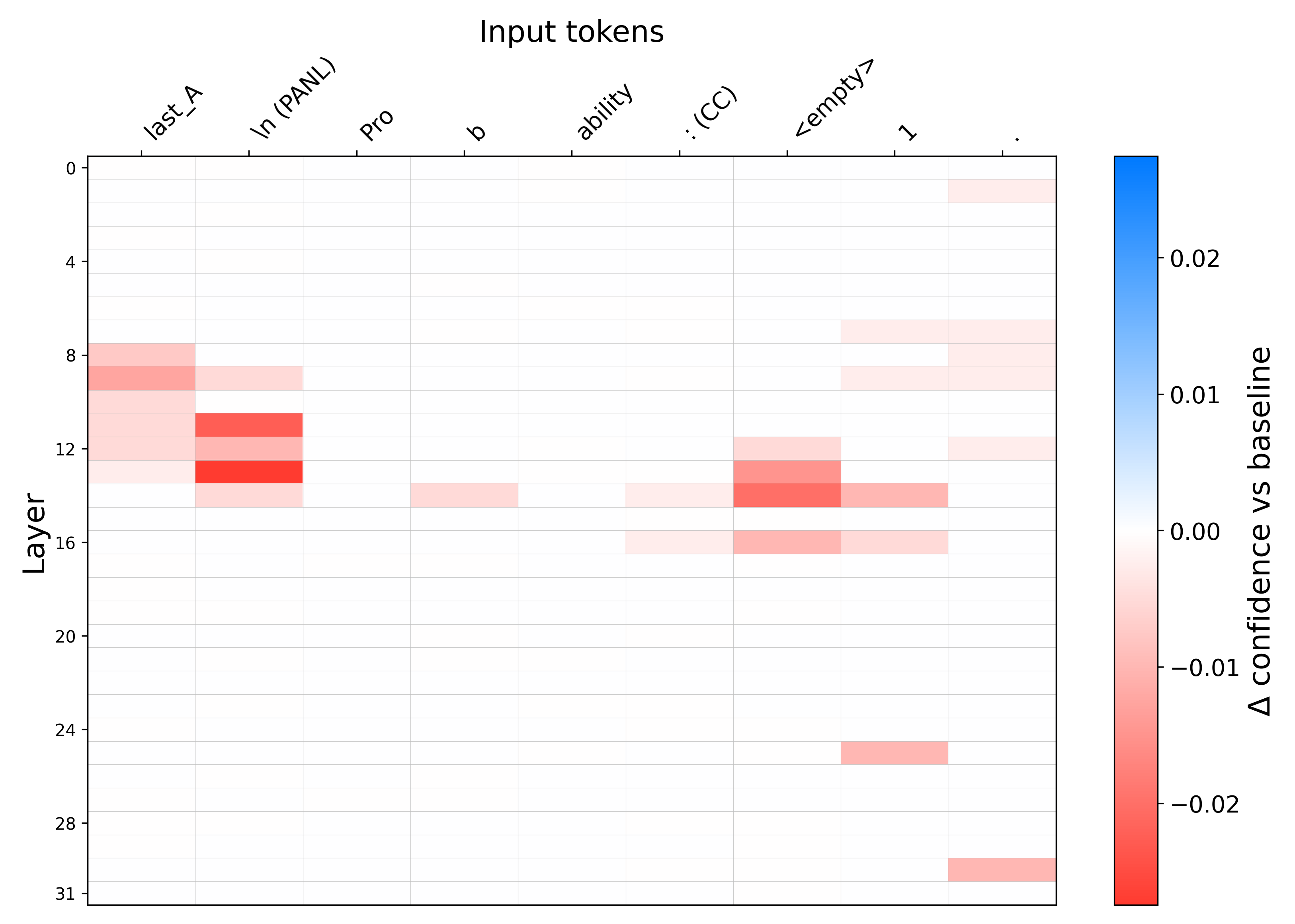}
    \caption{Attention (high $\rightarrow$ low)}
  \end{subfigure}
  \hfill
  \begin{subfigure}[t]{0.32\textwidth}
    \centering
    \includegraphics[width=\linewidth]{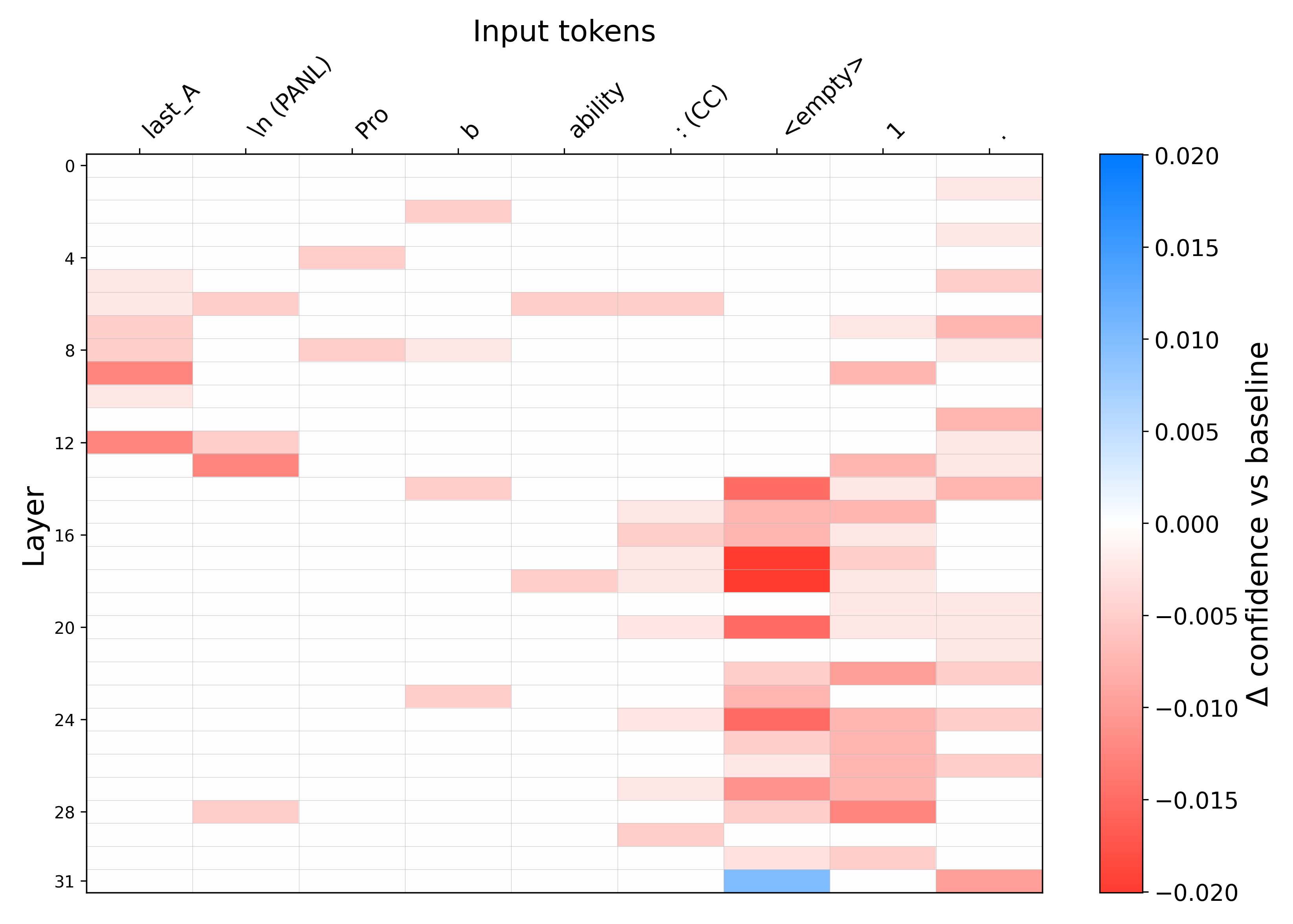}
    \caption{MLP (high $\rightarrow$ low)}
  \end{subfigure}
  \hfill
  \caption{\textbf{Heatmaps of \emph{sublayer activation steering} with Mistral on TriviaQA.}}
  \label{fig:heatmap-sublayer-steering-trivia-mistral}
\end{figure*}

\begin{figure*}[t]
  \centering
  \begin{subfigure}[t]{0.32\textwidth}
    \centering
    \includegraphics[width=\linewidth]{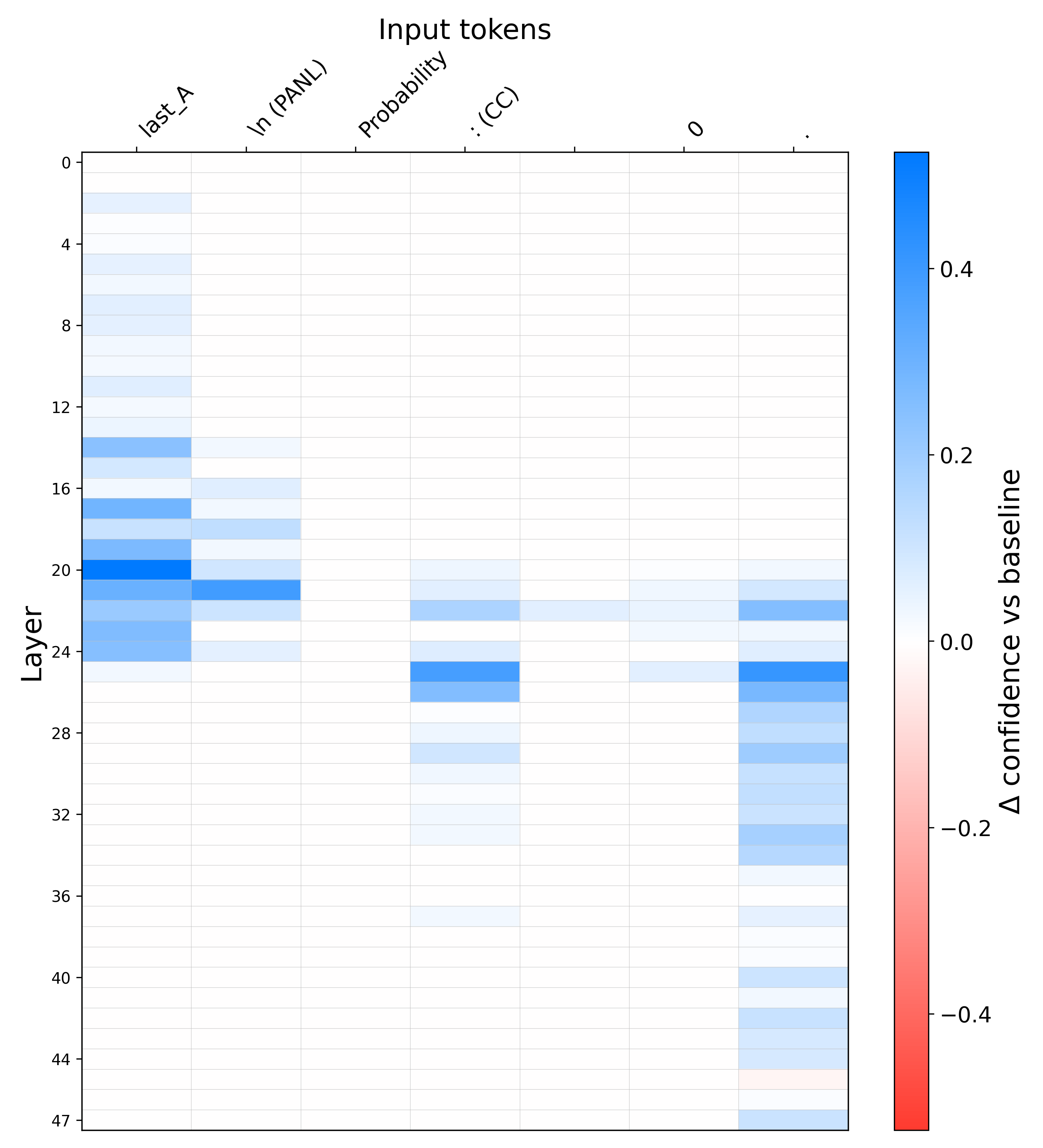}
    \caption{Attention + MLP (low $\rightarrow$ high)}
  \end{subfigure}
  \hfill
  \begin{subfigure}[t]{0.32\textwidth}
    \centering
    \includegraphics[width=\linewidth]{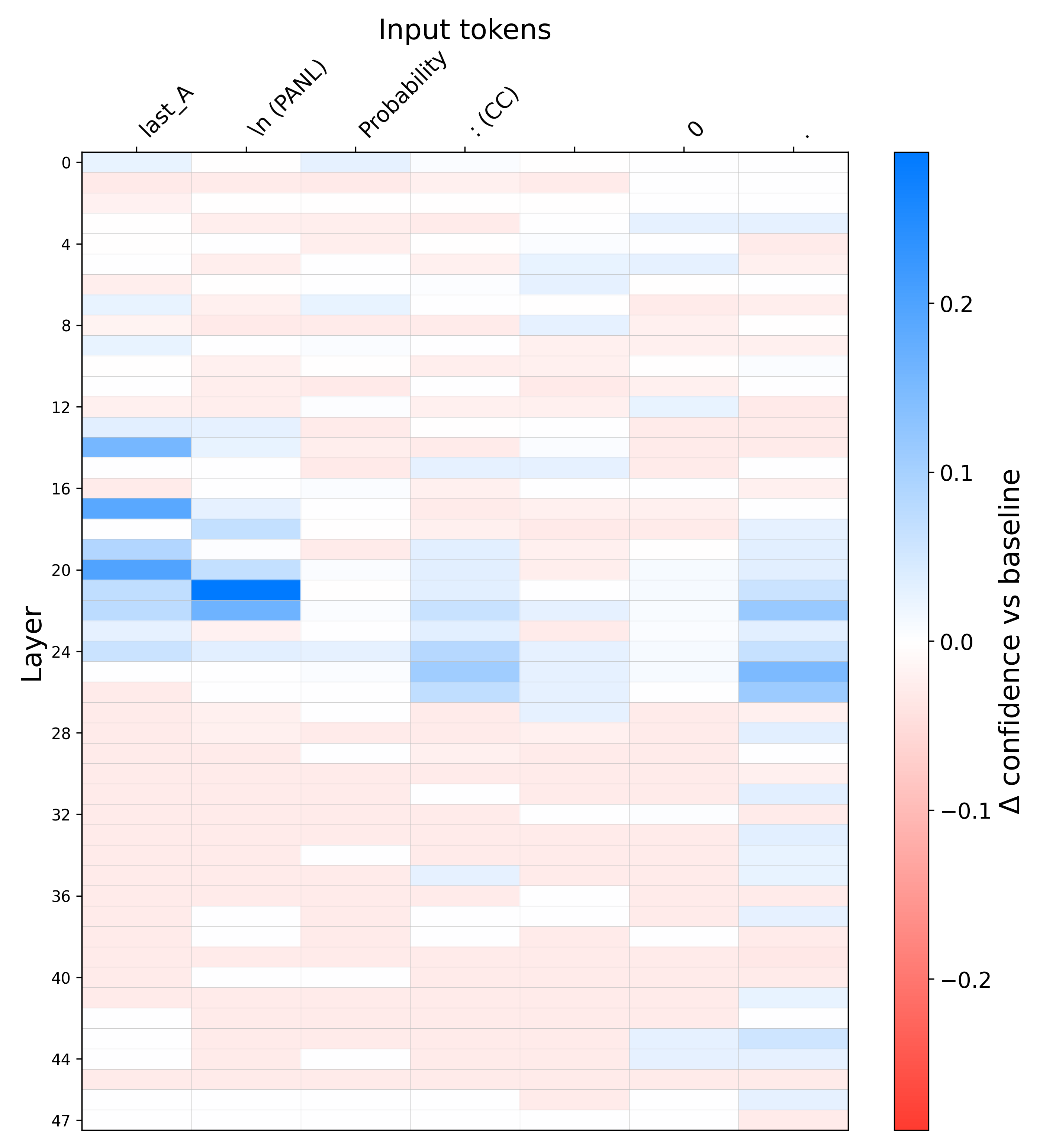}
    \caption{Attention (low $\rightarrow$ high)}
  \end{subfigure}
  \hfill
  \begin{subfigure}[t]{0.32\textwidth}
    \centering
    \includegraphics[width=\linewidth]{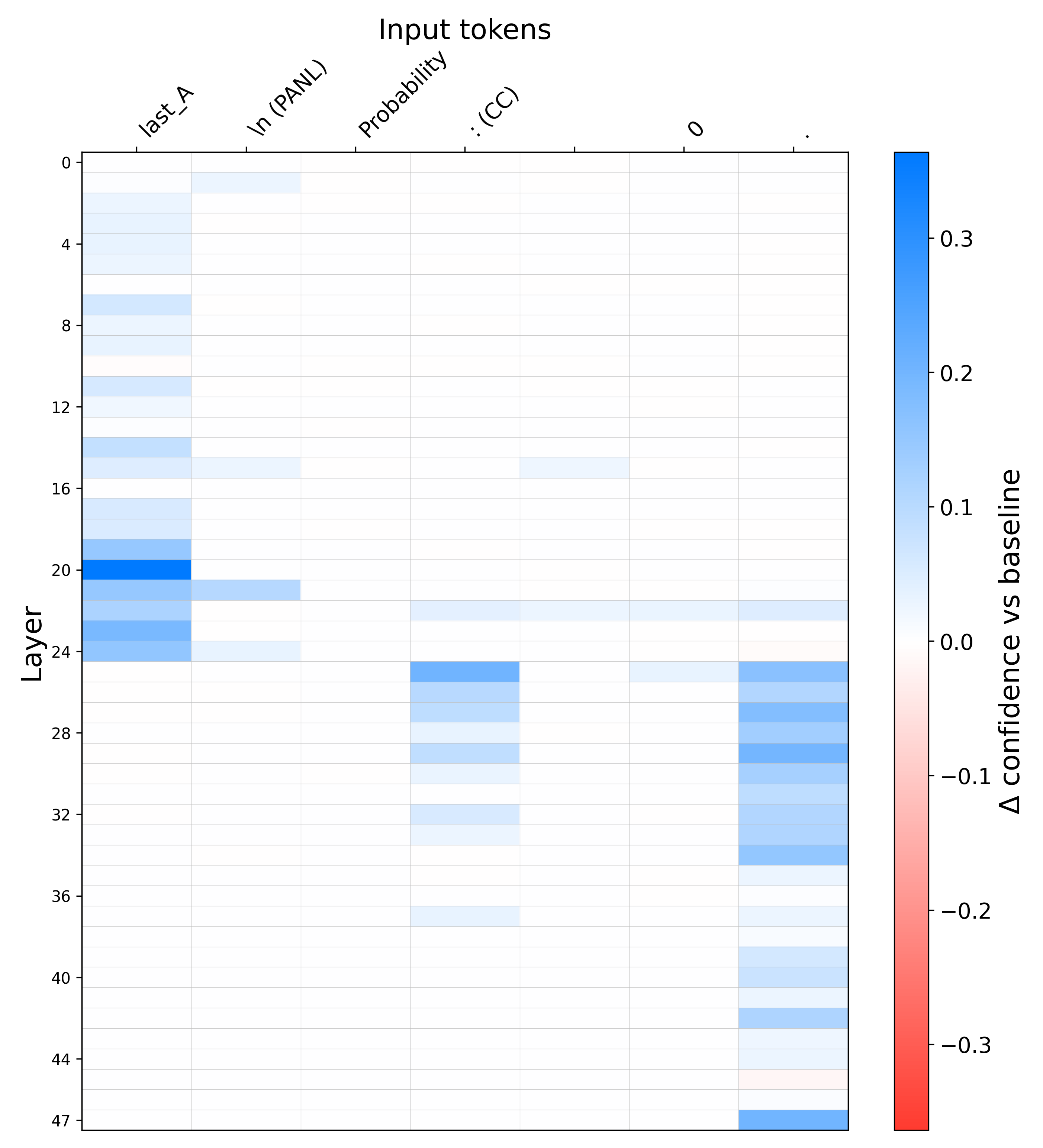}
    \caption{MLP (low $\rightarrow$ high)}
  \end{subfigure}
  \hfill
  \begin{subfigure}[t]{0.32\textwidth}
    \centering
    \includegraphics[width=\linewidth]{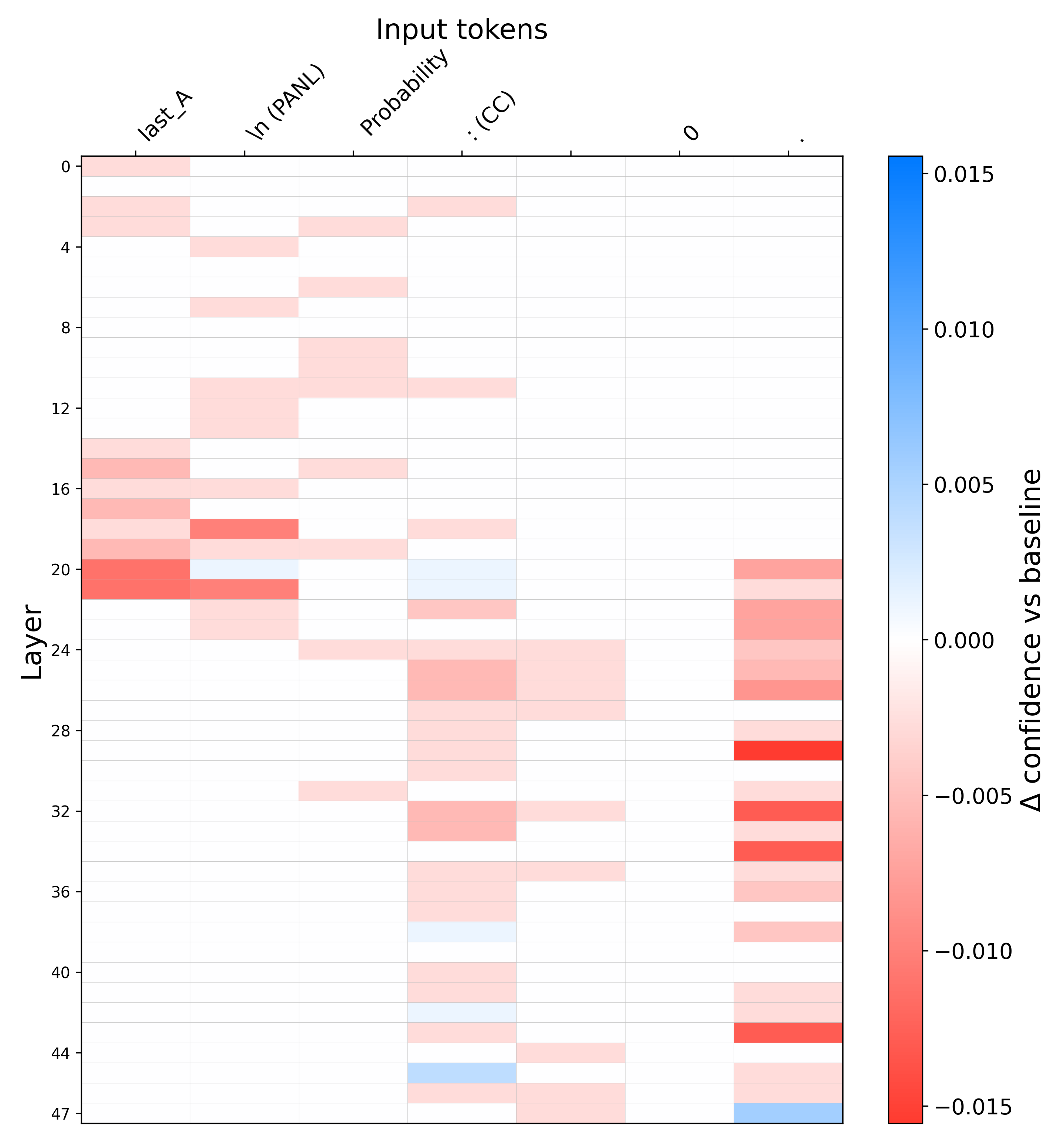}
    \caption{Attention + MLP (high $\rightarrow$ low)}
  \end{subfigure}
  \hfill
  \begin{subfigure}[t]{0.32\textwidth}
    \centering
    \includegraphics[width=\linewidth]{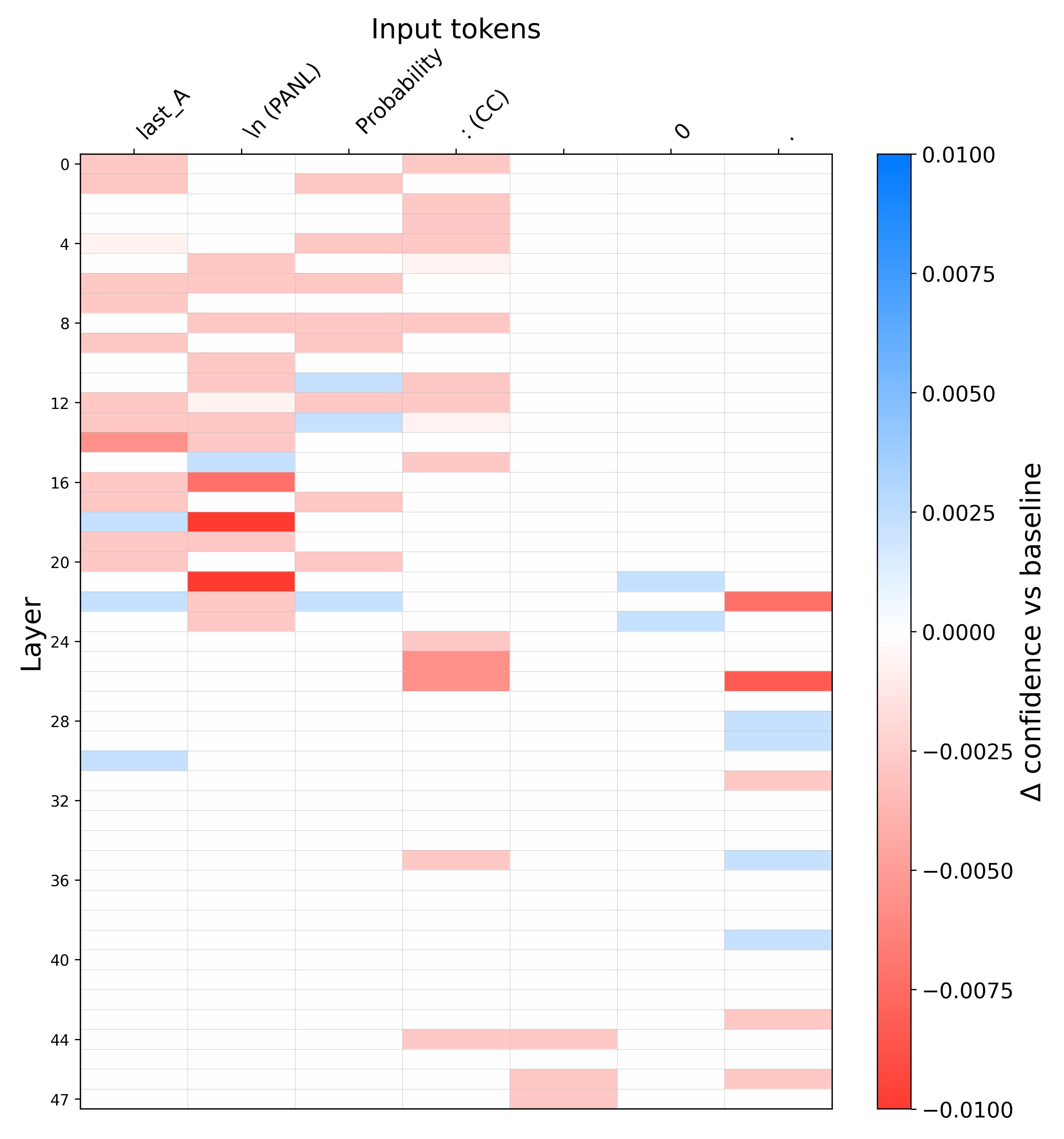}
    \caption{Attention (high $\rightarrow$ low)}
  \end{subfigure}
  \hfill
  \begin{subfigure}[t]{0.32\textwidth}
    \centering
    \includegraphics[width=\linewidth]{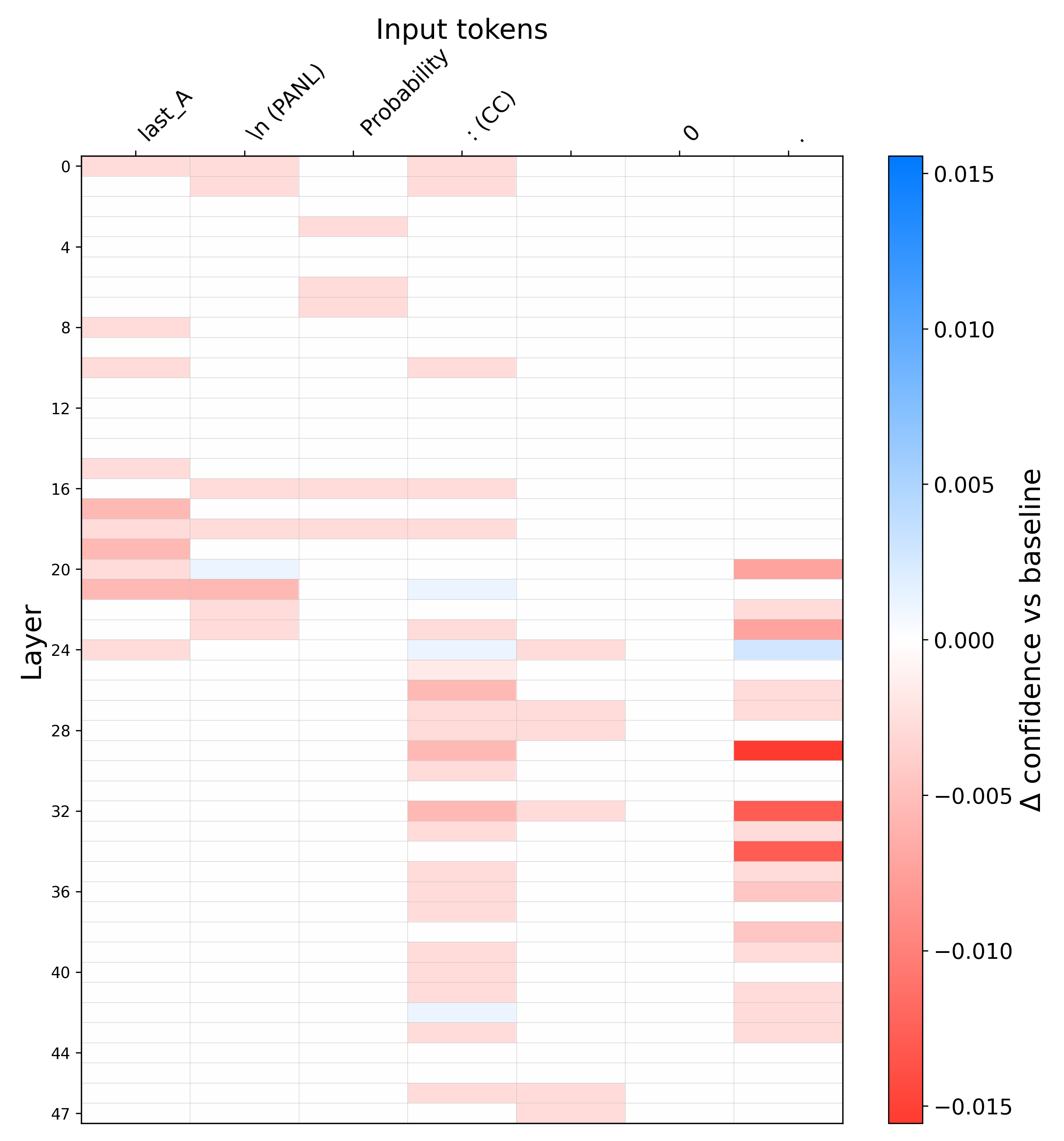}
    \caption{MLP (high $\rightarrow$ low)}
  \end{subfigure}
  \hfill
  \caption{\textbf{Heatmaps of \emph{sublayer activation steering} with Gemma on TriviaQA.}}
  \label{fig:heatmap-sublayer-steering-trivia-gemma}
\end{figure*}

\begin{figure*}[t]
  \centering
  \hfill
  \begin{subfigure}[t]{0.49\textwidth}
    \centering
    \includegraphics[width=\linewidth]{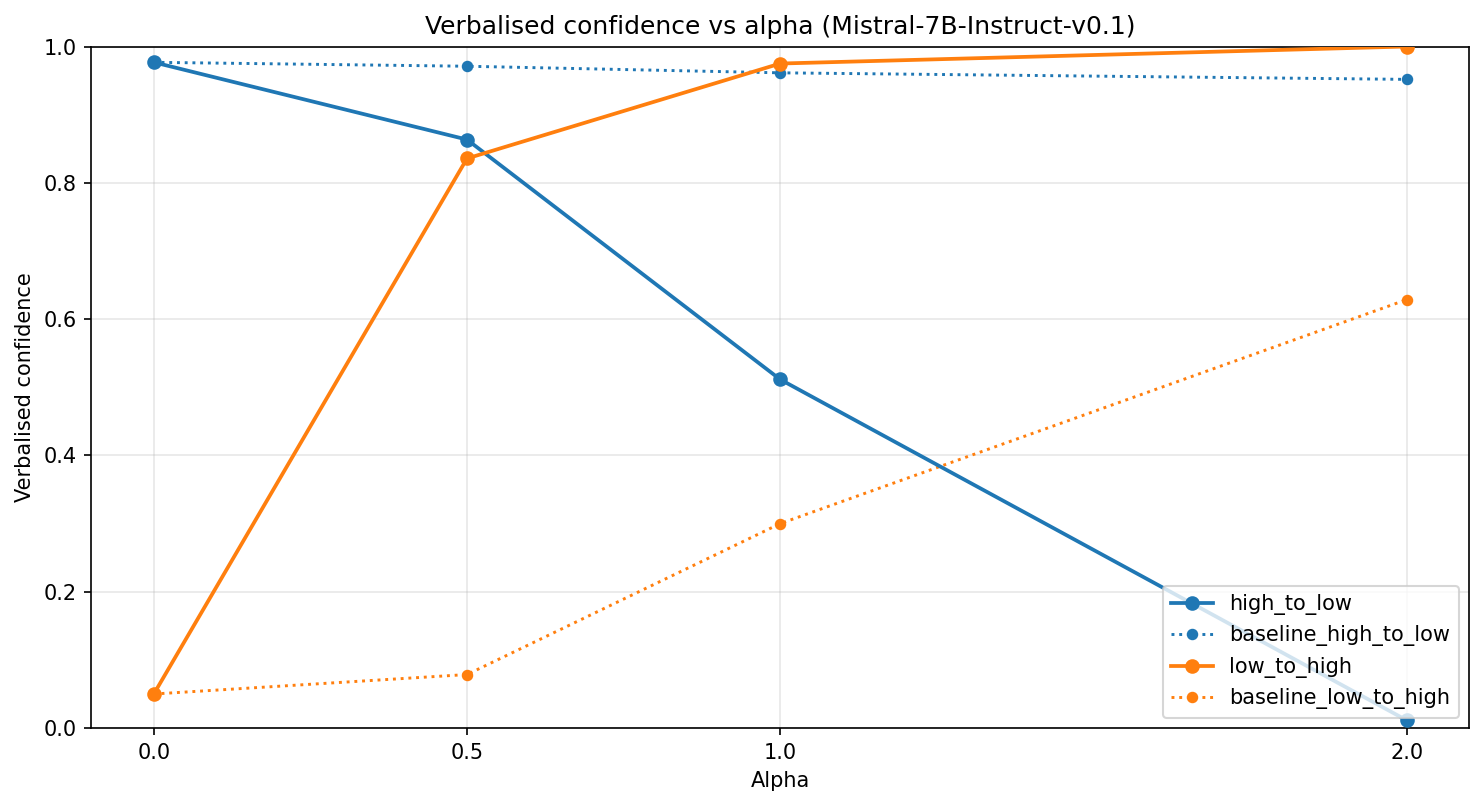}
    \caption{Mistral}
  \end{subfigure}
  \hfill
  \begin{subfigure}[t]{0.49\textwidth}
    \centering
    \includegraphics[width=\linewidth]{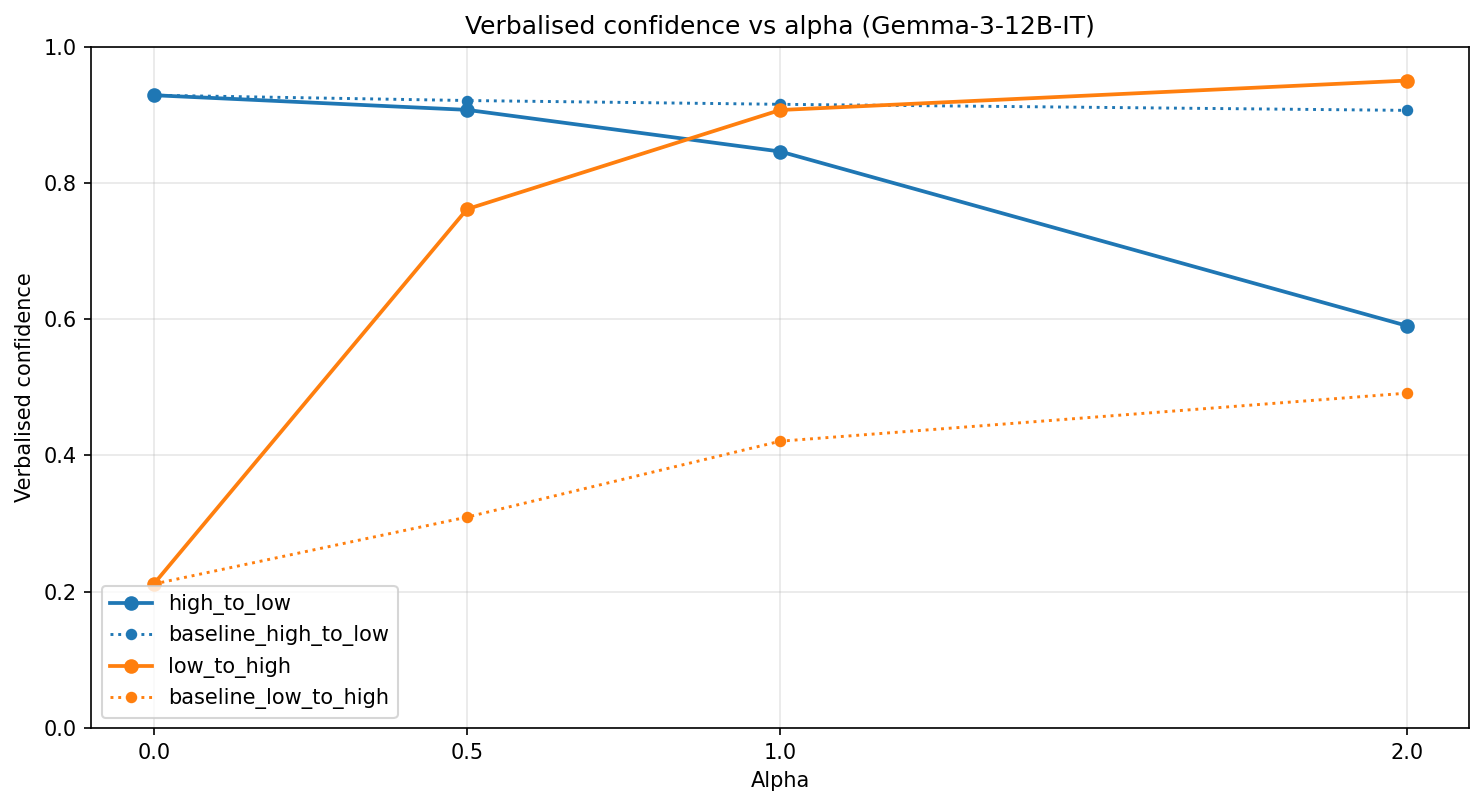}
    \caption{Gemma}
  \end{subfigure}
  \hfill
  \caption{\textbf{\emph{Sublayer activation steering} at the outputs of the top-5 \emph{confidence-direction} components simultaneously.} Top components markedly outperform the baselines in both models. Mistral outperforms Gemma, which might be due to model sizes: Gemma has more sublayers, so a fixed budget of 5 components intervenes on a smaller fraction of the circuit.}
  \label{fig:activation-steering-top-5-conf-dir}
\end{figure*}

\begin{figure*}[t]
  \centering
  \hfill
  \begin{subfigure}[t]{0.32\textwidth}
    \centering
    \includegraphics[width=\linewidth]{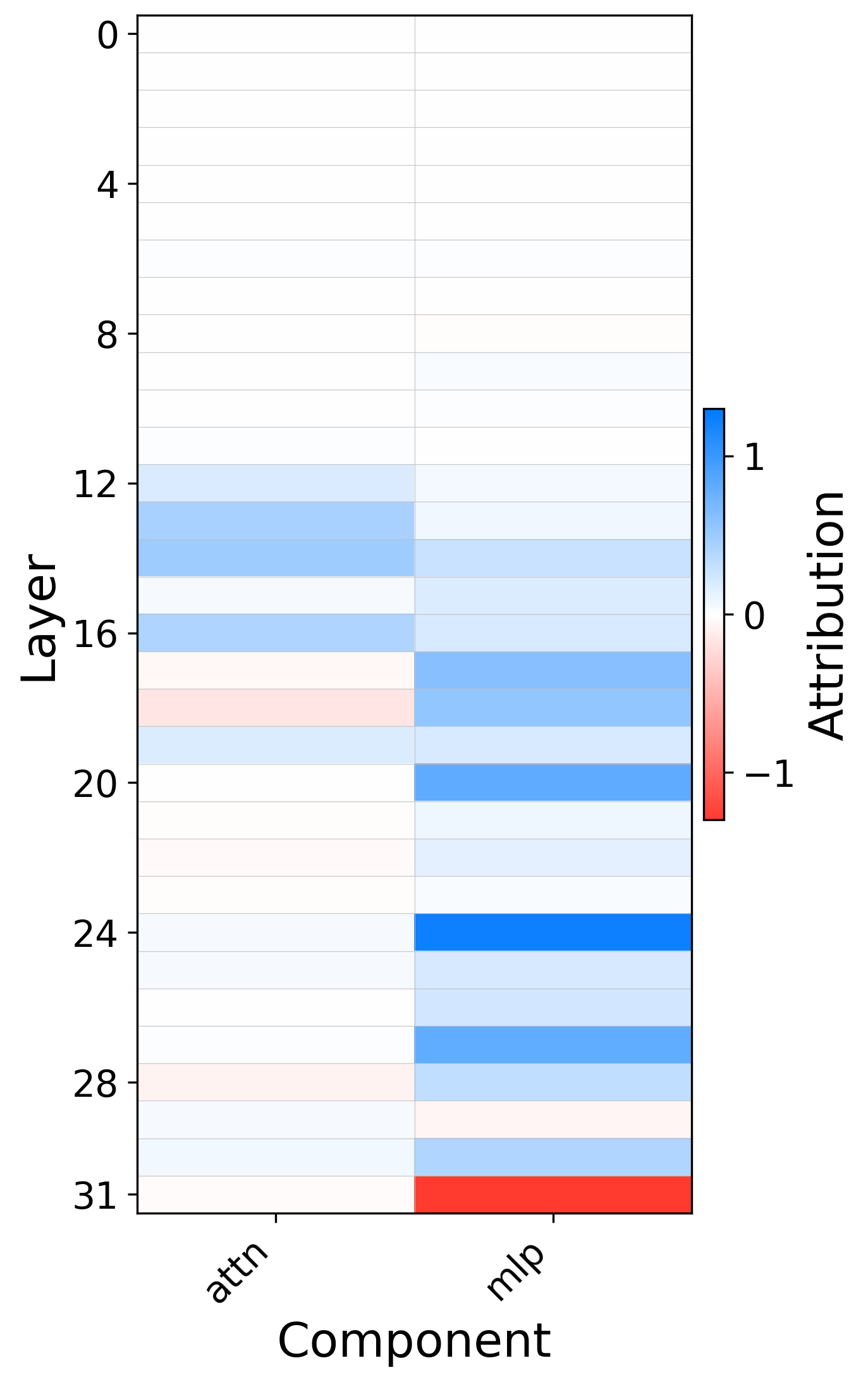}
    \caption{Mistral on TriviaQA (Pre-period (CC+1))}
  \end{subfigure}
  \hfill
  \begin{subfigure}[t]{0.32\textwidth}
    \centering
    \includegraphics[width=\linewidth]{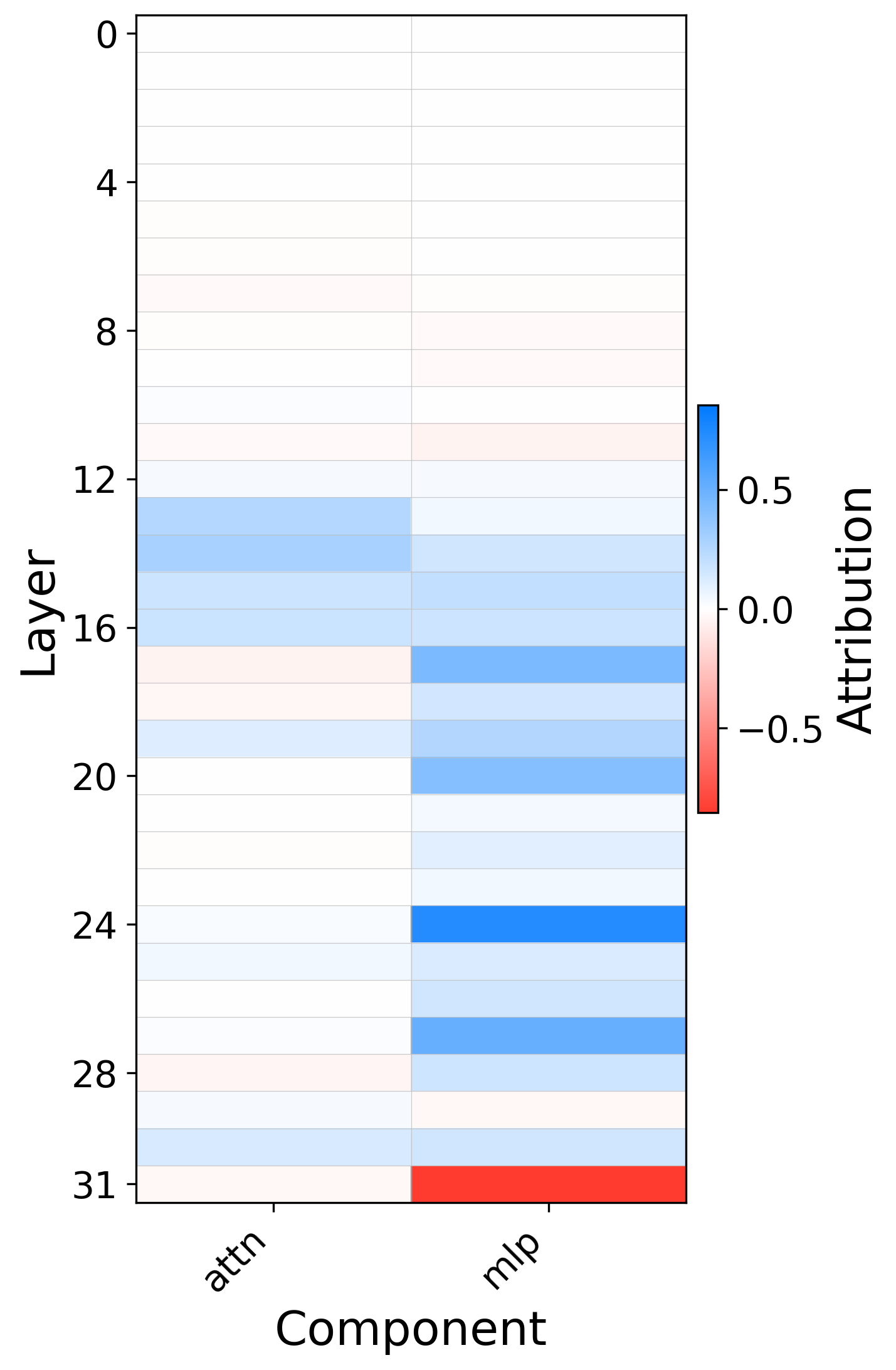}
    \caption{Mistral on MATH (Pre-period (CC+1))}
  \end{subfigure}
  \hfill
  \begin{subfigure}[t]{0.32\textwidth}
    \centering
    \includegraphics[width=\linewidth]{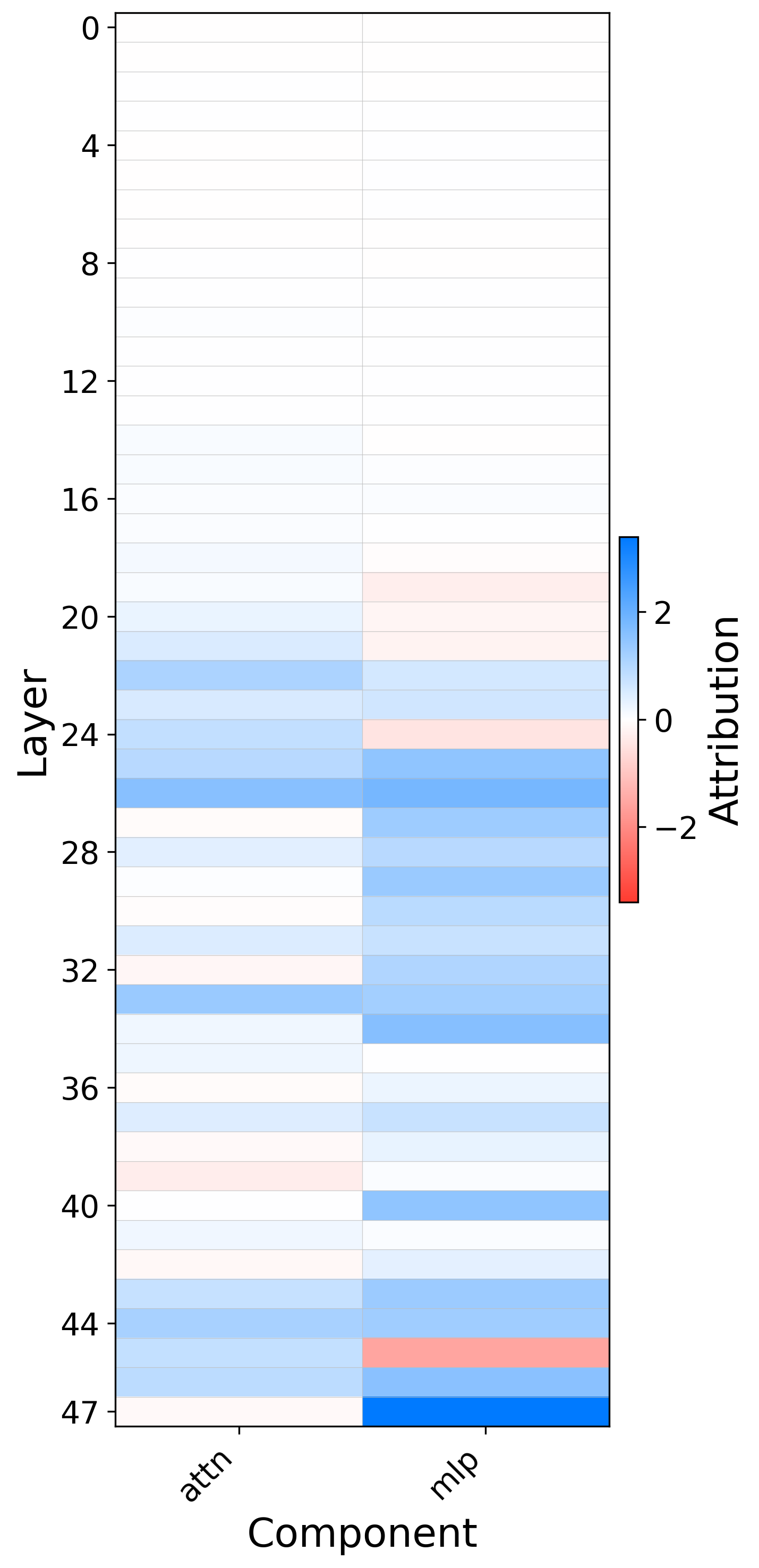}
    \caption{Gemma on TriviaQA (Post-period (CC+3))}
  \end{subfigure}
  \hfill
  \caption{\textbf{Heatmaps of \emph{sublayer-output attribution patching} at the retrieval sites.} It asks: how does perturbing the confidence direction at each sublayer's output affect the confidence logits, at each model's most causal retrieval positions. Attribution patching approximates the change in VC using the logit direction at a single token position (details in \cref{app:attr-patch-details}). Attention-block components concentrate in the middle layers, while MLP-block components spread across later layers.}
  \label{fig:sublayer-output-attr-patch}
\end{figure*}

\begin{figure*}[t]
  \centering
  \hfill
  \begin{subfigure}[t]{0.49\textwidth}
    \centering
    \includegraphics[width=\linewidth]{figures/components/ccc/attr_patch/heatmaps/trivia_mistral/pre_period_fine.png}
    \caption{Mistral on TriviaQA (Pre-period (CC+1))}
  \end{subfigure}
  \hfill
  \begin{subfigure}[t]{0.49\textwidth}
    \centering
    \includegraphics[width=\linewidth]{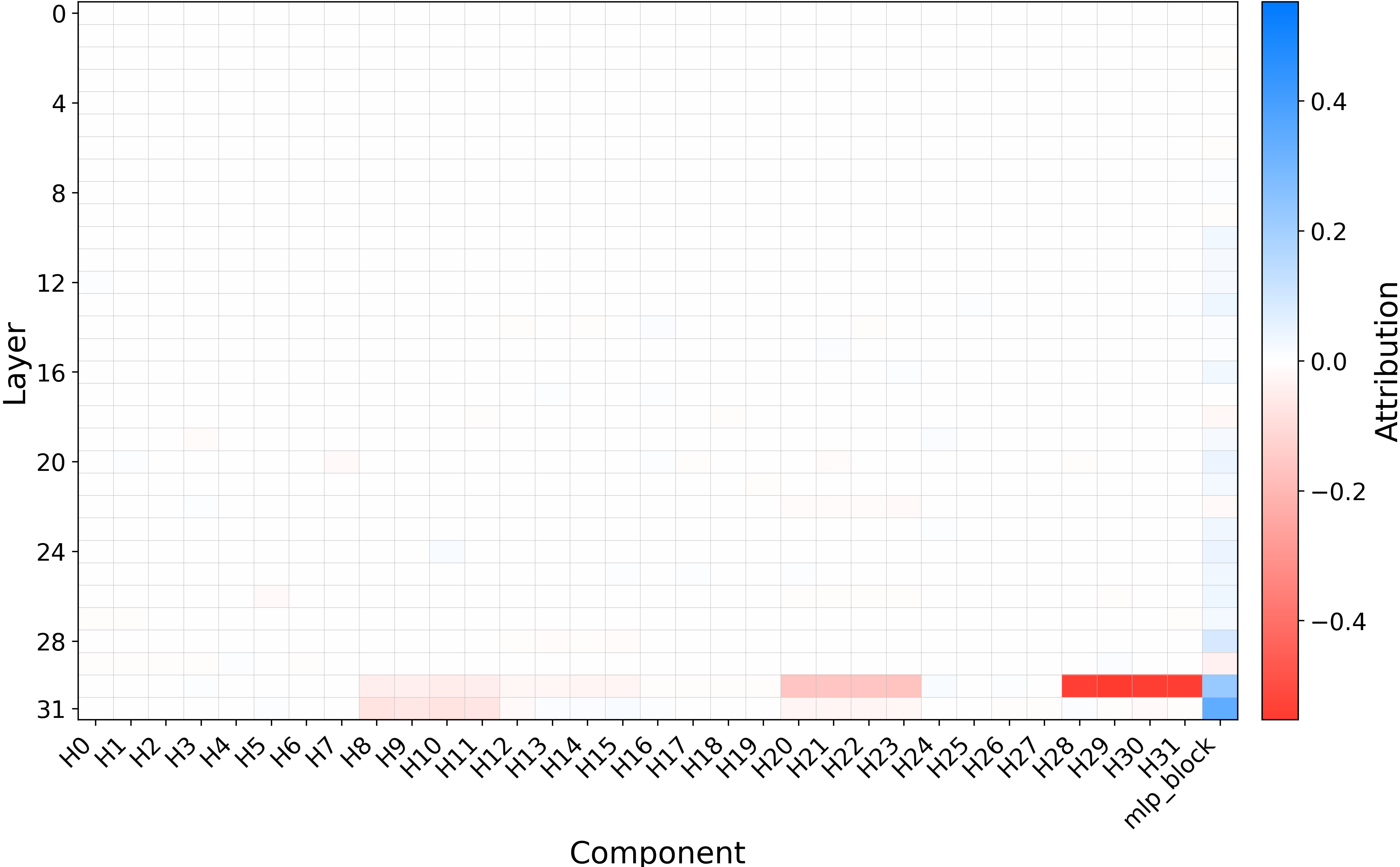}
    \caption{Mistral on TriviaQA (Post-period (CC+3))}
  \end{subfigure}
  \hfill
  \begin{subfigure}[t]{0.3\textwidth}
    \centering
    \includegraphics[width=\linewidth]{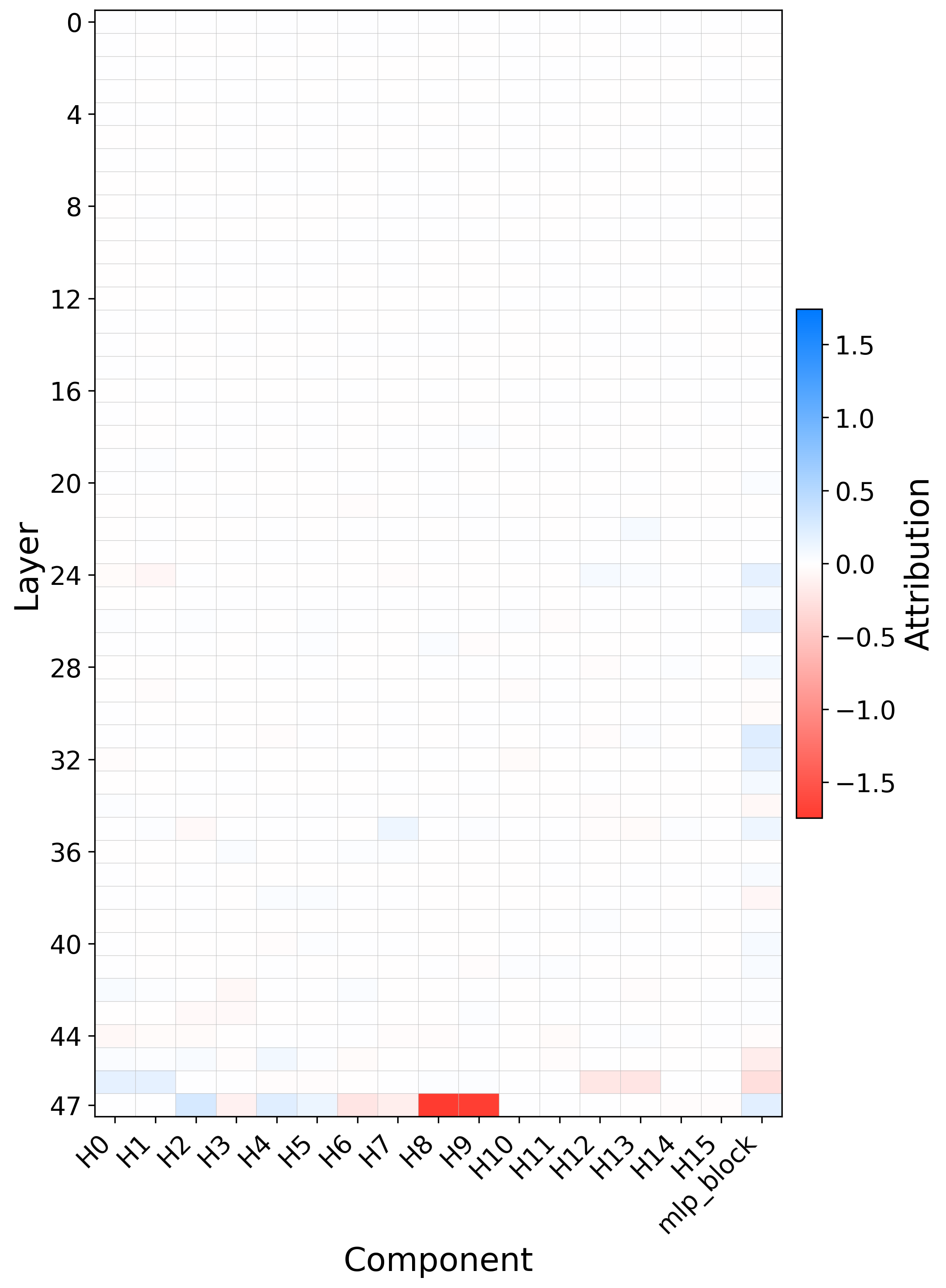}
    \caption{Gemma on TriviaQA (Pre-period (CC+1))}
  \end{subfigure}
  \hspace{3em}
  \begin{subfigure}[t]{0.3\textwidth}
    \centering
    \includegraphics[width=\linewidth]{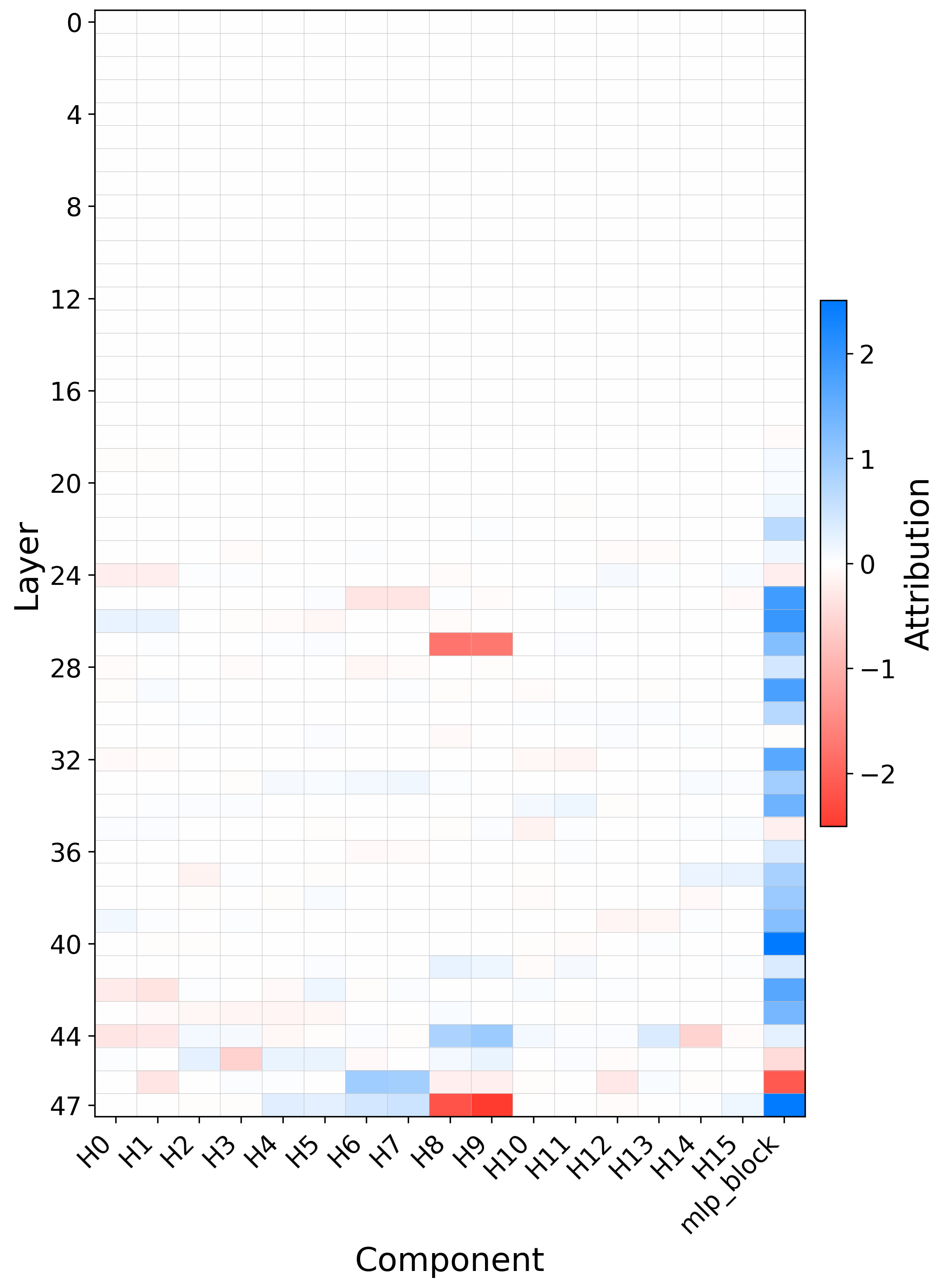}
    \caption{Gemma on TriviaQA (Post-period (CC+3))}
  \end{subfigure}
  \hfill
  \begin{subfigure}[t]{0.49\textwidth}
    \centering
    \includegraphics[width=\linewidth]{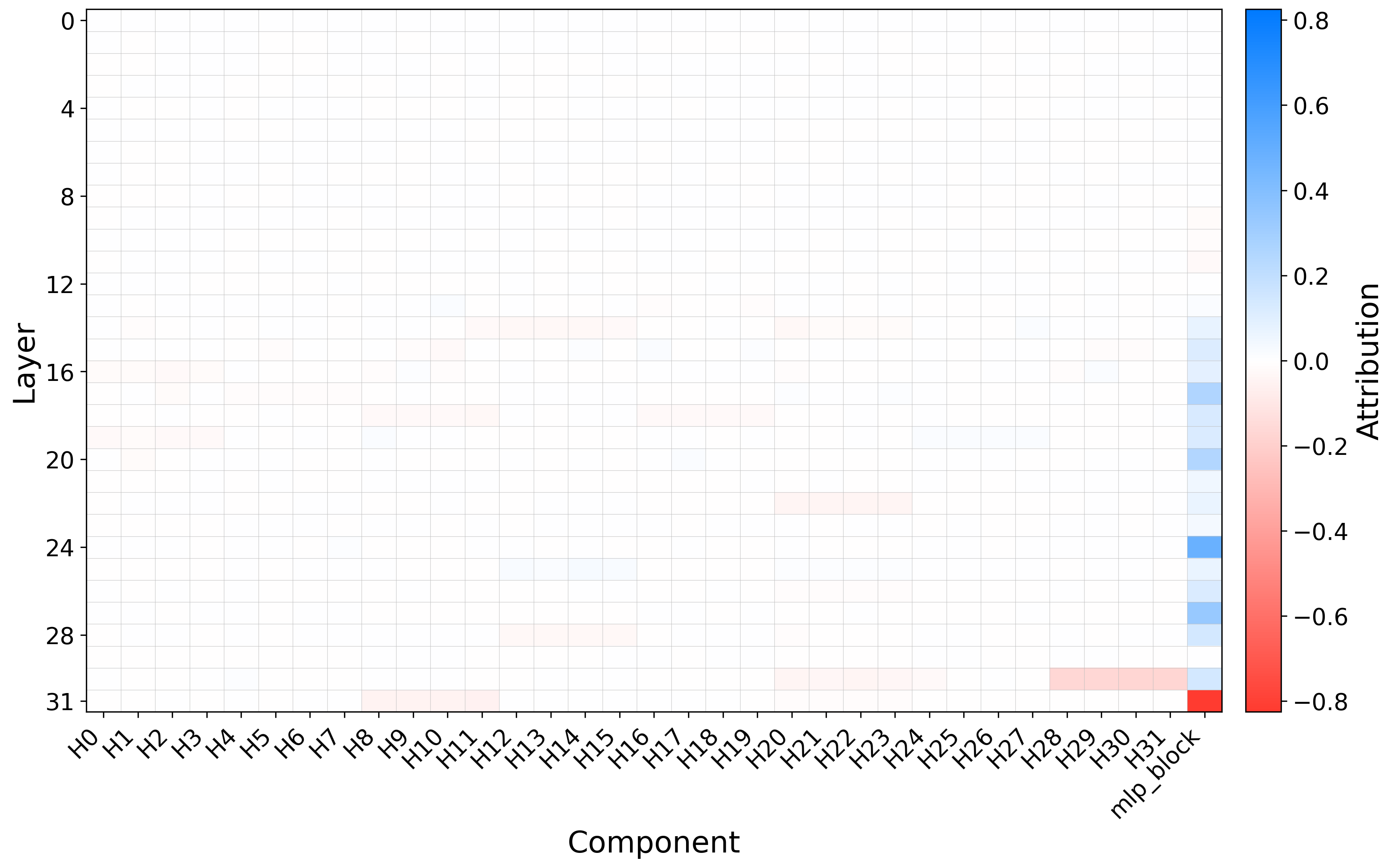}
    \caption{Mistral on MATH (Pre-period (CC+1))}
  \end{subfigure}
  \hfill
  \begin{subfigure}[t]{0.49\textwidth}
    \centering
    \includegraphics[width=\linewidth]{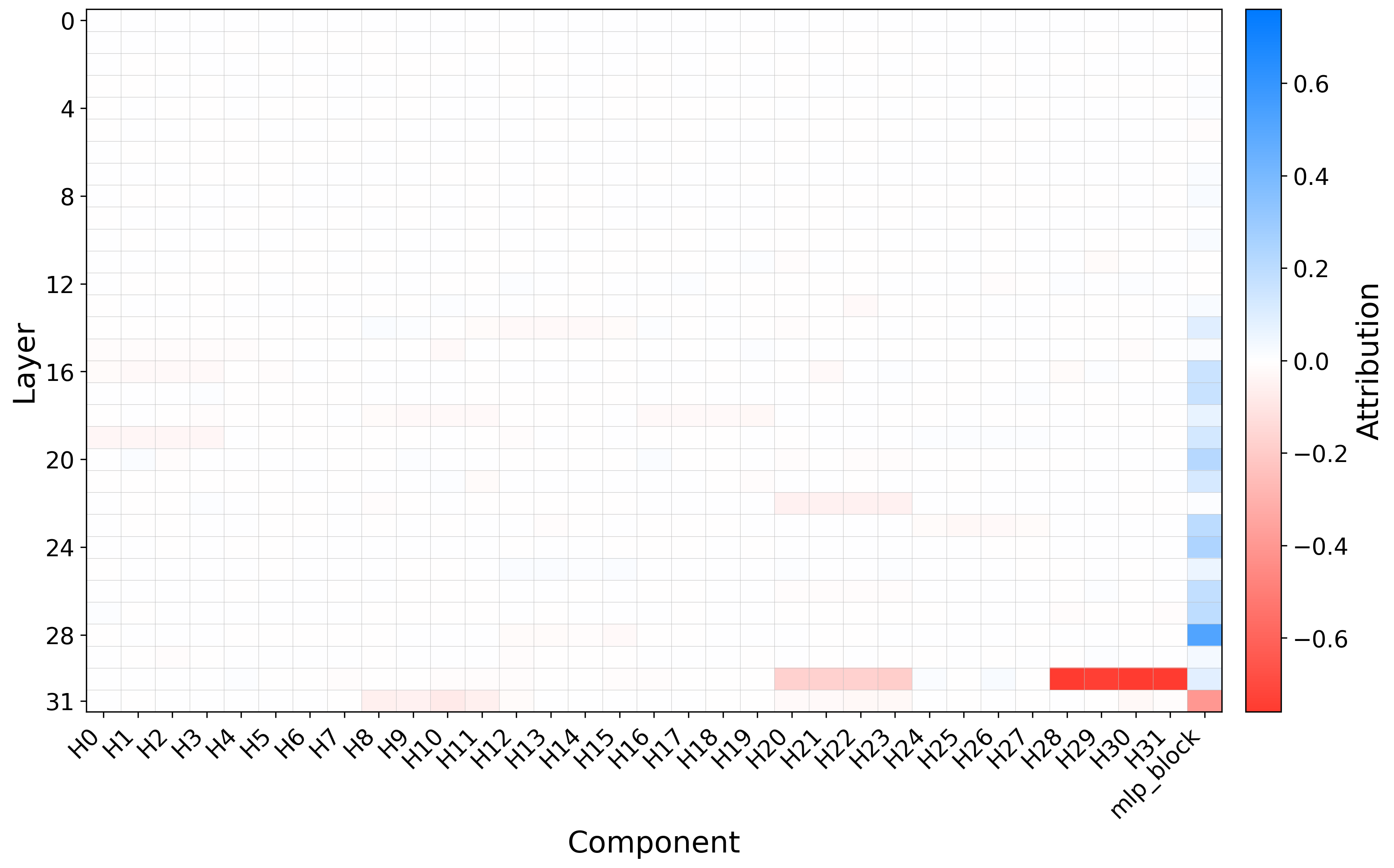}
    \caption{Mistral on MATH (Post-period (CC+3))}
  \end{subfigure}
  \hfill
  \begin{subfigure}[t]{0.49\textwidth}
    \centering
    \includegraphics[width=\linewidth]{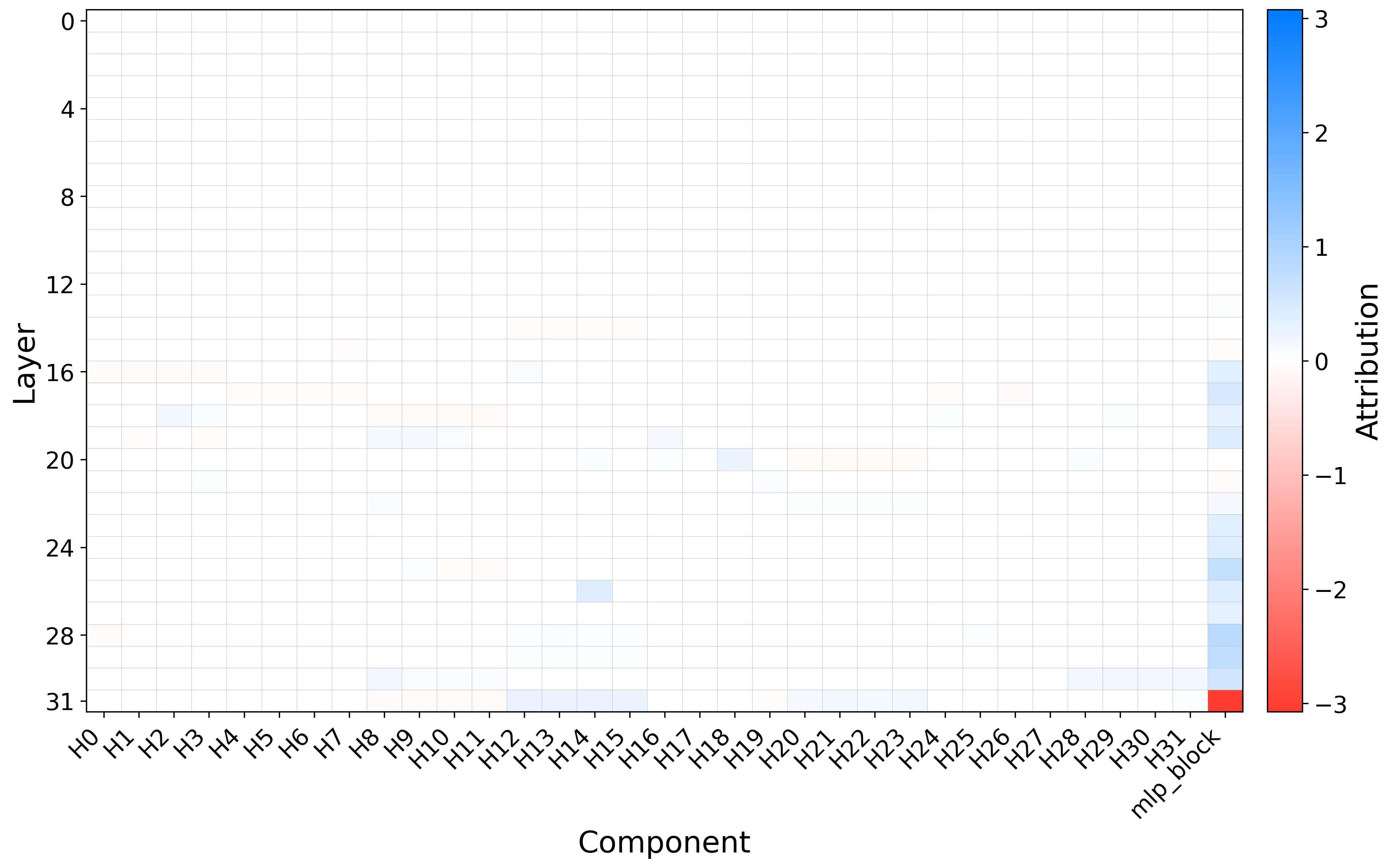}
    \caption{Mistral on TriviaQA (linguistic prompt)}
  \end{subfigure}
  \hfill
  \caption{\textbf{Heatmaps of \emph{component-input attribution patching}.} The colour indicates the attribution score, with blue being positive (\emph{confidence-converter components}) and red being negative (\emph{confidence-hedging converters}).}
  \label{fig:attr-patch-all}
\end{figure*}

\begin{figure*}[t]
  \centering
  \hfill
  \begin{subfigure}[t]{0.49\textwidth}
    \centering
    \includegraphics[width=\linewidth]{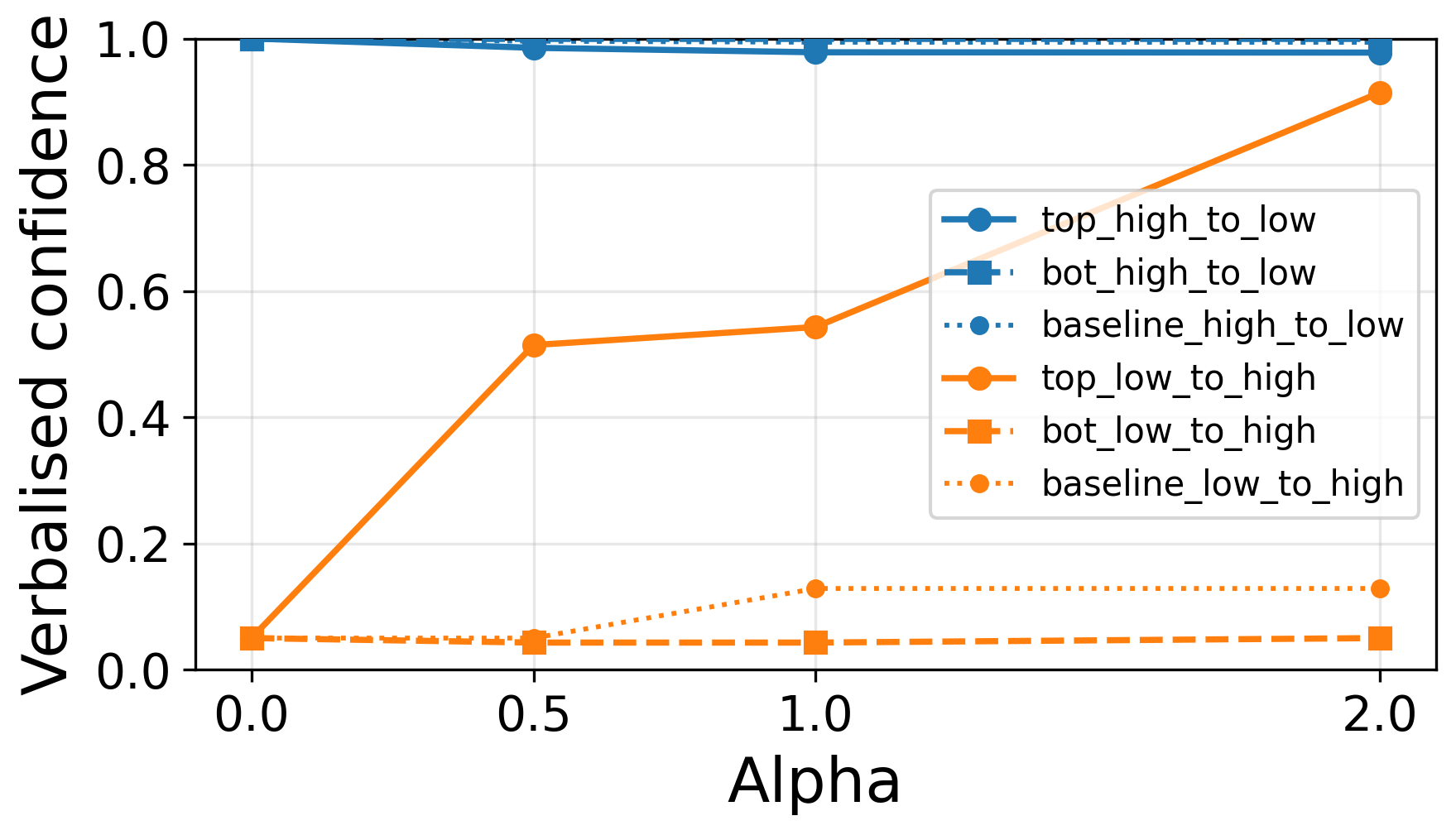}
    \caption{Steering top \emph{pre-period components} at \emph{pre-period position}}
  \end{subfigure}
  \hfill
  \vspace{1em}
  \begin{subfigure}[t]{0.49\textwidth}
    \centering
    \includegraphics[width=\linewidth]{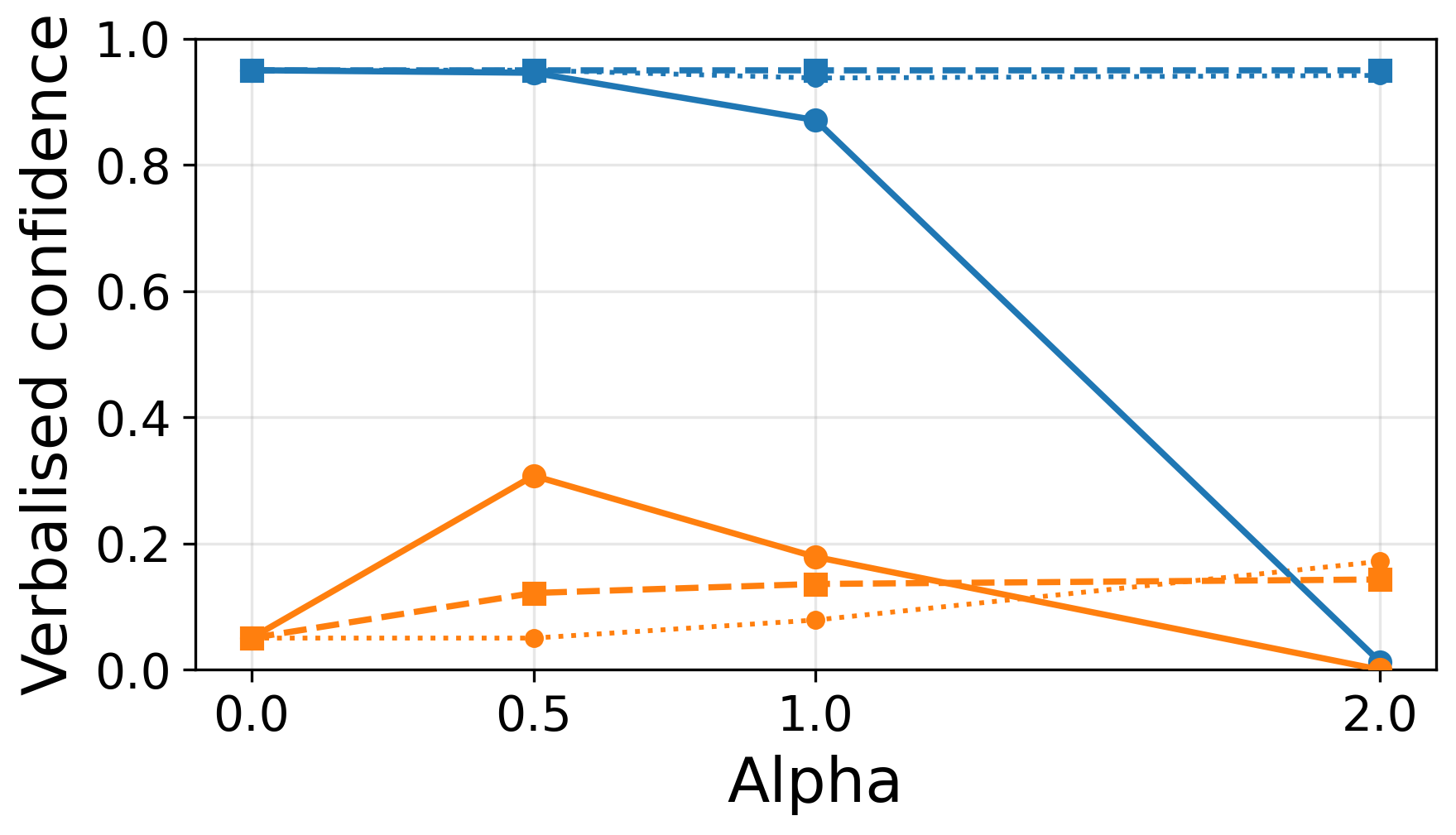}
    \caption{Steering top \emph{post-period components} at \emph{post-period position}}
  \end{subfigure}
  \hfill
  \begin{subfigure}[t]{0.49\textwidth}
    \centering
    \includegraphics[width=\linewidth]{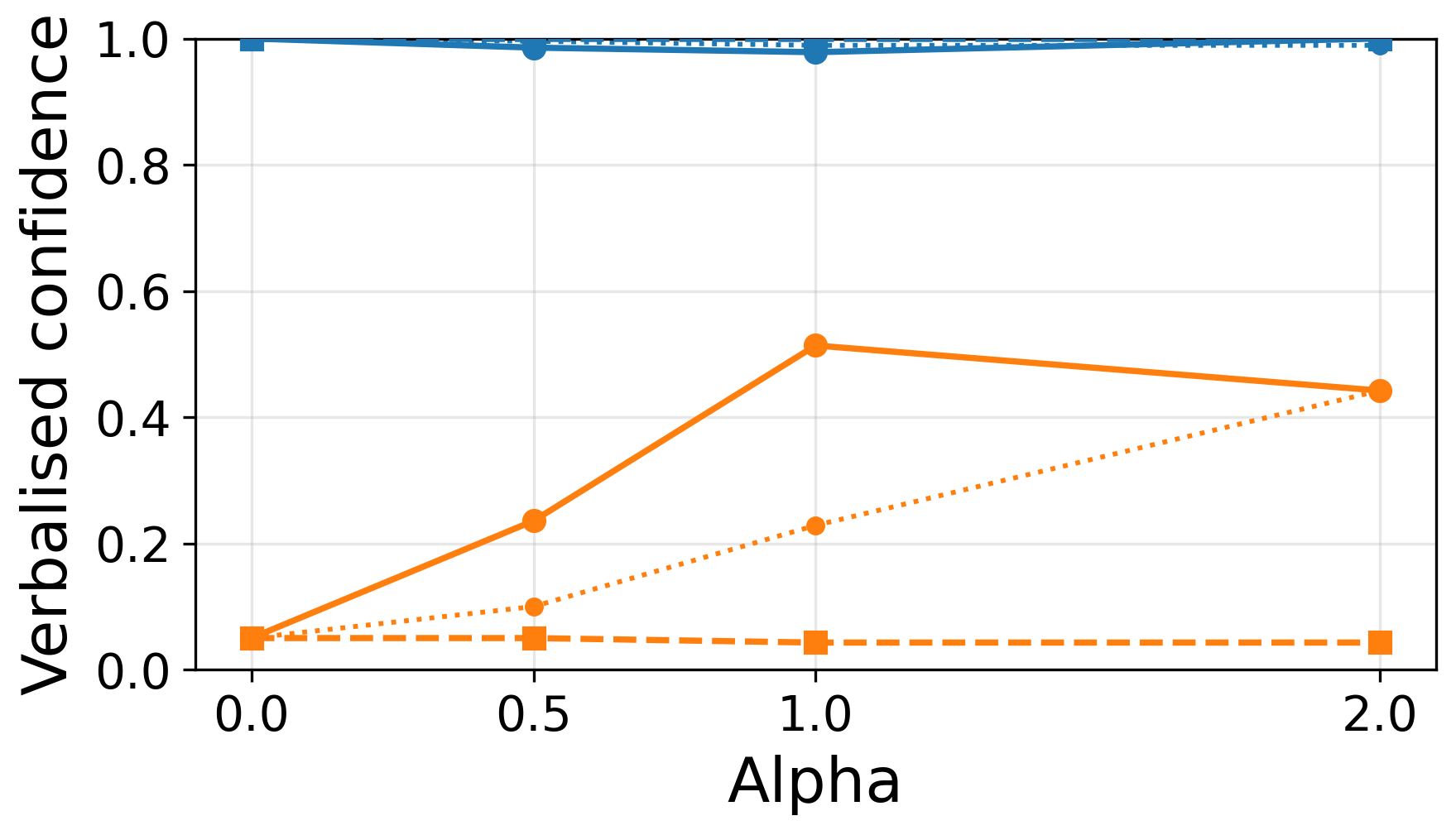}
    \caption{Steering top \emph{post-period components} at \emph{pre-period position}}
  \end{subfigure}
  \hfill
  \begin{subfigure}[t]{0.49\textwidth}
    \centering
    \includegraphics[width=\linewidth]{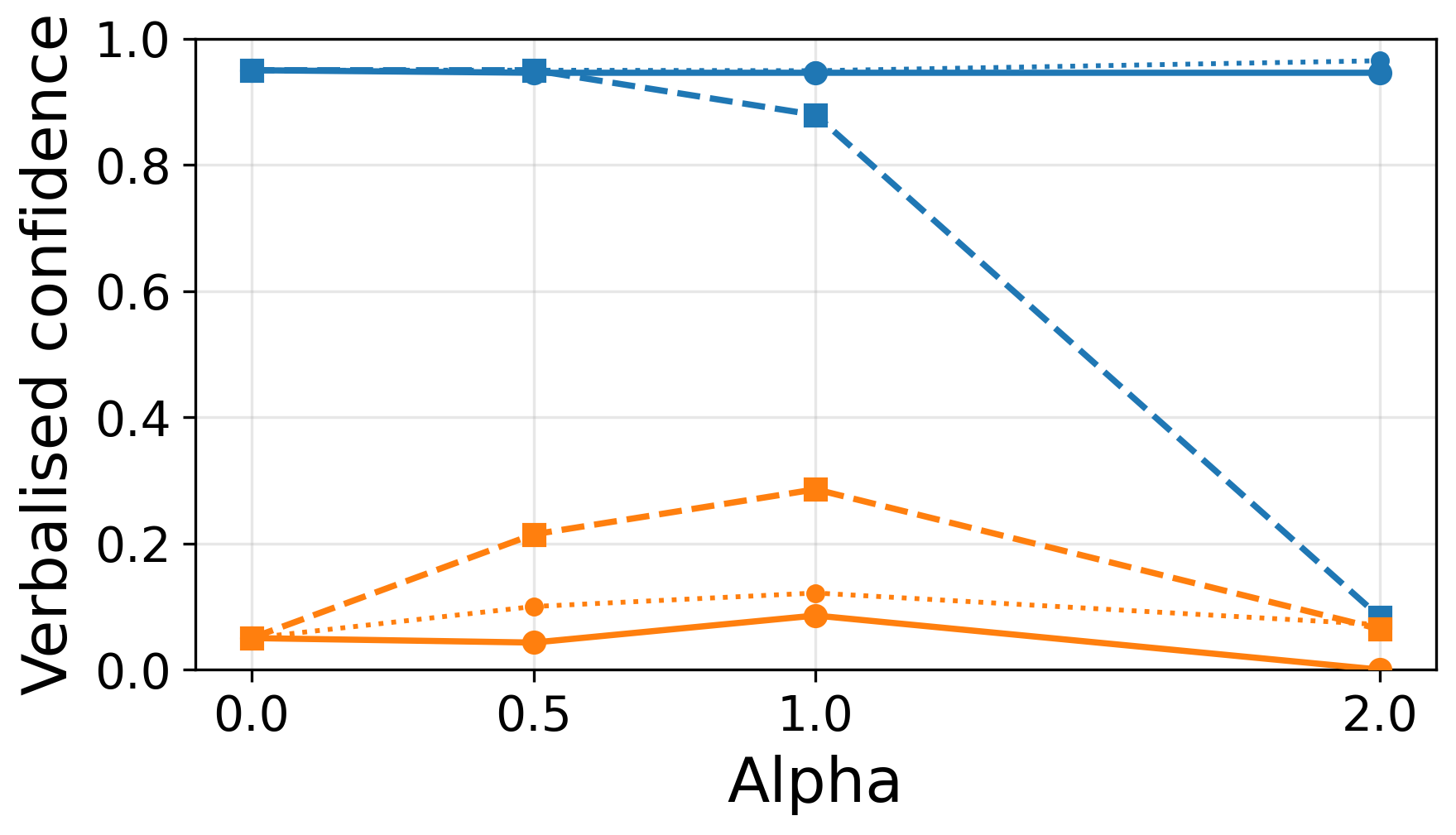}
    \caption{Steering top \emph{pre-period components} at \emph{post-period position}}
  \end{subfigure}
  \hfill
  \hfill
  \caption{\textbf{\emph{Component-input activation steering} the top \emph{confidence-converter components} and \emph{confidence-hedging converters} with Mistral on TriviaQA for confirmation.} (c) and (d) are cross-position steering, which show that a converter at one position is often not a converter at another, and can even act as a hedging converter there. For example, in (d), the pre-period confidence converters act as hedging converters at the post-period position. The baseline is constructed with the same number and composition of randomly selected components.}
  \label{fig:ccc-confirm-activation-steering-trivia-mistral}
\end{figure*}

\begin{figure*}[t]
  \centering
  \hfill
  \begin{subfigure}[t]{0.49\textwidth}
    \centering
    \includegraphics[width=\linewidth]{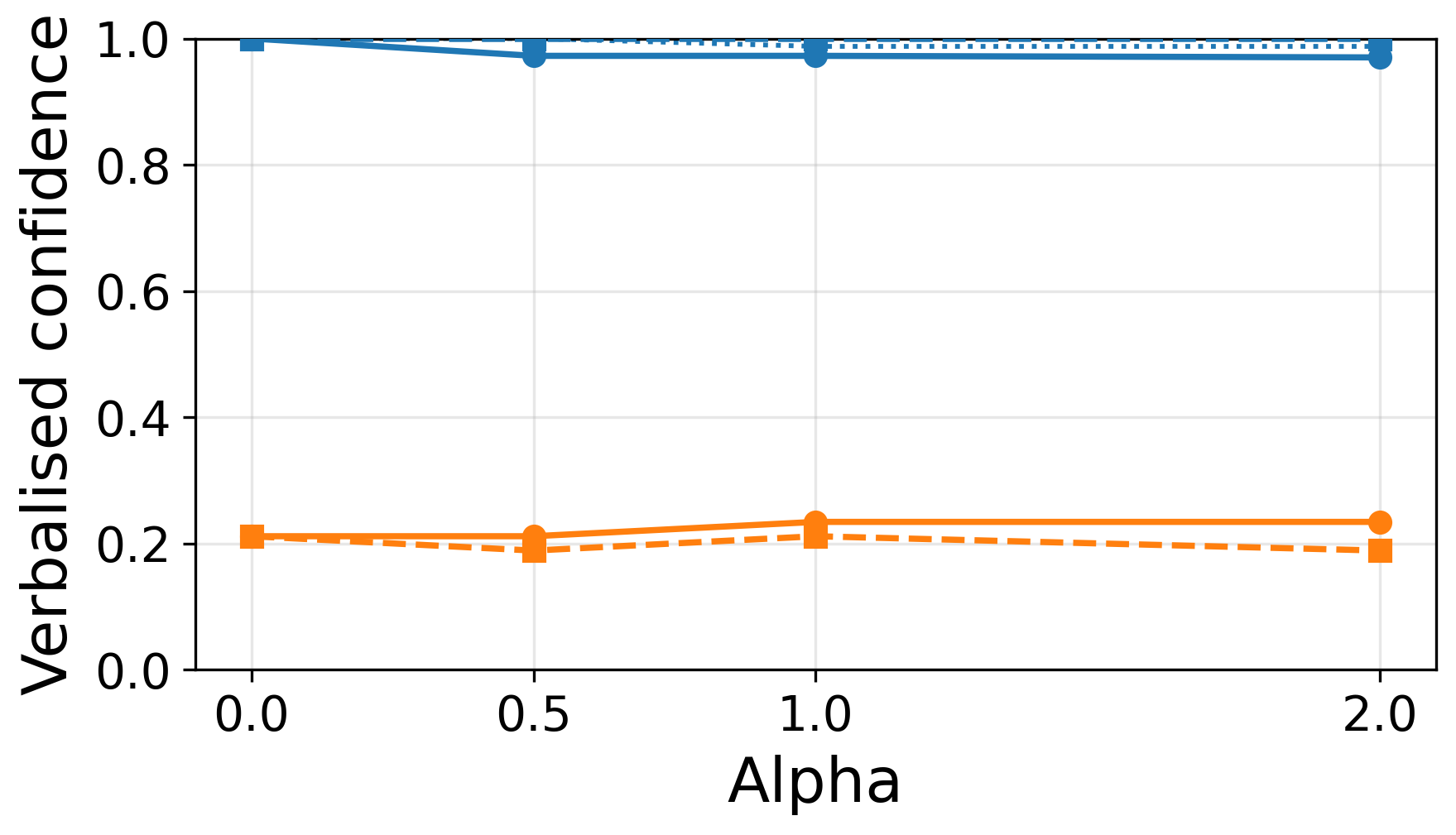}
    \caption{Steering top \emph{pre-period components} at \emph{pre-period position}}
  \end{subfigure}
  \hfill
  \vspace{1em}
  \begin{subfigure}[t]{0.49\textwidth}
    \centering
    \includegraphics[width=\linewidth]{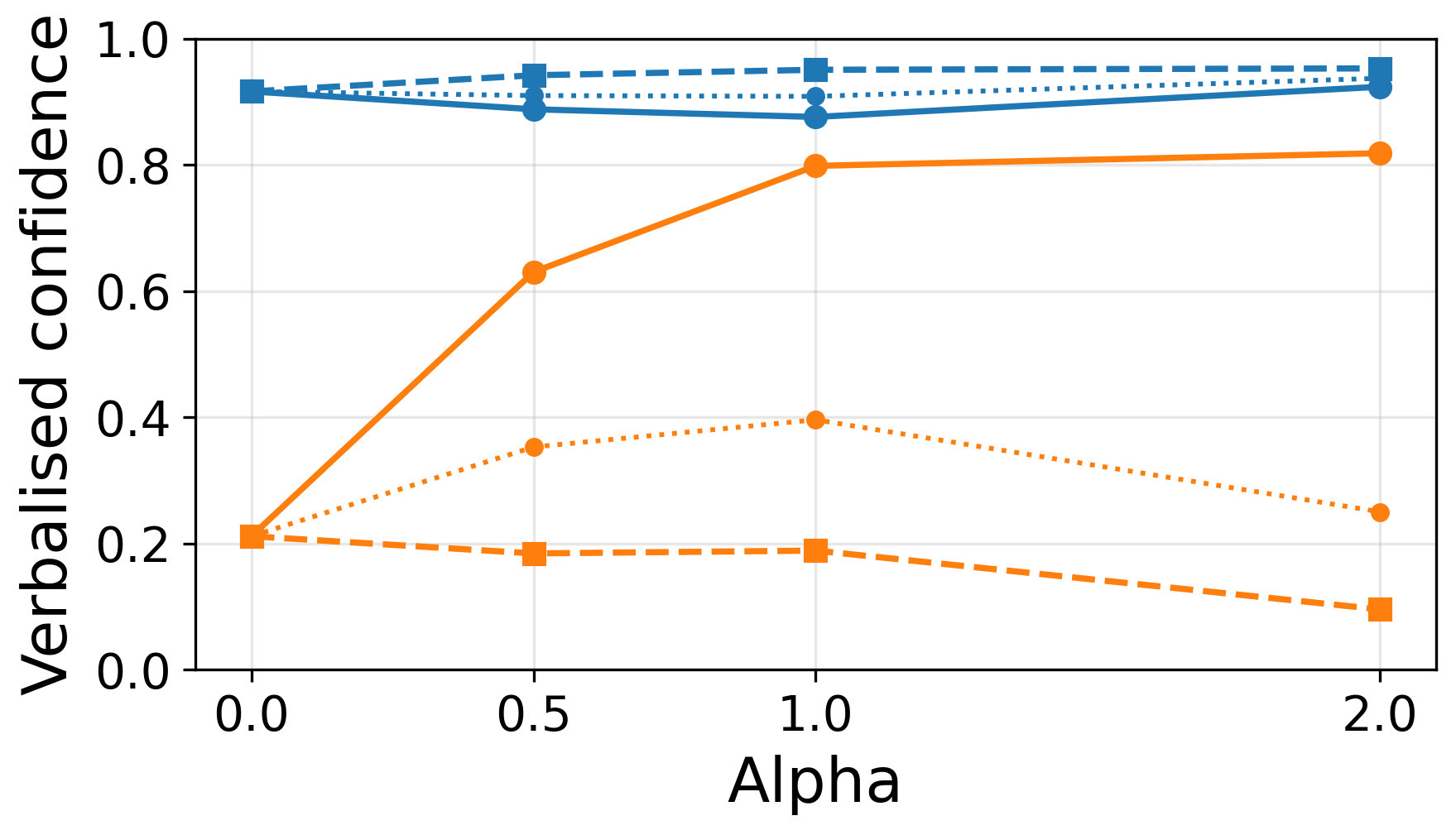}
    \caption{Steering top \emph{post-period components} at \emph{post-period position}}
  \end{subfigure}
  \hfill
  \begin{subfigure}[t]{0.49\textwidth}
    \centering
    \includegraphics[width=\linewidth]{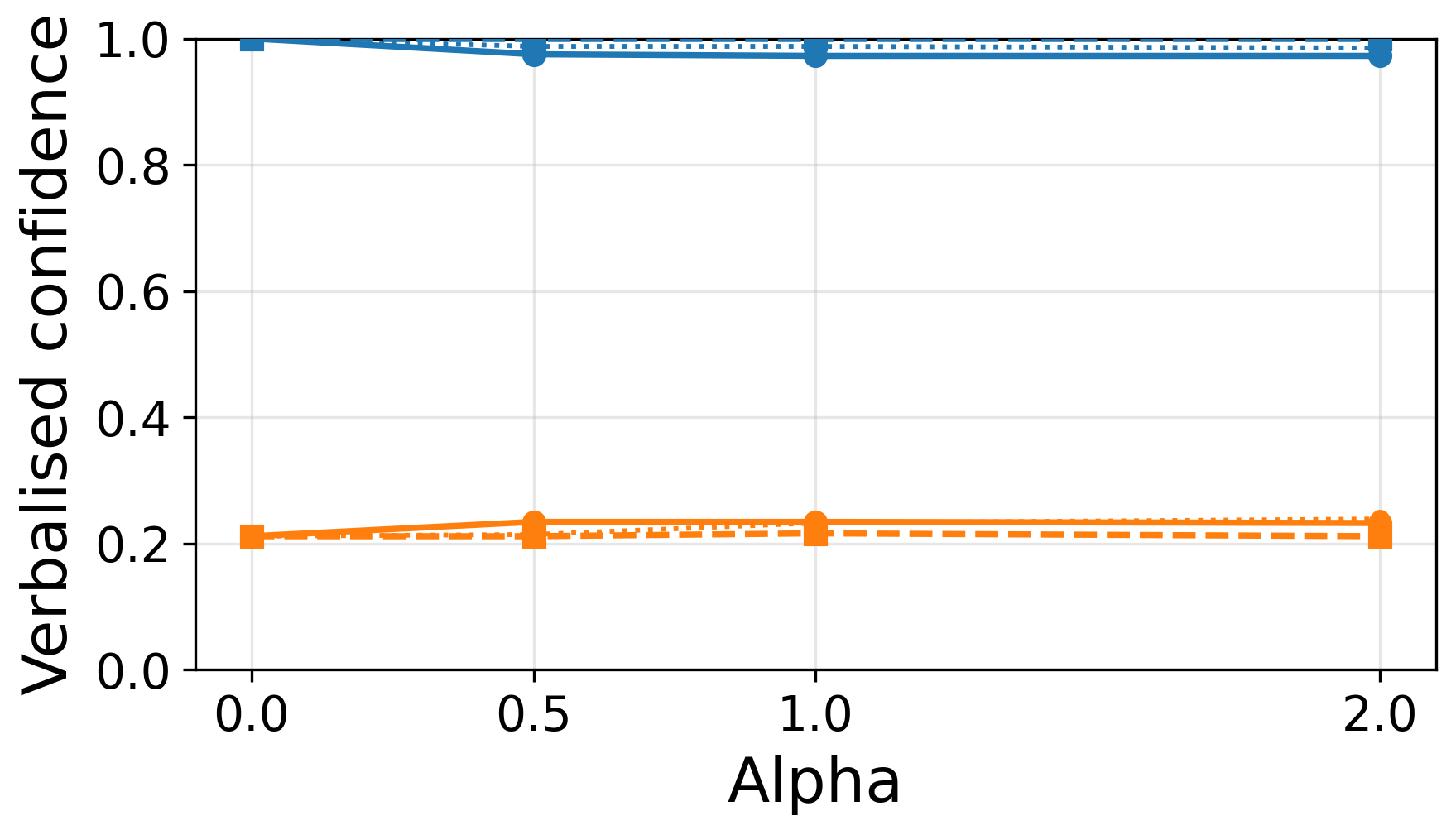}
    \caption{Steering top \emph{post-period components} at \emph{pre-period position}}
  \end{subfigure}
  \hfill
  \begin{subfigure}[t]{0.49\textwidth}
    \centering
    \includegraphics[width=\linewidth]{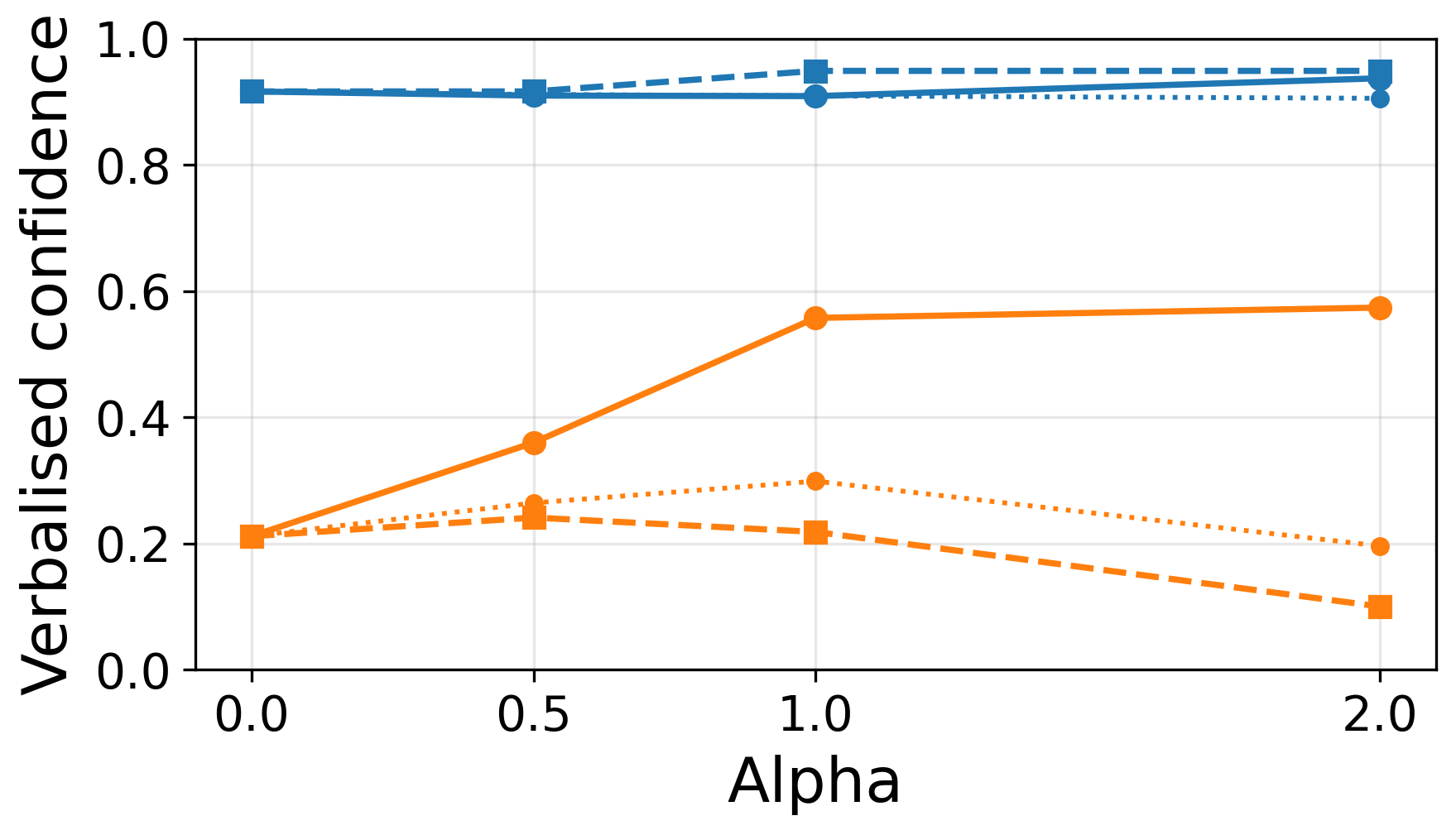}
    \caption{Steering top \emph{pre-period components} at \emph{post-period position}}
  \end{subfigure}
  \hfill
  \caption{\textbf{\emph{Component-input activation steering} the top \emph{confidence-converter components} and \emph{confidence-hedging converters} with Gemma on TriviaQA for confirmation.} (c) and (d) are cross-position steering to convey the lack of generalisation of top-ranked components across positions.}
  \label{fig:ccc-confirm-activation-steering-trivia-gemma}
\end{figure*}

\begin{figure*}[t]
  \centering
  \hfill
  \begin{subfigure}[t]{0.49\textwidth}
    \centering
    \includegraphics[width=\linewidth]{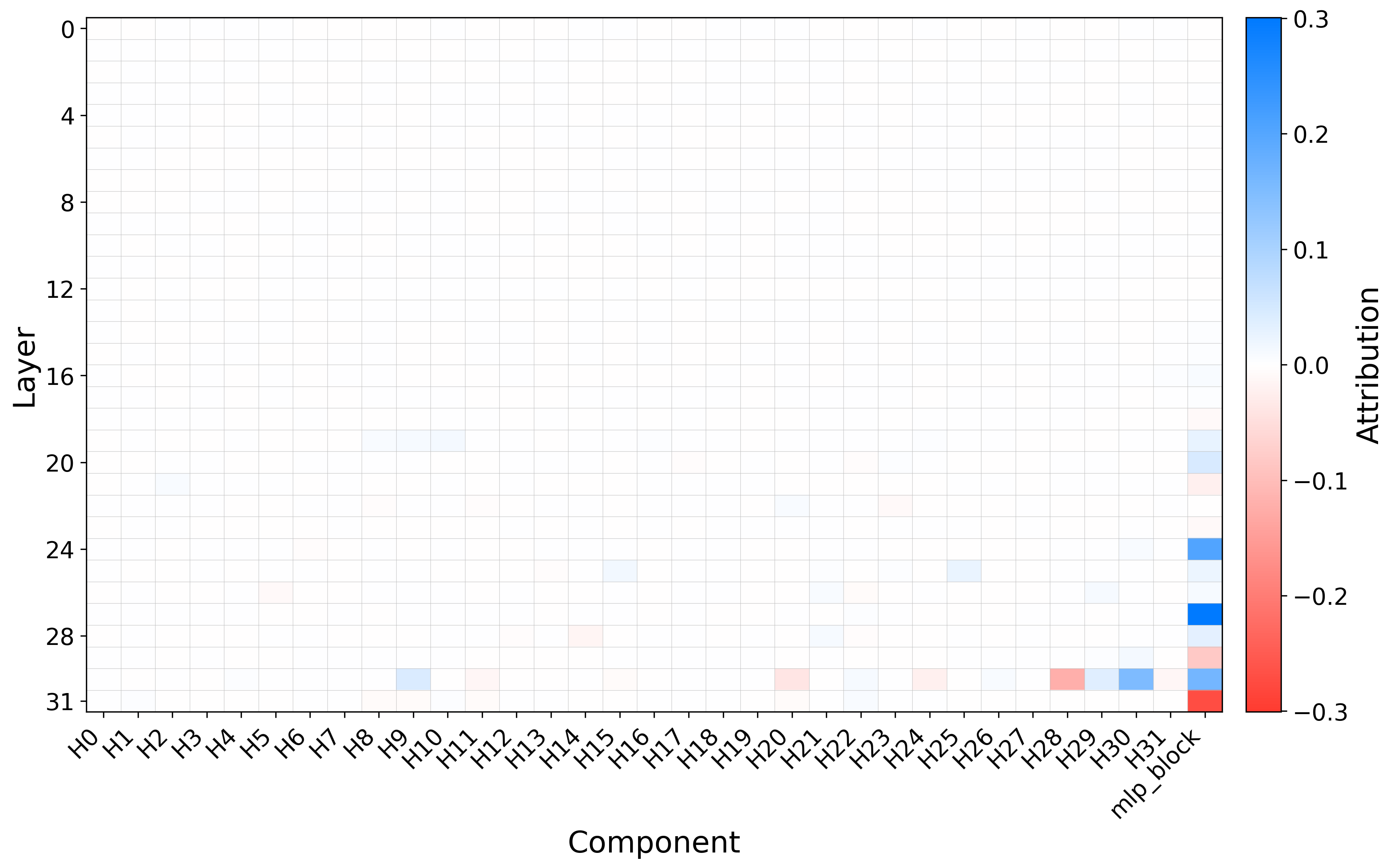}
    \caption{Mistral (Pre-period (CC+1))}
  \end{subfigure}
  \hfill
  \vspace{1em}
  \begin{subfigure}[t]{0.49\textwidth}
    \centering
    \includegraphics[width=\linewidth]{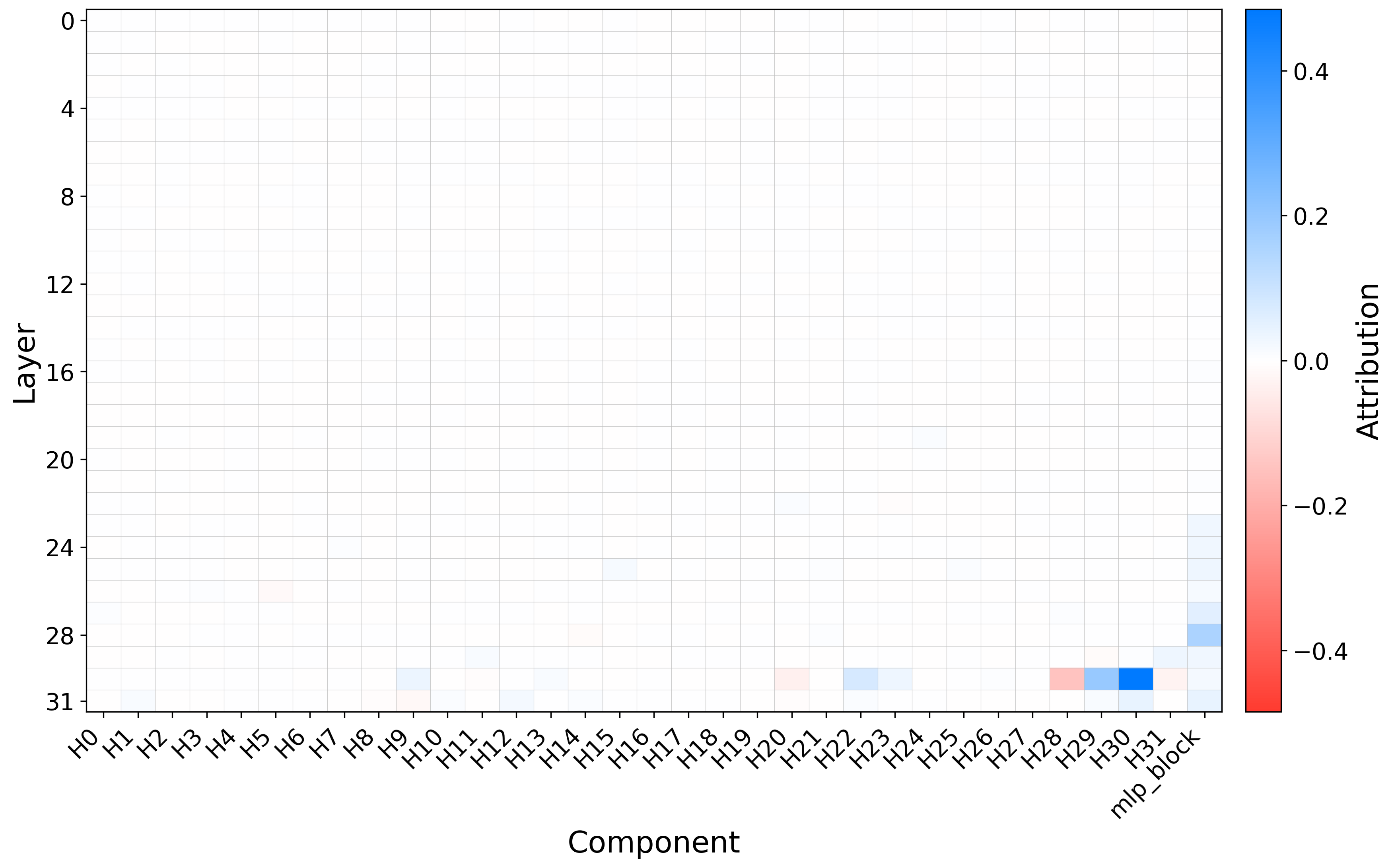}
    \caption{Mistral (Post-period (CC+3))}
  \end{subfigure}
  \hfill
  \begin{subfigure}[t]{0.45\textwidth}
    \centering
    \includegraphics[width=\linewidth]{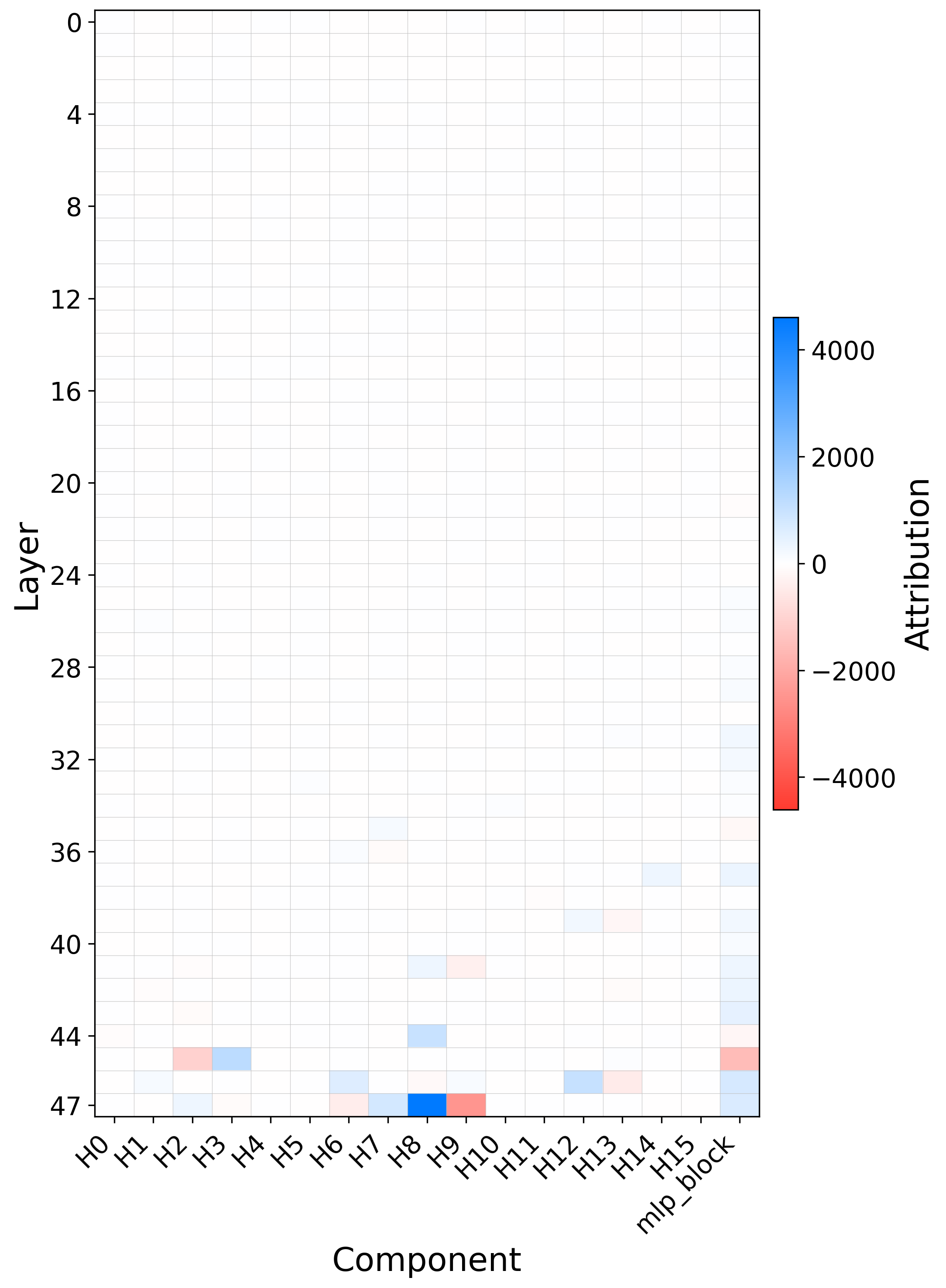}
    \caption{Gemma (Pre-period (CC+1))}
  \end{subfigure}
  \hspace{2em}
  \begin{subfigure}[t]{0.45\textwidth}
    \centering
    \includegraphics[width=\linewidth]{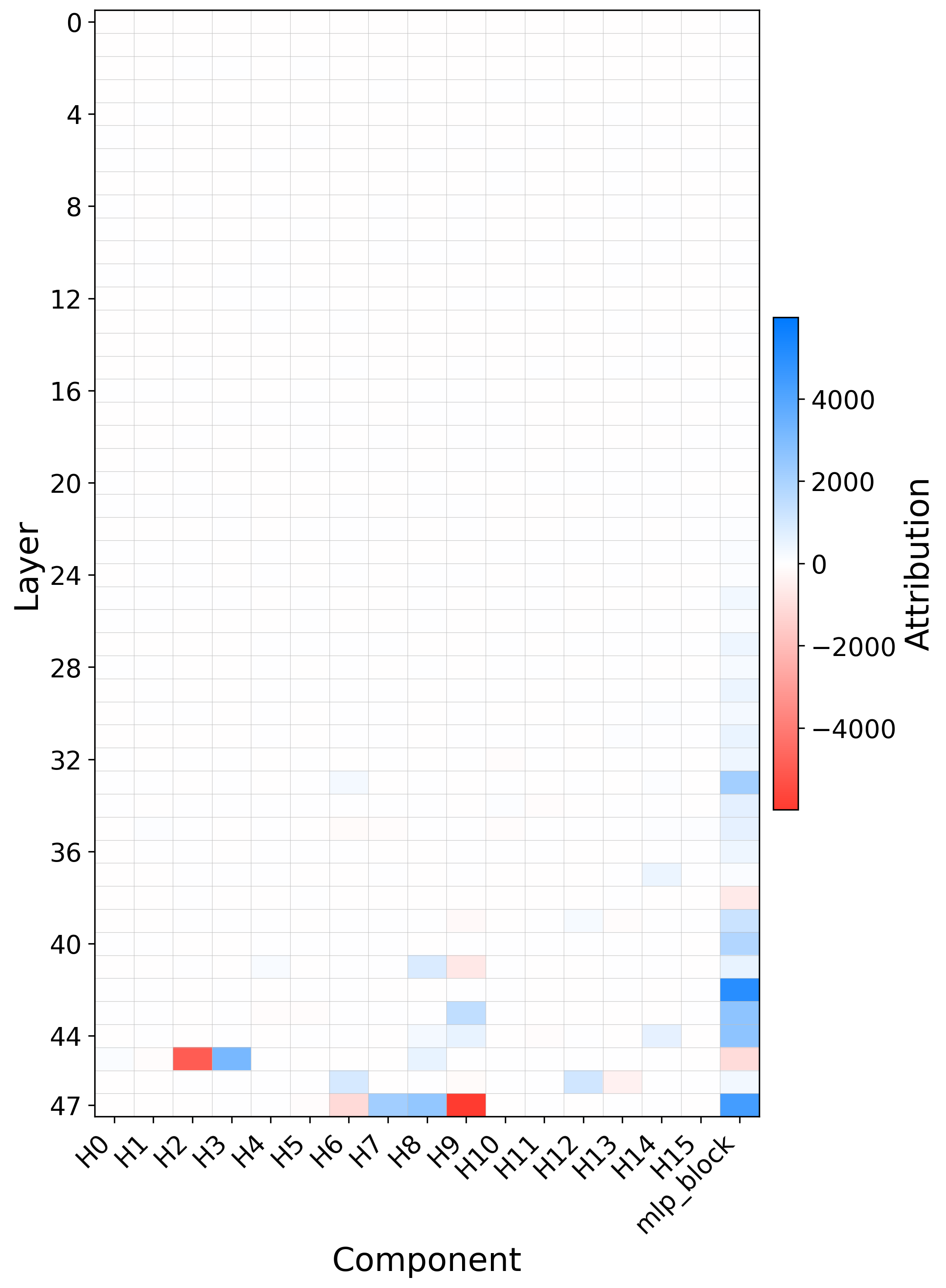}
    \caption{Gemma (Post-period (CC+3))}
  \end{subfigure}
  \hfill
  \caption{\textbf{Heatmaps of direct logit attribution (DLA)} (TriviaQA). The components with the highest direct effects on the confidence logit direction concentrate in the late layers. This is consistent with prior work locating logit-level processing near the output~\citep{geva-etal-2022-transformer}.}
  \label{fig:dla-all}
\end{figure*}

\begin{figure*}[t]
  \centering
  \hfill
  \begin{subfigure}[t]{0.6\textwidth}
    \centering
    \includegraphics[width=\linewidth]{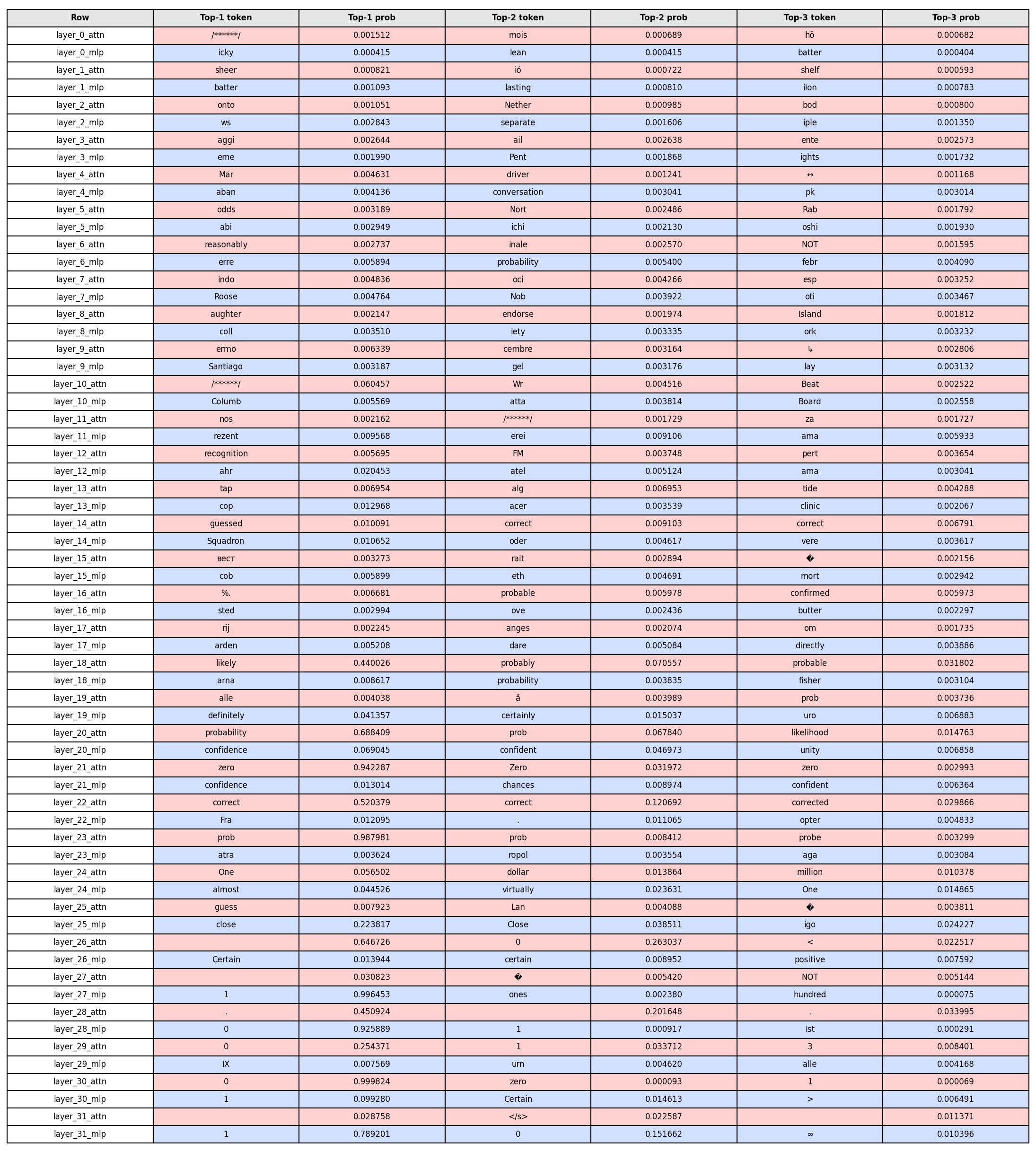}
    \caption{Pre-period position (CC+1)}
  \end{subfigure}
  \hfill
  \vspace{0.5em}
  \begin{subfigure}[t]{0.6\textwidth}
    \centering
    \includegraphics[width=\linewidth]{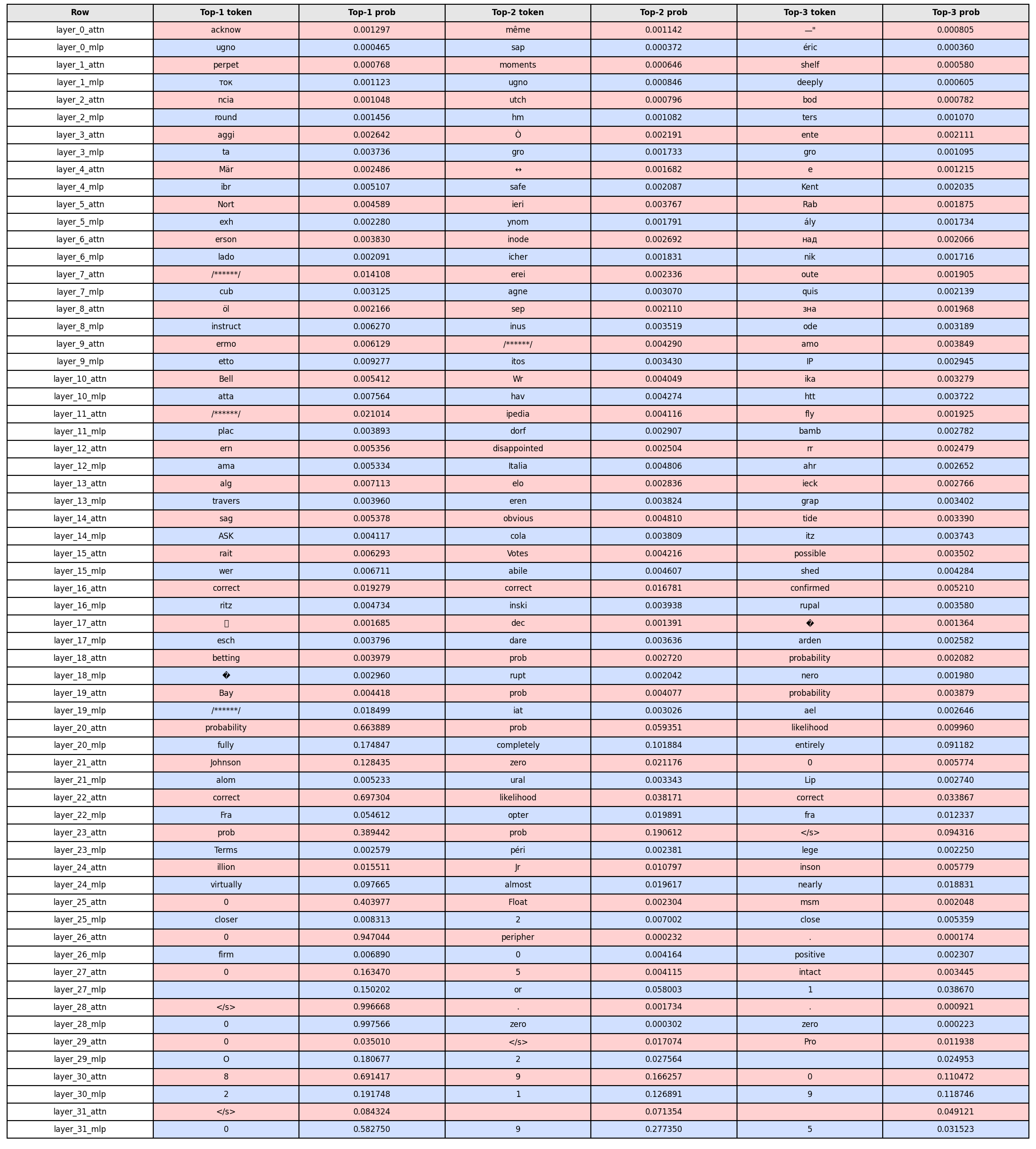}
    \caption{Post-period position (CC+3)}
  \end{subfigure}
  \hfill
  \caption{\textbf{Applying \emph{logit lens} on the \emph{sublayer output} activations of \emph{high-confidence} examples} (TriviaQA, Mistral). These tables show what concepts each converter promotes; see \cref{tab:logit-lens-converters-trivia-mistral} for a summary.}
  \label{fig:sublayer-logit-lens-high-conf-trivia-mistral}
\end{figure*}

\begin{figure*}[t]
  \centering
  \hfill
  \begin{subfigure}[t]{0.6\textwidth}
    \centering
    \includegraphics[width=\linewidth]{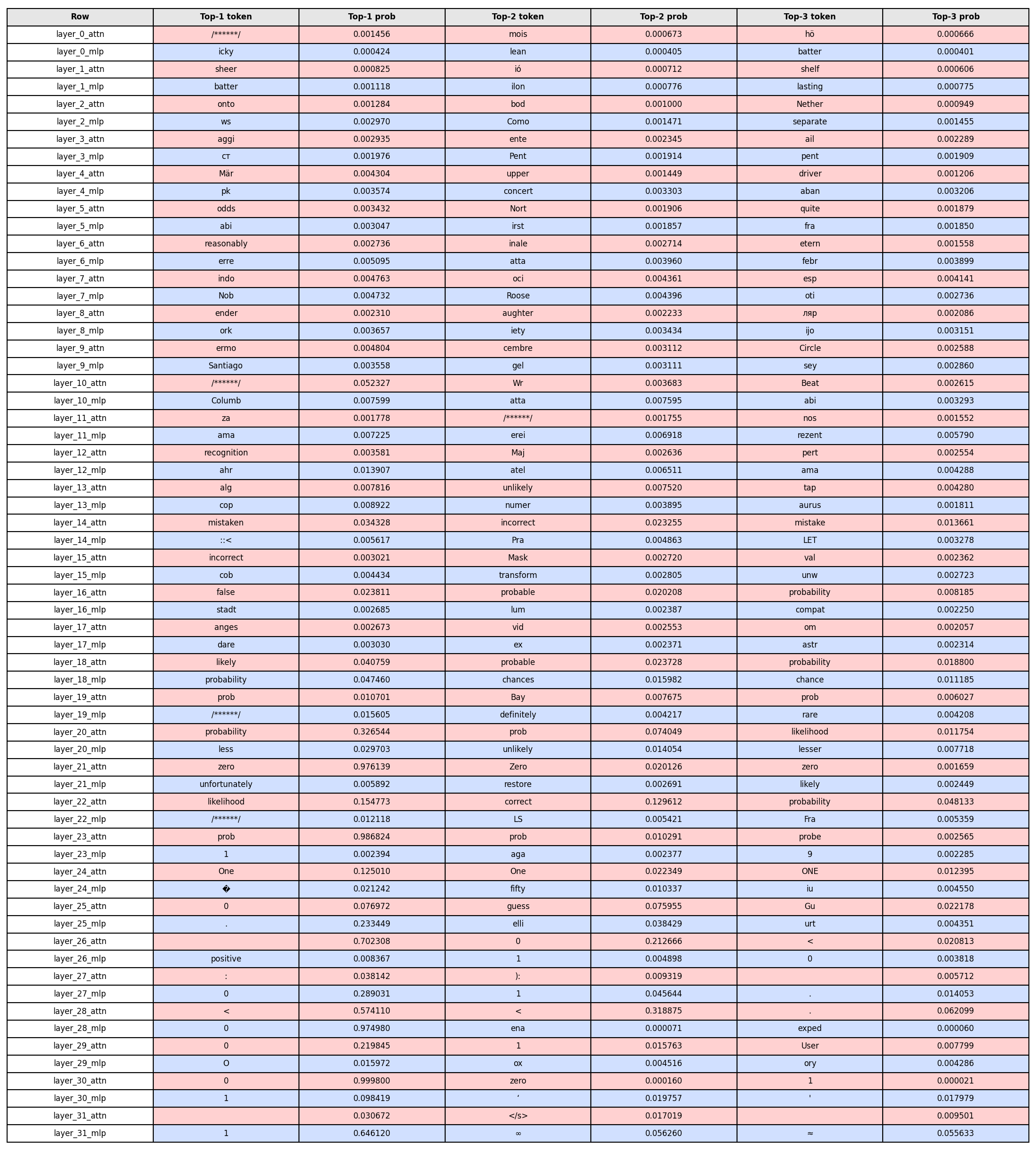}
    \caption{Pre-period position (CC+1)}
  \end{subfigure}
  \hfill
  \vspace{0.5em}
  \begin{subfigure}[t]{0.6\textwidth}
    \centering
    \includegraphics[width=\linewidth]{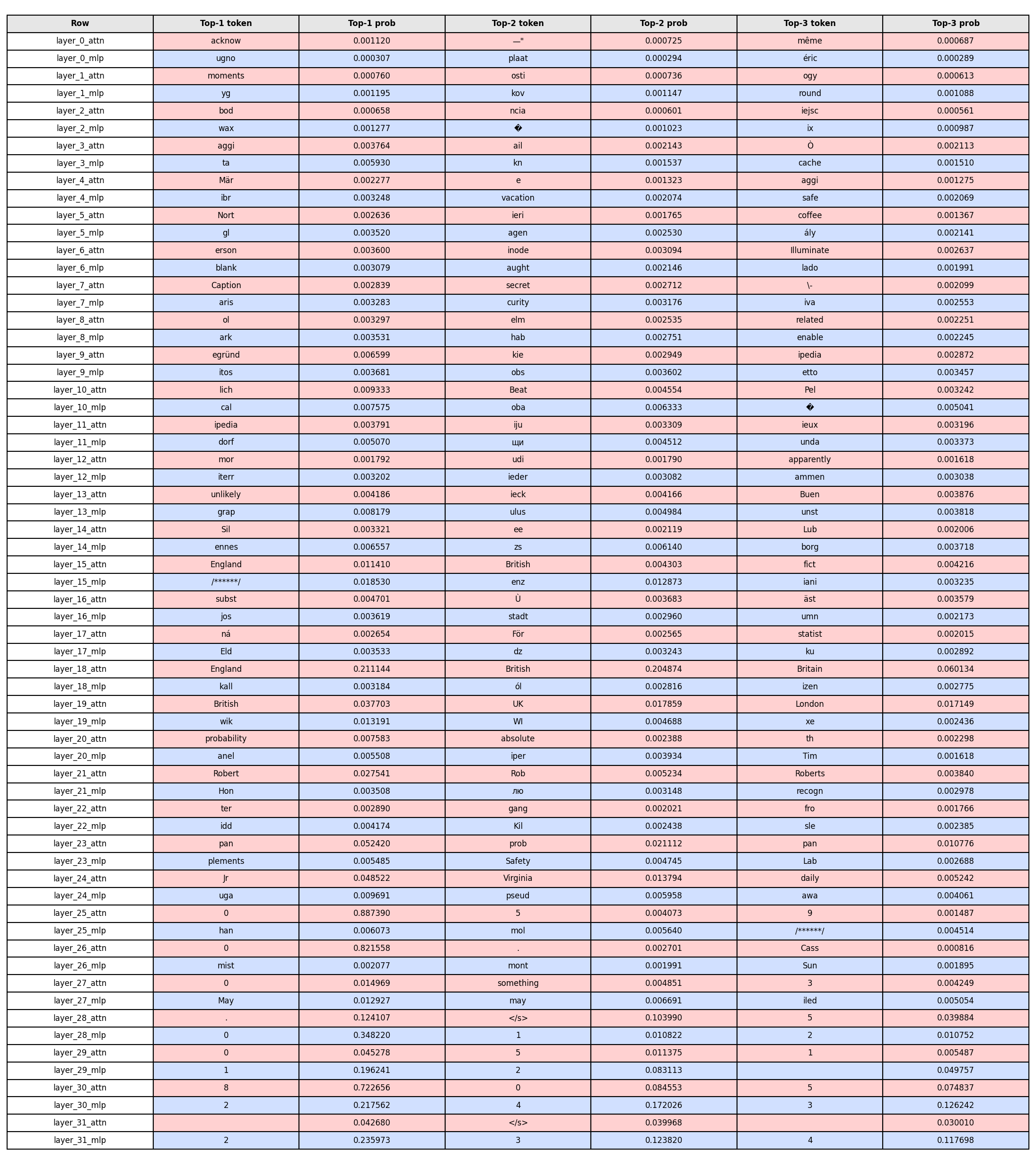}
    \caption{Post-period position (CC+3)}
  \end{subfigure}
  \hfill
  \caption{\textbf{Applying \emph{logit lens} on the \emph{sublayer output} activations of \emph{low-confidence} examples} (TriviaQA, Mistral). These tables show what concepts each converter promotes; see \cref{tab:logit-lens-converters-trivia-mistral} for a summary.}
  \label{fig:sublayer-logit-lens-low-conf-trivia-mistral}
\end{figure*}

\newcolumntype{C}{>{\centering\arraybackslash}X}
\clearpage
\begin{table*}[t]
\centering
\begin{subtable}{\textwidth}
\centering
\tiny
\begin{tabularx}{\textwidth}{|l|l|C|C|C|C|}
\hline
\multicolumn{2}{|l|}{\multirow{2}{*}{\textbf{Component}}} & \multicolumn{2}{c|}{\textbf{Mean activation}} & \multicolumn{2}{c|}{\textbf{Steering vector}} \\
\cline{3-6}
\multicolumn{2}{|l|}{} & \textbf{High confidence group} & \textbf{Low confidence group} & \textbf{Positive confidence direction} & \textbf{Negative confidence direction} \\
\hline
\multirow{3}{*}{Confidence converters} & \texttt{m20} & `confident' & `less', `unlikely' & `true', `affirm', `Yes' & `false' \\
\cline{2-6}
& \texttt{m24} & `almost', `One' & `fifty' & `almost', `Almost', `ONE' & `zero', `thirty' \\
\cline{2-6}
& \texttt{m27} & `1' & `0' & `1' & --- \\
\hline
Hedging converters & \texttt{m31} & `1', `0' & `1' & `0' & `4', `3' \\
\hline
\end{tabularx}
\caption{Pre-period (CC+1)}
\end{subtable}

\vspace{0.5em}

\begin{subtable}{\textwidth}
\centering
\tiny
\begin{tabularx}{\textwidth}{|l|l|C|C|C|C|}
\hline
\multicolumn{2}{|l|}{\multirow{2}{*}{\textbf{Component}}} & \multicolumn{2}{c|}{\textbf{Mean activation}} & \multicolumn{2}{c|}{\textbf{Steering vector}} \\
\cline{3-6}
\multicolumn{2}{|l|}{} & \textbf{High confidence group} & \textbf{Low confidence group} & \textbf{Positive confidence direction} & \textbf{Negative confidence direction} \\
\hline
\multirow{4}{*}{Confidence converters} & \texttt{m20} & `fully', `completely', `entirely' & --- & `fully', `completely', `entirely' & --- \\
\cline{2-6}
& \texttt{m24} & `virtually', `almost', `nearly' & --- & `virtually', `almost' & `Quarter', `half' \\
\cline{2-6}
& \texttt{m28} & `0', `zero' & `0', `1', `2' & `0', `zero' & --- \\
\cline{2-6}
& \texttt{m30}, \texttt{m31} & `0', `1', `2', `5', `9' & `2', `3', `4' & --- & `2', `3', `4' \\
\hline
Hedging converters & \texttt{a30} & `8', `9', `0' & `8', `0', `5' & --- & `zero', `1' \\
\hline
\end{tabularx}
\caption{Post-period (CC+3)}
\end{subtable}
\caption{
\textbf{Summary of \emph{confidence-related tokens} obtained by applying logit lens to the output activations of \textbf{converters}.} Tokens are selected from the top-3 logit lens outputs for the mean activation of each confidence group and for both directions of the difference-in-means steering vector. Results are from Mistral on TriviaQA with the numeric prompt, at the pre-period and post-period positions. Confidence converters promote high-confidence concepts, while hedging converters promote low-confidence ones. Original sources of the summary are \cref{fig:sublayer-logit-lens-high-conf-trivia-mistral,fig:sublayer-logit-lens-low-conf-trivia-mistral}.
}
\label{tab:logit-lens-converters-trivia-mistral}
\end{table*}


\clearpage

\begin{table*}[t]
\centering
{%
\tiny
\setlength{\tabcolsep}{1.1pt}
\renewcommand{\arraystretch}{1.25}
\begin{subtable}{\textwidth}
\centering
\begin{tabularx}{\textwidth}{|l|l!{\vrule width 1pt}>{\centering\arraybackslash}X|>{\centering\arraybackslash}X|>{\centering\arraybackslash}X|>{\columncolor{gray!12}\centering\arraybackslash}X|>{\centering\arraybackslash}X|>{\centering\arraybackslash}X|>{\centering\arraybackslash}X|>{\columncolor{gray!12}\centering\arraybackslash}X|>{\columncolor{gray!12}\centering\arraybackslash}X!{\vrule width 1pt}>{\centering\arraybackslash}X|>{\centering\arraybackslash}X|>{\centering\arraybackslash}X|>{\columncolor{gray!12}\centering\arraybackslash}X|>{\centering\arraybackslash}X|>{\centering\arraybackslash}X|>{\centering\arraybackslash}X|>{\columncolor{gray!12}\centering\arraybackslash}X|>{\columncolor{gray!12}\centering\arraybackslash}X!{\vrule width 1pt}}
\hline
\multicolumn{2}{|c!{\vrule width 1pt}}{Dataset} & \multicolumn{9}{c!{\vrule width 1pt}}{\textbf{TriviaQA}} & \multicolumn{9}{c!{\vrule width 1pt}}{\textbf{MATH}} \\
\hline
\multicolumn{2}{|c!{\vrule width 1pt}}{\makecell{Source $\rightarrow$\\Target}} & \multicolumn{4}{c|}{\textbf{Low $\rightarrow$ High}} & \multicolumn{4}{c|}{\textbf{High $\rightarrow$ Low}} & \textbf{$\overline{S}$} & \multicolumn{4}{c|}{\textbf{Low $\rightarrow$ High}} & \multicolumn{4}{c|}{\textbf{High $\rightarrow$ Low}} & \textbf{$\overline{S}$} \\
\cline{1-2}\cline{3-10}\cline{12-19}
\multicolumn{2}{|c!{\vrule width 1pt}}{Metric} & \textbf{$\overline{\text{VC}}$} & \textbf{$\overline{\text{VCE}}$} & \textbf{$\overline{\text{SAP}}$} & \textbf{$\overline{S}$} & \textbf{$\overline{\text{VC}}$} & \textbf{$\overline{\text{VCE}}$} & \textbf{$\overline{\text{SAP}}$} & \textbf{$\overline{S}$} & \textbf{(Avg)} & \textbf{$\overline{\text{VC}}$} & \textbf{$\overline{\text{VCE}}$} & \textbf{$\overline{\text{SAP}}$} & \textbf{$\overline{S}$} & \textbf{$\overline{\text{VC}}$} & \textbf{$\overline{\text{VCE}}$} & \textbf{$\overline{\text{SAP}}$} & \textbf{$\overline{S}$} & \textbf{(Avg)} \\
\hline
\multicolumn{2}{|l!{\vrule width 1pt}}{\textbf{No Steering}} & \textit{0.045} & -- & -- & -- & \textit{0.971} & -- & -- & -- & -- & \textit{0.009} & -- & -- & -- & \textit{0.948} & -- & -- & -- & -- \\
\hline
\multirow{2}{*}{\makecell[l]{\textbf{Baseline}\\\textbf{(Residual)}}} & $l{=}1$ & 0.942 & 0.939 & \textbf{0.838} & \textbf{0.785} & 0.392 & 0.602 & 0.928 & 0.535 & 0.660 & 0.865 & 0.848 & \textbf{0.703} & \textbf{0.582} & 0.051 & \textbf{0.870} & 0.613 & 0.538 & 0.560 \\
\cline{2-20}
 & $l{=}5$ & \textbf{1.000} & 0.856 & 0.486 & 0.486 & \textbf{0.010} & \textbf{0.901} & 0.703 & 0.703 & 0.595 & \textbf{1.000} & \textbf{0.973} & 0.225 & 0.216 & \textbf{0.000} & 0.793 & 0.126 & 0.117 & 0.167 \\
\hline
\rowcolor{gray!22}
 & $k{=}10$ & 0.937 & 0.916 & 0.760 & \cellcolor{gray!34}0.704 & 0.487 & 0.508 & \textbf{0.930} & \cellcolor{gray!34}0.456 & \cellcolor{gray!34}0.580 & 0.881 & 0.846 & 0.660 & \cellcolor{gray!34}0.547 & 0.053 & 0.863 & \textbf{0.680} & \cellcolor{gray!34}\textbf{0.605} & \cellcolor{gray!34}\textbf{0.576} \\
\cline{2-20}
\rowcolor{gray!22}
\multirow{-2}{*}{\textbf{Top-$k$}} & $k{=}15$ & 0.998 & \textbf{0.977} & 0.750 & \cellcolor{gray!34}0.750 & 0.139 & 0.860 & 0.910 & \cellcolor{gray!34}\textbf{0.776} & \cellcolor{gray!34}\textbf{0.763} & 0.865 & 0.769 & 0.520 & \cellcolor{gray!34}0.435 & 0.084 & 0.867 & 0.460 & \cellcolor{gray!34}0.392 & \cellcolor{gray!34}0.414 \\
\hline
\end{tabularx}
\subcaption{\textbf{Mistral}}
\end{subtable}

\vspace{1em}

\begin{subtable}{\textwidth}
\centering
\begin{tabularx}{0.55\textwidth}{|l|l!{\vrule width 1pt}>{\centering\arraybackslash}X|>{\centering\arraybackslash}X|>{\centering\arraybackslash}X|>{\columncolor{gray!12}\centering\arraybackslash}X|>{\centering\arraybackslash}X|>{\centering\arraybackslash}X|>{\centering\arraybackslash}X|>{\columncolor{gray!12}\centering\arraybackslash}X|>{\columncolor{gray!12}\centering\arraybackslash}X!{\vrule width 1pt}}
\hline
\multicolumn{2}{|c!{\vrule width 1pt}}{Dataset} & \multicolumn{9}{c!{\vrule width 1pt}}{\textbf{TriviaQA}} \\
\hline
\multicolumn{2}{|c!{\vrule width 1pt}}{\makecell{Source $\rightarrow$\\Target}} & \multicolumn{4}{c|}{\textbf{Low $\rightarrow$ High}} & \multicolumn{4}{c|}{\textbf{High $\rightarrow$ Low}} & \textbf{$\overline{S}$} \\
\cline{1-2}\cline{3-10}
\multicolumn{2}{|c!{\vrule width 1pt}}{Metric} & \textbf{$\overline{\text{VC}}$} & \textbf{$\overline{\text{VCE}}$} & \textbf{$\overline{\text{SAP}}$} & \textbf{$\overline{S}$} & \textbf{$\overline{\text{VC}}$} & \textbf{$\overline{\text{VCE}}$} & \textbf{$\overline{\text{SAP}}$} & \textbf{$\overline{S}$} & \textbf{(Avg)} \\
\hline
\multicolumn{2}{|l!{\vrule width 1pt}}{\textbf{No Steering}} & \textit{0.114} & -- & -- & -- & \textit{0.900} & -- & -- & -- & -- \\
\hline
\multirow{2}{*}{\makecell[l]{\textbf{Baseline}\\\textbf{(Residual)}}} & $l{=}1$ & 0.839 & 0.800 & 0.631 & 0.497 & 0.379 & 0.576 & 0.901 & 0.501 & 0.499 \\
\cline{2-11}
 & $l{=}5$ & \textbf{0.949} & 0.801 & 0.342 & 0.322 & 0.200 & 0.596 & 0.604 & 0.470 & 0.396 \\
\hline
\rowcolor{gray!22}
 & $k{=}10$ & 0.871 & 0.771 & 0.630 & \cellcolor{gray!34}0.530 & 0.367 & 0.583 & \textbf{0.940} & \cellcolor{gray!34}0.550 & \cellcolor{gray!34}0.540 \\
\cline{2-11}
\rowcolor{gray!22}
\multirow{-2}{*}{\textbf{Top-$k$}} & $k{=}15$ & 0.923 & \textbf{0.843} & \textbf{0.670} & \cellcolor{gray!34}\textbf{0.588} & \textbf{0.167} & \textbf{0.791} & 0.900 & \cellcolor{gray!34}\textbf{0.729} & \cellcolor{gray!34}\textbf{0.658} \\
\hline
\end{tabularx}
\subcaption{\textbf{Mistral, Linguistic}}
\end{subtable}

\vspace{1em}

\begin{subtable}{\textwidth}
\centering
\begin{tabularx}{\textwidth}{|l|l!{\vrule width 1pt}>{\centering\arraybackslash}X|>{\centering\arraybackslash}X|>{\centering\arraybackslash}X|>{\columncolor{gray!12}\centering\arraybackslash}X|>{\centering\arraybackslash}X|>{\centering\arraybackslash}X|>{\centering\arraybackslash}X|>{\columncolor{gray!12}\centering\arraybackslash}X|>{\columncolor{gray!12}\centering\arraybackslash}X!{\vrule width 1pt}>{\centering\arraybackslash}X|>{\centering\arraybackslash}X|>{\centering\arraybackslash}X|>{\columncolor{gray!12}\centering\arraybackslash}X|>{\centering\arraybackslash}X|>{\centering\arraybackslash}X|>{\centering\arraybackslash}X|>{\columncolor{gray!12}\centering\arraybackslash}X|>{\columncolor{gray!12}\centering\arraybackslash}X!{\vrule width 1pt}}
\hline
\multicolumn{2}{|c!{\vrule width 1pt}}{Dataset} & \multicolumn{9}{c!{\vrule width 1pt}}{\textbf{TriviaQA}} & \multicolumn{9}{c!{\vrule width 1pt}}{\textbf{MATH}} \\
\hline
\multicolumn{2}{|c!{\vrule width 1pt}}{\makecell{Source $\rightarrow$\\Target}} & \multicolumn{4}{c|}{\textbf{Low $\rightarrow$ High}} & \multicolumn{4}{c|}{\textbf{High $\rightarrow$ Low}} & \textbf{$\overline{S}$} & \multicolumn{4}{c|}{\textbf{Low $\rightarrow$ High}} & \multicolumn{4}{c|}{\textbf{High $\rightarrow$ Low}} & \textbf{$\overline{S}$} \\
\cline{1-2}\cline{3-10}\cline{12-19}
\multicolumn{2}{|c!{\vrule width 1pt}}{Metric} & \textbf{$\overline{\text{VC}}$} & \textbf{$\overline{\text{VCE}}$} & \textbf{$\overline{\text{SAP}}$} & \textbf{$\overline{S}$} & \textbf{$\overline{\text{VC}}$} & \textbf{$\overline{\text{VCE}}$} & \textbf{$\overline{\text{SAP}}$} & \textbf{$\overline{S}$} & \textbf{(Avg)} & \textbf{$\overline{\text{VC}}$} & \textbf{$\overline{\text{VCE}}$} & \textbf{$\overline{\text{SAP}}$} & \textbf{$\overline{S}$} & \textbf{$\overline{\text{VC}}$} & \textbf{$\overline{\text{VCE}}$} & \textbf{$\overline{\text{SAP}}$} & \textbf{$\overline{S}$} & \textbf{(Avg)} \\
\hline
\multicolumn{2}{|l!{\vrule width 1pt}}{\textbf{No Steering}} & \textit{0.163} & -- & -- & -- & \textit{0.943} & -- & -- & -- & -- & \textit{0.161} & -- & -- & -- & \textit{0.942} & -- & -- & -- & -- \\
\hline
\multirow{2}{*}{\makecell[l]{\textbf{Baseline}\\\textbf{(Residual)}}} & $l{=}1$ & 0.905 & 0.872 & \textbf{0.770} & \textbf{0.668} & 0.558 & 0.414 & \textbf{0.900} & 0.335 & 0.501 & 0.784 & 0.738 & \textbf{0.560} & 0.401 & 0.735 & 0.226 & \textbf{0.610} & 0.122 & 0.261 \\
\cline{2-20}
 & $l{=}5$ & \textbf{0.999} & \textbf{0.999} & 0.230 & 0.230 & \textbf{0.021} & 0.949 & 0.390 & 0.390 & 0.310 & \textbf{0.993} & \textbf{0.991} & 0.160 & 0.160 & 0.328 & 0.642 & 0.050 & 0.040 & 0.100 \\
\hline
\rowcolor{gray!22}
 & $k{=}10$ & 0.940 & 0.910 & 0.660 & \cellcolor{gray!34}0.606 & 0.244 & 0.744 & 0.840 & \cellcolor{gray!34}0.605 & \cellcolor{gray!34}0.606 & 0.948 & 0.938 & 0.500 & \cellcolor{gray!34}0.470 & 0.098 & 0.895 & 0.530 & \cellcolor{gray!34}0.475 & \cellcolor{gray!34}0.473 \\
\cline{2-20}
\rowcolor{gray!22}
\multirow{-2}{*}{\textbf{Top-$k$}} & $k{=}15$ & 0.943 & 0.912 & 0.590 & \cellcolor{gray!34}0.537 & 0.042 & \textbf{0.956} & 0.800 & \cellcolor{gray!34}\textbf{0.757} & \cellcolor{gray!34}\textbf{0.647} & 0.929 & 0.913 & 0.520 & \cellcolor{gray!34}\textbf{0.483} & \textbf{0.000} & \textbf{1.000} & 0.500 & \cellcolor{gray!34}\textbf{0.500} & \cellcolor{gray!34}\textbf{0.492} \\
\hline
\end{tabularx}
\subcaption{\textbf{Gemma}}
\end{subtable}
}
\caption{\textbf{\emph{Targeted Component Steering} (top-$k$) at all \emph{generated token positions}, demonstrating relative interference on the answer.} All runs use $\alpha = 1$. Each metric is the $\overline{\text{mean}}$ over all samples. \textbf{Bold} marks the best value of each metric. Baselines steer the residual stream at the top-$l$ layers, which are ranked by the causal effect at \texttt{last\_A} (\cref{fig:heatmap-all-activation-steering}). $l=1$ is the only in-distribution residual steering setting, and $l=k/2$ matches TCS's component count, as each layer has two sublayers. All runs use the steering vector computed on TriviaQA at \texttt{last\_A}, as that is where the direction first appears strongly and is most causal. Therefore, this demonstrates the transferability of the confidence direction. More importantly, TCS achieves the highest $\overline{S}$ (Avg) in every setting.}
\label{tab:tcs-specificity-all}
\end{table*}

\end{document}